%% file: main.tex
\documentclass{article} 
\usepackage{iclr2027_stylefiles/iclr2027_conference}
\usepackage{times}

\usepackage{hyperref}
\usepackage{url}

\input{common/00_packages}
\input{common/00_macros}

\title{Learning with empirical measures: practical transformers with universality guarantees}

\author{Maria-Luiza Vladarean, Pouria Fatemi \& Suvrit Sra\\
Department of Mathematics, Technical University of Munich,\\
Munich, Germany \\
\texttt{\{maria.vladarean,pouria.fatemi,s.sra\}@tum.de} \\
}

\iclrfinalcopy 
\begin{document}

\maketitle

\begin{abstract}
We propose the \emph{Quantile Transformer}, a transformer-based architecture for learning with empirical measures. This architecture alleviates the computational burden of existing transformer layers for this task, which either require all-to-all particle interactions or rely on expensive optimal transport subprocedures.
For measures on $\R$, we encode each empirical measure as a finite-dimensional token derived from order statistics and establish universal approximation guarantees for continuous maps on compact classes. For measures on $\R^d$, we extend both the construction and the universality result to compact classes of elliptical distributions using finitely many  one-dimensional projections. Preliminary synthetic experiments validate our approach in terms of both learning performance and computational efficiency.
\end{abstract}

\input{1_introduction}

\input{2_preliminaries_and_setting}

\input{3_theory}
\input{4_experiments}

\input{6_conclusion}

\subsection*{AI Use Statement}

GPT-5.5, GPT-5.6 Sol, and GPT-6 Astra were used across the development of this work to assist with polishing the writing, retrieving and discovering relevant literature, and brainstorming proof strategies and research directions for the theoretical results. The authors independently developed, completed, and verified all final proofs, critically evaluated all AI-assisted suggestions. The code was fully developed with Codex, which was relentlessly micromanaged by the authors (in this instance, contrary to the real world, micromanaging proved useful). We take full responsibility for the final content of this work, including all text, claims, proofs, code, and other artifacts produced with the assistance of generative AI.

\subsection*{Ethics statement}
This work is theoretical and aims to advance the understanding of machine learning. We identify no direct ethical or societal implications specific to the results, and any downstream impacts would depend on future applications.

\subsection*{Reproducibility statement}
All assumptions underlying the theoretical results are stated explicitly, with complete proofs provided in the appendices.  Appendix~\ref{sec:app-additional-exp-details} provides the synthetic data generation, model architecture, hyperparameter selection, training, evaluation, and computational details for the experiments. All code used to produce the experimental results is available at \url{https://github.com/mvladarean/quantile_transformers}.

\bibliography{references}
\bibliographystyle{iclr2027_stylefiles/iclr2027_conference}

\newpage

\appendix

\input{7_0_appendix_additional_literature}
\newpage
\input{7_2_appendix_auxiliary_results}
\newpage
\input{7_3_appendix_section_3}
\newpage
\input{7_3_appendix_section_5}
\newpage
\input{7_4_appendix_elliptical_distributions}

\input{new_decoder_draft}
\newpage
\input{7_1_appendix_additional_exp_details}

\end{document}

%% file: common/00_packages.tex
\usepackage{booktabs} 
\usepackage[tableposition=below, font=small]{caption}
\usepackage{float}
\usepackage[makeroom]{cancel}
\usepackage{enumitem}
\setlist[enumerate]{label = (\alph*),
                    ref = (\alph*),
                    topsep = 2mm,
                    parsep = 2mm,
                    itemsep = 3mm,
                    partopsep = 3mm
                   }
\setlist[itemize]{topsep = 2mm,
                    parsep = 2mm,
                    itemsep = 3mm,
                    partopsep = 3mm
                   }
                   
\usepackage{makecell}
\usepackage{amsfonts, amsmath, amssymb, amsthm}
\usepackage{thmtools,thm-restate}
\usepackage{mdframed}
\usepackage{algorithm}
\usepackage{algorithmic}

\usepackage{nicefrac}
\usepackage{tikz}
\usetikzlibrary{positioning,calc}
\usepackage{pifont}
\usepackage{colortbl}
\usepackage[rightcaption]{sidecap}
\usepackage{times}
\usepackage{dirtytalk}
\usepackage{mdframed}
\usepackage{cleveref}
\usepackage{times}
\usepackage{mathtools}
\usepackage{empheq}
\usepackage[font=small]{caption}
\usepackage{dblfloatfix}
\usepackage{bm}
\usepackage{leftindex}

\usepackage{siunitx} 
\usepackage[htt]{hyphenat}
\usepackage{appendix}

\usepackage{graphicx,xcolor}
\graphicspath{{images/}}

\usepackage{subfig}
\usepackage{booktabs}
\usepackage{lipsum}
\usepackage{microtype}
\usepackage{url}
\usepackage{multirow}
\usepackage[final]{pdfpages}

\newcounter{plotpanel}[figure]
\renewcommand{\theplotpanel}{\alph{plotpanel}}

\newcommand{\plotpanel}[4][0.326\linewidth]{%
  \refstepcounter{plotpanel}%
  \label{#4}%
  \begin{minipage}[t]{#1}
    \centering
    {\quad \fontsize{6pt}{7pt}\selectfont
      \textbf{(\theplotpanel)} #2\par}%
    \vspace{1pt}
    \includegraphics[width=\linewidth]{#3}
  \end{minipage}%
}

%% file: common/00_macros.tex
\makeatletter
\def\blfootnote{\xdef\@thefnmark{}\@footnotetext}
\makeatother

\newcommand{\avggradg}[2][]{\widetilde{\nabla}  g \ifx\\#1\\\else _{#1}\fi (#2)}

\newcommand{\Astoc}[1][]{\AA(\xi \ifx\\#1\\\else _{#1}\fi )}
\newcommand{\Astoci}[1][]{\AA(\xi \ifx\\#1\\\else _{#1}\fi )}

\let\norm\undefined 
\newcommand{\norm}[1]{\left\lVert \, #1 \, \right\rVert}
\newcommand{\abs}[1]{\left\lvert \, #1 \, \right\rvert}

\newcommand{\dotprod}[2]{\langle #1 ,\: #2  \rangle}

\newcommand{\wasstwo}{W_2}
\newcommand{\slicedwass}{SW}

\newcommand{\normal}{\mathcalorigin{N}}

\def\tr{{\rm Tr \,}}

\newcommand{\Exp}{\mathbb{E}}
\newcommand{\bigO}[1]{\mathcalorigin{O}\left(#1\right)}

\newcommand{\defeq}{\; \coloneqq \;}

\def\nn{{ \nonumber }}

\DeclareMathOperator*{\argmin}{arg\,min}

\DeclareMathOperator{\dist}{\mathrm{dist}}
\DeclareMathOperator{\proj}{\mathrm{proj}}

\newcommand{\Law}{\operatorname{law}}

\allowdisplaybreaks

\newcommand{\mathcalorigin}[1]{\mathcal{#1}}

\DeclareMathAlphabet{\mathcal}{OMS}{cmsy}{m}{n}
\DeclareMathAlphabet{\mathbfcal}{OMS}{cmsy}{b}{n}

\newtheorem{theorem}{Theorem}
\numberwithin{theorem}{section}

\newtheorem{lemma}{Lemma}
\numberwithin{lemma}{section}

\newtheorem{proposition}{Proposition}
\numberwithin{proposition}{section}

\newtheorem{remark}{Remark}
\numberwithin{remark}{section}

\newtheorem{corollary}{Corollary}
\numberwithin{corollary}{section}

\newtheorem{definition}{Definition}
\numberwithin{definition}{section}

\newtheorem{assumption}{Assumption}
\numberwithin{assumption}{section}

\numberwithin{example}{section}

\declaretheorem[name=Theorem,numberwithin=section]{thm-rest}
\declaretheorem[name=Lemma,numberwithin=section]{lem-rest}
\declaretheorem[name=Corollary,numberwithin=section]{cor-rest}
\declaretheorem[name=Definition,numberwithin=section]{def-rest}
\declaretheorem[name=Proposition,numberwithin=section]{prop-rest}
\declaretheorem[name=Assumption,numberwithin=section]{ass-rest}

\makeatletter
\renewenvironment{proof}[1][\proofname]{%
  \par\pushQED{\qed}\normalfont%
  \topsep6\p@\@plus6\p@\relax
  \trivlist\item[\hskip\labelsep\bfseries#1\@addpunct{.}]%
  \ignorespaces
}{%
  \popQED\endtrivlist\@endpefalse
}
\makeatother

\providecommand{\0}{\bm{0}}
\providecommand{\1}{\bm{1}}

\renewcommand{\AA}{\bm{A}}
\providecommand{\bb}{\bm{b}}
\providecommand{\BB}{\bm{B}}
\providecommand{\cc}{\bm{c}}
\providecommand{\CC}{\bm{C}}

\providecommand{\ee}{\bm{e}}
\providecommand{\EE}{\bm{E}}

\renewcommand{\gg}{\bm{g}}
\providecommand{\hh}{\bm{h}}
\providecommand{\HH}{\bm{H}}

\providecommand{\II}{\bm{I}}
\providecommand{\I}{\bm{I}}

\providecommand{\KK}{\bm{K}}

\providecommand{\mm}{\bm{m}}

\providecommand{\nn}{\bm{n}}

\providecommand{\pp}{\bm{p}}
\providecommand{\PP}{\bm{P}}
\providecommand{\qq}{\bm{q}}
\providecommand{\QQ}{\bm{Q}}

\providecommand{\RR}{\bm{R}}

\renewcommand{\ss}{\bm{s}}
\providecommand{\bt}{\bm{t}}
\providecommand{\uu}{\bm{u}}
\providecommand{\vv}{\bm{v}}

\providecommand{\ww}{\bm{w}}

\providecommand{\YY}{\bm{Y}}

\providecommand{\xx}{\bm{x}}
\providecommand{\XX}{\bm{X}}
\providecommand{\yy}{\bm{y}}
\providecommand{\zz}{\bm{z}}

\newcommand{\bmu}{\boldsymbol{\mathbf{\mu}}}
\newcommand{\bnu}{\boldsymbol{\mathbf{\nu}}}
\newcommand{\bSigma}{\boldsymbol{\mathbf{\Sigma}}}
\newcommand{\R}{\mathbb{R}}

\newcommand{\cK}{\mathcal{K}}
\newcommand{\cP}{\mathcal{P}}
\newcommand{\cC}{\mathcal{C}}

\newcommand{\cZ}{\mathcal{Z}}
\newcommand{\cE}{\mathcal{E}}
\newcommand{\cQ}{\mathcal{Q}}
\newcommand{\cS}{\mathcal{S}}
\newcommand{\cV}{\mathcal{V}}
\newcommand{\id}{\mathrm{id}}
\newcommand{\transf}{\mathcal{T}_\theta}
\newcommand{\transfm}{\mathcal{T}_{M,\theta}}
\newcommand{\iid}{\textnormal{i.\@i.\@d. }}
\newcommand{\elltwo}{{L^2}}
\newcommand{\elltwoLong}{{L^2(0,1)}}

\newcommand{\elliptic}{\mathrm{ell}}

\definecolor{Gray}{gray}{0.9}
\definecolor{TableRowColor}{rgb}{0.91,1.0,0.98}
\definecolor{TableMentionColor}{rgb}{0.0, 0.47, 0.44}

\definecolor{mygray}{gray}{0.6}

\definecolor{dark-gray}{gray}{0.3}
\definecolor{dkgray}{rgb}{.4,.4,.4}
\definecolor{dkblue}{rgb}{0,0,.5}
\definecolor{medblue}{rgb}{0,0,.75}
\definecolor{rust}{rgb}{0.5,0.1,0.1}
\definecolor{darkblue}{rgb}{0,0.08,0.45}
\definecolor{mydarkgreen}{RGB}{39,130,67}

\definecolor{mydarkred}{RGB}{192,47,25}
\definecolor{darkblue}{rgb}{0.0,0.0,0.65}
\definecolor{darkred}{rgb}{0.68,0.05,0.0}
\definecolor{darkgreen}{rgb}{0.0,0.29,0.29}
\definecolor{darkpurple}{rgb}{0.47,0.09,0.29}
\definecolor{mydarkblue}{rgb}{0,0.08,0.45}

\def\BT{\begin{theorem}}
	\def\ET{\end{theorem}}
\def\BL{\begin{lemma}}
	\def\EL{\end{lemma}}
\def\BC{\begin{corollary}}
	\def\EC{\end{corollary}}
\def\BD{\begin{definition}}
	\def\ED{\end{definition}}
\def\BR{\begin{remark}}
	\def\ER{\end{remark}}
\def\BAS{\begin{assumption}}
	\def\EAS{\end{assumption}}
\def\BI{\begin{itemize}}
	\def\EI{\end{itemize}}
\def\BP{\begin{proposition}}
	\def\EP{\end{proposition}}

\def\beq{\begin{equation}}
\def\eeq{\end{equation}}
\def\ba{\begin{array}}
	\def\ea{\end{array}}
\newcommand{\loss}{\mathcalorigin{L}}

\newcommand{\tf}{\mathcalorigin{T}}

\crefname{equation}{Eq.}{equations}
\Crefname{equation}{Equation}{equations}
\crefname{table}{Tab.}{tables}
\Crefname{table}{Table}{tables}
\crefname{figure}{Fig.}{figures}
\Crefname{figure}{Figure}{figures}
\crefname{algorithm}{Alg.}{algorithms}
\Crefname{algorithm}{Algorithm}{algorithms}
\crefname{section}{Sec.}{sections}
\Crefname{section}{Section}{sections}

\newcommand{\W}{W}

\definecolor{darkblue}{rgb}{0.0,0.0,0.65}
\definecolor{darkred}{rgb}{0.68,0.05,0.0}
\hypersetup{
   colorlinks = true,
   citecolor  = darkblue,
   linkcolor  = darkred,
   filecolor  = darkblue,
   urlcolor   = darkblue,
 }

%% file: 1_introduction.tex
\section{Introduction}
\label{sec:intro}

This paper proposes a transformer-based architecture for learning sequence-to-sequence maps over $\cP_2(\R^d)$ from finite samples, and establishes its ability to approximate continuous functions on compact measure sets.
Specifically, for a sequence of $T$ probability measures $\{\mu_t\}_{t=1}^T \subset \cP_2(\R^d)$ observed through their $M$-atom empirical counterparts $\{\widehat\mu_{t,M}\}_{t=1}^T \subseteq \cE_M(\R^d)$, we target architectures $\transfm: \cE_M(\R^d)^T \to \cE_M(\R^d)^T, \; \theta \in \R^p$ capable of ensuring arbitrary closeness to some continuous $\varphi: \cK^T \to \cK^T 
$\footnote{For notational simplicity, we take identical input and output classes. The universality arguments extend to continuous maps
\(\varphi:\mathcal K_{\mathrm{in}}^T\to\mathcal K_{\mathrm{out}}^T\)
between distinct compact subclasses of the measure class under consideration.}, as measured by 
{
\setlength{\abovedisplayskip}{3pt}
\setlength{\belowdisplayskip}{3pt}
\begin{align}
\label{eq:learning-objective}
    \max_{s \in \{1, \ldots T\} } \;\wasstwo\left(\;\transfm  (\{\widehat \mu_{t,M}\}_{t=1}^T )_s , \; \varphi(\{\mu_t\}_{t=1}^T)_{s} \; \right),
\end{align}
}where $\cK\subseteq\cP_2(\R^d)$ is $\wasstwo$-compact and $\wasstwo$ is the Wasserstein-2 distance. We balance practical concerns with theoretical guarantees by: i) controlling the forward pass complexity relative to $M$; ii) avoiding optimal transport subproblems during training; iii) ensuring consistency when $M \to \infty$, and iv) ensuring high-probability approximation universality for several measure classes.

Learning with distributional inputs is important when the objects of study are accessible only through samples. For example, in cellular dynamics and socio-economic systems, technological constraints~\citep{macosko2015highly} and privacy concerns~\citep{dwork2014algorithmic} preclude longitudinal tracking, and dynamics must be inferred from sequences of distribution-valued cross-sectional measurements. More generally, distributions can be used to summarize large collections of observations without renouncing knowledge of within-group variation~\citep{billard2003statistics,beranger2023new}. A prominent such example is AlphaFold~\citep{jumper2021highly,abramson2024accurate}, where distributions are used to model inter-residue distances for guiding protein structure prediction.

\paragraph{Related work.} 
Existing measure-based approaches typically equate tokens with empirical measure atoms, placing expressive modeling at odds with practical sequence processing:
this is the case for early measure-to-measure networks~\citep{de2019stochastic}, mean-field and measure-valued formulations of self-attention~\citep{geshkovski2024mathematicalperspectivetransformers,biswal2024universal,castin2025unified,bach2025learning}, and recent practical transformers~\citep{vandergrift2026measure}. At finite sample size, this particle-level representation entails quadratic interactions in $M$, and joint exposure to attention of $T$ measures incurs an impractical $\bigO{T^2M^2d}$ cost. In particular for self attention, the interacting-particle viewpoint was introduced by~\citet{lu2019understanding,vuckovic2020mathematical}, with the latter formulating self-attention as a nonlinear operator on probability measures and studying its Wasserstein regularity and stability. 

A separate line of work studies the continuous-depth regime of interacting particle transformers: \citet{geshkovski2024mathematicalperspectivetransformers,rigollet2026mean} model tokens as particles whose empirical measure evolves via a nonlinear continuity equation in the forward pass. Their simplified architecture yields a permutation-equivariant measure flow on $\mathbb S^{d-1}$, studied primarily for its long-time (large depth) clustering behavior. Subsequently, \citet{geshkovski2026measure} show that such a transformer augmented with ReLU feed-forward layers can interpolate finitely many measure pairs on $\mathbb S^{d-1}$. However, their inputs evolve separately under a shared map,
instead of being jointly coupled by attention. 

Finally,~\citet{vandergrift2026measure} tackle measure-to-measure regression on independent input--output pairs, using transformers to learn nonlinear measure-dependent pushforwards. Similarly, their architecture acts on the particles of a single measure, handling temporality by regressing on pairs of consecutive measures instead of joint modeling. 
Together, these works expose a vacant middle ground of theoretically backed yet still practical sequence-to-sequence architectures, which our paper addresses. Further related work is deferred to Appendix~\ref{app-sec:additional-related-lit} and section-level discussions.

\paragraph{Contributions.} We propose finite-dimensional measure representations that are compatible with $\wasstwo$-geometry and consistent in the population limit.
These representations form the basis of the \emph{Quantile Transformer}, our architecture that casts learning over sequences of measures as Euclidean token prediction. A standard transformer can then be trained with Euclidean losses in this token space.
Technically, we exploit the isometric representation of $(\cP_2(\R),\wasstwo)$ by quantile functions together with finite-dimensional projections onto step-function spaces, to represent each empirical measure by its normalized order statistics. 
We then extend this approach to elliptical measures in $\cP(\R^d)$, where finitely many one-dimensional projections were shown to be measure-identifying in a recent Cram\'er--Wold-type result~\citep{fraiman2023cramer}. 

\begin{figure}[!t]
  \centering
\includegraphics[width=0.87\textwidth]{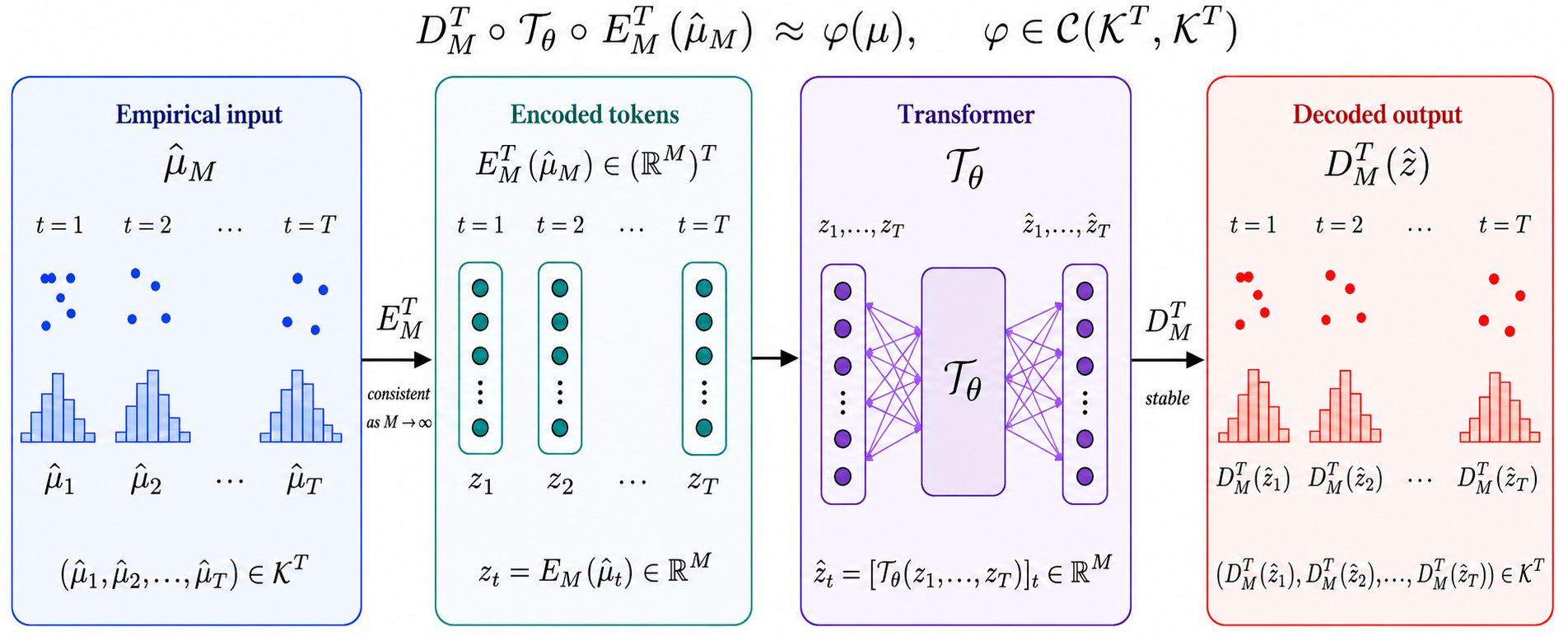}
  \caption{Conceptual pipeline for mapping sequences of empirical measures to sequences of empirical measures.}\vspace{-3mm}
  \label{fig:Schema}
\end{figure}

Consequently, attention operates over measures rather than particles, yielding a forward-pass complexity of $\bigO{T^2Md^2}$ after a one-time offline preprocessing cost of $\bigO{TM\log (M)d^2}$. We highlight the modularity of our construction: geometry-preserving encoders and stable decoders transfer approximation results from Euclidean space transformers into probability measure spaces, while remaining compatible with standard training pipelines. Figure~\ref{fig:Schema} summarizes the architecture, and our theoretical contributions (supported by preliminary experiments) are given below.
\begin{enumerate}[itemsep = 0mm, topsep = 0mm, leftmargin = 8mm]
   \item[\textbf{C1.}] In Section~\ref{subsec:desiderata-and-design-approach}, we formalize general encoder--decoder conditions for representing measures as finite-dimensional tokens and importing approximation universality from Euclidean sequence models. The framework is modular and allows alternative computable encoder--decoder pairs.
    \item[\textbf{C2.}] In Theorem~\ref{thm:transf-universality-gaussian-measures}, we establish high-probability approximation universality for continuous maps over compact subsets of $\cP_2(\R)^T$. Corollary~\ref{cor:transf-universality-expectation-compact-classes} strengthens this to universality in expectation via clipping before decoding, while Proposition~\ref{prop:quantitative-sample-size-thresholds} provides explicit 
    particle-count thresholds for the sampling and 
    finite-resolution
    projection errors under standard regularity assumptions.
    \item[\textbf{C3.}] In Theorem~\ref{thm:transf-universality-Rd}, we extend the high-probability universality result to the class of continuous functions over compact subsets  of elliptical measures in $\cP(\R^d)^T$.
\end{enumerate}

%% file: 2_preliminaries_and_setting.tex
\section{Preliminaries and problem setting}
\label{sec:preliminaries-and-setting}
\textbf{Notation.} We denote vectors and matrices by bold lowercase and uppercase letters, respectively, and scalars by regular letters. 
We write $\ee_i$ for the $i$\textsuperscript{th} canonical basis vector, and $\I_d$ for the 
identity matrix. Unless stated otherwise, $\norm{\cdot}$ denotes the Euclidean norm for vectors and the spectral norm for matrices. We use $\langle \cdot, \cdot \rangle$ for the inner product indexed by the corresponding space.  The cone of symmetric PSD matrices in $\mathbb{R}^{d\times d}$ is denoted by $\mathbb{S}^d_{\tiny +}$. We denote $[M]\coloneqq\{1,\dots,M\}$, and $\mathfrak{S}_M \coloneqq \{ \pi: [M] \to [M] \, \mid \, \pi\text{ is bijective}\}$ be the permutation group over $[M]$. We write $1_A$ for the indicator function of set $A$. We write $W_p$ for the Wasserstein-$p$ distance, $W_p(\mu,\nu) \coloneqq \left( \inf_{\gamma \in \Gamma(\mu,\nu)} \int_{\mathbb{R}^d \times \mathbb{R}^d} \|x-y\|^p \, d\gamma(x,y) \right)^{1/p}$, where $\Gamma(\mu,\nu)$ gives all $(\mu, \nu)$ couplings. We use $\cP_p(\R^d)$ for the set 
$\cP_p(\R^d)
=
\left\{
\mu \mid \int_{\R^d} \|x\|^p\,d\mu(x)<\infty
\right\}$. $\cC_{W_p}(\mathcal X,\mathcal Y)$ defines continuous maps
$\mathcal X\mapsto\mathcal Y$, with product Wasserstein spaces carrying the
product $W_p$ topology.

\paragraph{Problem setting.} We focus on learning functions $\varphi \in \cC_{\wasstwo}(\cK^T, \cK^T)$, where $\cK$ satisfies the following assumption which is equivalent to $\wasstwo$-compactness in $\cP_2(\R^d)$. 
\begin{assumption}
\label{assum:compactness}
    The set $\cK \subseteq \cP_2(\R^d)$ is $\wasstwo$-closed and
$\lim\limits_{R\to\infty}
\sup\limits_{\mu\in\mathcal K}
\int_{\{\|x\|>R\}}\|x\|^2\,d\mu(x)
=0$.
\end{assumption}
\vspace{-0.2cm}
In our scenario where measures are accessed via samples, consider $\mu \in \cP_2(\R^d)$ and a sequence $X_1, X_2, \ldots \overset{\text{\tiny \iid}}{\sim} \mu$. We define the equally weighted $M$-atom empirical measure as
{
\setlength{\abovedisplayskip}{2pt}
\setlength{\belowdisplayskip}{2pt}
\begin{equation}
\widehat \mu_M
\defeq
\frac{1}{M} \sum_{i=1}^M \delta_{X_i}
\in \cE_M(\R^d),
\label{eq:empirical-measure-definition}
\end{equation}
}where $\cE_M(\mathbb R^d)
\coloneqq
\{
M^{-1}\sum_{i=1}^M \delta_{x_i}
\mid
x_i\in\mathbb R^d 
\}$. Letting $\bmu \coloneqq [\mu_1, \ldots \mu_T]$ and $\widehat \bmu_M \coloneqq [\widehat \mu_{1, M}, \ldots \widehat \mu_{T,M}]$, our work seeks approximation guarantees in terms of $\wasstwo(\transfm(\widehat \bmu_M), \varphi(\bmu))$. 
We focus on \(\wasstwo\) since our encoder--decoder schemes map the metric geometry of \((\mathcal P_2(\mathbb R^d), \wasstwo)\) to the Euclidean \(\ell_2\) geometry of standard transformers.
However, the construction and qualitative universality results extend to $W_p$ and $\ell_p$ spaces for $1\leq p<\infty$ with minor modifications. 

\paragraph{Standard transformer architecture.} Let $\tf_\theta$ denote a standard unmasked softmax transformer~\citep{vaswani2017attention}, which was shown to be universal for continuous permutation-equivariant maps on compact product domains~\citep[Theorem~4.3]{pmlr-v221-alberti23a}. For our purposes, we extend the result of~\citet[Theorem~4.3]{pmlr-v221-alberti23a} with positional labels to obtain universality for ordered sequence maps --- the result is stated below, with proof deferred to Appendix~\ref{app-subsec:ordered-transformer-universality}.

\begin{restatable}[Corollary to Theorem 4.3 of
\citet{pmlr-v221-alberti23a}]
{prop-rest}{CorOrderedTransformerUniversality}
\label{cor:ordered-transformer-universality}
Fix $T,q\in\mathbb N_+$, let
$\mathcal U\subseteq\R^q$ be a nonempty compact set, and let
\(
G:
\mathcal U^T
\longrightarrow
(\R^q)^T
\)
be continuous. Then, for every $\eta>0$, there exists a
position-augmented unmasked softmax transformer
\(
\transf:
\mathcal U^T
\longrightarrow
(\R^q)^T
\)
such that
$\sup_{\zz\in\mathcal U^T}
\max_{s\in[T]}
\norm{
\transf(\zz)_s-G(\zz)_s
}_2
<
\eta$.
\end{restatable}

\subsection{Transformers for empirical measures --- an abstract framework}
\label{subsec:desiderata-and-design-approach}

We aim to reduce learning with empirical measures to standard
finite-dimensional sequence learning while preserving population-level
guarantees as $M\to\infty$.  The construction requires three ingredients. 

\paragraph{Step 1: an identifiable population representation.}
Fix a compact set $\cK\subseteq\cP_2(\R^d)$, and choose a separable Hilbert representation
space $\cZ$ and a continuous map
$\Phi:\cP_2(\R^d)\to\cZ$ whose restriction $\Phi|_{\cK}$ is injective\footnote{The pair $(\cZ,\Phi)$ is guaranteed to exist. Indeed, by ~\citep[Theorem~6.18]{villani2009optimal}
 $(\cP_2(\R^d),\wasstwo)$ is Polish and hence separable and metrizable, while
every separable metrizable space is homeomorphic to a subspace of a
separable Hilbert space~\citep[Theorem~VI.10]{nagata1985modern}. }. Compactness
then guarantees that $\Phi|_{\cK}$ is a homeomorphism onto
$\cQ\coloneqq\Phi(\cK)$.  Thus $\Phi$ preserves both underlying measure identifiability and $\wasstwo$-topology, allowing any $\varphi\in C_{\wasstwo}(\cK^T,\cK^T)$ to be represented as the continuous map $\widetilde\varphi: \cQ^T\to\cQ^T$, with $\widetilde\varphi \defeq \Phi^T\circ\varphi\circ(\Phi^{-1})^T$. 

\paragraph{Step 2: consistent finite-dimensional encoding and stable decoding.}
First, choose a deterministic collection of finite-dimensional subspaces
$\{\cZ_r\subseteq\cZ\}_{r\geq1}$ indexed by their dimension,
$\dim(\cZ_r)=r$, with orthogonal projections
$\Pi_r:\cZ\to\cZ_r$\footnote{Since $\cZ_r$ is finite-dimensional, it is closed in $\cZ$ and by the Hilbert projection theorem
\citep[Theorem~12.4]{rudin1991functional}, the
orthogonal projection $\Pi_r$ exists uniquely.} satisfying
\begin{equation}
\label{eq:projection-consistency}
    \lim_{r\to\infty}\norm{z-\Pi_r z}_{\cZ}=0,
    \qquad \forall z\in\cZ.
\end{equation}
Such a collection exists whenever $\cZ$ is separable.
For $M$-atom empirical measures, we let $r$ depend on $M$, such that $ \lim_{M\to\infty}r_M= \infty$. 
Then, to identify $\cZ_r$ with $\R^r$, fix an orthonormal basis
$(e_{r,j})_{j=1}^r$ of $\cZ_r$ and define $C_r:\cZ_r\to\R^r$ as
$    C_r(z)
    \coloneqq
    \bigl(
        \langle z,e_{r,1}\rangle_{\cZ},
        \ldots,
        \langle z,e_{r,r}\rangle_{\cZ}
    \bigr)$.
By Parseval's identity
\citep[Theorem~4.18]{rudin1987real},
$C_r$ is a linear isometric isomorphism.

With these choices, we define the finite-resolution population encoder $\overline E_{r_M}: \cP_2(\R^d) \to \R^{r_M}$ as $\overline E_{r_M} \coloneqq C_{r_M}\circ\Pi_{r_M}\circ\Phi$ and denote its restriction to empirical measures as $E_{r_M}\coloneqq \overline E_{r_M}|_{\cE_M(\R^d)}$. Remark that since $E_{r_M}$ is a function of
the empirical measure, it is permutation-invariant in the sample order. The following encoder consistency result ensues (proof deferred to Appendix~\ref{app-subsec:generic-consistency-result}).
\begin{restatable}
    {prop-rest}{representationConsistency}
\label{prop:representation-consistency}
Let $\cK\subseteq\cP_2(\R^d)$ be compact and $\lim_{M\to\infty} r_M=\infty$, and fix $\mu\in\cP_2(\R^d)$. Then,
\begin{enumerate}[itemsep = 0mm, topsep = 0mm, leftmargin = 8mm]
    \item it holds that $\;\lim_{M\to\infty}
        \sup_{\mu\in\cK}
        \norm{
            C_{r_M}^{-1}\overline E_{r_M}(\mu)-\Phi(\mu)
        }_{\cZ}
        =0$;
    \item it holds that, for every $\eta > 0$,  
$\;\lim_{M\to\infty}
\sup_{\mu\in\mathcal K} 
\mathbb P  ( 
\left\|
C_{r_M}^{-1}E_{r_M}(\widehat\mu_M)-\Phi(\mu)
\right\|_\cZ>\eta
)=0$.
\end{enumerate}
\end{restatable}
In words, the discretized population representation uniformly recovers the true representation, and the empirical representation is consistent. Note that finite-$M$ injectivity is not required of $\Phi$.

Second, choose a decoder defined on the entire space, $D_{r_M}:\R^{r_M}\to\cE_M(\R^d)$, and
which is asymptotically stable around finite-resolution population
representations. Formally, we require
\begin{equation}
\label{eq:decoder-asymptotic-stability}
\lim_{\eta\downarrow0}\; 
\limsup_{M\to\infty}
\sup_{\substack{
    \mu\in\cK,\; z\in\R^{r_M}\\
    \|z-\overline E_{r_M}(\mu)\|_2\leq\eta
}}
\wasstwo\!\left(D_{r_M}(z),\mu\right)
\; = \; 0.
\end{equation}
Uniformly Lipschitz decoders satisfying
    $\lim_{M\to\infty}\sup_{\mu\in\cK}
    \wasstwo\!\left(D_{r_M}(\overline E_{r_M}(\mu)),\mu\right)=0$
are a sufficient special case. Intuitively, decoders must ensure that closeness in $\R^{r_M}$ transfers to $\cP_2(\R^d)$.

\paragraph{Step 3: target function approximation and universality.}  Define the measure-based transformer $\transfm: \cE_M(\R^d)^T \to \cE_M(\R^d)^T, \; \theta \in \R^p$  as the composition 
\begin{equation}
    \label{eq:empirical-measure-to-measure-transformer}
    \transfm(\widehat \bmu_M) \defeq  (D_{r_M} \circ \transf \circ E_{r_M})(\widehat \bmu_M), 
\end{equation}
where $\transf$ is a standard Euclidean transformer. An ideally-trained $\transf$ predicts $\widehat \zz \in \overline E_{r_M}(\cK)$ for which an $f \in \cQ$ exists such that $\widehat \zz = \left(C_{r_M} \circ \Pi_{r_M} \circ \widetilde \varphi\right)(f)$. However, this need not be the case in practice (especially during early training), and any bound on~\eqref{eq:learning-objective} must quantify the distance to $\overline E_{r_M}^T(\cK)$. To this end, we proceed in three steps: first, we define a metric over the product space $\cZ^T$, 
\begin{equation}
    \dist_{T, \cZ} (\qq, \pp) \defeq \max_{s \in [T]} \dist_{\cZ} (\qq_s, \pp_s), \;\; \forall \qq, \pp \in \cZ^T,
    \label{eq:product-ambient-space-general}
\end{equation}
and build an $\alpha$-controlled closed neighborhood $\cQ_\alpha, \, \alpha>0,$ of $\cQ$ relative to~\eqref{eq:product-ambient-space-general} on which a representation's departure from $\overline E_{r_M}^T(\cK)$ is quantifiable. We then define a continuous surrogate $\widetilde\varphi_\alpha: \cQ_\alpha^T \to \cZ^T$ that stays faithful to $\widetilde\varphi$ on $\cQ_\alpha$, i.e., whenever $\;\dist_T(\hh,\qq)\leq \alpha$ for $\qq\in\cQ^T, \, \hh\in\cQ_\alpha^T$, we have $\dist_{T, \cZ} (\widetilde\varphi_{\alpha}(\hh),\;
\widetilde\varphi(\qq)) \leq \omega(\alpha)$ for some $\omega:\R \to \R$ satisfying $\lim_{r\to0}\omega(r) =0$.

Second, we define an event granting our mathematical wish that $\Phi^T(\widehat\bmu_M) \in \cQ_\alpha^T$, namely
{
\setlength{\abovedisplayskip}{3pt}
\setlength{\belowdisplayskip}{3pt}
\begin{equation}
\label{eq:good-empirical-wasserstein-event-abstract}
\widetilde{\mathcal A}_{M,\alpha}(\bmu)
\defeq
\left\{\,
\dist_{T,\cZ}\!\left(
\left(C_{r_M}^{-1} \circ E_{r_M}\right)^T(\widehat\bmu_M), \;
\Phi^T(\bmu)
\right)
\le \alpha
\,\right\}.
\end{equation}
}On this event, $E_{r_M}(\widehat \mu_M) \in C_{r_M}\!\left(
\cZ_{r_M}
\cap
\cQ_\alpha
\right)$ and we invoke Proposition~\ref{cor:ordered-transformer-universality} for the existence of a transformer $\transf$ approximating the compactly-supported map $ G_{{r_M},\alpha}
\coloneqq
C_{r_M}^T
\circ
\Pi_{r_M}^T
\circ
\widetilde\varphi_{\alpha}
\circ
(C_{r_M}^{-1})^T :  C_{r_M}^T\!\left(
\cZ_{r_M}^T
\cap
\cQ_\alpha^T
\right)
\to
(\R^{r_M})^T$ up to a desired accuracy $\eta > 0$.

Finally, having chosen $\transf$ on the event~\eqref{eq:good-empirical-wasserstein-event-abstract}, contractivity of
$\Pi_{r_M}$ and the consistency of $\widetilde \varphi_\alpha$ on $\cQ_\alpha$ ensure that $\max_{s\in[T]}
\norm{
\transf(E_{r_M}^T(\widehat\bmu_M))_s-\overline E_{r_M}^T(\varphi(\bmu))_s
}_2
\leq \eta+\omega(\alpha)$. Condition~\eqref{eq:decoder-asymptotic-stability} then
converts this token-space approximation into $\wasstwo$-closeness of the decoded
measures. Choosing $\alpha$ and $\eta$ appropriately small and $M$
sufficiently large yields an arbitrarily small measure-space error,
while encoder consistency drives the probability of~\eqref{eq:good-empirical-wasserstein-event-abstract}
to one over $\cK^T$. 

\paragraph{Discussion.} The main advantage of our framework is modularity. First, any universality result analogous to Proposition~\ref{cor:ordered-transformer-universality} for a sequence-to-sequence architecture transfers to measure space with high probability. This reduces the need for the simplified, measure-specific architectures of prior works~\citep {geshkovski2026measure, de2019stochastic}, and can leverage standard training pipelines. 
Second, our framework is flexible in its choice of the encoder-decoder pair, provided it satisfies the properties above. Finally, decoupling decoding from the trainable component $\transf$ isolates the return to measure space in the inference step, accounting for the likely complexity of this procedure.

A parallel, modular approach to measure prediction is proposed by~\citet{yang2026distribution}, based on kernel mean embeddings (KMEs) encoding and Gaussian mixture decoding. However, their framework predicts parametric marginal densities rather than empirical measures, and lacks formal guarantees.

We also considered KMEs for instantiating our abstract framework. Indeed, universal kernels such as RBF yield injective embeddings \citep{sriperumbudur2011universality}, which can be approximated by finite-dimensional Random Fourier Features averaged over samples \citep{rahimi2007random}. Guarantee-backed efficient decoding, however, is challenging: distributional
pre-image methods can involve non-convex optimization, while kernel herding 
requires iterative optimization over particle locations
\citep[Section~3.8]{muandet2017kernel}. Since we seek practicality in addition to formal guarantees, we instead adopt quantile function-based embeddings, which preclude such drawbacks.

%% file: 3_theory.tex
\section{The case of measures over $\R$}
\label{sec:measures-over-R} 
We fix a compact $\cK\subseteq\cP_2(\R)$ and, as per Section~\ref{subsec:desiderata-and-design-approach}, choose $(\Phi, \cZ)$ defining the representation homeomorphism. We settle on $\cZ = \elltwoLong \eqqcolon \elltwo$ and the quantile embedding $\Phi: \cP_2(\R) \to \elltwo$ with $\Phi(\mu)(z) \coloneqq \inf \left\{ x\in \R \mid F_{\mu}(x) \geq z\right\}$\footnote{Note that $\Phi(\mu)$ is the inverse of the cumulative distribution function $F_{\mu}(x) = \mu \left( (-\infty, x]\right)$.}. It is well-known (see~\citet[Theorem 2.18]{villani2003topics})  that $\Phi$ is an isometry between $(\cP_2 (\R), \wasstwo)$ and $(\elltwo, \norm{\cdot}_{\elltwo})$ and therefore injective on $\Phi|_{\cK}$ since 
{
\setlength{\abovedisplayskip}{3pt}
\setlength{\belowdisplayskip}{3pt}
\begin{equation}
\label{eq:quantile-isometry}
    \wasstwo(\mu, \nu) \; = \; \norm{\Phi(\mu) - \Phi(\nu)}_{\elltwo}.
\end{equation}
}For the collection of finite-dimensional subspaces
$\{\cZ_r\subseteq\cZ\}_{r\geq1}$ we let $r = M$ and choose $\cS_M$ to be 
the \(M\)-dimensional space of functions that are constant on each cell of the $(0,1)$ partition
{
\setlength{\abovedisplayskip}{3pt}
\setlength{\belowdisplayskip}{4pt}
\begin{equation}
\label{eq:empirical-partition-intervals}
I_{i,M}
\defeq
\Big(\frac{i-1}{M},\frac{i}{M}\Big],
\qquad i\in[M],
\end{equation}
}given by $\cS_M \coloneqq \{ f \in \elltwo \,\mid\,  f = \sum_{i=1}^M a_i  1_{I_{i,M}}, \, a_i \in \R\}$. The projection map $\Pi_M:\elltwo\to\cS_M$ is
{
\begin{equation}
\label{eq:projection-onto-step-functions}
\Pi_M(g)
\defeq
\sum_{i=1}^M
\Big(
M\int_{I_{i,M}} g(u)\,du
\Big)\mathbf 1_{I_{i,M}}.
\end{equation}
}The next result (proven in Appendix~\ref{app-subsec:supporting-results-functional-analysis}) confirms that the projection $\Pi_M$ fulfils condition~\eqref{eq:projection-consistency}.
\begin{restatable}[Properties of $\Pi_M$]{prop-rest}{PropCollapsingProjectionsOneDim}
\label{prop:cell-average-projections-converge}
The operator $\Pi_M$ defined in~\eqref{eq:projection-onto-step-functions} is an orthogonal projection onto $\cS_M$ and
$\lim_{M\to \infty} \norm{\Pi_Mg-g}_{\elltwo}
\,=\,
0$, \hspace{1mm}for every $g\in\elltwo$.
\end{restatable}
Finally, we define the coordinate isometry $C_M: \cS_M \to \R^M$ extracting the support of $f \in \cS_M$ as 
    $C_M\left(f\right) = \frac{1}{\sqrt{M}} \left[a_1, a_2, \ldots a_M\right]$, and characterize its properties in Proposition~\ref{prop:coordinate-map-isometry}. 

\paragraph{Empirical token encoding and decoding.} For an empirical measure $\widehat \mu_M$ realized on  atoms
$\{x_i\}_{i=1}^M$, consider the sorting permutation
$\pi_{\uparrow}\in \mathfrak{S}_M$ for which
$x_{\pi_{\uparrow}(1)}
\leq
\cdots
\leq
x_{\pi_{\uparrow}(M)}$. Further, let 
$\cS_M^{\uparrow}
\defeq
\left\{
f\in \cS_M  \,\mid\,
a_1\leq a_2\leq\cdots\leq a_M
\right\}$ be the monotone cone of $\cS_M$. Then, $\Phi(\widehat \mu_M) \in \cS_M^{\uparrow}$  is given by $\Phi (\widehat \mu_M)=  \sum_{i = 1}^M x_{\pi_{\uparrow}(i)}  1_{I_{i,M}}$ and the empirical embedding amounts to sorting coordinates\footnote{\text{Projections are implicit in~\eqref{eq:empirical-token-embedding}, since $\Phi(\widehat \mu_M) $ already belongs to $ \cS_M$.}} 
{
\setlength{\abovedisplayskip}{3pt}
\setlength{\belowdisplayskip}{4pt}
\begin{equation}
    \label{eq:empirical-token-embedding}
    E_M (\widehat \mu_M)
\defeq
(C_M\circ \Phi)(\widehat \mu_M) \;=\; \frac1{\sqrt M}
\left(
x_{\pi_{\uparrow}(1)},
x_{\pi_{\uparrow}(2)},
\ldots,
x_{\pi_{\uparrow}(M)}
\right)^\top.
\end{equation}
}We define $D_M$ starting from the inverse coordinate map $C_M^{-1}: \R^M \to \cS_M$ with ${C_M^{-1}(z)
\coloneqq
\sqrt M \, \sum_{i=1}^M z_i  1_{I_{i,M}}}$. We then return to measure space through $\Delta_M:\cS_M\to \mathcal P_2(\mathbb R)$, for $ {\Delta_M(f)
\coloneqq
\frac1M\sum_{i=1}^M \delta_{a_i}}$. 
The empirical token decoder therefore takes the form
{
\setlength{\abovedisplayskip}{1pt}
\setlength{\belowdisplayskip}{2pt}
\begin{align}
    \label{eq:empirical-token-decoder}
    D_M (z)
\defeq
(\Delta_M\circ C_M^{-1})(z) = \frac1M\sum_{i=1}^M \delta_{\sqrt M z_i}.
\end{align}
}It straightforwardly follows from definitions that $D_M$ is stable, since it is $1$-Lipschitz,
{
\setlength{\abovedisplayskip}{1pt}
\setlength{\belowdisplayskip}{2pt}
\begin{equation}
\label{eq:decoder-lipschitz-gaussian-case}
\wasstwo^2(D_M(z),D_M(w))
\leq
\frac1M\sum_{i=1}^M
\left|\sqrt M z_i-\sqrt M w_i\right|^2
=
\|z-w\|_2^2,
\end{equation}
}with equality holding over the monotone cone of $\R^M$ where $D_M(E_M(\widehat\mu_M))
=
\frac1M\sum_{i=1}^M
\delta_{x_{\pi_{\uparrow}(i)}}$.

\paragraph{Target function approximation and universality.}  Following Step 3 of Section~\ref{subsec:desiderata-and-design-approach}, we define the product metric $\dist_T(\pp, \qq) \coloneqq \max_{s\in[T]} \norm{\pp_s - \qq_s}_{\elltwo}$ and build a continuous surrogate $\widetilde\varphi_\alpha: \cQ_\alpha^T \to \elltwo^T$ using $\alpha$-nets. We show that whenever  $\;\dist_T(\hh,\qq)\leq \alpha$ for $\qq\in\cQ^T$ and
$\hh\in\cQ_\alpha^T$, it holds that
$\dist_T\!\left(
\widetilde\varphi_{\alpha}(\hh),\;
\widetilde\varphi(\qq)
\right)
\leq
\omega_{\widetilde\varphi}(4\alpha)$,
where $\omega_{\widetilde\varphi}$ is the continuity modulus of $\widetilde \varphi$. The construction and respective proofs are delegated to Appendix~\ref{app-subsec:surrogate-construction-procedure}.

For the remaining sections, we consider a stronger (and more natural) version of  event~\eqref{eq:good-empirical-wasserstein-event-abstract},
{
\setlength{\abovedisplayskip}{2pt}
\setlength{\belowdisplayskip}{2pt}
\begin{equation}
\label{eq:good-empirical-wasserstein-event}
\mathcal{A}_{M,\alpha}(\bmu)
\defeq
\left\{
\max_{t\in[T]}
\wasstwo(\widehat\mu_{t,M},\mu_t)
\leq \alpha
\right\}.
\end{equation}
}Indeed,~\citet{{hallin2021multivariate}} show  the probability of~\eqref{eq:good-empirical-wasserstein-event} approaches one uniformly over $\cK$ as $M \to \infty$. With the machinery in place, we obtain the following  universality result, proven in Appendix~\ref{app-subsec:transf-universality-gaussian-measures}.

\begin{restatable}[High-probability approximation universality in $\cP(\R)$ ]{thm-rest}{ThmGaussianUniversality}
\label{thm:transf-universality-gaussian-measures}
Let $\cK\subseteq\cP_2(\R)$ be a non-empty compact and let
$\varphi\in\cC_{\wasstwo}(\cK^T,\cK^T)$. For every
$\varepsilon>0$ and every $\delta>0$, there exists
$M_0\in\mathbb N$ such that, for every $M\geq M_0$, there exists $\theta$ and a
transformer-based map of kind~\eqref{eq:empirical-measure-to-measure-transformer} ensuring
{
\setlength{\abovedisplayskip}{2pt}
\setlength{\belowdisplayskip}{2pt}
\begin{equation*}
\sup_{\bmu\in\cK^T}
\mathbb P_{\bmu}\left(
\max_{s\in[T]}
\wasstwo\left(
\transfm(\widehat\bmu_M)_s,
\varphi(\bmu)_s
\right)
>
\varepsilon
\right)
<
\delta.
\end{equation*}
}
\end{restatable}
Interestingly, an additional clipping layer preceding $D_M$ allows us to derive the stronger statement below: uniform universal approximation in expectation. The proof is deferred to Appendix~\ref{app-subsec:transf-universality-expectation-compact-classes}.
\begin{restatable}[Expectation approximation universality in $\cP(\R)$]{cor-rest}{corGaussianUniversality}
\label{cor:transf-universality-expectation-compact-classes}
Let $\cK\subseteq\cP_2(\R)$ be compact, $\varphi\in\cC_{\wasstwo}(\cK^T,\cK^T)$, and $B_{\cK}\defeq\max_{\nu\in\cK}\wasstwo(\nu,\delta_0)$. For $B\geq0$, let $P_{B,M}:\R^M\to\R^M$ denote the Euclidean projection onto $\{z\in\R^M \,\mid \,\norm{z}_2\leq B\}$. Then, for every $\varepsilon>0$, there exists $M_0\in\mathbb N$ such that, for every $M\geq M_0$, there exists a clipped transformer 
\(
\;\transfm^{\mathrm{clip}}
\defeq
D_M^T\circ P_{B_{\cK},M}^T\circ\transf\circ E_M^T
\)
satisfying
$\;\sup_{\bmu\in\cK^T}
\mathbb E_{\bmu}\!\left[
\max_{s\in[T]}
\wasstwo\!\left(
\transfm^{\mathrm{clip}}(\widehat\bmu_M)_s,
\varphi(\bmu)_s
\right)
\right]
<\varepsilon$.
\end{restatable}
\paragraph{Sampling thresholds.} 
The proof of Theorem~\ref{thm:transf-universality-gaussian-measures} uses the sample-size
threshold $M_0$ to simultaneously control the probability
of the ``good'' event~\eqref{eq:good-empirical-wasserstein-event} and the quantile
projection error, once the neighborhood radius $\alpha$ is fixed. Proposition~\ref{prop:quantitative-sample-size-thresholds} makes the sampling's dependence on
$\alpha,\varepsilon,\delta$ explicit under three regularity assumptions (proof deferred to
Appendix~\ref{app-subsec:quantitative-sample-size-thresholds}).
\begin{restatable}{prop-rest}{propQuantitativeThresholds}
\label{prop:quantitative-sample-size-thresholds}
Under the assumptions of Theorem~\ref{thm:transf-universality-gaussian-measures},
fix an approximation error threshold $\varepsilon>0$, a failure
probability $\delta\in(0,1)$, and a neighborhood radius $\alpha>0$. Under any of the following three assumptions, the threshold \(M_0\) in Theorem 3.1 may be chosen as follows.
\begin{enumerate}[itemsep = 0mm, topsep = 0mm, leftmargin = 8mm]
    \item
    Suppose that, for some $D>0$, every $\mu\in\cK$ satisfies
    \(
    \operatorname{diam}(\operatorname{supp}\mu)
    \leq D.
    \)
    Then,  $M_0=\max\left\{
   1,\;
   \left\lceil\frac{D^4}{2\alpha^4}\log\left(\frac{2T}{\delta}\right)\right\rceil,\;
   \left\lceil\frac{9D^2}{4\varepsilon^2}\right\rceil
   \right\}$.

    \item
    Suppose that, for some $\sigma>0$, $\cK$ is uniformly
    $\sigma$-sub-Gaussian and that $0<\alpha\leq\sigma$.
    Then, for some universal constants \(c>0\) and \(C\geq1\), 
    $M_0=\max\left\{
    1,\;
    \left\lceil\frac{\sigma^4}{c\alpha^4}\log\left(\frac{CT}{\delta}\right)\right\rceil,\;
    \left\lceil\frac{288\sigma^2}{\varepsilon^2}
    \log\left(\frac{288\sigma^2}{\varepsilon^2}\right)\right\rceil
    \right\}$.

    \item
    Suppose that, for some $L>0$, every $\mu \in \cK$ induces an $L$-Lipschitz quantile function $\Phi(\mu)$.
    Then $
    M_0=\max\left\{
    1,\;
    \left\lceil\frac{L^2}{2\alpha^2}\log\left(\frac{2T}{\delta}\right)\right\rceil,\;
    \left\lceil\frac{\sqrt3 L}{2\varepsilon}\right\rceil
    \right\}.$
\end{enumerate}
\end{restatable}

\paragraph{Computational complexity. }
Quantile ordering maps point clouds to $M$-dimensional Euclidean vectors at a one-time $\bigO{M\log M}$ preprocessing cost per measure. Since we avoid all-to-all particle interactions, forward-pass complexity is reduced from a potential $\bigO{T^2M^2}$ to $\bigO{T^2M}$. Furthermore, this encoding eschews optimal transport subproblems, as well as train-time decoding due to~\eqref{eq:decoder-lipschitz-gaussian-case}. Decoding costs $\bigO{M}$ per measure and is isolated to the inference step.

\paragraph{Discussion.} We remark that an architectural $M$-dependence is typical of transformers designed to accurately approximate unknown measures from samples. Note, for example, the particle-based transformer of~\citet{geshkovski2026measure}, where the upper bound on the number of ``switches'' (i.e., layers) in their continuous-depth architecture scales linearly with $M$ (see their discussion in Section 1.4.3, point 2). For us, this type of dependence moves from depth to width.

However, our theory identifies an implicit trade-off between quantile function approximation accuracy and token size. Note that the linear-in-$M$ token size represents the \emph{choice} to store all $M$ particle projections, for a high-resolution approximation of the quantile function. Using the cell-averaging expression~\eqref{eq:projection-onto-step-functions}, we can instead divide the quantile domain into $B \coloneqq B(M) < M$ equal-probability bins and store the average quantile value per bin. Thus, we still use all $M$ particles to estimate quantiles but at a lower resolution, and with a correspondingly smaller token. This advantage of reduced storage and I/O costs applies at fixed $M$, since naturally our theory still requires that $\lim_{M\to\infty} B(M) = \infty$. The universality arguments in Theorems~\ref{thm:transf-universality-gaussian-measures}~and~\ref{thm:transf-universality-Rd} extend here since the binning error vanishes uniformly over the relevant compact classes as $M\to\infty$. Thus, token width can grow sublinearly in $M$ while retaining the asymptotic guarantee.

\section{The case of elliptical measures over $\R^d$}
\label{sec:measures-over-Rd}
To extend the quantile construction to measures on $\R^d$, we use the Sliced Wasserstein metric~\citep{rabin2011wasserstein, bonnotte2013unidimensional} which, for elliptical measures, reduces the problem to a finite set of one-dimensional projections which reuse the machinery of Section~\ref{sec:measures-over-R}. Although Brenier maps~\citep{brenier1991polar} are another higher-dimensional analogue of quantiles, their empirical computation for $d>1$ requires solving semi-discrete optimal transport problems. Sliced representations avoid this cost by retaining simple one-dimensional quantile computations along projected directions.

\subsection{The sliced Wasserstein distance and elliptical measure identifiability}
\label{sec:slicing}
Consider the unit sphere $\mathbb{S}^{d-1}$ and a vector $\ss\in\mathbb{S}^{d-1}$, and define the one-dimensional projection operator $P_{\ss}:\R^d\to\R$ as
$P_{\ss}(x)\coloneqq \langle \ss,x\rangle$.
For any measure $\mu \in \cP_p(\R^d)$ we define the induced one-dimensional push-forward measure by
$\mu^{\ss}\coloneqq (P_{\ss})_\#\mu\in\cP_p(\R)$.

\begin{restatable}[]{def-rest}{DefSlicedWasserstein}
\label{def:sliced-wasserstein}
Let $p\geq1$ and $\sigma_{d-1}$ be the uniform probability measure on $\mathbb{S}^{d-1}$. For $\mu,\nu\in\cP_p(\R^d)$, the Sliced Wasserstein-$p$ distance is
$\slicedwass_p^p(\mu,\nu)
\coloneqq
\int_{\mathbb{S}^{d-1}}
\W_p^p(\mu^{\ss},\nu^{\ss})
\,d\sigma_{d-1}(\ss)$.
\end{restatable}

The quantity $\slicedwass_2$ is a metric on $\cP_2(\R^d)$ \citep[Proposition 5.1.2]{bonnotte2013unidimensional} and topologically equivalent to $\wasstwo$  \citep[Theorem 2.3 (i)]{bayraktar2021strong}. For the elliptical distribution class introduced next, we show that a finite-slice version of $\slicedwass_2$ retains these properties.

\begin{restatable}[]{def-rest}{DefEllipticalDistribution}
\label{def:elliptical-distribution}
A Borel probability measure $\mu$ on $\R^d$ is called an
\emph{elliptical distribution} if its characteristic function has the form
$\varphi_\mu( \xx )
\; = \;
\exp\!\left(i\langle \mm,\xx\rangle\right) \,
\psi\!\left(\xx^\top\bSigma\xx\right)$,
for 
$\xx,\mm\in\R^d$,
$\bSigma\in\mathbb S^d_{\tiny +}$,
and a continuous function
$\psi:[0,\infty)\to\mathbb C$.
\end{restatable}
This class includes Gaussian, multivariate Student,
Cauchy, stable, logistic, and multivariate uniform-on-ellipsoid distributions. The recent result of~\citet{fraiman2023cramer} states that for the set $\cV_d \subseteq \mathbb S^{d-1}$
\begin{equation}
\label{eq:elliptical-identifying-directions}
\cV_d
\defeq
\left\{\ee_i  \,\mid\, i\in[d]\right\}
\cup
\left\{
\frac{1}{\sqrt 2}(\ee_j+\ee_k)  \,\mid\,
1\leq j<k\leq d
\right\},
\end{equation}
with cardinality $L_d\coloneqq\abs{\cV_d}=\frac{d(d+1)}{2}$, the following finite
Cram\'er--Wold-type result holds. 

\begin{restatable}[Restricted version of Theorem~1 of \citet{fraiman2023cramer}]{prop-rest}{ThmFiniteCramerWoldElliptical}
\label{thm:finite-cramer-wold-elliptical}
Let $\mu$ and $\nu$ be elliptical probability measures on $\R^d$.
If $\mu^{\ss}
=
\nu^{\ss}$ for every $\ss\in\cV_d,$ then $\mu=\nu$.
\end{restatable}
In what follows, we consider the compact 
$\cK_{\elliptic}
\subseteq
\left\{
\mu\in\cP_2(\R^d) \,\mid\,\mu\text{ is elliptical}
\right\}$
metrized by $\wasstwo$, on which it can be shown that $\slicedwass_{2,V_d}^2(\mu,\nu)
\defeq
L_d^{-1}\sum_{\ell=1}^{L_d}
\wasstwo^2(\mu^{s_\ell},\nu^{s_\ell})$ is also a metric. We defer the verification of Steps 1 and 2 from Section~\ref{subsec:desiderata-and-design-approach} to Appendix~\ref{app-subsec:verification-steps-section-31} since the operators $\Phi_{\cV_d}$, $\Pi_M^{L_d}$ and $C_M^{L_d}$ are component-wise applications of their counterparts in Section~\ref{sec:measures-over-R} and properties readily extend.

\paragraph{Empirical token encoding and decoding.} For an empirical measure $\widehat \mu_M$ realized on  atoms
$\{x_i\}_{i=1}^M \subset \R^d$ and every $s_\ell\in V_d$, choose
$\pi_{\ell,\uparrow}\in\mathfrak S_M$ such that
$\langle s_\ell,x_{\pi_{\ell,\uparrow}(1)}\rangle
\leq\cdots\leq
\langle s_\ell,x_{\pi_{\ell,\uparrow}(M)}\rangle$, and write
$y_{\ell,(i)}
\defeq
\langle s_\ell,x_{\pi_{\ell,\uparrow}(i)}\rangle$. Then, the empirical token amounts to
\begin{equation*}
E_M(\widehat\mu_M)
\defeq
\left(C_M^{L_d}\circ\Phi_{V_d}\right)(\widehat\mu_M)
=
\frac{1}{\sqrt{ML_d}}
\left[
    y_{1,(1)},\ldots,y_{1,(M)},
    \ldots,
    y_{L_d,(1)},\ldots,y_{L_d,(M)}
\right]^\top.
\end{equation*}
Since all requirements of Section~\ref{subsec:desiderata-and-design-approach} are satisfied, the consistency result in Proposition~\ref{prop:representation-consistency} holds. 

Decoding from $\R^d$, unlike in one dimension, suffers from the absence of a canonical inverse for the sliced token. This is due to independent sorting across slices, which destroys particle correspondence. However, for elliptical measures, decoding remains computationally tractable via a different route.

By the stochastic representation formula of 
\citet{cambanis1981theory}, an elliptical random vector can be written as 
$\XX
=
\mm+R\CC^{1/2}\uu$,
where $\mm$ and $\CC \succ \0$ are respectively the mean and covariance matrix, $\uu \sim \operatorname{Unif}(S^{d-1})$ and radius $R \sim \nu_R$ is independent of $\uu$. The assumption $\CC \succ \0$ is a simplifying one, with subsequent results having a straightforward extension to rank-deficient cases. We further impose $\Exp{[R^2]} = d$ to remove scale ambiguity.

Then, by $\uu$'s rotational invariance and  for every $\ss\in \mathbb S^{d-1}$,
$\dotprod{\ss}{\XX}
\stackrel{d}{=}
\dotprod{\ss}{\mm}
+
\sqrt{\ss^\top\CC\ss}\,R U_1$,
where $U_1$ is the first coordinate of
$\uu$. Therefore, all nondegenerate
one-dimensional projections have the same standardized marginal and, denoting the quantile function of $R U_1$ as $\phi_{RU_1}$,
\begin{equation}
\label{eq:elliptical-common-standardized-quantile}
\Phi(\mu^{\ss})
=
\dotprod{\ss}{\mm}\1
+
\sqrt{\ss^\top\CC\ss}\;\,\phi_{RU_1}.
\end{equation}
This suggests a three-step reconstruction of the elliptical law: i) recover $\mm$ and $\CC$; ii) recover the common standardized
marginal $\phi_{RU_1}$, and estimate $\nu_R$ from it; and iii) generate a point cloud 
using the aforementioned stochastic representation formula. We construct such a decoder $D_M$ with full detail in Appendix~\ref{app-subsec:decoder-reconstruction}, and give the following stability result (proven in Appendix~\ref{app-subsec:decoder-stability-statement-main}).

\begin{restatable}[Uniform decoder stability]
{prop-rest}{UniformDecoderStability}
\label{prop:variable-decoder-stability}
Let $d\ge2$, and let
$\cK_{\mathrm{ell}}\subset\cP_2(\R^d)$
be a nonempty $\wasstwo$-compact family of elliptical laws with
positive-definite covariances.
Let $D_M$ be the decoder constructed in
Appendix~\ref{app-subsec:decoder-reconstruction},
with parameters chosen as specified there. Then, $D_M$ satisfies~\eqref{eq:decoder-asymptotic-stability}.
\end{restatable}

\paragraph{Target function approximation and universality.} The surrogate construction from Section~\ref{sec:measures-over-R} is directly applicable here over $\elltwo^{L_dT}$ for 
$\dist_{T,\mathcal V_d}(\pp,\qq)
\defeq
\max_{t\in[T]}
\norm{\pp_t-\qq_t}_{\elltwo^{L_d}}$. We defer details to Appendix~\ref{app-subsec:surrogate-construction-procedure-rd} and proceed with the universality result, proven in Appendix~\ref{app-subsec:transf-universality-Rd}.

\begin{restatable}[High-probability approximation universality in $\cP_2(\R^d)$]{thm-rest}{ThmGaussianUniversalityRd}
\label{thm:transf-universality-Rd}
Let $d\ge2$, let
$\cK_{\mathrm{ell}}\subset\cP_2(\R^d)$
be a nonempty $\wasstwo$-compact family of elliptical laws with
positive-definite covariances and consider 
$\varphi\in\cC_{\wasstwo}\left((\cK_\elliptic)^T,(\cK_\elliptic)^T\right)$. For every
$\varepsilon>0$ and every $\delta>0$, there exists
$M_0\in\mathbb N$ such that, for every $M\geq M_0$, there exists $\theta$ and a
transformer-based map~\eqref{eq:empirical-measure-to-measure-transformer} ensuring
\begin{equation*}
\sup_{\bmu\in(\cK_\elliptic)^T}
\mathbb P_{\bmu}\left(
\max_{s\in[T]}
\wasstwo\left(
\transfm(\widehat\bmu_M)_s,
\varphi(\bmu)_s
\right)
>
\varepsilon
\right)
<
\delta.
\end{equation*}
\end{restatable}

\paragraph{Computational complexity.}
The $L_d$ projections and their sorted order statistics map point clouds to $ML_d$-dimensional Euclidean vectors at a one-time $\bigO{M d^2\log M}$ cost per measure. Attention thus acts over $T$ tokens, with forward-pass complexity $\bigO{T^2Md^2}$. As before, training uses ordinary Euclidean losses and eschews optimal transport subproblems. 
Our proposed three-step decoder has a complexity of $\bigO{M^{7/4}+Md^2+d^3}$ (see Appendix~\ref{app-subsec:decoder-reconstruction}) accounting for optimizing a simply-constrained strongly convex objective to prescribed accuracy, moment computations across slices, and spectral manipulation of the estimated covariance $\widehat \CC$, respectively.

%% file: 4_experiments.tex
\section{Synthetic next-measure prediction experiments}
\label{sec:experiments}

We consider a range of settings that highlight the advantages and limitations of our Quantile Transformer (QT). We test several one-dimensional distributions, including sequences with evolving bimodality. In higher dimensions, we address measure sequences within a fixed elliptical distribution class; measure sequences with varying elliptical distribution classes; non-elliptical measure sequences with varying degrees of non-ellipticity; and a comparison with the particle transformer M2M-$\wasstwo$~\citep{vandergrift2026measure} for a Gaussianity-preserving McKean--Vlasov
system\footnote{The code is available at \url{https://github.com/mvladarean/quantile_transformers}.}.

\paragraph{Baselines.}
We use \emph{Persistence}, which predicts
$\widehat\mu_{t+1,M}=\widehat\mu_{t,M}$ and is parameterless; the \emph{Population oracle}, also parameterless, which uses the true population quantiles, with experiment-specific reconstruction; the causal
\emph{Moment Transformer}, which performs next-token
prediction using each point cloud's sample mean and log standard
deviation (or covariance matrix, for $d\geq 2$); and the \emph{True distribution oracle} which uses
the true distribution to construct
$M$-particle approximations directly, bypassing token
construction and decoding. We emphasize that the \emph{Population oracle} and \emph{True distribution oracle} are maximally strong, since they have full knowledge of the underlying measure. Furthermore, the \emph{Moment Transformer} is a very strong baseline that requires prior specification of the parametric distribution family (e.g., Gaussian) for decoding. 
Comparatively, \emph{QT} requires no class knowledge when $\mu_t\in\cP_2(\R)$, and only knowledge of generic ellipticity when $\mu_t\in \cK_{\mathrm{ell}}\subset\cP_2(\R^d)$.

\paragraph{Evaluation metric.}
We use $T=15$ and evaluate
$N_{\text{\tiny test}}=2048$ test sequences with loss
$\mathcal L^{\text{\tiny test}}_{\wasstwo,\text{\tiny emp}}
\coloneqq
\frac{1}{TN_{\text{\tiny test}}}
\sum_{i=1}^{N_{\text{\tiny test}}}\sum_{t=1}^{T}
\wasstwo\!\left(
\widehat\mu_{t,M}^{i,\text{\tiny pred}},
\widehat\mu_{t,M}^{i}
\right)$.
This error is averaged over $3$ seeds. We use
the same metric for comparing with M2M-$\wasstwo$~\citep{vandergrift2026measure} for one training seed, with results averaged over $N_{\text{\tiny test}}=10$ sequences. In the respective appendix sections of the next experiments, we further report token-level errors highlighting the accuracy to which our QT approximates discretizations of the true quantiles. The relative performance of our method extends here. 

\begin{figure}[t!]
\centering

\plotpanel{1D Gaussian: stable $\AA$}
  {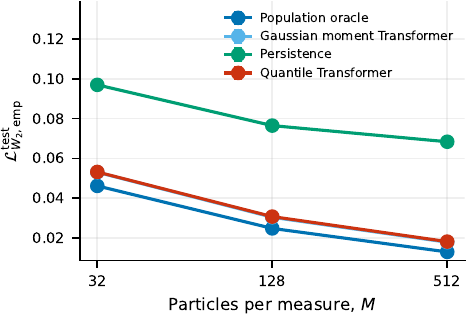}
  {fig:accuracy-gaussian-1d-stable}\hfill
\plotpanel{1D Gaussian: marginally stable $\AA$}
  {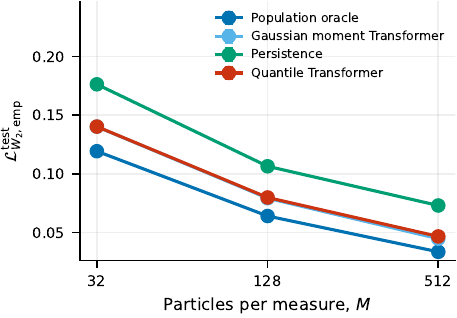}
  {fig:accuracy-gaussian-1d-marginal}\hfill
\plotpanel{1D Gaussian: unstable $\AA$}
  {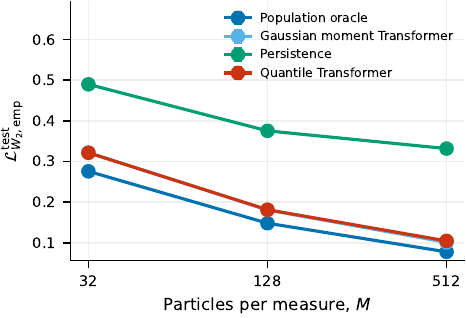}
  {fig:accuracy-gaussian-1d-unstable}
\par\vspace{3mm}

\plotpanel{5D Gaussian: stable $\AA$}
  {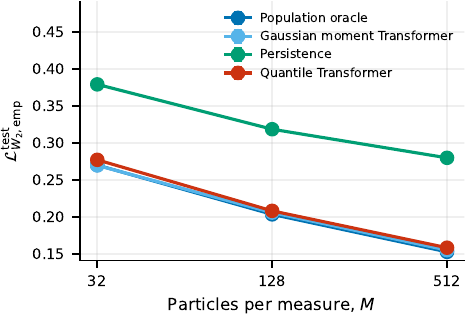}
  {fig:accuracy-gaussian-mv-stable}\hfill
\plotpanel{5D Gaussian: marginally stable $\AA$}
  {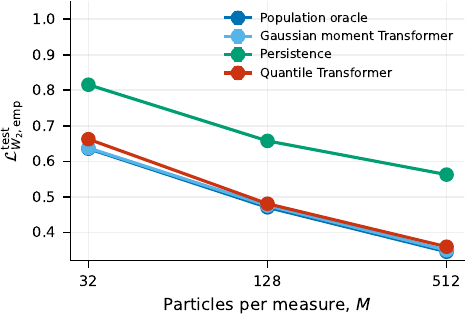}
  {fig:accuracy-gaussian-mv-marginal}\hfill
\plotpanel{5D Gaussian: unstable $\AA$}
  {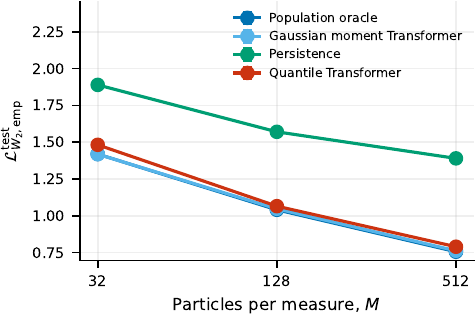}
  {fig:accuracy-gaussian-mv-unstable}
\par\vspace{3mm}

\plotpanel{1D Student-t}
  {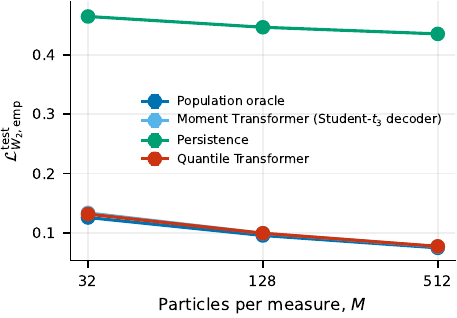}
  {fig:accuracy-studentt-1d}\hfill
\plotpanel{5D Student-t}
  {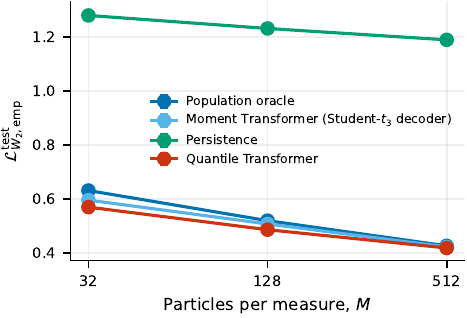}{fig:accuracy-studentt-mv}\hfill
\plotpanel{2D Gaussian-to-elliptical dynamics}
{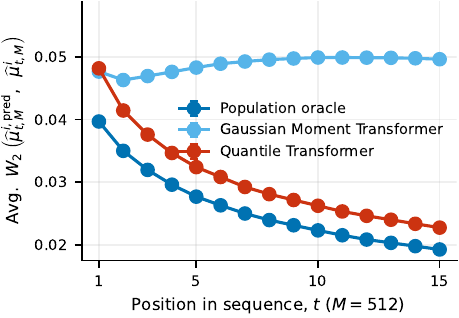}{fig:accuracy-gaussian-to-elliptical}
\caption{Panels~(\ref{fig:accuracy-gaussian-1d-stable})--(\ref{fig:accuracy-studentt-mv}) report three-seed mean empirical test \(\wasstwo\) error versus particles per measure \(M\in\{32,128,512\}\). The 1D Gaussian panels~(\ref{fig:accuracy-gaussian-1d-stable})--(\ref{fig:accuracy-gaussian-1d-unstable}) and 5D Gaussian panels~(\ref{fig:accuracy-gaussian-mv-stable})--(\ref{fig:accuracy-gaussian-mv-unstable}) cover stable, marginally stable, and unstable regimes; panels~(\ref{fig:accuracy-studentt-1d}) and~(\ref{fig:accuracy-studentt-mv}) show the 1D and 5D Student-\(t\) cases. Panel~(\ref{fig:accuracy-gaussian-to-elliptical}) evaluates sequences that start out Gaussian ($t=1$) and subsequently evolve into elliptical measures of varying radial law ($t\geq 2$).}\vspace{-5mm}
\label{fig:accuracy-vs-M}
\end{figure}
\paragraph{One-dimensional measure sequences.} We give a flavor of our data-generating processes with the following one-dimensional linear dynamical system with Gaussian noise,
\begin{equation}
\mu_t=\normal\!\left(\cc^\top\mm_t,
\cc^\top\PP_t\cc+\sigma_v^2\right), \qquad
    \mm_{t+1}=\AA\mm_t,
    \qquad
    \PP_{t+1}=\AA\PP_t\AA^\top+\QQ.
    \label{eq:experiment-lds}
\end{equation}
We fix system parameters, and independently resample $\mm_0\in\R^p$ and
$\PP_0\in\mathbb S_{++}^p$, $p=10$, per
sequence (see App.~\ref{app-subsec:additional-exp-details-linear-gaussian}).
We defer remaining data models to their respective appendix sections due to lack of space. In Fig.~\ref{fig:accuracy-vs-M}~(\ref{fig:accuracy-gaussian-1d-stable})--(\ref{fig:accuracy-gaussian-1d-unstable}), QT performs indistinguishably from the Gaussianity-aware Moment Transformer, despite having \emph{no class knowledge}. Both methods perform close to the maximally-knowledgeable Population oracle. Similar performance extends to the heavy-tailed case of  Student-t distributions in Fig.~\ref{fig:accuracy-vs-M}~(\ref{fig:accuracy-studentt-1d}) (see App.~\ref{app-subsec:additional-nonlinear-student-t}); bimodal mixtures with time-varying degrees of separation (App.~\ref{app-subsec:additional-bimodal-gaussian}); and Gaussian sequences with non-linear mean and variance dynamics (App.~\ref{app-subsec:additional-nonlinear-gaussian-dynamics}).

\paragraph{High-dimensional measure sequences of a fixed elliptical class.} We evaluate our QT on five-dimensional sequences of Gaussian  (App.~\ref{app-subsec:multivariate-gaussian}) and heavy-tailed Student-$t$ measures (App.~\ref{app-subsec:multivariate-student}). Here, the measure class persists throughout the sequence, with varying parameters. We observe the strong performance of our QT in Fig.~\ref{fig:accuracy-vs-M} panels~(\ref{fig:accuracy-gaussian-mv-stable})-(\ref{fig:accuracy-gaussian-mv-unstable}) and~(\ref{fig:accuracy-studentt-mv}), respectively, where it again nearly matches the  distribution-aware predictors. We emphasize that QT's only assumption is ellipticity, whereas the Moment Transformer assumes gaussianity and the Population oracle uses the true quantile functions. 

\paragraph{High-dimensional measure sequences with varying ellipticity class.} We evolve an initial Gaussian measure $\mu_1$ through repeated applications of a non-linear map $f$, producing a sequence of compactly-supported, non-Gaussian elliptical measures for $t\geq1$ (App.~\ref{app-subsec:gaussian-to-elliptical}). Here, the radial law, and hence generator
$\psi$ in Def.~\ref{def:elliptical-distribution}, changes at every $t$. QT accommodates these changes by construction, whereas the Gaussian Moment
Transformer's decoder becomes misspecified after $t=1$. 
Crucially, supplying the latter with the true radial law per step would mean providing the very distributional evolution it is supposed to learn.
Fig.~\ref{fig:accuracy-vs-M}~(\ref{fig:accuracy-gaussian-to-elliptical})
shows that the QT remains close to the
population oracle, while the Gaussian Moment Transformer
incurs substantially larger errors.

\begin{figure}[t!]
\centering

\begin{minipage}[t]{0.32\linewidth}
\centering
\vspace{2mm}
\plotpanel[\linewidth]{$c=0.25$}
  {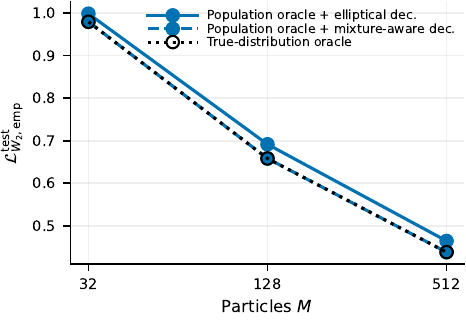}
  {fig:population-c025}
\par\vspace{3mm}
\plotpanel[\linewidth]{$c=0.25$}
  {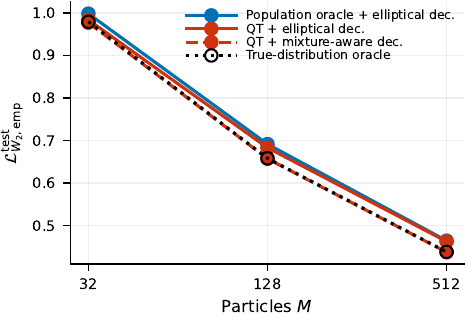}
  {fig:qt-c025}
\end{minipage}\hfill
\begin{minipage}[t]{0.32\linewidth}
\centering
\vspace{2mm}
\plotpanel[\linewidth]{$c=1$}
  {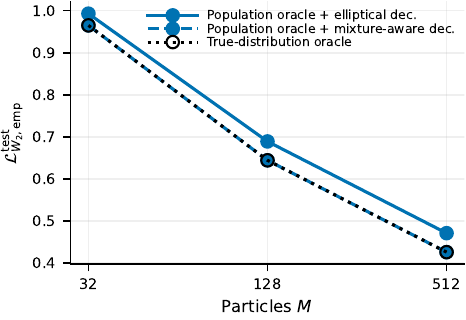}
  {fig:population-c1}
\par\vspace{3mm}
\plotpanel[\linewidth]{$c=1$}
  {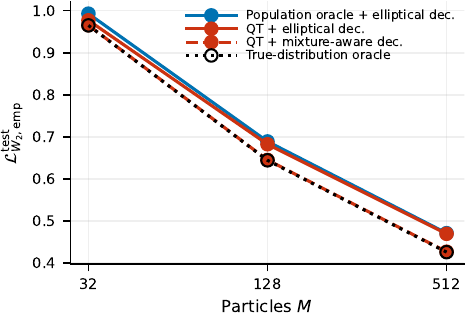}
  {fig:qt-c1}
\end{minipage}\hfill
\begin{minipage}[t]{0.32\linewidth}
\centering
\vspace{2mm}
\plotpanel[\linewidth]{$M=32$}
  {figures/comparison_vandergrift/dimension_effect_M32_seed0_w2_per_sqrt_d_vs_time}
  {fig:dimension-M32}
\par\vspace{3mm}
\plotpanel[\linewidth]{$M=128$}
  {figures/comparison_vandergrift/dimension_effect_M128_seed0_w2_per_sqrt_d_vs_time}
  {fig:dimension-M128}
\end{minipage}

\caption{\textbf{1\textsuperscript{st} column:} performance under mild ellipticity departure. \textbf{2\textsuperscript{nd} column:} performance under stronger ellipticity departure. \textbf{3\textsuperscript{rd} column:} comparison with the particle-based M2M-$\wasstwo$~\citep{vandergrift2026measure}.}\vspace{-5mm}
\label{fig:accuracy-vs-M-bla}
\end{figure}

\paragraph{High-dimensional non-elliptical measure sequences.} We evaluate QT's sensitivity to ellipticity departure by considering mixtures governed by a parameter $a_t=c\,\bigl(0.55+0.40\cos(\phi+t\frac{4\pi}{15})\bigr)$ as
\begin{equation}
\label{eq:non-ellip}
    \mu_t=
0.5 \cdot \normal(-a_t\ee_1,\operatorname{Diag}(1-a_t^2,1,1))
+0.5 \cdot\normal(a_t\ee_1,\operatorname{Diag}(1-a_t^2,1,1)).
\end{equation}
These laws have mean $\0_3$ and covariance $\II_3$, but are
non-elliptical for $a_t>0$.
We compare mild ($c=0.25$, $a_t\in[0.0375,0.2375]$)
and stronger ($c=1$, $a_t\in[0.15,0.95]$) ellipticity departures (see App.~\ref{app-subsec:multivariate-mixture}). To distinguish token prediction errors from decoder misspecification errors,
we decode both \emph{Population oracle} tokens and QT's predictions with either
our elliptical decoder or a mixture-aware decoder specialized
to~\eqref{eq:non-ellip}. In Fig.~\ref{fig:accuracy-vs-M-bla}
(\ref{fig:population-c025},\ref{fig:population-c1}),
mixture-aware decoding of \emph{Population oracle} tokens matches the
\emph{True distribution oracle}, while elliptical decoding of these tokens is increasingly erroneous with stronger departure. Panels~(\ref{fig:qt-c025},\ref{fig:qt-c1}) show that QT also 
nearly matches the \emph{True distribution oracle} under mixture-aware decoding, suggesting the appropriateness of quantile representations in this scenario. QT incurs a similar error degradation for elliptical decoding, suggesting that  decoder
misspecification, rather than token prediction, is the
main source of excess error. 

\paragraph{Comparison with the particle-based M2M-$\wasstwo$~\citep{vandergrift2026measure}.} 
We compare QT with M2M-$\wasstwo$ on Gaussian-preserving
McKean--Vlasov dynamics, for $d\in\{3,6\}$ and
$M\in\{32,128, 500\}$ (see App.~\ref{app-subsec:comparison-vandergrift}; $M=500$ is deferred there). We normalize $\wasstwo$ by $\sqrt{d}$ to handle dimensional scaling. QT has a steady advantage and  smaller variance across all settings.
Predictably,  both methods' errors increase with dimension at fixed $M$. Notably, M2M-$\wasstwo$'s variance increases starkly with dimension, while QT's increase remains modest. 
We hypothesize this effect is due to QT avoiding intermediate particle reconstruction (via token-based training), thus preventing particle-level error accumulation during recursive rollout. Finally, across all settings, M2M-$W_2$ requires $\approx 16{\times}$ the mean training time of QT for $10^5$ updates on an NVIDIA L4, including periodic validation.

%% file: 6_conclusion.tex
\section{Conclusion, limitations and future work}
\label{sec:conclusion}

We introduced the \emph{Quantile Transformer}  {(QT)}, an architecture encoding empirical measures into $\wasstwo$-compatible $\R^d$ tokens. Further, we proved its universal approximation ability for continuous sequence-to-sequence functions over \emph{arbitrary compacts} in $\cP_2(\R)$ and \emph{compacts of elliptical measures} in $\cP_2(\R^d)$.  {Our architecture's competitive performance is showcased against strong, distribution-aware baselines on synthetic sequence data.}

 {Alongside} its advantages,  {QT} has several limitations worth further investigation. First, measure-token parity  {incurs} a linear-in-$M$ token dimension. More compact, consistency-preserving representations are thus desirable. Second, studying  {our} framework for broader $\R^d$ measure classes remains open. 
 {Finally,  QT's ``in-the-wild'' performance remains to be established on real-world experiments.}

%% file: 7_0_appendix_additional_literature.tex
\section{Additional related work and technical approach discussions}
\label{app-sec:add-rel-work-and-approach-discussion}

\subsection{Additional related literature.}
\label{app-sec:additional-related-lit}
\paragraph{Classical learning methods with distributional inputs.}
Early approaches largely adapt classical kernel methods to distribution-valued data by defining positive-definite kernels directly on probability measures. Examples include the Probability Product Kernel of~\citet{jebara2004probability} and kernels based on Kernel Mean Embeddings (KMEs)~\citep{smola2007hilbert,muandet2012learning}, which map distributions into an RKHS and are injective for characteristic kernels. This enables standard discriminative methods to operate on distributional inputs --- see~\citet{muandet2017kernel} for a review. 

\paragraph{Next-distribution-prediction work.} To our knowledge, \citet{lampert2015predicting} provide the earliest treatment of next-distribution prediction. They embed time-varying distributions via kernel mean embeddings (KMEs) and learn their evolution through a regularized linear operator in the corresponding RKHS, with optional measure reconstruction through kernel herding. While their framework similarly relies on measure embeddings, the representation and restrictions in the sequence model differ substantially.

\citet{de2019stochastic} introduce an early general-purpose network for learning nonlinear maps between probability measures. Their structural and functional unit is the \emph{elementary block} implementing $\mathbf x
\mapsto
\Exp_{\mathbf X'\sim\mu}
\bigl[f(\mathbf x,\mathbf X')\bigr]$, which for $M$-atom empirical measures, amounts to $\bigO{M^2}$ pairwise interactions. They show that three blocks with an intermediate stochastic excitation yield $W_1$ universality for continuous maps between compactly supported probability measures (note that our work does not require a compact support assumption). Note that the elementary block unit can be viewed as a learned, query-dependent analogue of the above KME aggregation.

Finally, we remark that the class of functions covered by~\citet{geshkovski2026measure} (measure-to-measure maps) is strictly included in ours (sequence-of-measures to sequence-of-measures maps), whenever measures are elliptical (our one-dimensional case does not have a counterpart there, since~\citet{geshkovski2026measure} only cover $d \geq 3$).

\paragraph{Standard transformer expressivity.}
Transformer universality has been established under increasingly restrictive architectures. \citet{yun2019transformers} cover continuous permutation-equivariant maps, and general sequence maps with positional encodings. \citet{pmlr-v221-alberti23a} obtain uniform approximation on compact product domains with a single attention layer. \citet{kajitsuka2024transformers} further restrict to single-head, low-rank self-attention. Finally, \citet{hu2025universal} show universality with softmax attention alone. Our analysis builds on a direct extension of the uniform result of \citet{pmlr-v221-alberti23a}.

\paragraph{Wasserstein distance slicing in set and measure representations.} Among sliced-Wasserstein methods, \citet{amir2025fourier} construct injective finite-dimensional encodings for measures with a bounded number of atoms. \citet{naderializadeh2021pooling} learn fixed-size pooling representations using reference measures and interpolation. \citet{meunier2022distribution} construct universal sliced-Wasserstein kernels on probability measures and derive learning bounds for scalar-valued regression when the measures are supported on a common compact domain.

\paragraph{Other related works.} 

\citet{bach2025learning} propose \emph{measure neural mappings} (MNMs), an operator-learning formulation combining measure-valued cross-attention and pushforward operations, with the former reducing to standard particle attention for empirical measures.

Another body of work on jointly learning transformations across multiple measures focuses on parameterizing transport maps. CondOT \citep{bunne2022supervised} learns a family of Monge maps from source--target measure pairs labeled by context, using partially input-convex neural networks to parameterize the context-dependent convex potentials. Meta OT \citep{pmlr-v202-amos23a} tackles a broadly similar formulation, but focuses instead on amortizing optimization across related optimal transport (OT) problems. Finally, HOTET \citep{jiang2025embedding} uses transformers to produce empirical distribution embeddings, which are then passed through hypernetworks to generate parameters of neural OT potentials. This work connects with ours through its use of empirical measure representations for downstream predictions (the representations here are, however, learned). While these works share our broad goal of learning with distributional inputs, their outputs describe OT solutions between measures, whereas our model predicts the next measure from an observed sequence without requiring its evolution to follow an OT map.

\subsection{Further discussion on the implications of our technical approach}
\label{app-subsec:further-discussion-points-on-tech-approach}

Particle-based architectures transport measures by moving each particle to its destination. Conversely, we transport the entire measure by transforming its embedding. From a formal approximation standpoint, whenever measures evolve through local particle interactions and this evolution gives rise to  a $W_2$-continuous map between the compact sets considered in Theorems~\ref{thm:transf-universality-gaussian-measures}~and~\ref{thm:transf-universality-Rd}, there exists a Quantile Transformer that can approximate it under the circumstances of these theorems.

However, from a practical standpoint, a possible ramification concerns learning efficiency, i.e., how many training sequences are needed to reach a certain $W_2$ test error level. Specifically, a particle transformer with neighborhood attention applies a shared rule directly to nearby particles, which could make such local dynamics easier to learn from finite data. In contrast, since the Quantile Transformer attends across measure tokens, it learns how local interactions affect the next distribution without explicitly updating each particle from its neighbors. It may therefore require more training sequences to attain the same next-measure $W_2$ error on unseen sequences. We do not explicitly test this hypothesis in our experiments.

\clearpage

%% file: 7_2_appendix_auxiliary_results.tex
\newpage
\section{Auxiliary results used throughout the paper}
\label{app-sec:aux-results}

\subsection{Supporting results: mathematical analysis}
\label{app-subsec:supporting-results-mathematical-analysis}

\begin{restatable}[Uniform continuity on compact domains,{~\citet[Thm. 4.19]{rudin1976principles}}]{prop-rest}{PropUniformContinuityCompactDomain}
\label{prop:uniform-continuity-compact-domain}
Let $X$ and $Y$ be metric spaces, with $X$ compact. Every continuous map
$f:X\to Y$ is uniformly continuous.
\end{restatable}

\medskip

\begin{restatable}[Strong uniform continuity on compact domains]{prop-rest}{PropStrongUniformContinuityCompactDomain}
\label{prop:strong-uniform-continuity-compact-domain}
Let $(X,d_X)$ and $(Y,d_Y)$ be metric spaces, let $\cK\subseteq X$ be compact, and let $f:X\to Y$ be continuous. Then, for every $\varepsilon>0$, there exists $\delta>0$ such that, for every $x\in \cK$ and $y\in X$,
\[
d_X(x,y)<\delta
\quad\Longrightarrow\quad
d_Y(f(x),f(y))<\varepsilon.
\]
In particular, \(f|_K\) is uniformly continuous.
\end{restatable}
\begin{proof}
    The proof of~\citet[Theorem~4.19]{rudin1976principles} applies with the following changes. In Rudin's notation, (i) the finite subcover in~(18)
is taken over our $\cK$ instead of our $X$, and ii) while we also need that $p \in \cK$, we only  ask that $q\in X$ be arbitrary subject to $d_X(p,q)<\delta$. Indeed, only $p\in\cK$ is required for inequality~(20) in~\citet[Theorem~4.19]{rudin1976principles}, and the subsequent argument applies.
\end{proof}

\medskip

\begin{restatable}[Continuous images of compact sets,{~\citet[Thm. 26.5]{munkres2000topology}}]{prop-rest}{PropContinuousImageCompact}
\label{prop:continuous-images-of-compact-sets}
Let $X$ be compact, let $Y$ be a topological space, and let $f:X\to Y$ be
continuous. Then $f(X)$ is compact.
\end{restatable}

\medskip

\begin{restatable}[Compact embeddings are homeomorphisms onto their images,{~\citet[Thm. 26.6]{munkres2000topology}}]{prop-rest}{PropCompactEmbeddingHomeomorphism}
\label{prop:compact-embeddings-are-homeomorphisms}
Let $X$ be compact and let $Y$ be Hausdorff. If $f:X\to Y$ is continuous and
injective, then $f:X\to f(X)$
is a homeomorphism. In particular, $f^{-1}:f(X)\to X$ is continuous.
\end{restatable}

\medskip

\begin{restatable}[Finite products of compact spaces,{~\citet[Thm. 26.7]{munkres2000topology}}]{prop-rest}{PropFiniteProductsCompact}
\label{prop:finite-products-of-compact-spaces}
Let $X_1,\ldots,X_T$ be compact topological spaces. Then the product space $X_1\times\cdots\times X_T$
is compact in the product topology. In particular, if $X$ is compact, then
$X^T$ is compact.
\end{restatable}

\medskip

\begin{restatable}[Compact sets admit $\alpha$-nets]{prop-rest}{ExistenceOfAlphaNets}
\label{prop:compact-sets-admit-alpha-nets}
A compact subset $\cQ$ of a metric space $(\mathcal X, d)$ admits an $\alpha$-net for every $\alpha>0$.
\end{restatable}
\begin{proof}
We start from Definition~2.32 of compactness from~\citet{rudin1976principles}, stating that a set $\cQ$ is compact if every open cover admits a finite subcover. 

Consider the family of open covers of $\cQ$ indexed by $\alpha > 0$, $\mathcal C_\alpha =  \{B(x, \alpha) \; \mid\; x \in \cQ\}$. It is straightforward to see that for any $\alpha > 0$, $\cQ \subseteq \bigcup_{Y \in \mathcal C_\alpha} Y$. By compactness, there exists for every $\alpha > 0$ an integer $J_\alpha \in \mathbb N_{+}$ and a set of points $\{x_1, x_2, \ldots x_{J_\alpha}\}$ such that $\cQ \in \bigcup_{i = 1}^{J_{\alpha}} B(x_i, \alpha)$. 

From here, and observing that the finite cover means that every $x\in \cQ$ belongs to at least one ball $B(x_j, \alpha)$, the result immediately follows.
\end{proof}

\bigskip 

\subsection{Supporting results: functional analysis}
\label{app-subsec:supporting-results-functional-analysis}

\begin{restatable}
    {prop-rest}{CellAverageProjectionsConvergence}
\label{lem:cell-averages}
Let $\mathcal J$ be a finite partition of $(0,1]$ into positive length
intervals, and let $\cS(\mathcal J)$ be the space of functions constant on each interval. Define the operator $\Pi_{\mathcal J}: \elltwo \to \cS(\mathcal J)$ by
\begin{equation}\label{eq:general-cell-average-projection}
\Pi_{\mathcal J}(g)
\defeq
\sum_{J\in\mathcal J}
\left(\frac1{\abs{J}}\int_J g(u)\,du\right)\1_J,
\end{equation}
where $\abs{J}$ denotes interval length. Then,
\begin{enumerate}
    \item $\Pi_{\mathcal J}$ is the orthogonal projection
onto $\cS(\mathcal J)$;
    \item for a sequence of partitions $(\mathcal J_M)_{M\ge1}$ satisfying $\lim_{M\to\infty} \max_{J\in\mathcal J_M}\abs{J} =0$, it holds that $\lim_{M\to\infty}\norm{\Pi_{\mathcal J_M}g-g}_{\elltwo}
 =0$
 for every $g\in\elltwo$;
    \item for the same sequence of partitions $(\mathcal J_M)_{M\ge1}$ as  above and any compact set $\mathcal Q \in \elltwo$, it holds that $\lim_{M\to\infty} \sup_{g\in\mathcal Q}
 \norm{\Pi_{\mathcal J_M}g-g}_{\elltwo}
 =0$.
\end{enumerate}
\end{restatable}

\begin{proof}
We prove point (a). For every $h\in\cS(\mathcal J_M)$, we have
\[
\left\langle
g-\Pi_{\mathcal J_M}g,\;h
\right\rangle_\elltwo
\;=\;
\sum_{J\in\mathcal J}
h_J
\int_J
\bigl(g-\Pi_{\mathcal J_M}g\bigr)
=0,
\]
where $h_J$ is the value of $h$ on $J$ and the last equality simply comes from the definition of $\Pi_{\mathcal J}$. We thus have orthogonality and the ensuing non-expansiveness.

To prove point (b), define $\rho_M \coloneqq \max_{J\in\mathcal J_M}\abs{J}$ and let $g\in C([0,1])$. Pick any interval $J\in \mathcal J_M$ and a point $u\in J$. By definition, we have
\begin{align*}
\abs{\Pi_{\mathcal J_M}g(u)-g(u)}
&=
\left|
\frac1{\abs J}\int_J \bigl(g(z)-g(u)\bigr)\,dz
\right|  \\[2mm]
&\leq 
\frac1{\abs J}\int_J \left|\bigl(g(z)-g(u)\bigr)\right| \,dz\\[2mm]
&\le
\sup_{\abs{z-u}\le\delta_M}
\abs{g(z)-g(u)}.
\end{align*}
Since $g$ is continuous on the compact $[0,1]$ it is uniformly continuous which means $ \lim_{M\to\infty} \sup_{\abs{z-u}\le\delta_M}
\abs{g(z)-g(u)} = 0$. We now bring back this property into $\elltwo$ by the density of $C([0,1])$ in $\elltwo$~\citep[Theorem~3.14]{rudin1987real}.

Pick an arbitrary $h\in\elltwo$. Densness of $C([0,1])$ in
$\elltwo$, means that for every $\varepsilon>0$ there exists
$g\in C([0,1])$ such that
\[
\norm{h-g}_{\elltwo}<\varepsilon.
\]
Using that $\Pi_{\mathcal J_M}$ is a contraction, adding and subtracting $\Pi_{\mathcal J_M} g$ and $g$, and using the triangle inequality
\begin{align*}
\norm{\Pi_{\mathcal J_M}h-h}_{\elltwo}
&\le
\norm{\Pi_{\mathcal J_M}(h-g)}_{\elltwo}
+
\norm{\Pi_{\mathcal J_M}g-g}_{\elltwo}
+
\norm{g-h}_{\elltwo}\\
&\le
2\varepsilon
+
\norm{\Pi_{\mathcal J_M}g-g}_{\elltwo}.
\end{align*}
The last term tends to zero by the first part of the argument, and since $\varepsilon>0$ is arbitrary, $\lim_{M\to\infty}\norm{\Pi_{\mathcal J_M}h-h}_{\elltwo}=0$
for every $h\in\elltwo$.

Since $\lim_{M\to\infty}\Pi_{\mathcal J_M} = I$ pointwise on $\elltwo$ from before, where $I$ is the identity map, and
$\elltwo$ is a Banach space, the convergence is uniform on compact
subsets of $\elltwo$ by \citet[Corollary~10.7]{kress2014linear}.
Hence, for every compact $\mathcal K\subset\elltwo$,
$\lim_{M\to\infty}\sup_{h\in\mathcal K}
\norm{\Pi_{\mathcal J_M}h-h}_{\elltwo}
=0$. \qedhere
\end{proof}

\bigskip

\PropCollapsingProjectionsOneDim*
\begin{proof}
Orthogonality follows directly from point (a) of Proposition~\ref{lem:cell-averages}. Convergence of projections to the identity map follows by noticing that partition~\eqref{eq:empirical-partition-intervals} has equal interval length of $1/M$ which goes to zero as $M \to \infty$, and point (b) of Proposition~\ref{lem:cell-averages} applies.
\end{proof}

\bigskip

\subsection{Supporting results: measure theory, probability theory and optimal transport}
\label{app-subsec:supporting-results-measure-theory-probability-theory-and-optimal-transport}

\begin{restatable}[One-dimensional quantile formula,{~\citet{villani2003topics}[Thm. 2.18, Remarks 2.19]}]{prop-rest}{PropOneDimensionalQuantileFormula}
\label{prop:one-dimensional-quantile-formula}
Let $p\geq 1$ and let $\mu,\nu\in\mathcal P_p(\mathbb R)$. Then
\begin{equation}
\label{eq:appendix-one-dimensional-quantile-formula}
W_p^p(\mu,\nu)
=
\int_0^1
\left|
F_\mu^{-1}(u)-F_\nu^{-1}(u)
\right|^p\,du.
\end{equation}
In particular, for $p=2$,
$\wasstwo(\mu,\nu)
=
\left\|
F_\mu^{-1}-F_\nu^{-1}
\right\|_{L^2(0,1)}$.
\end{restatable}

\medskip

\begin{theorem}[Empirical convergence in Wasserstein distance]
\label{thm:emp-convergence-in-wasserstein-distance}
Let $\mu\in\mathcal P_p(\mathbb R^d)$ and let
$X_1,X_2,\ldots  \overset{\text{\tiny i.\@i.\@d.\@}}{\sim} \mu $. Define the empirical measure
\begin{equation}
\label{eq:appendix-empirical-measure}
\widehat\mu_M
=
\frac1M\sum_{i=1}^M\delta_{X_i}.
\end{equation}
Then $\lim_{M\to\infty}
W_p(\widehat\mu_M,\mu)
=
0$ 
almost surely.
\end{theorem}
\begin{proof}
We first remark the almost sure weak convergence result for probability measures given by~\citet{varadarajan1958convergence}.  

Let $(\Omega, \mathcal F, \mathbb P)$ be a probability space and let $(\mathcal Z, \mathrm{d}_{\mathcal Z})$ be a metric space and $\mathcal B (\mathcal Z)$ the class of Borel sets of $\mathcal Z$. Let $\implies$ denote the weak convergence of probability measures, meaning that for a measure $\mu$ and a sequence $\{\mu_n\}_{n\geq 1}$ defined on $\mathcal Z$,
\begin{equation*}
    \mu_n \implies \mu \qquad \iff \qquad \int_{\mathcal Z} g \mathrm{d}\mu_n \overset{n\to\infty}{\longrightarrow}\int_{\mathcal Z} g \mathrm{d}\mu,
\end{equation*}
for each bounded continuous function $g$ on $\mathcal Z$.
The corollary to Theorem~3~ of~\citet{varadarajan1958convergence} states
\begin{theorem}
    Consider a sequence of \iid random variables $\{X_i\}_{i\geq 1}$ with $X_i: \Omega \to \mathcal Z$, and let $(\mathcal Z, \mathrm{d}_{\mathcal Z})$ be a separable metric space. For each $w \in \Omega$ we denote $\mu_n^w$ as the measure with masses $\frac{1}{n}$ at each of the $n$ points $X_1(w), X_2(w), \ldots X_{n}(w)$. Then $\mathbb{P}( \{ w\in \Omega \; \mid\; \mu_n^w \implies \mu  \}) = 1 $.
\end{theorem}
Since for us $\mathcal Z = \R^d$ and $\mathrm{d}_{\mathcal Z} \equiv \norm{\cdot}$, the corrolary applies and we have that $\widehat \mu_M \implies \mu $ almost surely w.r.t. $\mathbb P$.

Next, since for us $\mu \in \cP_p(\R^d)$, by the strong law of large numbers we have,
\begin{align}
\int_{\mathbb R^d}\|x\|^p\,d\widehat\mu_M(x)
=
\frac{1}{M}\sum_{i=1}^M \|X_i\|^p
\longrightarrow
\mathbb E\!\left[\|X_1\|^p\right]
=
\int_{\mathbb R^d}\|x\|^p\,d\mu(x)
\qquad \text{almost surely}.
\end{align}

Finally, we refer to Thm~7.12 of~\citet{villani2003topics}. Specifically, we have just shown that condition iii) in the aforementioned theorem holds almost surely for our setting, hence condition i) is implied, which is this theorem's claim.
\end{proof}

\bigskip

\begin{restatable}[Uniform empirical $W_p$ consistency on compact classes; adaptation of Corollary~1 of \citet{hallin2021multivariate}]{prop-rest}{UniformEmpiricalConsistencyProbability}
\label{prop:uniform-empirical-wasserstein-consistency-hallin}
Let $\cK\subseteq\cP_p(\R^d)$ be compact. For every $\mu\in\cK$, let
$X_1, X_2, \ldots \overset{\iid}{\sim}\mu$ and
$\widehat\mu_M=M^{-1}\sum_{i=1}^M\delta_{X_i}$. Then, for every $\varepsilon>0$ and every fixed $T\in\mathbb N_+$,
\begin{equation}
\label{eq:uniform-high-probability-empirical-wasserstein-consistency}
\lim_{M\to \infty } \; \sup_{\bmu\in\cK^T}
\mathbb P_{\bmu}\left(
\max_{t\in[T]}
W_p^p(\widehat\mu_{t,M},\mu_t)>\varepsilon
\right)
\; = \; 0.
\end{equation}
\end{restatable}
\begin{proof}
    The proof follows immediately from our assumption of compactness of $\cK$ in $\mathcal P_p(\R^d)$ and Corollary~1 of \citet{hallin2021multivariate}, which we state here in full adapted to our notation.

    \begin{restatable}[Corollary~1 of~\citet{hallin2021multivariate}]{cor-rest}{CorollaryOfHallin}
Let $\cK\subseteq\cP_p(\R^d)$ be such that
\[
\lim_{r\to\infty}
\sup_{\mu\in\cK}
\int_{\{\norm{x}>r\}}
\norm{x}^p\,d\mu(x)
=
0.
\]
Then, it holds that
\[
\forall \varepsilon>0,
\qquad
\lim_{M\to\infty} \,
\sup_{\mu\in\cK}
\mathbb{P}
\left(
W_p^p(\widehat\mu_M,\mu)>\varepsilon
\right)
=
0,
\]
i.e.,
$W_p^p(\widehat\mu_M,\mu)\to0$ in probability as $M\to\infty$,
uniformly in $\mu\in\cK$.
\end{restatable}
Since we assume $\cK$ is compact w.r.t. $W_p$, by Assumption~\ref{assum:compactness} the condition of the above corollary is fulfilled and the result follows.
\end{proof}

\bigskip

%% file: 7_3_appendix_section_3.tex
\section{Omitted results in Section~\ref{sec:preliminaries-and-setting}}

\subsection{Finite resolution empirical consistency result in Section~\ref{subsec:desiderata-and-design-approach}}
\label{app-subsec:generic-consistency-result}
\representationConsistency*
\begin{proof}
\textbf{For point (a)}, since $\cK$ is compact and $\Phi$ is continuous,
$\Phi(\cK)$ is compact in $\cZ$. Moreover, the orthogonal projections
$\Pi_r$ are contractions and converge strongly to the identity by
\eqref{eq:projection-consistency}. Strong convergence of a uniformly bounded
family of linear operators is uniform on compact subsets. Therefore,
\[
    \lim_{M\to\infty}
    \sup_{\mu\in\cK}
    \|\Pi_{r_M}\Phi(\mu)-\Phi(\mu)\|_{\cZ}
    =0.
\]


\textbf{For point b)} Fix an arbitrary $\eta>0$. Recall that, by the definition of $E_{r_M}$, $ C_{r_M}^{-1}E_{r_M}(\widehat\mu_M)
    =
    \Pi_{r_M}\Phi(\widehat\mu_M)$. We use the triangle inequality relative to $\Pi_{r_M}\Phi(\mu)$ and the contractivity of orthogonal projections, to get
\begin{align}
\norm{C_{r_M}^{-1}E_{r_M}(\widehat\mu_M)
-\Phi(\mu)}_{\cZ} \leq
\norm{\Phi(\widehat\mu_M)-\Phi(\mu)}_{\cZ}
+\norm{\Pi_{r_M}\Phi(\mu)-\Phi(\mu)}_{\cZ}. \label{app-eq:dfhksdhsdlaihd}
\end{align}
Notice that, by definition of $\overline E_{r_M}$ the second term of~\eqref{app-eq:dfhksdhsdlaihd} identifies as $\norm{\Pi_{r_M}\Phi(\mu)-\Phi(\mu)}_{\cZ} = \norm{
            C_{r_M}^{-1}\overline E_{r_M}(\mu)-\Phi(\mu)
        }_{\cZ}$. By point (a), there exists (deterministically) \(M_0\in\mathbb N_+\) such that, for every \(M\geq M_0\),
\begin{equation}
    \sup_{\mu\in\mathcal K}
\left\|\Pi_{r_M}\Phi(\mu)-\Phi(\mu)\right\|_{\cZ}
\leq\frac{\eta}{2}.
\label{app-eq:lkasfdghslkc}
\end{equation}
The first term on the RHS of~\eqref{app-eq:dfhksdhsdlaihd} is a function of $\widehat \mu_M$ and we are concerned with bounding the probability of the sampling event $\{ \norm{\Phi(\widehat\mu_M)-\Phi(\mu)}_{\cZ} \leq \eta/2\}$, uniformly over $\cK$. To this end, by continuity of $\Phi$, compactness of $\cK$ and Proposition~\ref{prop:strong-uniform-continuity-compact-domain} we know that, there exists $\gamma > 0$ such that for every $\mu \in \cK$ and $\nu \in \cP_2(\R^d)$, we have
\begin{equation}
W_2(\mu,\nu)<\gamma
\quad\implies\quad
\norm{\Phi(\mu)-\Phi(\nu)}_{\cZ}<\frac{\eta}{2}.
\label{app-eq:lkasfdwliefh}
\end{equation}
Taking $\nu = \widehat \mu_M$ in~\eqref{app-eq:lkasfdwliefh}, we get the following inclusion of events $\{\norm{\Phi(\mu)-\Phi(\widehat \mu_M)}_{\cZ} > \eta/2\} \subseteq \{W_2(\mu,\widehat \mu_M)\geq\gamma\}$. Further, due to~\eqref{app-eq:lkasfdghslkc}, we have that $
\{
\left\|C_{r_M}^{-1}E_{r_M}(\widehat\mu_M)
-\Phi(\mu)\right\|_Z>\eta
\}\subseteq\{
\left\|\Phi(\widehat\mu_M)-\Phi(\mu)\right\|_Z
>\frac{\eta}{2}
\}$.
Since both \(M_0\) and \(\gamma\) are independent of \(\mu\), applying probabilities and taking the supremum over \(\mu\in\mathcal K\) on both sides yields, for every \(M\geq M_0\),
\begin{equation}
\sup_{\mu\in\mathcal K}
\mathbb P\left(
\left\|C_{r_M}^{-1}E_{r_M}(\widehat\mu_M)
-\Phi(\mu)\right\|_\cZ>\eta
\right)\leq
\sup_{\mu\in\mathcal K}
\mathbb P\left(
W_2(\widehat\mu_M,\mu)\geq\gamma
\right).
\end{equation}
We finalize by applying Proposition~\ref{prop:uniform-empirical-wasserstein-consistency-hallin} with $T=1$, $p=2$ to for the event $\{W_2^2(\widehat\mu_M,\mu)>
\gamma^2/2\}$, after observing that $\{W_2(\widehat\mu_M,\mu)\geq\gamma\}
=\{W_2^2(\widehat\mu_M,\mu)\geq\gamma^2\} \subseteq \{W_2^2(\widehat\mu_M,\mu)>
\gamma^2/2\}$. Therefore,
\begin{equation*}
0\leq
\sup_{\mu\in\mathcal K}
\mathbb P\left(
W_2(\widehat\mu_M,\mu)\geq\gamma
\right)
\leq
\sup_{\mu\in\mathcal K}
\mathbb P(
W_2^2(\widehat\mu_M,\mu)>
\gamma^2/2
),
\end{equation*}
and via Proposition~\ref{prop:uniform-empirical-wasserstein-consistency-hallin}, $\lim_{M\to \infty } \sup_{\bmu\in\cK}\mathbb P(
W_2^2(\widehat\mu_M,\mu)>
\gamma^2/2
) = 0$, which proves our claim.
\end{proof}

\subsection{Uniform approximation of ordered sequence maps (Proposition~\ref{cor:ordered-transformer-universality})}
\label{app-subsec:ordered-transformer-universality}

\CorOrderedTransformerUniversality*

\begin{proof}
We reduce the ordered map $G$ to a continuous
permutation-equivariant map on an augmented compact product domain and
then apply Theorem~4.3 of
\citet{pmlr-v221-alberti23a}.
For this, we choose pairwise distinct positional labels
$\tau_1,\ldots,\tau_T\in(0,1)$ and set
\(
S_\tau
\defeq
\{\tau_1,\ldots,\tau_T\}.
\)
Define the linear embedding
$\iota:\R^q\to\R^{q+1}$ by
$\iota(z)\defeq(z,0)$ and the fixed positional vectors
$\mathbf p_s\defeq(\mathbf 0_q,\tau_s)$. The corresponding positional
lift is given by $P_T:
\mathcal U^T
\longrightarrow
(\R^{q+1})^T$ with
\begin{equation*}
P_T(\zz)_s
\defeq
\iota(z_s)+\mathbf p_s
=
(z_s,\tau_s).
\end{equation*}
Thus, $P_T$ consists of a shared tokenwise linear input map followed
by fixed absolute positional encodings. The augmented token space
\(
\mathcal X
\defeq
\mathcal U\times S_\tau
\subseteq
\R^{q+1}
\)
is compact, and $P_T(\mathcal U^T)\subseteq\mathcal X^T$.
Let the permutation group $\mathfrak S_T$ act on token sequences by
\begin{equation*}
(\pi\cdot\mathbf x)_s
\defeq
x_{\pi^{-1}(s)},
\quad
\pi\in\mathfrak S_T,
\quad
s\in[T].
\end{equation*}
For each $\pi\in\mathfrak S_T$, define
\(
\mathcal A_\pi
\coloneqq
\pi\cdot P_T(\mathcal U^T)
=
\prod_{s=1}^T
\left(
\mathcal U\times\{\tau_{\pi^{-1}(s)}\}
\right).
\)
This product identity is where the assumption that the
original domain is the full product $\mathcal U^T$ is used.
Because $S_\tau$ is finite, every singleton
$\{\tau_j\}$ is both open and closed in $S_\tau$. Hence each
$\mathcal A_\pi$ is both open and closed in the relative topology of
$\mathcal X^T$. Moreover, the sets
$\{\mathcal A_\pi:\pi\in\mathfrak S_T\}$ are pairwise disjoint because
their ordered positional-label patterns are distinct. Set
\(
\mathcal A
\defeq
\bigcup_{\pi\in\mathfrak S_T}\mathcal A_\pi.
\)
Since the union is finite, both $\mathcal A$ and
$\mathcal X^T\setminus\mathcal A$ are open and closed in
$\mathcal X^T$.
Every $\mathbf x\in\mathcal A$ has a unique representation
\begin{equation*}
\mathbf x
=
\pi\cdot P_T(\zz),
\quad
\pi\in\mathfrak S_T,
\quad
\zz\in\mathcal U^T.
\end{equation*}
Indeed, in this representation,
\(
x_s
=
\left(
z_{\pi^{-1}(s)},
\tau_{\pi^{-1}(s)}
\right).
\)
Since the positional labels are distinct, their order uniquely
determines $\pi$. Once $\pi$ is known, $z_r$ is recovered from the
first $q$ coordinates of $x_{\pi(r)}$.
Let
$\iota^T:(\R^q)^T\to(\R^{q+1})^T$
denote the componentwise application of $\iota$. The extra zero
coordinate introduced by $\iota^T$ only matches the augmented token
dimension and will be removed at the end of the proof. Define
$F:\mathcal X^T\to(\R^{q+1})^T$ by
\begin{equation*}
F(\mathbf x)
\defeq
\begin{cases}
\pi\cdot\iota^T\bigl(G(\zz)\bigr),
&
\mathbf x=\pi\cdot P_T(\zz)\in\mathcal A,
\\[1mm]
\mathbf 0,
&
\mathbf x\notin\mathcal A.
\end{cases}
\end{equation*}
The uniqueness above ensures that $F$ is well defined.
For each $\pi\in\mathfrak S_T$ and $\mathbf x\in\mathcal A_\pi$,
we have
\begin{equation*}
F(\mathbf x)
=
\pi\cdot\iota^T
\left(
G\left(
P_T^{-1}(\pi^{-1}\cdot\mathbf x)
\right)
\right).
\end{equation*}
Every map in this expression is continuous. In particular, the inverse of $P_T$ on its image simply discards the positional
coordinates and is continuous. Therefore,
$F$ is continuous on each $\mathcal A_\pi$. It is also continuous on
$\mathcal X^T\setminus\mathcal A$, where it is identically zero.
The sets $\mathcal A_\pi$, together with
$\mathcal X^T\setminus\mathcal A$, are closed, pairwise disjoint, and
form a finite cover of $\mathcal X^T$. Thus, repeated application of
the pasting lemma
\citep[Theorem~18.3]{munkres2000topology}
shows that $F$ is continuous on $\mathcal X^T$.

The map $F$ is also permutation equivariant. First, for every
$\sigma,\pi\in\mathfrak S_T$, we have 
\(
\sigma\cdot\mathcal A_\pi
=
\mathcal A_{\sigma\pi}.
\)
Thus, $\mathcal A$ and its complement are invariant under
permutations. If
$\mathbf x=\pi\cdot P_T(\zz)\in\mathcal A$, then
\begin{align*}
F(\sigma\cdot\mathbf x)
=
F\bigl((\sigma\pi)\cdot P_T(\zz)\bigr)
=
(\sigma\pi)\cdot\iota^T(G(\zz))
=
\sigma\cdot F(\mathbf x).
\end{align*}
If $\mathbf x\notin\mathcal A$, then also
$\sigma\cdot\mathbf x\notin\mathcal A$, and both sides of the same
identity are zero. Therefore, $F$ is a continuous
permutation-equivariant map on the compact product domain
$\mathcal X^T$.
For
$\mathbf v=(v_1,\ldots,v_T)\in(\R^{q+1})^T$, let
\begin{equation*}
\norm{\mathbf v}_{\infty}
\defeq
\max_{s\in[T]}
\max_{j\in[q+1]}
|(v_s)_j|.
\end{equation*}
Applying the continuous case of
\citet[Theorem~4.3]{pmlr-v221-alberti23a} to $F$, with approximation
accuracy $\eta/\sqrt q$, yields an unmasked softmax transformer
$\widetilde{\transf}$ such that
\begin{equation*}
\sup_{\mathbf x\in\mathcal X^T}
\norm{
\widetilde{\transf}(\mathbf x)-F(\mathbf x)
}_{\infty}
<
\frac{\eta}{\sqrt q}.
\end{equation*}
Here $\widetilde{\transf}$ belongs to the residual
softmax-transformer class of
\citet[Definition~2.4]{pmlr-v221-alberti23a}.
Let $R:\R^{q+1}\to\R^q$ be the linear projection
$R(y,t)\defeq y$, and let $R^T$ denote its componentwise application.
Define
\(
\transf
\defeq
R^T
\circ
\widetilde{\transf}
\circ
P_T.
\)
This is a position-augmented unmasked softmax transformer with a
tokenwise linear output projection. Moreover,
\(
F(P_T(\zz))
=
\iota^T(G(\zz))
\)
and
\(
R^T F(P_T(\zz))
=
G(\zz)
\)
for every $\zz\in\mathcal U^T$. Therefore,
\begin{align*}
\sup_{\zz\in\mathcal U^T}
\max_{s\in[T]}
\norm{
\transf(\zz)_s-G(\zz)_s
}_2&\\
&\hspace{-20mm}\leq
\sqrt q\,
\sup_{\zz\in\mathcal U^T}
\norm{
\widetilde{\transf}(P_T(\zz))
-
F(P_T(\zz))
}_{\infty}\leq
\sqrt q\,
\sup_{\mathbf x\in\mathcal X^T}
\norm{
\widetilde{\transf}(\mathbf x)-F(\mathbf x)
}_{\infty} <
\eta,
\end{align*}
where we used
$\norm{u}_2\leq\sqrt q\,\norm{u}_{\infty}$ for
$u\in\R^q$. This proves the result.
\end{proof}

\bigskip

%% file: 7_3_appendix_section_5.tex
\section{Omitted results in Section~\ref{sec:measures-over-R}}
\label{app-sec:omitted-proofs-theory}

\subsection{Normalized coordinate map isometry}
\label{app-subsec:normalized-coordinate-map-isometry}

\begin{restatable}[The normalized coordinate map is an isometry]{prop-rest}{PropCoordinateMapIsometry}
\label{prop:coordinate-map-isometry}
Let $\cS_M\subseteq \elltwo$ be the step-function space associated with the
partition $\{I_{i,M}\}_{i=1}^M$ defined in~\eqref{eq:empirical-partition-intervals},
and let $C_M:\cS_M\to\R^M$ be defined by
\begin{equation*}
C_M\left(
\sum_{i=1}^M a_i\1_{I_{i,M}}
\right)
\defeq
\frac{1}{\sqrt{M}}
\left[
a_1,\ldots,a_M
\right]^\top.
\end{equation*}
Then $C_M$ is a linear isometric isomorphism from
$(\cS_M,\norm{\cdot}_{\elltwo})$ onto $(\R^M,\norm{\cdot}_2)$. In particular,
for every $f,g\in\cS_M$,
\begin{equation}
\label{eq:coordinate-map-isometry}
\norm{C_M(f)-C_M(g)}_2
=
\norm{f-g}_{\elltwo}.
\end{equation}
Consequently, $C_M$ is bijective and its inverse
$C_M^{-1}:\R^M\to\cS_M$ is also an isometry.
\end{restatable}

\begin{proof}
Let $f
=
\sum_{i=1}^M a_i\1_{I_{i,M}}
$, $\;g
=
\sum_{i=1}^M b_i\1_{I_{i,M}}$
belong to $\cS_M$. By definition of $C_M$, we have 
$C_M(f)-C_M(g)
=
\frac{1}{\sqrt{M}}
\left[
a_1-b_1,\ldots,a_M-b_M
\right]^\top$.
Therefore, 
\begin{align}
\norm{C_M(f)-C_M(g)}_2^2
&=
\frac{1}{M}
\sum_{i=1}^M
|a_i-b_i|^2.
\label{eq:coordinate-map-euclidean-distance}
\end{align}
Furthermore, since
$I_{1,M},\ldots,I_{M,M}$ are pairwise disjoint and each has Lebesgue
measure $1/M$,
\begin{align}
\norm{f-g}_{\elltwo}^2
&=
\int_0^1
\left|
\sum_{i=1}^M
(a_i-b_i)\1_{I_{i,M}}(u)
\right|^2
\,du
=
\sum_{i=1}^M
|a_i-b_i|^2
\int_{I_{i,M}}1\,du
=
\frac{1}{M}
\sum_{i=1}^M
|a_i-b_i|^2.
\label{eq:coordinate-map-l2-distance}
\end{align}
Comparing
\eqref{eq:coordinate-map-euclidean-distance}
and
\eqref{eq:coordinate-map-l2-distance} and taking square root gives~\eqref{eq:coordinate-map-isometry}.

Linearity follows directly from the definition. Moreover, for every
$z=(z_1,\ldots,z_M)^\top\in\R^M$,
\[
C_M^{-1}(z)
=
\sqrt{M}
\sum_{i=1}^M
z_i\1_{I_{i,M}},
\]
so $C_M$ is bijective, and its inverse
also preserves distances. 
\end{proof}

\bigskip

\subsection{Quantile identity after cell averaging}
\label{app-subsec:quantile-identity-after-cell-averaging}

\begin{restatable}[Quantile identity after cell averaging]{prop-rest}{PropDeltaPiPhi}
\label{prop:identity-of-mappings-in-monotone-cone}
For every measure $\nu\in\cK$, it holds that
\begin{equation}
\label{eq:identity-of-mappings-in-monotone-cone}
\left(\Phi\circ\Delta_M\circ\Pi_M\circ\Phi\right)(\nu)
=
\left(\Pi_M\circ\Phi\right)(\nu),
\end{equation}
where $\Phi$, $\Delta_M$ and $\Pi_M$ follow the definitions of Section~\ref{sec:measures-over-R}.
\end{restatable}
\begin{proof}
    We recall first the definitions of all the operators. 
    \begin{align}
        &\Phi: \cP_2(\R) \to \elltwo \text{ with } \Phi(\mu)(z) \defeq \inf \left\{ x\in \R \mid F_{\mu}(x) \geq z\right\}, \\[2mm]
&\Delta_M:\cS_M\to \mathcal E_M(\mathbb R)
\text{ with }
 \Delta_M(f)
\defeq
\frac1M\sum_{i=1}^M \delta_{a_i},\\[2mm]
&\Pi_M: \elltwo \to \cS_M \text{ with }\Pi_M(g)
\defeq
\sum_{i=1}^M
\left(
M\int_{I_{i,M}} g(u)\,du
\right)\1_{I_{i,M}},
    \end{align}
where $I_{i,M}$ are the partition intervals defined in~\eqref{eq:empirical-partition-intervals}.

Now, notice that map $\Phi$ is non-decreasing, meaning that $z \leq u  \,\implies\,\Phi(\mu)(z) \leq \Phi(\mu)(u)$.
This in turn implies that $(\Pi_M \circ \Phi )(\mu)$ belongs to the monotone cone as
$\cS_M^{\uparrow}
\defeq
\left\{
f\in \cS_M \,\mid\,
a_1\leq a_2\leq\cdots\leq a_M
\right\}$ of the finite-dimensional step-function space $\cS_M$. Specifically, for every \(i,j\in[M]\) such that \(i<j\), every
\(u\in I_{i,M}\), and every \(v\in I_{j,M}\), we have \(u\leq v\). Define the coefficients
\begin{equation*}
a_{i,M}(\mu)
\defeq
M\int_{I_{i,M}}\Phi(\mu)(u)\,du,
\end{equation*}
for $i\in[M]$, and observe that
\begin{equation*}
(\Pi_M\circ\Phi)(\mu)
=
\sum_{i=1}^M
a_{i,M}(\mu)\1_{I_{i,M}}.
\end{equation*}
Since each interval \(I_{i,M}\) has Lebesgue measure \(1/M\), for every
\(i<j\) we have
\begin{align*}
a_{j,M}(\mu)-a_{i,M}(\mu)
&=
M\int_{I_{j,M}}\Phi(\mu)(v)\,dv
-
M\int_{I_{i,M}}\Phi(\mu)(u)\,du
\nn\\
&=
M^2
\int_{I_{i,M}}
\int_{I_{j,M}}
\left(
\Phi(\mu)(v)-\Phi(\mu)(u)
\right)
\,dv\,du
\nn\\
&\geq 0,
\end{align*}
where the second line comes from $1 = M \int _{I_{k,M}} du$ for all $k\in[M]$. Therefore, $a_{1,M}(\mu)
\leq
a_{2,M}(\mu)
\leq
\cdots
\leq
a_{M,M}(\mu)$, and $(\Pi_M\circ\Phi)(\mu)\in\cS_M^{\uparrow}$.

In parallel, note that $\left. (\Phi \circ \Delta_M)\right|_{\cS_M^{\uparrow}} = \mathrm{Id}$. Specifically, take an arbitrary $f
=
\sum_{i=1}^M a_i\1_{I_{i,M}}
\in\cS_M^{\uparrow},$
so that $a_1\leq a_2\leq\cdots\leq a_M.$
Let \(\Phi^{-1}(\Delta_M(f))\) denote the cumulative distribution function of
\(\Delta_M(f)\). Then, for every \(x\in\R\),
\begin{equation}
\label{eq:cdf-of-decoded-step-function}
\Phi^{-1}(\Delta_M(f))(x)
=
\frac1M
\sum_{k=1}^M
\1_{\{a_k\leq x\}}.
\end{equation}

We now show that the quantile function of \(\Delta_M(f)\) is precisely
\(f\). Fix \(i\in[M]\) and let
$u\in I_{i,M}
=
\left(
\frac{i-1}{M},
\frac{i}{M}
\right].$
Since \(a_1,\ldots,a_i\leq a_i\), it follows from
\eqref{eq:cdf-of-decoded-step-function} that
\[
\Phi^{-1}(\Delta_M(f))(a_i)
\geq
\frac{i}{M}
\geq
u.
\]
Therefore, by the definition of the generalized inverse,
\begin{equation}
\label{eq:decoded-quantile-upper-bound}
\Phi(\Delta_M(f))(u)
=
\inf\left\{
x\in\R \,\mid\,
\Phi^{-1}(\Delta_M(f))(x)\geq u
\right\}
\leq
a_i.
\end{equation}

Conversely, let \(x<a_i\). Since
$a_i\leq a_{i+1}\leq\cdots\leq a_M$,
none of the indices \(k\geq i\) satisfies \(a_k\leq x\). Hence, at most
\(i-1\) atoms of \(\Delta_M(f)\) lie in \((-\infty,x]\), and consequently
$\Phi^{-1}(\Delta_M(f))(x)
\leq
\frac{i-1}{M}
<
u$. Thus no \(x<a_i\) belongs to the set
$\left\{
x\in\R \,\mid\,
\mathrm{CDF}_{\Delta_M(f)}(x)\geq u
\right\}$,
which implies that
\begin{equation}
\label{eq:decoded-quantile-lower-bound}
\Phi(\Delta_M(f))(u)
\geq
a_i.
\end{equation}
Combining
\eqref{eq:decoded-quantile-upper-bound} and
\eqref{eq:decoded-quantile-lower-bound}, we obtain, for every $i \in [M]$ and every $u \in I_{i,M}$, that 
$\Phi(\Delta_M(f))(u)
=
a_i$,
which is exactly $f \in \cS_M^{\uparrow}$. The conclusion immediately follows.
\end{proof}

\bigskip

\subsection{Construction of the surrogate in (Section~\ref{sec:measures-over-R})}
\label{app-subsec:surrogate-construction-procedure}

To build the continuous surrogate $\widetilde\varphi_\alpha: \cQ_\alpha^T \to \elltwo^T$, we need to introduce the notion of $\alpha$-net. 
\begin{definition}[$\alpha$-net]
\label{def:alpha-net}
Let $(\mathcal X,d)$ be a metric space, let $\mathcal A\subseteq\mathcal X$, and fix
$\alpha>0$. A finite set
$\mathcal N_\alpha
\defeq
\{x^1,\ldots,x^{J_\alpha}\}
\subseteq
\mathcal A$
is called an $\alpha$-net of $\mathcal A$ if
\begin{equation*}
\sup_{x\in\mathcal A}
\min_{j\in[J_\alpha]}
d(x,x^j)
\leq
\alpha.
\end{equation*}
Equivalently, the closed balls of radius $\alpha$ centered at the points of
$\mathcal N_\alpha$ cover $\mathcal A$.
\end{definition}
It is known that compact sets in a given metric space admit finite $\alpha$-nets (see Proposition~\ref{prop:compact-sets-admit-alpha-nets}). 
We enlarge \(\cQ=\Phi(\cK)\) to an \(\alpha\)-neighborhood and use such a finite \(\alpha\)-net of \(\cQ\) to construct a continuous and ``accurate-enough'' approximation of \(\widetilde\varphi\) on this enlarged domain.

Define the $\alpha$-net $\mathcal N_{\alpha}$ with cardinality $J_\alpha$ over $\cQ^T$ with respect to $\dist_T$, for some $\alpha > 0$. Further, let the $\alpha$-sized neighborhood enlargement of $\cQ^T$ with respect to this same metric be
\begin{align}
    \label{eq:alpha-neighborhood-enlargement}
    \cQ_{\alpha} \defeq \left\{ \hh \in \elltwo \;\middle|\; \inf_{\qq \in \cQ} \dist_T(\hh, \qq) \leq \alpha \right\}.
\end{align}

The set $\cQ_{\alpha}^T$ is closed in $\elltwo^T$, although it need
not be compact since $\elltwo^T$ is infinite-dimensional. Compactness
will only be required after restricting this neighborhood to the
finite-dimensional space of step functions $\cS_M^T$. We now define the surrogate function $\widetilde \varphi_\alpha: \cQ_{\alpha}^T \to \elltwo^T$ as the convex combination
\begin{align}
    \label{eq:surrogate-continuous-phi}
    \widetilde \varphi_\alpha (\hh)\defeq \sum_{i=1}^{J_{\alpha}} c_j(\hh) \widetilde \varphi(\qq_i),
\end{align}
where for every $j \in [J_\alpha]$, $c_j: \cQ_{\alpha}^T \to [0,1]$ is defined as 
\begin{equation}
\label{eq:surrogate-partition-weights}
c_j(\hh)
\defeq
\frac{\beta_j(\hh)}
{\displaystyle\sum_{k=1}^{J_{\alpha}}\beta_k(\hh)}, \qquad
\beta_j(\hh)
\defeq
\max\{0, \, 3\alpha-\dist_T(\hh,\qq_j)\}.
\end{equation}
The following proposition establishes the validity of our construction (proof in Appendix~\ref{app-subsec:surrogate-construction-validity}).

\begin{restatable}[Validity of surrogate function]{prop-rest}{ValidityOfSurrogate}
\label{prop:validity-of-surrogate-construction} The following hold for construction~\eqref{eq:surrogate-continuous-phi}.
\begin{enumerate}
    \item The quantity $\sum_{k=1}^{J_{\alpha}}\beta_k(\hh)$ is positive and hence $c_j$ is well-defined $\forall j\in[J_\alpha]$; 
    \item The function $\widetilde \varphi_\alpha$ is continous on $\cQ_{\alpha}^T$ relative to $\dist_T$. 
\end{enumerate}  
\end{restatable}
We further note some properties of $\widetilde \varphi_\alpha$ that allow us to transfer bounds back onto $\widetilde \varphi$. Note that $\widetilde\varphi$ is continuous over $\cQ^T$ with respect to $\dist_T$ and hence uniformly continuous. We define its modulus of continuity below, and later use it to quantify the notion of closeness to $\widetilde \varphi$.
\begin{equation}
\label{eq:quantile-target-modulus-continuity}
\omega_{\widetilde\varphi}(r)
\defeq
\sup\left\{
 \dist_T\!\left(
 \widetilde\varphi(\qq),
 \,\widetilde\varphi(\pp)
 \right) \;\middle|\;
 \qq,\pp\in\cQ^T,
 \ \dist_T(\qq,\pp)\leq r
\right\},
\end{equation}
with 
$\lim_{r\to 0}\omega_{\widetilde\varphi}(r)
= 0$. The following properties of $\widetilde \varphi_\alpha$ ensue (proof in Appendix~\ref{app-subsec:surrogate-construction-properties}).
\begin{restatable}[Properties of the surrogate function]{prop-rest}{PropertiesOfSurrogate}
\label{prop:properties-of-surrogate-construction} The following hold for construction~\eqref{eq:surrogate-continuous-phi}.
\begin{enumerate}
    \item If $\qq\in\cQ^T$ and
$\hh\in\cQ_\alpha^T$ satisfy $\;\dist_T(\hh,\qq)\leq \alpha$, then
$\dist_T\!\left(
\widetilde\varphi_{\alpha}(\hh),\;
\widetilde\varphi(\qq)
\right)
\leq
\omega_{\widetilde\varphi}(4\alpha)$.
\item For any $s\in [T]$, the function $\widetilde\varphi_{\alpha}(\hh)_s$ is a non-decreasing element of $\elltwo$ and hence the quantile function of some measure in $\mathcal P_2(\R)$.
\end{enumerate}
\end{restatable}

Now, based on the surrogate of $\widetilde\varphi$, we define the surrogate target map in the finite-dimensional space $(\R^M)^T$, for which we can later invoke standard transformer universality results. Define
\begin{equation*}
G_{M,\alpha}
\defeq
C_M^T
\circ
\Pi_M^T
\circ
\widetilde\varphi_{\alpha}
\circ
(C_M^{-1})^T:
\mathcal D_{M,\alpha}
\longrightarrow
(\R^M)^T.
\end{equation*}
The map $G_{M,\alpha}$ is continuous and $\mathcal D_{M,\alpha} \defeq 
C_M^T\!\left(
\cS_M^T
\cap
\cQ_\alpha^T
\right)
\subseteq
(\R^M)^T$ is compact. To verify that the empirical quantile token belongs to $D_{M,\alpha}$ with high
probability, fix $\bmu=(\mu_1,\ldots,\mu_T)\in\cK^T$ and set
\begin{equation*}
\qq
\defeq
\Phi^T(\bmu)
\in\cQ^T,
\quad
\widehat{\qq}_M
\defeq
\Phi^T(\widehat{\bmu}_M)
\in(\cS_M)^T.
\end{equation*}
On the good event $\mathcal{A}_{M,\alpha}(\bmu)$ in~\eqref{eq:good-empirical-wasserstein-event}, it follows from the quantile isometry property that
\begin{align}
d_T(\widehat{\qq}_M,\qq)
&=
\max_{t\in[T]}
\norm{
\Phi(\widehat\mu_{t,M})-
\Phi(\mu_t)
}_{\elltwo} =
\max_{t\in[T]}
\wasstwo(\widehat\mu_{t,M},\mu_t)
\leq \alpha.
\label{eq:empirical-quantile-enters-neighborhood}
\end{align}
Since $\qq\in\cQ^T$, ~\eqref{eq:empirical-quantile-enters-neighborhood} implies
$\widehat{\qq}_M\in\cQ^T_\alpha$. Since also
$\widehat{\qq}_M\in \cS_M^T$, then on the event $\mathcal{A}_{M,\alpha}(\bmu)$,
\begin{equation*}
E_M^T(\widehat{\bmu}_M)
=
C_M^T(\widehat{\qq}_M)
\in
\mathcal D_{M,\alpha}.
\end{equation*}
Finally, Proposition~\ref{prop:uniform-empirical-wasserstein-consistency-hallin} controls the probability that that an empirical token lies outside $\mathcal D_{M,a}$. Therefore, via Proposition~\ref{prop:uniform-empirical-wasserstein-consistency-hallin} we have, as $M\to\infty$, that
\begin{align*}
&\sup_{\bmu\in\cK^T}
\mathbb{P}_{\bmu}\!\left(
E_M^T(\widehat{\bmu}_M)
\notin
\mathcal D_{M,\alpha}
\right) \leq
\sup_{\bmu\in\cK^T}
\mathbb{P}_{\bmu}\!\left(
\max_{t\in[T]}
\wasstwo(\widehat\mu_{t,M},\mu_t)>\alpha
\right)
\longrightarrow0,
\end{align*}
and hence for sufficiently large $M$, $E_M^T(\widehat{\bmu}_M) \in D_{M,\alpha}$ w.h.p.

\bigskip

\subsection{Proof of validity for the surrogate $\widetilde\varphi_\alpha$ (Proposition~\ref{prop:validity-of-surrogate-construction})}
\label{app-subsec:surrogate-construction-validity}

\ValidityOfSurrogate*

\begin{proof}
\textbf{Point (a). } For every $\hh\in\cQ_\alpha^T$, compactness
of $\cQ^T$ implies that there exists $\qq\in\cQ^T$ satisfying
$\dist_T(\hh,\qq)\leq a$. By the defining property in Definition~\eqref{def:alpha-net}, there is
$j\in[J_a]$ such that $\dist_T(\qq,\qq^j)\leq a$. Hence
\begin{equation}
\label{eq:positive-weight-denominator}
\dist_T(\hh,\qq^j)
\leq
\dist_T(\hh,\qq)+\dist_T(\qq,\qq^j)
\leq 2a,
\end{equation}
and therefore $\beta_j(\hh)\geq a>0$.

\textbf{Point (b). } For each $j\in[J_a]$, the map
$\hh\mapsto d_T(\hh,\qq^j)$ is continuous. Hence $\beta_j$ is
continuous. From point (a) above, the denominator in~\eqref{eq:surrogate-partition-weights}
is strictly positive on $\cQ^T_\alpha$, so every
$c_j$ is continuous. Equation~\eqref{eq:surrogate-continuous-phi}
then shows that $\widetilde\varphi_a$ is continuous.
\end{proof}

\subsection{Proof of properties of the surrogate $\widetilde\varphi_\alpha$ (Proposition~\ref{prop:properties-of-surrogate-construction})}
\label{app-subsec:surrogate-construction-properties}

\PropertiesOfSurrogate*

\begin{proof}
\textbf{Point (a). } Let $\qq\in\cQ^T$ and suppose that $\dist_T(\hh,\qq)\leq \alpha$. If
$c_j(\hh)>0$, then $\dist_T(\hh,\qq_j)<3\alpha$, and therefore
\begin{equation}
\label{eq:net-point-within-four-a}
\dist_T(\qq,\qq_j)
\leq
\dist_T(\qq,\hh)+\dist_T(\hh,\qq_j)
<4\alpha.
\end{equation}
Using the definition of $\dist_T$, the triangle inequality in $\elltwo$,
and the fact that the weights are nonnegative and sum to one, we get
\begin{align}
\dist_T\!\left(
\widetilde\varphi_{\alpha}(\hh),
\widetilde\varphi(\qq)
\right)&=
\max_{s\in[T]}
\norm{
\sum_{j=1}^{J_{\alpha}}
c_j(\hh)
\left(
[\widetilde\varphi(\qq_j)]_s
-
[\widetilde\varphi(\qq)]_s
\right)
}_{\elltwo}
\nn\\
&\quad\leq
\sum_{j=1}^{J_{\alpha}}
c_j(\hh)
\max_{s\in[T]}
\norm{
[\widetilde\varphi(\qq_j)]_s
-
[\widetilde\varphi(\qq)]_s
}_{\elltwo}
\nn\\
&\quad=
\sum_{j=1}^{J_{\alpha}}
c_j(\hh)
 \dist_T\!\left(
 \widetilde\varphi(\qq_j),
 \widetilde\varphi(\qq)
 \right)
\nn\\
&\quad\leq
\omega_{\widetilde\varphi}(4\alpha),
\end{align}
where the last inequality follows from~\eqref{eq:net-point-within-four-a}.

\textbf{Point (b). } For each $s\in[T]$, we have 
$[\widetilde\varphi_{\alpha}(\hh)]_s
=
\sum_{j=1}^{J_{\alpha}}
c_j(\hh)
[\widetilde\varphi(\qq_j)]_s$.
Since, by the definition $\cQ$ as $\Phi(\cK)$, each function $[\widetilde\varphi(\qq_j)]_s$ is nondecreasing and
belongs to $\elltwo$. A convex combination of such functions has the
same properties. Hence $[\widetilde\varphi_{\alpha}(\hh)]_s$ is the quantile
function, up to equality almost everywhere, of a measure in
$\cP_2(\R)$.
\end{proof}

\subsection{High probability approximation universality on compact sets of $\cP_2(\R)$ (Theorem~\ref{thm:transf-universality-gaussian-measures})}
\label{app-subsec:transf-universality-gaussian-measures}
\ThmGaussianUniversality*

\begin{proof}
The route to proving this result goes through showing that the event
\begin{align*}
    \mathcal B_{M, \theta, \alpha}( \bmu)^C \defeq \left\{ \; \max_{s\in[T]} \, \wasstwo (\transfm(\widehat \bmu_M)_s, \, \varphi(\bmu)_s) > \varepsilon \; \right\} \; \subseteq \; \mathcal A_{M, \alpha}(\bmu)^{C},
\end{align*}
where $\theta$ is the parameter that satisfies~\eqref{eq:good-empirical-wasserstein-event} and $\mathcal A_{M, \alpha}(\bmu)^C$ is the event defined in~\eqref{eq:good-empirical-wasserstein-event}, repeated below for convenience
\begin{equation*}
\mathcal{A}_{M,\alpha}(\bmu)^C
\defeq
\left\{
\max_{t\in[T]}
\wasstwo(\widehat\mu_{t,M},\mu_t)
> \alpha
\right\}.
\end{equation*}
Once this result is established, we select an $M_1 = M_1(\delta, \alpha)$ such that for all $M \geq M_1$ it holds that  $P(\mathcal{A}_{M,\alpha}(\bmu)^C) < \delta$,
it will immediately follow that
\begin{align}
\label{app-eq:def-of-M1}
    &\mathbb P(\mathcal B_{M, \theta, \alpha}(\widehat \bmu_M, \bmu)^C) \leq \mathbb P(\mathcal{A}_{M,\alpha}(\bmu)^C) < \delta.
\end{align}

Moving forward, we study what happens on the event $\mathcal{A}_{M,\alpha}(\bmu)$. To begin, we use the triangle inequality with respect to $(D_M \circ G_{M, \alpha} \circ E_M^T)(\widehat \bmu_M)_s  $ to get
\begin{align}
    \max_{s\in[T]} \, \wasstwo (\transfm(\widehat \bmu_M)_s, \, \varphi(\bmu)_s) &\leq  \max_{s\in[T]} \,  \wasstwo (\transfm(\widehat \bmu_M)_s, \, (D_M \circ G_{M, \alpha} \circ E_M^T)(\widehat \bmu_M)_s) \nn\\
    &\hspace{5mm}+  \max_{s\in[T]} \, \wasstwo ((D_M \circ G_{M, \alpha} \circ E_M^T)(\widehat \bmu_M)_s, \, \varphi(\bmu)_s)
\label{eq:wasserstein-triangle-ineq-final-proof}
\end{align}
Note that the quantity $(D_M (G_{M, \alpha} \circ E_M^T)(\widehat \bmu_M)_s)$ is well defined on $\mathcal{A}_{M,\alpha}(\bmu)$, since, by definition 
\begin{align}
    (G_{M, \alpha} \circ E_M^T)(\widehat \bmu_M) &\defeq C_M^T
\circ
\Pi_M^T
\circ
\widetilde\varphi_{\alpha}
\circ
(C_M^{-1})^T \circ C_M^T\circ \Phi^T(\widehat \mu_M) \nn \\
&\;\, = \;C_M^T
\circ
\Pi_M^T
\circ
\widetilde\varphi_{\alpha}
\circ \Phi^T(\widehat \mu_M),
    \label{eq:well-definedness-of-argument-relative-to-domain}
\end{align}
and by~\eqref{eq:empirical-quantile-enters-neighborhood} we have that $\Phi^T(\widehat \mu_M) \in \cQ_\alpha$, the domain of $\widetilde\varphi_{\alpha}$.

 We now bound the terms of~\eqref{eq:wasserstein-triangle-ineq-final-proof} separately, beginning with the first one. 
  By construction,
\begin{equation*}
     \mathcal D_{M,\alpha} = 
C_M^T\!\left(
\cS_M^T
\cap
\cQ_\alpha^T
\right) = C_M^T\!\left(\left(
\cS_M
\cap
\cQ_\alpha
\right)^T\right) = \Big(C_M\left(
\cS_M
\cap
\cQ_\alpha
\right)\Big)^T
\end{equation*}
is a compact Cartesian product, and
$G_{M,\alpha}$ is continuous on
$\mathcal D_{M,\alpha}$. Therefore,
 by the standard transformer universality in Proposition~\ref{cor:ordered-transformer-universality}, for any $\varepsilon > 0$ there exists $\theta$ such that 
 \begin{align}
     \label{eq:transf-universality-sup}
     \sup_{\zz_M \in \mathcal D_{M, \alpha}}\max_{s\in[T]}
       \norm{\transf(\zz_M)_s -\, G_{M, \alpha} (\zz_M)_s}_2 \leq \frac{\varepsilon}{3}.
 \end{align}
Using the definition of $\transfm$, the decoder's Lipschitz property~\eqref{eq:decoder-lipschitz-gaussian-case} and the notation $\zz_M \defeq E_M^T(\widehat \bmu_M)$, the first term of~\eqref{eq:wasserstein-triangle-ineq-final-proof} is processed as
\begin{align*}
    \wasstwo \left(\transfm(\widehat \bmu_M)_s, \, D_M \left( G_{M, \alpha} \circ E_M^T(\widehat \bmu_M)_s\right)\right) &\nn \\
    &\hspace{-25mm}= \wasstwo \left(D_M \left(\transf\circ E_M^T(\widehat \bmu_M)_s\right), \, D_M \left(G_{M, \alpha} \circ E_M^T(\widehat \bmu_M)_s\right)\right) \nn \\
    &\hspace{-25mm}\leq \norm{\transf(\zz_M)_s -  \, G_{M, \alpha} (\zz_M)_s}_2.
\end{align*}
We have shown that for all realizations $\widehat \bmu_M$ of $\bmu$ satisfying event $\mathcal A_{M, \alpha}$, it holds that $\zz_M \in D_{M, \alpha}$. Therefore, transformer universality applies and we have that for any $\epsilon > 0$, there exists $\theta$ such that for any realization of empirical measures within $\mathcal A_{M, \alpha}$
\begin{align}
       \max_{s\in[T]} \wasstwo \left(\transfm(\widehat \bmu_M)_s, \, D_M \left( G_{M, \alpha} \circ E_M^T(\widehat \bmu_M)_s\right)\right)  
       &\leq \sup_{\zz_M \in \mathcal D_{M, \alpha}}\max_{s\in[T]}
       \norm{\transf(\zz_M)_s - \, G_{M, \alpha} (\zz_M)_s}_2 \nn\\
       &\leq \frac{\varepsilon}{3}
\label{eq:final-first-term-first-theorem}
\end{align}
 
We move to the second term of~\eqref{eq:wasserstein-triangle-ineq-final-proof}, which dictates the lower bounds on $M$. Note that, by definition, $\varphi = \Phi^{-1} \circ \widetilde \varphi \circ \Phi$. Using the quantile isometry and the expansion in~\eqref{eq:well-definedness-of-argument-relative-to-domain}, we get that
\begin{align}
    \wasstwo (D_M ( G_{M, \alpha} \circ E_M^T(\widehat \bmu_M)_s), \, \varphi(\bmu)_s) \nn&\\
    &\hspace{-20mm}= \norm{\Phi \circ D_M ( C_M^T
\circ
\Pi_M^T
\circ
\widetilde\varphi_{\alpha}
\circ \Phi^T(\widehat \mu_M)_s) - (\widetilde \varphi \circ \Phi^T) (\bmu)_s}_{\elltwo}\nn \\
&\hspace{-20mm}= \norm{\Phi \circ \Delta_M( 
\Pi_M^T
\circ
\widetilde\varphi_{\alpha}
\circ \Phi^T(\widehat \bmu_M)_s) - (\widetilde \varphi \circ \Phi^T) (\bmu)_s}_{\elltwo},
\label{eq:processing-second-term-final-theorem}
\end{align}
where the second equality comes from the definition of $D_M$ in~\eqref{eq:empirical-token-decoder}.
Next, let $\widehat \qq_{M} \defeq \Phi^T(\widehat \bmu_M) \in \cQ_\alpha$ and $\qq \defeq \Phi^T (\bmu) \in \cQ$. From Proposition~\ref{prop:properties-of-surrogate-construction}, we know that all components of $\widetilde \varphi_\alpha(\widehat \qq_{M})$ are non-decreasing elements of $\elltwo$ and hence the quantile functions of some measures in $\mathcal P_2(\R)$. Therefore, letting $\hh_M \defeq \widetilde \varphi_\alpha(\widehat \qq_{M})$ and applying Proposition~\ref{prop:identity-of-mappings-in-monotone-cone} we continue~\eqref{eq:processing-second-term-final-theorem} as
\begin{align}
    \norm{\Phi \circ \Delta_M( 
\Pi_M^T
\circ
\widetilde\varphi_{\alpha}
\circ \Phi^T(\widehat \bmu_M)_s) - (\widetilde \varphi \circ \Phi^T) (\bmu)_s}_{\elltwo} &\nn\\
&\hspace{-30mm}= \norm{ 
\Pi_M^T(\hh_M)_s - \widetilde \varphi(\qq)_s}_{\elltwo} \nn \\
&\hspace{-30mm}\leq  \norm{ 
\Pi_M^T(\hh_M)_s - (\hh_M)_s}_{\elltwo} +\norm{ \widetilde \varphi_\alpha(\widehat \qq_{M})_s - \widetilde \varphi(\qq)_s}_{\elltwo}
\label{eq:some-weird-intermediate-development-lol}
\end{align}
where the first inequality comes from the triangle inequality and the definition of $\hh_M$. Since these developments hold for any $s \in [T]$, we apply the maximum and combine~\eqref{eq:processing-second-term-final-theorem} with~\eqref{eq:some-weird-intermediate-development-lol} to get 
\begin{align}
\max_{s\in [T]} \wasstwo (D_M ( G_{M, \alpha} \circ E_M^T(\widehat \bmu_M)_s), \, \varphi(\bmu)_s)&\nn \\
    &\hspace{-25mm}\leq  \max_{s \in [T]}\norm{ 
\Pi_M^T(\hh_M)_s - (\hh_M)_s}_{\elltwo} + \max_{s\in[T]}\norm{ \widetilde \varphi_\alpha(\widehat \qq_{M})_s - \widetilde \varphi(\qq)_s}_{\elltwo} \nn \\
&\hspace{-25mm}=  \max_{s \in [T]}\norm{ 
\Pi_M^T(\hh_M)_s - (\hh_M)_s}_{\elltwo} + \omega_{\widetilde\varphi}(4\alpha).
\label{eq:second-term-after-triangle-ineq-something-something}
\end{align}
We process~\eqref{eq:second-term-after-triangle-ineq-something-something} one last time,
\begin{align}
    \max_{s \in [T]}\norm{ 
\Pi_M^T(\hh_M)_s - (\hh_M)_s}_{\elltwo} &= \max_{s \in [T]}\norm{ 
\Pi_M^T(\widetilde \varphi_\alpha(\widehat \qq_{M}))_s - (\widetilde \varphi_\alpha(\widehat \qq_{M}))_s}_{\elltwo} \nn \\
&= \max_{s \in [T]}\norm{ 
\sum_{i=1}^{J_{\alpha}} c_j(\hh_M) \left( \Pi_M(\widetilde \varphi(\qq_i)_s) -  \widetilde \varphi(\qq_i)_s \right)}_{\elltwo} \nn\\
&\leq \max_{s \in [T]} 
\sum_{i=1}^{J_{\alpha}} c_j(\hh_M) \norm{ \Pi_M(\widetilde \varphi(\qq_i)_s) -  \widetilde \varphi(\qq_i)_s }_{\elltwo} \nn \\
&\leq \max_{s \in [T]}\max_{i \in [J_{\alpha}]} \norm{\Pi_M(\widetilde \varphi(\qq_i)_s) -  \widetilde \varphi(\qq_i)_s }_{\elltwo},
\label{eq:final-processing-step-for-term-two}
\end{align}
where the first equality comes from the definition of $\hh_M$; the second equality comes from the definition of $\widetilde \varphi_\alpha$; the first inequality comes from the triangle inequality; and the final inequality comes from the fact that for any $M\in\mathbb N_+$ and any $\alpha$-net, $c_j(\hh_M) \in [0, 1]$. Putting~\eqref{eq:final-processing-step-for-term-two} and~\eqref{eq:second-term-after-triangle-ineq-something-something} together, we have that
\begin{align*}
    \max_{s\in [T]} \wasstwo (D_M ( G_{M, \alpha} \circ E_M^T(\widehat \bmu_M)_s), \, \varphi(\bmu)_s) &\nn \\
    &\hspace{-15mm}\leq \max_{s \in [T]}\max_{i \in [J_{\alpha}]} \norm{\Pi_M(\widetilde \varphi(\qq_i)_s) -  \widetilde \varphi(\qq_i)_s }_{\elltwo} + \omega_{\widetilde\varphi}(4\alpha)
\end{align*}
Since we know that $\lim_{M\to\infty} \norm{\Pi_M(\widetilde \varphi(\qq_i)_s) -  \widetilde \varphi(\qq_i)_s }_{\elltwo} = 0$ by Proposition~\ref{prop:cell-average-projections-converge} and $\lim_{\alpha \downarrow 0}\omega_{\widetilde\varphi}(4\alpha) = 0$ and $T, J_\alpha < \infty$, there exist $M_2 = M_2 (\cK) \in \mathbb N_+$ such that for any $M \geq M_2$  
\begin{equation}
\label{app-eq:def-of-M2}
    \max_{s \in [T]}\max_{i \in [J_{\alpha}]} \norm{\Pi_M(\widetilde \varphi(\qq_i)_s) -  \widetilde \varphi(\qq_i)_s }_{\elltwo} \leq \frac{\varepsilon}{3},
\end{equation}
and an $\alpha$ sufficiently small such that 
$\omega_{\widetilde\varphi}(4\alpha) \leq \frac{\varepsilon}{3}$.

Finally, we have that for any $M\geq M_2$ and a small enough $\alpha$, the second term of~\eqref{eq:wasserstein-triangle-ineq-final-proof} is bounded as follows on the event $\mathcal A_{M, \alpha} (\bmu)$
\begin{align}
    \wasstwo (D_M ( G_{M, \alpha} \circ E_M^T(\widehat \bmu_M)_s), \, \varphi(\bmu)_s) \leq \frac{2\varepsilon}{3}.
\label{eq:final-second-term-first-theorem}
\end{align}

Putting~\eqref{eq:final-first-term-first-theorem} and ~\eqref{eq:final-second-term-first-theorem} together, we have that for any fixed $\varepsilon, \delta > 0$, there exist $\alpha = \alpha(\varepsilon) > 0$ and $M_0 = M_0(\varepsilon, \delta, \alpha, \cK) \defeq \max \{M_2(\cK), M_1(\alpha, \delta, \varepsilon) \}$ such that for any $M\geq M_0$ there exists $\theta$ which, for all $\bmu \in \cK$ ensures that
\begin{equation*}
    \mathcal B_{M, \theta, \alpha}( \bmu) \; = \; \left\{ \; \max_{s\in[T]} \, \wasstwo (\transfm(\widehat \bmu_M)_s, \, \varphi(\bmu)_s) < \varepsilon \; \right\}
\end{equation*}
happens whenever $\mathcal A_{M, \alpha}$ happens. This means that $\mathcal A_{M, \alpha} \subseteq \mathcal B_{M, \theta, \alpha}$ and therefore $\mathcal B_{M, \theta, \alpha}^C \subseteq \mathcal A_{M, \alpha}^C$. The result immediately follows. 
\end{proof}

\subsection{Approximation universality in expectation on compact sets of $\cP_2(\R)$ (Corollary~\ref{cor:transf-universality-expectation-compact-classes})}
\label{app-subsec:transf-universality-expectation-compact-classes}
The uniform approximation in probability of
Theorem~\ref{thm:transf-universality-gaussian-measures} cannot extend to an expectation result without modification, since $\wasstwo$ error can be 
arbitrarily large on the exceptional event where the
high-probability approximation fails. The clipping
layer modifying the original architecture is introduced to remove this possibility. Particularly, we first show that
clipping cannot increase the distance to any possible target in
$\cK$, while at the same time placing every decoded output in a
uniformly bounded $\wasstwo$ ball. We then combine this deterministic bound
with the high-probability conclusion of
Theorem~\ref{thm:transf-universality-gaussian-measures} to derive the following expectation statement.

\corGaussianUniversality*

\begin{proof}
We begin by verifying that the radius $B_\cK$ is well-defined. By the
reverse triangle inequality for $\wasstwo$, for every
$\nu,\nu'\in\cP_2(\R)$,
\begin{equation*}
\left|
\wasstwo(\nu,\delta_0)
-
\wasstwo(\nu',\delta_0)
\right|
\leq
\wasstwo(\nu,\nu').
\end{equation*}
Thus, the map
$\nu\mapsto \wasstwo(\nu,\delta_0)$ is continuous, and even
$1$-Lipschitz, on $\cP_2(\R)$. Since $\cK$ is compact,
this map attains a finite maximum on $\cK$.

We next establish the key geometric property of the clipping layer.
Fix $M\in\mathbb N_+$, $z\in\R^M$, and $\nu\in\cK$, and introduce
the quantile functions
$q_z
\defeq
\Phi(D_M(z))$,
$q_\nu
\defeq
\Phi(\nu)$.
The normalization used in the decoder
\eqref{eq:empirical-token-decoder} implies that the Euclidean norm of
the token is exactly the $\elltwo$ norm of the decoded quantile
function. Indeed,
\begin{align}
\label{eq:decoded-token-quantile-norm}
\norm{q_z}_{\elltwo}^2
=
\wasstwo^2(D_M(z),\delta_0)
=
\frac1M
\sum_{i=1}^M
\left|\sqrt M z_i\right|^2
=
\norm{z}_2^2.
\end{align}
Thus, the radial size of a token in $\R^M$ agrees exactly with the
second-moment radius of the measure obtained after decoding.
Let
\begin{equation*}
c_z
\defeq
\begin{cases}
1,
& \norm{z}_2\leq B_{\cK},\\[1mm]
\displaystyle
\frac{B_{\cK}}{\norm{z}_2},
& \norm{z}_2>B_{\cK}.
\end{cases}
\end{equation*}
Then
$P_{B_{\cK},M}(z)=c_z z$,
$0\leq c_z\leq1$.
Multiplying $z$ by the nonnegative $c_z$ multiplies every atom
of $D_M(z)$ by the same scalar. Since a nonnegative scaling preserves
the ordering of the atoms, the corresponding quantile function is
scaled by the same factor. Consequently, up to equality almost
everywhere,
\begin{equation}
\Phi\left(
D_M(P_{B_{\cK},M}(z))
\right)
=
c_z q_z.
\label{eq:quantile-after-token-clipping}
\end{equation}

Consider the closed $\elltwo$ ball $\mathbb B_{\cK}
\defeq
\left\{
q\in\elltwo \,\mid\,
\norm{q}_{\elltwo}\leq B_{\cK}
\right\}$.
By~\eqref{eq:decoded-token-quantile-norm}, the right-hand side of
\eqref{eq:quantile-after-token-clipping} is precisely the metric
projection of $q_z$ onto $\mathbb B_{\cK}$. In other words,
\begin{equation*}
\Phi\left(
D_M(P_{B_{\cK},M}(z))
\right)
=
\operatorname{proj}_{\mathbb B_{\cK}}(q_z).
\end{equation*}
On the other hand, because $\nu\in\cK$, the definition of $B_{\cK}$
and the quantile isometry gives
$\norm{q_\nu}_{\elltwo}
=
\wasstwo(\nu,\delta_0)
\leq
B_{\cK}$.
Hence $q_\nu\in\mathbb B_{\cK}$ and therefore
$\operatorname{proj}_{\mathbb B_{\cK}}(q_\nu)
=
q_\nu$.

The metric projection onto a closed convex subset of a Hilbert space
is nonexpansive. Applying this fact to the ball $\mathbb B_{\cK}$ and
then using the quantile isometry~\eqref{eq:quantile-isometry}, we
obtain
\begin{align}
\wasstwo\left(
D_M(P_{B_{\cK},M}(z)),
\nu
\right)
&=
\norm{
\operatorname{proj}_{\mathbb B_{\cK}}(q_z)
-
q_\nu
}_{\elltwo}
\nn\\
&=
\norm{
\operatorname{proj}_{\mathbb B_{\cK}}(q_z)
-
\operatorname{proj}_{\mathbb B_{\cK}}(q_\nu)
}_{\elltwo}
\nn\\
&\leq
\norm{q_z-q_\nu}_{\elltwo}
\nn\\
&=
\wasstwo(D_M(z),\nu).
\label{eq:clipping-cannot-increase-target-error}
\end{align}
Therefore, clipping the output token cannot increase its decoded
$\wasstwo$ distance to any target measure in $\cK$.
The same quantile-space interpretation also gives the required
uniform bound on the clipped output,
\begin{align}
\wasstwo\left(
D_M(P_{B_{\cK},M}(z)),
\delta_0
\right)
&=
\norm{
\Phi\left(
D_M(P_{B_{\cK},M}(z))
\right)
}_{\elltwo}
=
\norm{
\operatorname{proj}_{\mathbb B_{\cK}}(q_z)
}_{\elltwo}
\leq
B_{\cK}.
\label{eq:clipped-output-uniform-radius}
\end{align}

We now transfer these two deterministic properties to the full
sequence-to-sequence architecture. For a fixed $M$ and fixed
transformer parameters $\theta$, let
$\transfm
\coloneqq
D_M^T\circ\transf\circ E_M^T$
denote the un-clipped architecture from
Theorem~\ref{thm:transf-universality-gaussian-measures}. Define the
un-clipped and clipped random losses, respectively, by
\begin{align}
L_{M,\theta}(\bmu)
&\defeq
\max_{s\in[T]}
\wasstwo\left(
\transfm(\widehat\bmu_M)_s,
\varphi(\bmu)_s
\right),
\label{eq:unclipped-random-loss}
\\
L_{M,\theta}^{\mathrm{clip}}(\bmu)
&\defeq
\max_{s\in[T]}
\wasstwo\left(
\transfm^{\mathrm{clip}}(\widehat\bmu_M)_s,
\varphi(\bmu)_s
\right).
\label{eq:clipped-random-loss}
\end{align}
For each output index $s\in[T]$, the target
$\varphi(\bmu)_s$ belongs to $\cK$. We may therefore apply
\eqref{eq:clipping-cannot-increase-target-error} separately to every
output token of the transformer. Taking the maximum over $s$ gives
the pointwise domination
\begin{equation}
L_{M,\theta}^{\mathrm{clip}}(\bmu)
\leq
L_{M,\theta}(\bmu)
\label{eq:clipped-loss-is-dominated}
\end{equation}
for every $\bmu\in\cK^T$ and every realization of the empirical
samples.
Moreover, by~\eqref{eq:clipped-output-uniform-radius}, every clipped
prediction has $\wasstwo$ distance at most $B_{\cK}$ from $\delta_0$.
Every target $\varphi(\bmu)_s\in\cK$ has the same property by the
definition of $B_{\cK}$. Consequently, the triangle inequality through
$\delta_0$ gives, for every $s\in[T]$,
\begin{align*}
\wasstwo\left(
\transfm^{\mathrm{clip}}(\widehat\bmu_M)_s,
\varphi(\bmu)_s
\right)
&\leq
\wasstwo\left(
\transfm^{\mathrm{clip}}(\widehat\bmu_M)_s,
\delta_0
\right)
+
\wasstwo\left(
\delta_0,
\varphi(\bmu)_s
\right)
\leq
2B_{\cK}.
\end{align*}
Taking the maximum over the output indices yields the deterministic
bound
\begin{equation}
0
\leq
L_{M,\theta}^{\mathrm{clip}}(\bmu)
\leq
2B_{\cK}
\label{eq:clipped-loss-deterministically-bounded}
\end{equation}
for every $\bmu\in\cK^T$ and every sample realization. This is the
additional control that is not provided by convergence in
probability alone.
If $B_{\cK}=0$, then every $\nu\in\cK$ satisfies
$\wasstwo(\nu,\delta_0)=0$, and therefore $\cK=\{\delta_0\}$. In this
case, $P_{0,M}$ maps output tokens to the origin and
$D_M(0_M)=\delta_0$. Since the target also equals $\delta_0$ in $t\in[T]$, $L_{M,\theta}^{\mathrm{clip}}(\bmu)=0$. We may therefore assume for the remainder of the proof
that $B_{\cK}>0$.

Fixing $\varepsilon>0$, and setting
$\eta
\coloneqq
\frac{\varepsilon}{2}
$, $
\delta
\coloneqq
\min\left\{
1,
\frac{\varepsilon}{8B_{\cK}}
\right\}$, we apply  Theorem~\ref{thm:transf-universality-gaussian-measures} with
approximation threshold $\eta$ and probability level $\delta$. Therefore, there
exists $M_0\in\mathbb N$ such that, for every $M\geq M_0$, one can
choose transformer parameters $\theta$ satisfying
\begin{equation}
\sup_{\bmu\in\cK^T}
\mathbb P_{\bmu}\left(
L_{M,\theta}(\bmu)>\eta
\right)
<
\delta.
\label{eq:unclipped-high-probability-bound-for-corollary}
\end{equation}
Using the same parameters $\theta$ in the clipped
architecture, by~\eqref{eq:clipped-loss-is-dominated}, we have the event inclusion
\begin{equation}
\left\{
L_{M,\theta}^{\mathrm{clip}}(\bmu)>\eta
\right\}
\subseteq
\left\{
L_{M,\theta}(\bmu)>\eta
\right\},
\label{eq:clipped-bad-event-inclusion}
\end{equation}
and the clipped loss inherits the high-probability guarantee, which we now turn into an expectation
bound. We fix an arbitrary $\bmu\in\cK^T$ and split the expectation
depending on $\1_{\{
L_{M,\theta}^{\mathrm{clip}}(\bmu)>\eta
\}}$. Using~\eqref{eq:clipped-loss-deterministically-bounded},
we obtain
\begin{align*}
\mathbb E_{\bmu}\left[
L_{M,\theta}^{\mathrm{clip}}(\bmu)
\right]
&=
\mathbb E_{\bmu}\left[
L_{M,\theta}^{\mathrm{clip}}(\bmu)
\1_{\{
L_{M,\theta}^{\mathrm{clip}}(\bmu)\leq\eta
\}}
\right]+
\mathbb E_{\bmu}\left[
L_{M,\theta}^{\mathrm{clip}}(\bmu)
\1_{\{
L_{M,\theta}^{\mathrm{clip}}(\bmu)>\eta
\}}
\right]
\nn\\
&\leq
\eta
+
2B_{\cK}
\mathbb P_{\bmu}\left(
L_{M,\theta}^{\mathrm{clip}}(\bmu)>\eta
\right)
\nn\\
&\leq
\eta
+
2B_{\cK}
\mathbb P_{\bmu}\left(
L_{M,\theta}(\bmu)>\eta
\right),
\end{align*}
where the last inequality follows from
\eqref{eq:clipped-bad-event-inclusion}.
Taking the supremum over $\bmu\in\cK^T$ and using
\eqref{eq:unclipped-high-probability-bound-for-corollary} gives
\begin{align*}
\sup_{\bmu\in\cK^T}
\mathbb E_{\bmu}\left[
L_{M,\theta}^{\mathrm{clip}}(\bmu)
\right]
\;<\;
\eta+2B_{\cK}\delta
\;\leq\;
\frac{\varepsilon}{2}
+
2B_{\cK}
\frac{\varepsilon}{8B_{\cK}}
\;=\;
\frac{3\varepsilon}{4}
\;<\;
\varepsilon.
\end{align*}
By the definition of
$L_{M,\theta}^{\mathrm{clip}}(\bmu)$ in
\eqref{eq:clipped-random-loss}, this is precisely the final statement.
\end{proof}

\bigskip

\subsection{Quantitative sample-size thresholds (Proposition~\ref{prop:quantitative-sample-size-thresholds})}
\label{app-subsec:quantitative-sample-size-thresholds}
The next proposition gives bounds the sampling lower bound $M_0$ in Theorem~\ref{thm:transf-universality-gaussian-measures} under several standard regularity assumptions. The result relies of the Dvoretzky--Kiefer--Wolfowitz inequality with the sharp
constant of \citet{massart1990tight} and the transportation-cost
concentration bound of \citet{larsson2024concentration}.
The corresponding equal-weight quantization problem is studied in
\citet{xu2019best} and \citet{bencheikh2022approximation}. 

\propQuantitativeThresholds*

\begin{proof}
	
	The overarching route is to quantify sample counts $M_1$ and $M_2$ determining the sampling lower bound $M_0 = \max \{M_1, M_2\}$ in Theorem~\ref{thm:transf-universality-gaussian-measures} (see~\eqref{app-eq:def-of-M1},~\eqref{app-eq:def-of-M2}). Here, $M_1 = M_1(\alpha, \delta)$ ensures the good event~\eqref{eq:good-empirical-wasserstein-event} happens with $\mathbb{P}(\mathcal A_{M,\alpha}(\bmu))\geq 1-\delta$ uniformly over $\bmu \in \cK$, when $\alpha$ is such that $\omega_{\widetilde{\varphi}}(4\alpha)\leq\varepsilon/3$, as required by the proof (see line following~\eqref{app-eq:def-of-M2}). Note that, $\omega_{\widetilde{\varphi}}$ is the modulus of continuity of $\widetilde \varphi$. Furthermore, $M_2 = M_2(\varepsilon)$ controls the quantile domain discretization error (recall that $(0,1]$ is split into $M$ equal-length intervals). 
	
Fix $\bmu=(\mu_1,\ldots,\mu_T)\in\cK^T$ and
define 
$\rho_M(\cK)
\defeq
\sup_{\mu\in\cK}
\norm{
\Pi_M\Phi(\mu)-\Phi(\mu)
}_{\elltwo}$. Recall the good event~\eqref{eq:good-empirical-wasserstein-event} on which universality is established
\begin{equation*}
\mathcal A_{M,\alpha}(\bmu)
\defeq
\left\{
\max_{t\in[T]}
\wasstwo(\widehat\mu_{t,M},\mu_t)
\leq\alpha
\right\}.
\end{equation*}
Let $\mathbb P_{\bmu}$ denote the joint sampling law of these random
variables.
We derive finite-$M$ bounds in each of the three regimes and then
select $M_1$ and $M_2$. The union bound gives
\begin{equation}
\label{eq:quantitative-threshold-union-bound}
\mathbb P_{\bmu}\left(
\mathcal A_{M,\alpha}(\bmu)^C
\right)
\leq
\sum_{t=1}^T
\mathbb P_{\mu_t}\left(
\wasstwo(\widehat\mu_{t,M},\mu_t)>\alpha
\right).
\end{equation}
Thus, no independence across $t\in[T]$ is needed, and it suffices to
control the empirical Wasserstein error for an arbitrary $\mu\in\cK$.
For a probability measure $\nu$ on $\R$, write
$F_\nu(x)\defeq\nu((-\infty,x])$ and define
\begin{equation*}
\kappa_M(\mu)
\defeq
\sup_{x\in\R}
|F_{\widehat\mu_M}(x)-F_\mu(x)|.
\end{equation*}
The Dvoretzky--Kiefer--Wolfowitz inequality gives, for some 
$\eta>0$,
\begin{equation}
\label{eq:quantitative-threshold-dkw}
\mathbb P_\mu\left(
\kappa_M(\mu)>\eta
\right)
\leq
2\exp(-2M\eta^2).
\end{equation}

\textbf{Point a) --- bounded support.} Fix $\mu\in\cK$, write
$q=\Phi(\mu)$ and denote the support of $\mu$ as $\operatorname{supp}(\mu)$. Let $I_\mu$ be the smallest
closed interval containing $\operatorname{supp}(\mu)$. Then, the length of
$I_\mu$ is at most $D$, and $\widehat\mu_M$ is supported on $I_\mu$
almost surely. Hence
$|\widehat q_M(u)-q(u)|\leq D$ for almost every $u\in(0,1)$. Using
the one-dimensional representations of $\wasstwo$ and $W_1$, we obtain
\begin{align}
\wasstwo^2(\widehat\mu_M,\mu)
&=
\int_0^1
|\widehat q_M(u)-q(u)|^2
\,\mathrm du
\nn\\
&\leq
D\int_0^1
|\widehat q_M(u)-q(u)|
\,\mathrm du
\nn\\
&=
D\,W_1(\widehat\mu_M,\mu)
\nn\\
&=
D\int_\R
|F_{\widehat\mu_M}(x)-F_\mu(x)|
\,\mathrm dx
\nn\\
&\leq
D^2\kappa_M(\mu).
\label{eq:bounded-threshold-w2-kolmogorov}
\end{align}
Consequently, the event inclusion holds:
\(
\{\wasstwo(\widehat\mu_M,\mu)>\alpha\}
\subseteq
\{\kappa_M(\mu)>\alpha^2/D^2\}.
\)
Combining this with
\eqref{eq:quantitative-threshold-dkw}, substituting the result into
\eqref{eq:quantitative-threshold-union-bound}, and taking the supremum
over $\bmu\in\cK^T$ gives
\begin{equation*}
\sup_{\bmu\in\cK^T}
\mathbb P_{\bmu}\left(
\mathcal A_{M,\alpha}(\bmu)^C
\right)
\leq
2T\exp\left(
-\frac{2M\alpha^4}{D^4}
\right).
\end{equation*}
It follows that one may take
\begin{equation}
\label{eq:bounded-threshold-M1-choice}
M_1(\alpha,\delta)
\defeq
\left\lceil
\frac{D^4}{2\alpha^4}
\log\left(\frac{2T}{\delta}\right)
\right\rceil
=
O\left(
1+
\frac{D^4}{\alpha^4}
\log\left(\frac{2T}{\delta}\right)
\right).
\end{equation}

We next control the projection error $\norm{q-\Pi_Mq}_{\elltwo}$. Set $q(0)\coloneqq\lim_{u\downarrow 0}q(u)$ and
$q(1)\coloneqq\lim_{u\uparrow 1}q(u)$, which are finite by
boundedness and monotonicity. Then, for each $i\in[M]$ we can define
$\Delta_{i,M}
\defeq
q\left(\frac{i}{M}\right)
-
q\left(\frac{i-1}{M}\right)$.
Since $q$ is nondecreasing, $\Delta_{i,M}\geq0$ and
\begin{equation}
\label{eq:bounded-threshold-quantile-increments}
\sum_{i=1}^M\Delta_{i,M}
=
q(1)-q(0)
\leq D.
\end{equation}
The values of $q$ on $I_{i,M}$ lie, up to a null set, in an interval
of length at most $\Delta_{i,M}$. Now, recall that the variance of a random variable
supported on an interval of length $\Delta$ is at most $\Delta^2/4$. 
Since $(\Pi_Mq)|_{I_{i,M}} = (\Pi_Mq)(u)=M\int_{I_{i,M}}q(v)\,\mathrm dv$,
we have, for $U\sim \mathrm{Unif}(I_{i,M})$, that
\begin{equation*}
\int_{I_{i,M}}
|q(u)-(\Pi_Mq)(u)|^2
\,\mathrm du = \Exp \left[ (q(U) - \Exp[q(U)] )^2\right]
\leq
\frac{\Delta_{i,M}^2}{4M}.
\end{equation*}
Summing over the cells and using
\eqref{eq:bounded-threshold-quantile-increments} yields
\begin{align}
\label{app-eq:bounded-range-calculation}
\norm{q-\Pi_Mq}_{\elltwo}^2
&\leq
\frac{1}{4M}
\sum_{i=1}^M\Delta_{i,M}^2
\leq
\frac{1}{4M}
\left(
\sum_{i=1}^M\Delta_{i,M}
\right)^2
\leq
\frac{D^2}{4M}.
\end{align}
Taking the square root and the supremum over $\mu\in\cK$ gives
$\rho_M(\cK)
\leq
\frac{D}{2\sqrt M}$. Hence it is enough to take
\begin{equation}
\label{eq:bounded-threshold-M2-choice}
M_2(\varepsilon)
\defeq
\left\lceil
\frac{9D^2}{4\varepsilon^2}
\right\rceil
=
O\left(
1+
\frac{D^2}{\varepsilon^2}
\right).
\end{equation}

Hence, $M_0 = \max \left\{1, \;\left\lceil
\frac{D^4}{2\alpha^4}
\log\left(\frac{2T}{\delta}\right)
\right\rceil , \;\left\lceil
\frac{9D^2}{4\varepsilon^2}
\right\rceil\right\}$

\medskip 

\textbf{Point b) --- sub-Gaussianity.} By uniform
$\sigma$-sub-Gaussianity, for every $\mu\in\cK$ one can choose a
center $a_\mu\in\R$ such that
\begin{equation}
\label{eq:subgaussian-threshold-assumption}
\mu\bigl(
|x-a_\mu|>t
\bigr)
\leq
2\exp\left(
-\frac{t^2}{2\sigma^2}
\right),
\quad
t\geq0.
\end{equation}
Fix $\mu\in\cK$, choose such a center, and define
\begin{equation*}
S_\mu(x)
\defeq
\frac{x-a_\mu}{\sigma},
\qquad
\nu
\defeq
(S_\mu)_\#\mu,
\qquad
\widehat\nu_M
\defeq
(S_\mu)_\#\widehat\mu_M.
\end{equation*}

To choose $M_1$, we rely on a specialization of the concentration bound for the optimal transport cost between $\nu$ and $\widehat \nu_M$ of \citet[Example~3.4(a)]{larsson2024concentration}, reproduced below for completeness.
\begin{restatable}[Example~3.4(a) \citep{larsson2024concentration}]{prop-rest}{ExampleLarsson}
\label{eample:larsson}
Let $\nu$ be a probability measure on $\mathbb R^d$. Let us assume
$E\coloneqq\int_{\mathbb R^d}e^{a|y|^\beta}\,\mathrm d\nu(y)<\infty$
for some $a$,$\beta\geq p$. Then for all $M\in\mathbb N$
and $x>0$,
\[
\mathbb P\!\left(W_p^p(\nu,\widehat \nu_M)>x\right)
\leq C\left(
e^{-cM\tau(x)}\mathbf 1_{\{x\leq 1\}}
+
e^{-cMx^{\beta/p}}\mathbf 1_{\{x\geq 1\}}
\right).
\]
Here, the constants $c>0$ and $C>0$ depend only on
$d,p,a,\beta,E$ and the rate function $\tau: [0, \infty] \to [0,\infty]$ is defined as
\[
\tau(x):=
\begin{cases}
x^2, & p>d/2,\\[2pt]
\left(\dfrac{x}{\log(2+1/x)}\right)^2, & p=d/2,\\[6pt]
x^{d/p}, & 0<p<d/2.
\end{cases}
\]
\end{restatable}

\medskip

We require Proposition~\ref{eample:larsson} for $d=1$, $p=2$. Via~\eqref{eq:subgaussian-threshold-assumption}, if $Y\sim\nu$, then
$\mathbb P(|Y|>t)\leq2\exp(-t^2/2)$ for every $t\geq0$. We select $a=1/4$, $\beta=2$ and apply
Tonelli's theorem to compute the expectation of 
\(
\exp(|Y|^2/4)
=
1+\int_0^{|Y|}(t/2)\exp(t^2/4)\,\mathrm dt
\)
to get
\begin{align}
\int_\R
\exp\left(\frac{|y|^2}{4}\right)
\,\mathrm d\nu(y)
&=
1+
\int_0^\infty
\frac{t}{2}
\exp\left(\frac{t^2}{4}\right)
\nu(|y|>t)
\,\mathrm dt
\leq
1+
\int_0^\infty
t\exp\left(-\frac{t^2}{4}\right)
\,\mathrm dt
=3.
\label{eq:subgaussian-threshold-exponential-moment}
\end{align}
Therefore, the hypothesis of Proposition~\ref{eample:larsson} is satisfied and for $d=1$, $p=2$ the rate function is $\tau(x)=x^2$. 
Consequently, there exist numerical constants $C\geq1$, $c>0$
such that, for every $0<x\leq1$,
\begin{equation}
\label{eq:subgaussian-threshold-transport-concentration}
\mathbb P_\nu\left(
\wasstwo^2(\widehat\nu_M,\nu)>x
\right)
\leq
C\exp(-cMx^2).
\end{equation}
At $x=1$, the two terms are absorbed by
enlarging $C$. Since $S_\mu$ rescales distances by $1/\sigma$,
\begin{equation*}
\wasstwo(\widehat\nu_M,\nu)
=
\frac{1}{\sigma}
\wasstwo(\widehat\mu_M,\mu).
\end{equation*}
When the good-event bound $\alpha$ satisfies $0<\alpha\leq\sigma$, we substitute
$x=(\alpha/\sigma)^2$ into
\eqref{eq:subgaussian-threshold-transport-concentration}, and use
\eqref{eq:quantitative-threshold-union-bound}, to get
\begin{equation*}
\sup_{\bmu\in\cK^T}
\mathbb P_{\bmu}\left(
\mathcal A_{M,\alpha}(\bmu)^C
\right)
\leq
CT\exp\left(
-cM\left(\frac{\alpha}{\sigma}\right)^4
\right).
\end{equation*}
It is therefore enough to take
\begin{equation*}
M_1(\alpha,\delta)
\defeq
\left\lceil
\frac{1}{c}
\left(\frac{\sigma}{\alpha}\right)^4
\log\left(\frac{CT}{\delta}\right)
\right\rceil
=
O\left(
\left(\frac{\sigma}{\alpha}\right)^4
\log\left(\frac{\mathrm e T}{\delta}\right)
\right),
\end{equation*}
where the last relation uses $0<\alpha\leq\sigma$ and the fact that
$C$ and $c$ are numerical constants.

We now turn to the projection error $\norm{q-\Pi_Mq}_{\elltwo}$. Write $q=\Phi(\mu)$, let
$a=a_\mu$, and, for $R>0$, define the the bounded, clipped quantile
\begin{equation*}
q_R(u)
\defeq
a+\max\{-R,\min\{q(u)-a,R\}\}.
\end{equation*}
The function $q_R$ is nondecreasing, agrees with $q$ whenever
$q(u)\in[a-R,a+R]$, and has range diameter at most $2R$. Applying
the bounded-range calculation leading to
\eqref{app-eq:bounded-range-calculation} directly to $q_R$, and
using that $\mathrm{Id}-\Pi_M$ is an
orthogonal projection and hence a contraction on $\elltwo$, yields
\begin{align}
\norm{\Pi_Mq-q}_{\elltwo}
&\leq
\norm{(\mathrm{Id}-\Pi_M)q_R}_{\elltwo}
+
\norm{(\mathrm{Id}-\Pi_M)(q-q_R)}_{\elltwo}
\leq
\frac{R}{\sqrt M}
+
\norm{q-q_R}_{\elltwo}.
\label{eq:subgaussian-threshold-basic-clipping-bound}
\end{align}
Clipping $q$ changes its value only when
$|q(u)-a|>R$, with $\abs{q(u) - q_R(u)} = \max \{|q(u)-a|-R, 0\}$. To leverage the tail bound in~\eqref{eq:subgaussian-threshold-assumption}, we first express the $\max$ function as $\max \{|q(u)-a|-R, 0\}^2 = \int_{R}^{\infty} 2(t-R)1_{\abs{q(u)-a} > t} dt$ and apply Tonelli's theorem. This gives
\begin{align}
\norm{q-q_R}_{\elltwo}^2
&=
\int_{\mathbb R}\int_R^\infty
  2(t-R)\,\mathbf 1_{\{|x-a|>t\}}\,dt\,d\mu(x)\nn\\
&=
2\int_R^\infty
(t-R)\mu(|x-a|>t)
\,\mathrm dt \nn\\
&\leq
4\int_R^\infty
(t-R)
\exp\left(-\frac{t^2}{2\sigma^2}\right)
\,\mathrm dt
\nn\\
&\leq
4\int_R^\infty
t\exp\left(-\frac{t^2}{2\sigma^2}\right)
\,\mathrm dt
\nn\\
&=
4\sigma^2
\exp\left(-\frac{R^2}{2\sigma^2}\right).
\label{eq:subgaussian-threshold-tail-identity}
\end{align}
Substituting~\eqref{eq:subgaussian-threshold-tail-identity} into
\eqref{eq:subgaussian-threshold-basic-clipping-bound}, and choosing $R=2\sigma\sqrt{\log(\mathrm e M)}$ gives
\begin{equation*}
\norm{\Pi_M\Phi(\mu)-\Phi(\mu)}_{\elltwo}
\leq
\frac{R}{\sqrt M}
+
2\sigma
\exp\left(-\frac{R^2}{4\sigma^2}\right) = 2\sigma
\sqrt{\frac{\log(\mathrm e M)}{M}}
+
\frac{2\sigma}{\mathrm e M} \leq
4\sigma
\sqrt{\frac{\log(\mathrm e M)}{M}}.
\end{equation*}
Taking the supremum over $\mu\in\cK$ proves the finite-$M$ bound
$\rho_M(\cK)
\leq
4\sigma
\sqrt{\frac{\log(\mathrm e M)}{M}}.$ Recall that we want $\rho_M(\cK) \leq \varepsilon/3$, so it is sufficient to choose $M$ such that $4\sigma
\sqrt{\frac{\log(\mathrm e M)}{M}} \leq \varepsilon/3 \, \iff \, \log(\mathrm e M)/M \leq \varepsilon^2/(144 \sigma^2)$. Notice that
\begin{align*}
\frac{\log(\mathrm e M)}{M}
&=
\frac{1}{M}\left(
1+\log\left(\frac{288\sigma^2}{\varepsilon^2}\right)
+\log\left(\frac{M\varepsilon^2}{288\sigma^2}\right)
\right) \leq
\frac{1}{M}\log\left(\frac{288\sigma^2}{\varepsilon^2}\right)
+\frac{\varepsilon^2}{288\sigma^2},
\end{align*}
where we used $\log x\leq x-1$ for $x>0$. Thus, it suffices to require $\frac{1}{M}\log\left(\frac{288\sigma^2}{\varepsilon^2}\right)
\leq\frac{\varepsilon^2}{288\sigma^2}$, which translates into 
\begin{equation*}
    M_2(\varepsilon) \defeq \max \left\{ 1, \, \left\lceil\frac{288\sigma^2}{\varepsilon^2} \log \left(\frac{288\sigma^2}{\varepsilon^2}\right) \right\rceil\right\}.
\end{equation*}

Hence 
$    M_0 \geq \max \left\{1, \; \left\lceil
\frac{1}{c}
\left(\frac{\sigma}{\alpha}\right)^4
\log\left(\frac{CT}{\delta}\right)
\right\rceil, \;  \left\lceil\frac{288\sigma^2}{\varepsilon^2} \log \left(\frac{288\sigma^2}{\varepsilon^2}\right) \right\rceil\right\}$.

\medskip 

\textbf{Point c) --- uniformly
$L$-Lipschitz quantiles.} Formally, unifrom Lipschitzness of quantiles means
\begin{equation}
\label{eq:lipschitz-threshold-assumption}
|\Phi(\mu)(u)-\Phi(\mu)(v)|
\leq
L|u-v|,
\end{equation}
for every $
u,v\in(0,1),
\mu\in\cK$. Fix $\mu\in\cK$, write $q=\Phi(\mu)$ and
$\widehat q_M=\Phi(\widehat\mu_M)$. Set $q(0)\coloneqq\lim_{u\downarrow 0}q(u)$ and
$q(1)\coloneqq\lim_{u\uparrow 1}q(u)$, which are finite by
boundedness and monotonicity. This extension remains $L$-Lipschitz, and
$\mu([q(0),q(1)])=1$. Hence every observation in
$\widehat\mu_M$ lies in $[q(0),q(1)]$ almost surely. To estimate $M_1$, we need to transfer the CDF bound in~\eqref{eq:quantitative-threshold-dkw} to a bound on $q$, $\widehat q_M$. 

Let $F=F_\mu$, $\widehat F=F_{\widehat\mu_M}$, and
$\kappa=\kappa_M(\mu)$. By definition of $\kappa_M(\mu)$ we have
\begin{equation}
F(x)-\kappa\leq \widehat F(x)\leq F(x)+\kappa.
\label{app-eq:sdksfksjlsdlsdlad}
\end{equation}
 Further, fix a probability level $u\in(0,1)$ and define
\begin{equation}
\label{app-eq:def-of-uplus-uminus}
u_-
\defeq
\max \{ (u-\kappa), \, 0\} \in [0,1],
\quad
u_+
\defeq
\min\{(u+\kappa), \, 1\} \in [0,1].
\end{equation}
We use that for any $v\in(0,1)$, the quantile fucntion definition and
the right-continuity of $F$ ensure
\begin{equation}
\label{eq:lipschitz-threshold-generalized-inverse-properties}
F(x)\geq v\iff x\geq q(v).
\end{equation}
Using~\eqref{eq:lipschitz-threshold-generalized-inverse-properties}, since  \(\widehat q_M(u)\in[q(0),q(1)]\) almost surely, we have via~\eqref{app-eq:sdksfksjlsdlsdlad} that
\begin{align*}
F(\widehat q_M(u)) \geq\max\{\widehat F(\widehat q_M(u))-\kappa,0\} \geq\max\{u-\kappa,0\}=u_-,
\end{align*}
which implies that $\widehat q_M(u)\geq q(u_-)$. Similarly, for every $x < \widehat q_M(u)$, we have via~\eqref{app-eq:sdksfksjlsdlsdlad} that
\begin{align*}
	F(x)\leq\widehat F(x)+\kappa<u+\kappa.
\end{align*}
Since \(x<\widehat q_M(u)\leq q(1)\), we also have \(F(x)<1\), and therefore,
\[
F(x)<\min\{u+\kappa,1\}=u_+,
\]
which implies that \(\widehat q_M(u)\leq q(u_+)\). Thus, almost surely, for every $u\in(0,1)$,
\begin{equation}
\label{eq:lipschitz-threshold-empirical-quantile-sandwich}
q\left(u_-\right)
\leq
\widehat q_M(u)
\leq
q\left(u_+\right).
\end{equation}
Subtracting $q(u)$ from~\eqref{eq:lipschitz-threshold-empirical-quantile-sandwich} and using the Lipschitz property, we have that
\begin{equation}
	\label{eq:lipschitz-threshold-empirical-quantile-sandwich2}
	-L \abs{u_- - u} \leq q\left(u_-\right) -q(u)
	\leq
	\widehat q_M(u) -q(u)
	\leq
	q\left(u_+\right) -q(u) \leq L \abs{u_+ - u}.
\end{equation}
From the definitions of $u_+, u_-$~\eqref{app-eq:def-of-uplus-uminus}, we have $
|u_--u|=\min\{\kappa,u\}\leq\kappa,
|u_+-u|=\min\{\kappa,1-u\}\leq\kappa,$ which together with~\eqref{eq:lipschitz-threshold-empirical-quantile-sandwich2} ensure that
\begin{equation*}
\label{eq:lipschitz-threshold-w2-kolmogorov}
	W_2(\widehat\mu_M,\mu) =\left(\int_0^1|\widehat q_M(u)-q(u)|^2\,\mathrm du\right)^{1/2}\leq\left(\int_0^1L^2\kappa^2\,\mathrm du\right)^{1/2} =L\kappa.
\end{equation*}
Consequently,
\(
\{\wasstwo(\widehat\mu_M,\mu)>\alpha\}
\subseteq
\{\kappa>\alpha/L\}.
\)
Combining the latter with
\eqref{eq:quantitative-threshold-dkw}, then using
\eqref{eq:quantitative-threshold-union-bound}, gives
\begin{equation*}
\label{eq:lipschitz-threshold-empirical-bound}
\sup_{\bmu\in\cK^T}
\mathbb P_{\bmu}\left(
\mathcal A_{M,\alpha}(\bmu)^C
\right)
\leq
2T\exp\left(
-\frac{2M\alpha^2}{L^2}
\right).
\end{equation*}
It follows that one may take $$M_1(\alpha,\delta)
\defeq
\left\lceil
\frac{L^2}{2\alpha^2}
\log\left(\frac{2T}{\delta}\right)
\right\rceil.$$

We now turn to the projection error $\norm{q-\Pi_Mq}_{\elltwo}$. On each cell $I_{i,M}$,
whose length is $1/M$, the cellwise variance identity gives
\begin{align*}
\int_{I_{i,M}}
|q(u)-(\Pi_Mq)(u)|^2
\,\mathrm du =
\frac{M}{2}
\int_{I_{i,M}}
\int_{I_{i,M}}
|q(u)-q(v)|^2
\,\mathrm du\,\mathrm dv
 \leq
\frac{L^2M}{2}
\int_{I_{i,M}}
\int_{I_{i,M}}
|u-v|^2
\,\mathrm du\,\mathrm dv
=
\frac{L^2}{12M^3},
\end{align*}
where $\int_{I_{i,M}}
\int_{I_{i,M}}
|u-v|^2
\,\mathrm du\,\mathrm dv
=
\frac{1}{6M^4}$.
Summing over $i\in[M]$ further gives
$\norm{q-\Pi_Mq}_{\elltwo}^2
\leq
\frac{L^2}{12M^2}$.
Taking the square root and then the supremum over $\mu\in\cK$
yields $\rho_M(\cK)
\leq
\frac{L}{\sqrt{12}\,M}$. 
Therefore, it is enough to take
\begin{equation}
\label{eq:lipschitz-threshold-M2-choice}
M_2(\varepsilon)
\defeq
\left\lceil
\frac{\sqrt3\,L}{2\varepsilon}
\right\rceil.
\end{equation}
Therefore we have that $M_0 \defeq  \max \left\{1, \, \left\lceil
	\frac{L^2}{2\alpha^2}
	\log\left(\frac{2T}{\delta}\right)
	\right\rceil, \, \left\lceil
	\frac{\sqrt3\,L}{2\varepsilon}
	\right\rceil \right\}.$ \qedhere
\end{proof}

\bigskip

%% file: 7_4_appendix_elliptical_distributions.tex
\section{Omitted results in Section~\ref{sec:measures-over-Rd}}
\label{app-sec:proofs-for-elliptical-distrib}

\begin{table}[t]
    \centering
    \caption{Characteristic functions for representative elliptical distributions.
    We use the convention
    $\varphi_\mu(t)
    = \exp(i m^\top t)\,\psi(t^\top \Sigma t)$,
    with $q \coloneqq t^\top \Sigma t$. Here, $\Gamma$ denotes the Gamma function,
$J_\nu$ the Bessel function of the first kind of order $\nu$,
and $K_\nu$ the modified Bessel function of the second kind of order $\nu$.}
    \label{tab:elliptical-generators}
    \resizebox{\textwidth}{!}{
    \begin{tabular}{llll}
        \toprule
        Distribution
        & Generator $\psi(q)$
        & Characteristic function $\varphi_\mu(t)$
        & In $\mathcal P_2(\mathbb R^d)$? \\
        \midrule

        Gaussian
        &
        $\displaystyle e^{-q/2}$
        &
        $\displaystyle
        \exp\!\left(
            i m^\top t - \frac12 t^\top \Sigma t
        \right)$
        &
        Yes
        \\[1.2em]

        Student $t_\nu$
        &
        $\displaystyle
        \frac{2^{1-\nu/2}}{\Gamma(\nu/2)}
        (\sqrt{\nu q})^{\nu/2}
        K_{\nu/2}(\sqrt{\nu q})$
        &
        $\displaystyle
        e^{i m^\top t}
        \frac{2^{1-\nu/2}}{\Gamma(\nu/2)}
        \bigl(\sqrt{\nu\,t^\top\Sigma t}\bigr)^{\nu/2}
        K_{\nu/2}\!\left(\sqrt{\nu\,t^\top\Sigma t}\right)$
        &
        iff $\nu>2$
        \\[1.2em]

        Cauchy
        &
        $\displaystyle e^{-\sqrt{q}}$
        &
        $\displaystyle
        \exp\!\left(
            i m^\top t - \sqrt{t^\top\Sigma t}
        \right)$
        &
        No
        \\[1.2em]

        Symmetric $\alpha$-stable
        &
        $\displaystyle e^{-q^{\alpha/2}},
        \quad 0<\alpha\leq 2$
        &
        $\displaystyle
        \exp\!\left(
            i m^\top t
            - (t^\top\Sigma t)^{\alpha/2}
        \right)$
        &
        Only $\alpha=2$
        \\[1.2em]

        Logistic
        &
        $\displaystyle
        \frac{\pi\sqrt{q}}
             {\sinh(\pi\sqrt{q})}$
        &
        $\displaystyle
        e^{i m^\top t}
        \frac{\pi\sqrt{t^\top\Sigma t}}
             {\sinh\!\left(
                 \pi\sqrt{t^\top\Sigma t}
             \right)}$
        &
        Yes
        \\[1.2em]

        Uniform on solid ellipsoid
        &
        $\displaystyle
        2^{d/2}
        \Gamma\!\left(\frac d2+1\right)
        \frac{J_{d/2}(\sqrt{q})}
             {q^{d/4}}$
        &
        $\displaystyle
        e^{i m^\top t}
        2^{d/2}
        \Gamma\!\left(\frac d2+1\right)
        \frac{
            J_{d/2}\!\left(
                \sqrt{t^\top\Sigma t}
            \right)}
        {(t^\top\Sigma t)^{d/4}}$
        &
        Yes
        \\
        \bottomrule
    \end{tabular}
    }
\end{table}

\subsection{Verification of Steps 1 and 2 from Section~\ref{subsec:desiderata-and-design-approach} in the construction of Section~\ref{sec:slicing}}
\label{app-subsec:verification-steps-section-31}

Let $\Phi:\cP_2(\R)\to\elltwo$ denote the one-dimensional quantile
representation. We choose $\cZ\defeq\elltwo^{L_d}$, equipped with
$\norm{h}_{\cZ}^2
\defeq
L_d^{-1}\sum_{\ell=1}^{L_d}\norm{h_\ell}_{\elltwo}^2$, and define
$\Phi_{V_d}(\mu)
\defeq
\left[
    \Phi(\mu^{s_1}),
    \ldots,
    \Phi(\mu^{s_{L_d}})
\right]^\top$.
Defining
$\slicedwass_{2,V_d}^2(\mu,\nu)
\defeq
L_d^{-1}\sum_{\ell=1}^{L_d}
\wasstwo^2(\mu^{s_\ell},\nu^{s_\ell})$,
the one-dimensional quantile isometry gives
\begin{equation}
\label{eq:finite-sliced-quantile-isometry}
\norm{\Phi_{V_d}(\mu)-\Phi_{V_d}(\nu)}_{\cZ}
=
\slicedwass_{2,V_d}(\mu,\nu)
\leq
\wasstwo(\mu,\nu).
\end{equation}
Thus, $\Phi_{V_d}$ is continuous. Injectivity of $\Phi_{V_d}|_{\cK_{\mathrm{ell}}}$ follows directly from injectivity of $\Phi$ in one dimension and Proposition~\ref{thm:finite-cramer-wold-elliptical}. Therefore,
$\Phi_{V_d}|_{\cK_{\mathrm{ell}}}$ is a homeomorphism onto
$\cQ_{\mathrm{ell}}\defeq\Phi_{V_d}(\cK_{\mathrm{ell}})$ and satisfies the requirements of Step~1 in
Section~\ref{subsec:desiderata-and-design-approach}. 

Next, we let $r_M\defeq ML_d\to\infty$ and define the collection of finite-dimensional subspaces as carthesian products of $\cS_M$ from Section~\ref{sec:measures-over-R}, namely $\cZ_{r_M}\defeq\cS_M^{L_d}\subseteq\cZ$. Then, the projection operator $ \Pi_M^{L_d}: \elltwo^{L_d} \to \cS_M^{L_d}$ is a component-wise application of $\Pi_M$ in \eqref{eq:projection-onto-step-functions} and satisfies condition~\eqref{eq:projection-consistency} via Proposition~\ref{prop:cell-average-projections-converge}. Likewise, $C_M^{L_d}: \cS_M^{L_d} \to \R^{ML_d}$ is a component-wise application of $C_M$ from Section~\ref{sec:measures-over-R} further normalized by $\sqrt{L_d}$. The population embedding is then $\overline E_M
\defeq
C_M^{L_d}
\circ
\Pi_M^{L_d}
\circ
\Phi_{V_d}$.

\bigskip

\begin{restatable}[Symmetric-matrix uniqueness set; Definition~2 of \citet{fraiman2023cramer}]{def-rest}{DefSymmetricMatrixUniquenessSet}
\label{def:symmetric-matrix-uniqueness-set}
A set
$\cV\subseteq\R^d$
is called a \emph{symmetric-matrix uniqueness set}, or
\emph{sm-uniqueness set}, if for every real symmetric matrix $\AA\in\R^{d\times d}$, 
\begin{equation*}
\vv^\top\AA\vv=0, \; \forall \vv\in\cV \;\;\implies \;\; \AA=\0_{d\times d}.
\end{equation*}
\end{restatable}

\begin{restatable}[Minimal symmetric-matrix uniqueness set; Corollary~4 of \citet{fraiman2023cramer}]{cor-rest}{CorCanonicalSMUniquenessSet}
\label{cor:canonical-sm-uniqueness-set}
Let
$\cV_d
\defeq
\left\{
\ee_i:i\in[d]
\right\}
\cup
\left\{
\ee_j+\ee_k:
1\leq j<k\leq d
\right\}$.
Then $\cV_d$ is an symmetric-matrix uniqueness set in $\R^d$ with cardinality
\begin{equation*}
\abs{\cV_d}
=
d+\binom{d}{2}
=
\frac{d(d+1)}{2}.
\end{equation*}
\end{restatable}

\subsection{Empirical--population token bound (Proposition~\ref{prop:elliptical-empirical-embedding-properties})}
\label{app-subsec:elliptical-empirical-population-token-bound}

The following useful properties of the embedding map immediately emerge (proof in Appendix~\ref{app-subsec:elliptical-empirical-population-token-bound}).
\begin{restatable}{prop-rest}{PropEllipticalEmpiricalEmbeddingProperties}
\label{prop:elliptical-empirical-embedding-properties}
The empirical quantile embedding $E_M$ satisfies
\begin{enumerate}
    \item For any $\widehat\mu_M,\widehat\nu_M\in\cE_M(\R^d)$,
\begin{equation}
\norm{
E_M(\widehat\mu_M)-E_M(\widehat\nu_M)
}_2^2
=
\slicedwass_{2,\mathcal V_d}^2
\left(
\widehat\mu_M,\widehat\nu_M
\right).
\end{equation}

\item For every
$\mu\in\cK_{\mathrm{ell}}$
and every
$\widehat\mu_M\in\cE_M(\R^d)$,
\begin{equation}
\label{eq:app-blabla}
\norm{
E_M(\widehat\mu_M)
-
\overline E_M(\mu)
}_2
\leq
\slicedwass_{2,\mathcal V_d}
\left(
\widehat\mu_M,\mu
\right)
\leq
\wasstwo\left(
\widehat\mu_M,\mu
\right).
\end{equation}
\end{enumerate}
\end{restatable}

\begin{proof}
\textbf{Point a)} follows by applying the one-dimensional quantile identity
componentwise across the slicing directions and then using the isometry of
$C_M^{L_d}$. Indeed, for
$\widehat\mu_M,\widehat\nu_M\in\cE_M(\R^d)$,
\begin{align}
\norm{
E_M(\widehat\mu_M)-E_M(\widehat\nu_M)
}_2^2
&=
\norm{
\Phi_{\mathcal V_d}(\widehat\mu_M)
-
\Phi_{\mathcal V_d}(\widehat\nu_M)
}_{\elltwo^{L_d}}^2
\nn\\
&=
\frac1{L_d}
\sum_{\ell=1}^{L_d}
\norm{
\Phi(\widehat\mu_M^{\ss_\ell})
-
\Phi(\widehat\nu_M^{\ss_\ell})
}_{\elltwo}^2
\nn\\
&=
\frac1{L_d}
\sum_{\ell=1}^{L_d}
\wasstwo^2\!\left(
\widehat\mu_M^{\ss_\ell},
\widehat\nu_M^{\ss_\ell}
\right)
\nn\\
&=
\slicedwass_{2,\mathcal V_d}^2
\left(
\widehat\mu_M,\widehat\nu_M
\right),
\end{align}
where the first equality uses $C_M$'s isometry from
Proposition~\ref{prop:coordinate-map-isometry}, the second follows from
the definition of the norm on $\elltwo^{L_d}$, and the third uses the one-dimensional quantile formula in
Proposition~\ref{prop:one-dimensional-quantile-formula}.
\medskip 

\textbf{For point b)}, let
$\widehat\mu_M
=
\frac1M
\sum_{i=1}^M
\delta_{\xx_i}
\in
\cE_M(\R^d)$.
For every $\ell\in[L_d]$, the projected empirical measure
$\widehat\mu_M^{\ss_\ell}$ is an equally weighted empirical measure
on $\R$ with $M$ atoms. Hence its quantile function is constant on
each interval $I_{i,M}$ and therefore belongs to $\cS_M$. Consequently,
\begin{equation}
\label{eq:empirical-sliced-quantile-fixed-by-projection}
\Pi_M^{L_d}
\Phi_{\mathcal V_d}(\widehat\mu_M)
=
\Phi_{\mathcal V_d}(\widehat\mu_M).
\end{equation}

Using the definitions of $E_M$ and $\overline E_M$,
\eqref{eq:empirical-sliced-quantile-fixed-by-projection},
and the linearity of $\Pi_M^{L_d}$,
\begin{align}
E_M(\widehat\mu_M)
-
\overline E_M(\mu)
&=
C_M^{L_d}
\Phi_{\mathcal V_d}(\widehat\mu_M)
-
C_M^{L_d}
\Pi_M^{L_d}
\Phi_{\mathcal V_d}(\mu)
\nn\\
&=
C_M^{L_d}
\Pi_M^{L_d}
\left(
\Phi_{\mathcal V_d}(\widehat\mu_M)
-
\Phi_{\mathcal V_d}(\mu)
\right).
\label{eq:empirical-population-token-difference-projected}
\end{align}
Since $C_M^{L_d}$ is an isometry and $\Pi_M^{L_d}$ is contractive,
\begin{align}
\norm{
E_M(\widehat\mu_M)
-
\overline E_M(\mu)
}_2
&=
\norm{
\Pi_M^{L_d}
\left(
\Phi_{\mathcal V_d}(\widehat\mu_M)
-
\Phi_{\mathcal V_d}(\mu)
\right)
}_{\elltwo^{L_d}}
\nn\\
&\leq
\norm{
\Phi_{\mathcal V_d}(\widehat\mu_M)
-
\Phi_{\mathcal V_d}(\mu)
}_{\elltwo^{L_d}}
\nn\\
&=
\slicedwass_{2,\mathcal V_d}
(\widehat\mu_M,\mu),
\label{eq:empirical-population-token-bound-first-inequality}
\end{align}
where the last equality follows from the elliptical finite sliced quantile isometry.
Finally, each slicing projection map
$P_{\ss_\ell}$ is $1$-Lipschitz, since
\begin{align}
\label{eq:slicing-proj-one-lipschitz}
\abs{P_{\ss_\ell}(\xx)-P_{\ss_\ell}(\yy)} =
\abs{\langle \ss_\ell,\xx-\yy\rangle}
\leq
\norm{\ss_\ell}_2\norm{\xx-\yy}_2 =
\norm{\xx-\yy}_2.
\end{align}
Therefore, we have
\begin{align}
\wasstwo^2\!\left(
\widehat\mu_M^{\ss_\ell},
\mu^{\ss_\ell}
\right)
&=
\inf_{\gamma\in
\Pi(\widehat\mu_M^{\ss_\ell},\mu^{\ss_\ell})}
\int_{\R\times\R}
\abs{x-y}^2\,d\gamma(x,y)
\nn\\
&\leq
\inf_{\pi\in\Pi(\widehat\mu_M,\mu)}
\int_{\R^d\times\R^d}
\abs{
P_{\ss_\ell}(\xx)-P_{\ss_\ell}(\yy)
}^2
\,d\pi(\xx,\yy)
\nn\\
&\leq
\inf_{\pi\in\Pi(\widehat\mu_M,\mu)}
\int_{\R^d\times\R^d}
\norm{\xx-\yy}_2^2
\,d\pi(\xx,\yy)
\nn\\
&=
\wasstwo^2(\widehat\mu_M,\mu).
\end{align}
Averaging over the directions gives
\begin{align*}
\slicedwass_{2,\mathcal V_d}^2
(\widehat\mu_M,\mu)
&=
\frac1{L_d}
\sum_{\ell=1}^{L_d}
\wasstwo^2\!\left(
\widehat\mu_M^{\ss_\ell},
\mu^{\ss_\ell}
\right)
\leq
\wasstwo^2(\widehat\mu_M,\mu).
\end{align*}
Taking square roots proves the second inequality in
\eqref{eq:app-blabla}.
\end{proof}

\subsection{Construction of the surrogate in (Section~\ref{sec:measures-over-Rd})}
\label{app-subsec:surrogate-construction-procedure-rd}
We reuse the surrogate construction of Section~\ref{sec:measures-over-R}. We first have to define the appropriate product metric, and equip $\left(\elltwo^{L_d}\right)^T$ with
\begin{equation}
\label{eq:elliptical-product-representation-metric}
\dist_{T,\mathcal V_d}(\pp,\qq)
\defeq
\max_{t\in[T]}
\norm{\pp_t-\qq_t}_{\elltwo^{L_d}}.
\end{equation}
We apply the $\alpha$-net-based construction in~\eqref{eq:alpha-neighborhood-enlargement}--\eqref{eq:surrogate-partition-weights} to the compact $\cQ_{\mathrm{ell}}^T$, relative to~\eqref{eq:elliptical-product-representation-metric}. 
Denote the resulting map by
$\widetilde\varphi_{\mathrm{ell},\alpha}:
(\cQ_{\mathrm{ell}}^T)_\alpha
\longrightarrow
\left(\elltwo^{L_d}\right)^T$, and note that the validity statements of 
Proposition~\ref{prop:validity-of-surrogate-construction} apply. We further obtain an impoverished analog of Proposition~\eqref{prop:properties-of-surrogate-construction} (proof in Appendix~\ref{app-subsec:elliptical-surrogate-approximation}).

\begin{restatable}[Surrogate approximation on $\cK_{\mathrm{ell}}$]
{prop-rest}{PropEllipticalSurrogateApproximation}
\label{prop:elliptical-surrogate-approximation}
Let
$\qq\in\cQ_{\mathrm{ell}}^T$
and
$\hh\in(\cQ_{\mathrm{ell}}^T)_\alpha$
satisfy
$\dist_{T,\mathcal V_d}(\hh,\qq)\leq\alpha$.
Then,
\begin{equation*}
\dist_{T,\mathcal V_d}
\left(
\widetilde\varphi_{\mathrm{ell},\alpha}(\hh),
\widetilde\varphi_{\mathrm{ell}}(\qq)
\right)
\leq
\omega_{\widetilde\varphi_{\mathrm{ell}}}(4\alpha).
\end{equation*}
\end{restatable}

Define the compact finite-dimensional domain
$\mathcal D_{M,\alpha}^{\mathrm{ell}}
\coloneqq
(C_M^{L_d})^T
\left(
(\cS_M^{L_d})^T
\cap
(\cQ_{\mathrm{ell}}^T)_\alpha
\right)
\subseteq
(\R^{ML_d})^T$
and the finite-dimensional, continuous surrogate $G_{M,\alpha}^{\mathrm{ell}}: \mathcal D_{M,\alpha}^{\mathrm{ell}}
\to
(\R^{ML_d})^T$ given by
\begin{equation}
\label{eq:elliptical-finite-surrogate}
G_{M,\alpha}^{\mathrm{ell}}
\defeq
(C_M^{L_d})^T
\circ
(\Pi_M^{L_d})^T
\circ
\widetilde\varphi_{\mathrm{ell},\alpha}
\circ
((C_M^{L_d})^{-1})^T.
\end{equation}

For
$\bmu=(\mu_1,\ldots,\mu_T)\in\cK_{\mathrm{ell}}^T$, let
$\widehat\bmu_M=(\widehat\mu_{1,M},\ldots,\widehat\mu_{T,M})$ be the empirical
sequence and consider the same event $\mathcal A_{M,\alpha}(\bmu)$ as in~\eqref{eq:good-empirical-wasserstein-event}.
On this event,
\[
\dist_{T,\mathcal V_d}
\left(
\Phi_{\mathcal V_d}^T(\widehat\bmu_M),
\Phi_{\mathcal V_d}^T(\bmu)
\right)
=
\max_{t\in[T]}
\slicedwass_{2,\mathcal V_d}(
\widehat\mu_{t,M},\mu_t)
\leq\alpha,
\]
and hence
$E_M^T(\widehat\bmu_M)
\in
\mathcal D_{M,\alpha}^{\mathrm{ell}}$.
For fixed $M$ and $\alpha$, the map
$G_{M,\alpha}^{\mathrm{ell}}$ is continuous on the compact
finite-dimensional domain
$\mathcal D_{M,\alpha}^{\mathrm{ell}}$. Applying the same finite-dimensional
transformer universality result used in Section~\ref{sec:measures-over-R}, for
every $\eta>0$ there exists $\theta$ such that
\begin{equation}
\label{eq:elliptical-transformer-uniform-approximation}
\sup_{\zz\in\mathcal D_{M,\alpha}^{\mathrm{ell}}}
\max_{s\in[T]}
\norm{
\transf(\zz)_s
-
G_{M,\alpha}^{\mathrm{ell}}(\zz)_s
}_2
\leq\eta.
\end{equation}

\subsection{Surrogate approximation on the compact elliptical class (Proposition~\ref{prop:elliptical-surrogate-approximation})}
\label{app-subsec:elliptical-surrogate-approximation}

\PropEllipticalSurrogateApproximation*

\begin{proof}
The surrogate
$\widetilde\varphi_{\mathrm{ell},\alpha}$
is obtained from the same $\alpha$-net construction as
$\widetilde\varphi_{\alpha}$ in
Proposition~\ref{prop:properties-of-surrogate-construction}, with
$\cQ^T$ replaced by $\cQ_{\mathrm{ell}}^T$ and $\dist_T$ replaced by
$\dist_{T,\mathcal V_d}$. Since $\cQ_{\mathrm{ell}}^T$ is compact, the
same construction applies.

Hence, if
$\qq\in\cQ_{\mathrm{ell}}^T$ and
$\hh\in(\cQ_{\mathrm{ell}}^T)_\alpha$ satisfy
$\dist_{T,\mathcal V_d}(\hh,\qq)\leq\alpha$, Point~(a) of
Proposition~\ref{prop:properties-of-surrogate-construction} gives
\[
\dist_{T,\mathcal V_d}
\left(
\widetilde\varphi_{\mathrm{ell},\alpha}(\hh),
\widetilde\varphi_{\mathrm{ell}}(\qq)
\right)
\leq
\omega_{\widetilde\varphi_{\mathrm{ell}}}(4\alpha). \qedhere
\]
\end{proof}

\begin{restatable}[Uniform continuity of the finite sliced inverse map]
{prop-rest}{PropEllipticalFiniteSlicedUniformContinuity}
\label{prop:elliptical-finite-sliced-uniform-continuity}
Let $\cK_{\mathrm{ell}}\subseteq\cP_2(\R^d)$ be a compact on elliptical measures.
Then the identity map
\[
\id:
(\cK_{\mathrm{ell}},\slicedwass_{2,\mathcal V_d})
\longrightarrow
(\cK_{\mathrm{ell}},\wasstwo)
\]
is uniformly continuous.
\end{restatable}

\begin{proof}
It holds that, for every $\mu,\nu\in\cK_{\mathrm{ell}}$,
\begin{align}
\label{eq:elliptical-finite-sliced-quantile-isometry}
    \norm{
\Phi_{\mathcal V_d}(\mu)
-
\Phi_{\mathcal V_d}(\nu)
}_{\elltwo^{L_d}}
=
\slicedwass_{2,\mathcal V_d}(\mu,\nu).
\end{align}
Moreover, as established in Step~1,
$\Phi_{\mathcal V_d}:
\cK_{\mathrm{ell}}
\longrightarrow
\cQ_{\mathrm{ell}}$
is a homeomorphism onto its image. In particular,
$\Phi_{\mathcal V_d}^{-1}:\cQ_{\mathrm{ell}}\to\cK_{\mathrm{ell}}$
is continuous when $\cQ_{\mathrm{ell}}$ is equipped with the
$\elltwo^{L_d}$ norm and $\cK_{\mathrm{ell}}$ with $\wasstwo$.

Now let $\{\mu_n\}_{n\geq1}\subseteq\cK_{\mathrm{ell}}$ and
$\mu\in\cK_{\mathrm{ell}}$ satisfy
$\slicedwass_{2,\mathcal V_d}(\mu_n,\mu)
\longrightarrow0$.
By
\eqref{eq:elliptical-finite-sliced-quantile-isometry},
\[
\norm{
\Phi_{\mathcal V_d}(\mu_n)
-
\Phi_{\mathcal V_d}(\mu)
}_{\elltwo^{L_d}}
\longrightarrow0.
\]
Continuity of $\Phi_{\mathcal V_d}^{-1}$ therefore gives
\[
\wasstwo(\mu_n,\mu)
=
\wasstwo\!\left(
\Phi_{\mathcal V_d}^{-1}
\bigl(\Phi_{\mathcal V_d}(\mu_n)\bigr),
\Phi_{\mathcal V_d}^{-1}
\bigl(\Phi_{\mathcal V_d}(\mu)\bigr)
\right)
\longrightarrow0.
\]
Hence
$\id:
(\cK_{\mathrm{ell}},\slicedwass_{2,\mathcal V_d})
\longrightarrow
(\cK_{\mathrm{ell}},\wasstwo)$
is continuous.

Finally, since $\cK_{\mathrm{ell}}$ is compact in $\wasstwo$ and
$\slicedwass_{2,\mathcal V_d}\leq \wasstwo$ by
\eqref{eq:elliptical-finite-sliced-quantile-isometry},
the identity map
\[
\id:
(\cK_{\mathrm{ell}},\wasstwo)
\longrightarrow
(\cK_{\mathrm{ell}},\slicedwass_{2,\mathcal V_d})
\]
is continuous. Uniform continuity now follows from
Proposition~\ref{prop:uniform-continuity-compact-domain}
applied to $\id$.
\end{proof}

\subsection{Uniform empirical quantile-token universality in probability on compact classes in $\R^d$ (Theorem~\ref{thm:transf-universality-Rd})}

\label{app-subsec:transf-universality-Rd}

\ThmGaussianUniversalityRd*

\begin{proof}
The proof follows the same conceptual argument as that of
Theorem~\ref{thm:transf-universality-gaussian-measures}.
Fix $\varepsilon,\delta>0$. The route to proving the result is to find
$\alpha>0$ and $M_0\in\mathbb N$ such that, for every $M\geq M_0$, one
can choose transformer parameters $\theta$ for which
\begin{equation}
\label{eq:elliptical-final-proof-event-inclusion}
\left\{
\max_{s\in[T]}
\wasstwo\left(
\transfm(\widehat\bmu_M)_s,
\varphi(\bmu)_s
\right)
>
\varepsilon
\right\}
\subseteq
\mathcal A_{M,\alpha}(\bmu)^c
\end{equation}
for every $\bmu\in\cK_{\mathrm{ell}}^T$.

Indeed, once~\eqref{eq:elliptical-final-proof-event-inclusion} is
established, we have that
\begin{align}
&
\sup_{\bmu\in\cK_{\mathrm{ell}}^T}
\mathbb P_{\bmu}
\left(
\max_{s\in[T]}
\wasstwo\left(
\transfm(\widehat\bmu_M)_s,
\varphi(\bmu)_s
\right)
>
\varepsilon
\right)
\leq
\sup_{\bmu\in\cK_{\mathrm{ell}}^T}
\mathbb P_{\bmu}
\left(
\mathcal A_{M,\alpha}(\bmu)^c
\right),
\label{eq:elliptical-final-proof-probability-reduction}
\end{align}
and the right-hand side converges to zero as $M\to\infty$ via
Proposition~\ref{prop:uniform-empirical-wasserstein-consistency-hallin}.

We will now prove
\eqref{eq:elliptical-final-proof-event-inclusion}.
Fix some $\alpha>0$, $\eta>0$, and $M\in\mathbb N$, and choose
$\theta$ so that
\eqref{eq:elliptical-transformer-uniform-approximation} holds.
Fix also an arbitrary
$\bmu\in\cK_{\mathrm{ell}}^T$ and let
$\bnu\defeq\varphi(\bmu)$.

We first control the discrepancy between the transformer output token
and the population token of $\bnu$ on the event
$\mathcal A_{M,\alpha}(\bmu)$.
Recall that
\begin{align*}
\alpha
&\geq
\max_{t\in[T]}
\wasstwo(\widehat\mu_{t,M},\mu_t)
\geq
\max_{t\in[T]}
\slicedwass_{2,\mathcal V_d}
\left(
\widehat\mu_{t,M},\mu_t
\right)
=
\dist_{T,\mathcal V_d}
\left(
\Phi_{\mathcal V_d}^T(\widehat\bmu_M),
\Phi_{\mathcal V_d}^T(\bmu)
\right),
\end{align*}
where the first inequality follows from the definition of
$\mathcal A_{M,\alpha}(\bmu)$, the second from
Proposition~\ref{prop:elliptical-empirical-embedding-properties}~(b),
and the equality from the definition of
$\slicedwass_{2,\mathcal V_d}$ and
$\dist_{T,\mathcal V_d}$ in
\eqref{eq:elliptical-product-representation-metric}, together with
the one-dimensional quantile identity.
This implies that
$E_M^T(\widehat\bmu_M)\in\mathcal D_{M,\alpha}^{\mathrm{ell}}$,
and hence the input of $\transf$ is well defined.

Let
$\zz_M\defeq E_M^T(\widehat\bmu_M)$.
For every $s\in[T]$, the triangle inequality gives
\begin{align}
&
\norm{
\transf(\zz_M)_s
-
\overline E_M(\bnu_s)
}_2
\leq
\norm{
\transf(\zz_M)_s
-
G_{M,\alpha}^{\mathrm{ell}}(\zz_M)_s
}_2
+
\norm{
G_{M,\alpha}^{\mathrm{ell}}(\zz_M)_s
-
\overline E_M(\bnu_s)
}_2 .
\label{eq:elliptical-final-proof-token-error-decomposition}
\end{align}
The first term is bounded by
\eqref{eq:elliptical-transformer-uniform-approximation}.
For the second term, using the definitions of
$G_{M,\alpha}^{\mathrm{ell}}$ and $\overline E_M$, we obtain
\begin{align}
\norm{
G_{M,\alpha}^{\mathrm{ell}}(\zz_M)_s
-
\overline E_M(\bnu_s)
}_2
\nn\\
&\hspace{-30mm}=
\norm{
C_M^{L_d}
\left(
\left(
(\Pi_M^{L_d})^T
\circ
\widetilde\varphi_{\mathrm{ell},\alpha}
\circ
((C_M^{L_d})^{-1})^T
\right)(\zz_M)_s
\right)
-
(C_M^{L_d}\circ\Pi_M^{L_d}\circ\Phi_{\mathcal V_d})(\bnu_s)
}_2
\nn\\
&\hspace{-30mm}=
\norm{
\Pi_M^{L_d}
\left(
\left(
\widetilde\varphi_{\mathrm{ell},\alpha}
\circ
((C_M^{L_d})^{-1})^T
\right)(\zz_M)_s
-
\Phi_{\mathcal V_d}(\bnu_s)
\right)
}_{\elltwo^{L_d}}
\nn\\
&\hspace{-30mm}\leq
\norm{
\left(
\widetilde\varphi_{\mathrm{ell},\alpha}
\circ
((C_M^{L_d})^{-1})^T
\right)(\zz_M)_s
-
\Phi_{\mathcal V_d}(\bnu_s)
}_{\elltwo^{L_d}},
\label{eq:elliptical-final-proof-surrogate-term}
\end{align}
where the second equality follows from the isometry of
$C_M^{L_d}$ and the linearity of $\Pi_M^{L_d}$, while the final
inequality follows from the contractiveness of $\Pi_M^{L_d}$.

Now recall that
$\zz_M
=
E_M^T(\widehat\bmu_M)
=
\bigl((C_M^{L_d})^T\circ
\Phi_{\mathcal V_d}^T\bigr)(\widehat\bmu_M)$,
and that
$\Phi_{\mathcal V_d}(\bnu_s)
=
\widetilde\varphi_{\mathrm{ell}}
\left(
\Phi_{\mathcal V_d}^T(\bmu)
\right)_s$.
Therefore,
\eqref{eq:elliptical-final-proof-surrogate-term} continues as
\begin{align}
\norm{
G_{M,\alpha}^{\mathrm{ell}}(\zz_M)_s
-
\overline E_M(\bnu_s)
}_2
&\leq
\norm{
\widetilde\varphi_{\mathrm{ell},\alpha}
\left(
\Phi_{\mathcal V_d}^T(\widehat\bmu_M)
\right)_s
-
\widetilde\varphi_{\mathrm{ell}}
\left(
\Phi_{\mathcal V_d}^T(\bmu)
\right)_s
}_{\elltwo^{L_d}}
\nn\\
&\leq
\dist_{T,\mathcal V_d}
\left(
\widetilde\varphi_{\mathrm{ell},\alpha}
\left(
\Phi_{\mathcal V_d}^T(\widehat\bmu_M)
\right),
\widetilde\varphi_{\mathrm{ell}}
\left(
\Phi_{\mathcal V_d}^T(\bmu)
\right)
\right)
\nn\\
&\leq
\omega_{\widetilde\varphi_{\mathrm{ell}}}(4\alpha),
\label{eq:elliptical-final-proof-surrogate-term-1}
\end{align}
where the second inequality follows from the definition of
$\dist_{T,\mathcal V_d}$ and the final inequality follows from
Proposition~\ref{prop:elliptical-surrogate-approximation}.

Combining
\eqref{eq:elliptical-final-proof-token-error-decomposition},
\eqref{eq:elliptical-transformer-uniform-approximation}, and
\eqref{eq:elliptical-final-proof-surrogate-term-1}, we obtain
\begin{equation}
\label{eq:elliptical-final-proof-surrogate-term-2}
\norm{
(\transf\circ E_M^T)(\widehat\bmu_M)_s
-
\overline E_M(\bnu_s)
}_2
\leq
\eta
+
\omega_{\widetilde\varphi_{\mathrm{ell}}}(4\alpha)
\end{equation}
for every $s\in[T]$ on the event
$\mathcal A_{M,\alpha}(\bmu)$.

We now use the uniform stability of the decoder.
For $r>0$, define
\begin{equation}
\label{eq:elliptical-final-proof-decoder-envelope}
\Delta_M(r)
\defeq
\sup_{\substack{
\nu\in\cK_{\mathrm{ell}},\ \zz\in\R^{ML_d}\\
\norm{\zz-\overline E_M(\nu)}_2\leq r
}}
\wasstwo(D_M(\zz),\nu).
\end{equation}
By Proposition~\ref{prop:variable-decoder-stability},
$\lim_{r\downarrow0}
\limsup_{M\to\infty}
\Delta_M(r)
=
0$.
Hence, there exists $r_\varepsilon>0$ such that
$\limsup_{M\to\infty}
\Delta_M(r_\varepsilon)
<
\frac{\varepsilon}{2}$.
Further, by the definition of $\limsup$, there exists
$M_1\in\mathbb N$ such that, for every $M\geq M_1$,
\begin{equation}
\label{eq:elliptical-final-proof-decoder-control}
\Delta_M(r_\varepsilon)
<
\varepsilon.
\end{equation}

We now choose $\alpha$ and $\eta$ so that the transformer output
falls inside this decoder-stability neighborhood.
Since
$\lim_{r\downarrow0}
\omega_{\widetilde\varphi_{\mathrm{ell}}}(r)
=
0$,
we choose $\alpha>0$ such that
\begin{equation}
\label{eq:elliptical-final-proof-alpha-choice}
\omega_{\widetilde\varphi_{\mathrm{ell}}}(4\alpha)
<
\frac{r_\varepsilon}{2}.
\end{equation}
Next, we choose $\eta>0$ such that
\begin{equation}
\label{eq:elliptical-final-proof-eta-choice}
\eta
<
\frac{r_\varepsilon}{2}.
\end{equation}
For every $M$, choose the transformer parameters $\theta$ so that
\eqref{eq:elliptical-transformer-uniform-approximation} holds with
this fixed $\eta$.

Then, on $\mathcal A_{M,\alpha}(\bmu)$,
\eqref{eq:elliptical-final-proof-surrogate-term-2},
\eqref{eq:elliptical-final-proof-alpha-choice}, and
\eqref{eq:elliptical-final-proof-eta-choice} imply that, for every
$s\in[T]$,
\begin{align}
\norm{
(\transf\circ E_M^T)(\widehat\bmu_M)_s
-
\overline E_M(\bnu_s)
}_2
&\leq
\eta
+
\omega_{\widetilde\varphi_{\mathrm{ell}}}(4\alpha) <
r_\varepsilon.
\label{eq:elliptical-final-proof-token-inside-decoder-radius}
\end{align}

Since
$\bnu=\varphi(\bmu)\in\cK_{\mathrm{ell}}^T$,
we have $\bnu_s\in\cK_{\mathrm{ell}}$ for every $s\in[T]$.
Therefore, for every $M\geq M_1$,
\eqref{eq:elliptical-final-proof-decoder-control} and
\eqref{eq:elliptical-final-proof-token-inside-decoder-radius} yield
\begin{align}
\wasstwo\left(
\transfm(\widehat\bmu_M)_s,
\varphi(\bmu)_s
\right)
&=
\wasstwo\left(
D_M\left(
(\transf\circ E_M^T)(\widehat\bmu_M)_s
\right),
\bnu_s
\right)
\leq
\Delta_M(r_\varepsilon) <
\varepsilon
\end{align}
for every $s\in[T]$.
Therefore, for every $M\geq M_1$, the following inclusion holds
\begin{align}
&\mathcal A_{M,\alpha}(\bmu)
 \subseteq \left\{
\max_{s\in[T]}
\wasstwo\left(
\transfm(\widehat\bmu_M)_s,
\varphi(\bmu)_s
\right)
<
\varepsilon\right\} \iff 
\left\{
\max_{s\in[T]}
\wasstwo\left(
\transfm(\widehat\bmu_M)_s,
\varphi(\bmu)_s
\right)
>
\varepsilon
\right\}
\subseteq
\mathcal A_{M,\alpha}(\bmu)^c \label{eq:elliptical-final-proof-deterministic-inclusion}
\end{align}

 Finally, for the fixed $\alpha$ chosen above,
Proposition~\ref{prop:uniform-empirical-wasserstein-consistency-hallin}
implies that there exists $M_2\in\mathbb N$ such that, for every
$M\geq M_2$,
\begin{equation}
\label{eq:elliptical-final-proof-probability-M}
\sup_{\bmu\in\cK_{\mathrm{ell}}^T}
\mathbb P_{\bmu}
\left(
\mathcal A_{M,\alpha}(\bmu)^c
\right)
<
\delta.
\end{equation}
Let
$M_0\defeq\max\{M_1,M_2\}$.
Then, for every $M\geq M_0$, choosing $\theta$ according to
\eqref{eq:elliptical-transformer-uniform-approximation} with the
fixed $\eta$ above, we obtain from
\eqref{eq:elliptical-final-proof-probability-reduction},
\eqref{eq:elliptical-final-proof-deterministic-inclusion}, and
\eqref{eq:elliptical-final-proof-probability-M} that
\[
\sup_{\bmu\in\cK_{\mathrm{ell}}^T}
\mathbb P_{\bmu}
\left(
\max_{s\in[T]}
\wasstwo\left(
\transfm(\widehat\bmu_M)_s,
\varphi(\bmu)_s
\right)
>
\varepsilon
\right)
<
\delta. \qedhere
\]
\end{proof}

%% file: new_decoder_draft.tex
\section{Decoder reconstruction for elliptical measures (Section~\ref{sec:measures-over-Rd})}
\label{app-subsec:decoder-reconstruction}
First, recall the stochastic representation of an elliptical measure given by~\citet{cambanis1981theory},
\begin{equation}
\label{eq:elliptical-radial-representation}
\XX
=
\mm+R\CC^{1/2}\uu.
\end{equation}

Now, fix a token
$\zz
=
[\zz_1^\top,\ldots,\zz_{L_d}^\top]^\top
\in\R^{ML_d}$,
$\zz_\ell\in\R^M$,
where the $\ell$th block corresponds to direction
$\ss_\ell\in V_d$. Let
$\proj_M^\uparrow:\R^M\to\R_\uparrow^M$ denote the Euclidean projection onto
the monotone cone. For every $\ell\in[L_d]$, the quantile function associated to $\zz$ is
\begin{equation}
\label{eq:variable-decoder-repaired-slice}
\phi_{\ell,\zz}
\coloneqq
C_M^{-1}
\left(
\proj_M^\uparrow\left(\sqrt{L_d}\,\zz_\ell\right)
\right)
\in\cS_M^\uparrow .
\end{equation}
Whenever $\zz=\overline E_M(\mu)$, it holds that
$\phi_{\ell,\zz}
=
\Pi_M\Phi(\mu^{\ss_\ell})$. Since $\phi_{\ell,\zz}\in\cS_M$, it takes the form $\phi_{\ell,\zz}
=
\sum_{i=1}^M
a_{\ell,i}(\zz)\1_{I_{i,M}}$, which we use henceforth.

\subsection{Recovery of the mean and covariance} The quantile function $\phi_\mu$ of a one-dimensional distribution $\mu$ retains all its distributional information. This fact leads to an identity which we use repeatedly in our development: given a random variable $V \sim \mathrm{Unif}(0, 1)$ and $Y \sim \mu$, it holds that 
\begin{equation}
\label{eq:distrib-of-quantile-of-uniform-rv-is-true-distrib}
    \phi_\mu(V) \; \overset{d}{=} \; Y.
\end{equation}
For a canonical reference and proof, see \citet[Thm. 14.1, second proof]{billingsley1995probability}.

Since $\phi_{\ell,\zz}$ in~\eqref{eq:variable-decoder-repaired-slice} is nondecreasing, it is the quantile function of the
equal-weight measure
$\frac1M\sum_{i=1}^M\delta_{a_{\ell,i}(\zz)}$.
We thus use~\eqref{eq:distrib-of-quantile-of-uniform-rv-is-true-distrib} to recover the directional mean and variance of this measure by
\begin{equation}
\label{eq:variable-decoder-directional-moments}
m_{\ss_\ell}(\zz)
:=
\frac1M\sum_{i=1}^M a_{\ell,i}(\zz),
\qquad
c_{\ss_\ell}^2(\zz)
:=
\frac1M\sum_{i=1}^M
\left(
a_{\ell,i}(\zz)-m_\ell(\zz)
\right)^2 .
\end{equation}

Using the directions composing $V_d$ in~\eqref{eq:elliptical-identifying-directions}, we reconstruct the mean as
\begin{equation*}
    \widehat \mm(\zz) \defeq [m_{\ee_1}(\zz), m_{\ee_2}(\zz), \ldots m_{\ee_d}(\zz)]^\top,
\end{equation*}
and the individual covariance entries $(i,j) \in [d]\times[d]$  as
\begin{equation}
\label{eq:temporary-covar-mat}
 [\CC^0(\zz)]_{ii}
\defeq
c_{\ee_i}^2(\zz),
\quad [\CC^0(\zz)]_{ij}
=
[\CC^0(\zz)]_{ji}
\defeq 
c_{(\ee_i+\ee_j)/\sqrt2}^2(\zz)
-
\frac12
\left(
c_{\ee_i}^2(\zz)+c_{\ee_j}^2(\zz)
\right).
\end{equation}
Since for an arbitrary output token $\CC^0$ above need not be PSD, we further project onto $\mathbb{S}^d_+$ to get the final reconstruction
\begin{equation}
\label{eq:variable-decoder-psd-projection}
\widehat{\CC}(\zz)
\defeq
\argmin_{\CC\in\mathbb S_+^d}
\norm{
\CC-\CC^0(\zz)
}_F^2 .
\end{equation}

\subsection{Standardized marginal extraction} Recall that $\phi_{\ell,\zz}$ approximates $\Phi(\mu^{\ss_\ell})$ of the supposed measure $\mu$ encoded in $\zz$. Since according to~\eqref{eq:elliptical-common-standardized-quantile} every direction contains the same standardized quantile, we seek to recover it from our slice estimates $\phi_{\ell,\zz}$. 

For every $\ell\in[L_d]$, let
$\widehat c_\ell(\zz)
\coloneqq
\sqrt{
\ss_\ell^\top
\widehat{\CC}(\zz)
\ss_\ell}$
 as the recovered directional variance and define $\beta(\zz)
\coloneqq
\sum_{\ell=1}^{L_d}
\widehat c_\ell^2(\zz)$. Whenever $\beta(\zz)>0$, define
$\phi^0_{\zz}\in\elltwo$ as the solution of
\begin{equation}
\label{eq:variable-decoder-pooled-quantile-ls}
\phi^0_{\zz}
\in
\argmin_{\varphi\in\elltwo}
\sum_{\ell=1}^{L_d}
\norm{
\phi_{\ell,\zz}
-
\dotprod{\ss_\ell}{\widehat{\mm}(\zz)}\1
-
\widehat c_\ell(\zz)\varphi
}_{\elltwo}^2 .
\end{equation}
Note that since all compoenents of ~\eqref{eq:variable-decoder-pooled-quantile-ls} are in $\cS_M$, the minimizer necessarily belongs to $\cS_M$. Therefore, the minimization is finite dimensional and amounts to recovering the coefficients of every component constant function on the partition~\eqref{eq:empirical-partition-intervals}.
The minimizer is unique and is given by
\begin{equation}
\label{eq:variable-decoder-pooled-quantile}
\phi^0_{\zz}
=
\frac{
\displaystyle
\sum_{\ell=1}^{L_d}
\widehat c_\ell(\zz)
\left(
\phi_{\ell,\zz}
-
\dotprod{\ss_\ell}{\widehat{\mm}(\zz)}\1
\right)
}{
\beta(\zz)
}.
\end{equation}
On an exact elliptical law, this corresponds to
\eqref{eq:elliptical-common-standardized-quantile}, for which the common
standardized marginal is $\Phi_{RU_1}$. Since the recovery is only approximate, and we know that the law of $RU_1$ is symmetrical around zero, we enforce this structural property on our standardized quantile approximation by defining
\begin{equation}
\label{eq:variable-decoder-symmetrization}
\phi_{\zz}^{\rm sym}(u)
:=
\frac{
\phi^0_{\zz}(u)-\phi^0_{\zz}(1-u)
}{2}.
\end{equation}
To control stability of the reconstruction in ill-defined cases, we choose a floor threshold $\kappa_M$ with $\lim_{M\to\infty} \kappa_M = 0$. Then, the good scenario of $\beta(\zz)>\kappa_M$ or $
\norm{\phi_{\zz}^{\rm sym}}_{\elltwo}>\kappa_M$,
gives a quantile approximation of
\begin{equation}
\label{eq:variable-decoder-standardized-quantile}
\widehat\phi_{RU_1,\zz}
\defeq
\frac{
\phi_{\zz}^{\rm sym}
}{
\norm{\phi_{\zz}^{\rm sym}}_{\elltwo}
}.
\end{equation}
Otherwise, it means we are dealing either with a pathological output $\zz$ for which $\beta(\zz) \sim 0$ or $\norm{\phi_{\zz}^{\mathrm {sym}}}_\elltwo \sim 0$. Since $D_M$ has to be defined for any $\zz \in \R^{ML_d}$, we bypass the radial fitting step and directly set the radial law as
\begin{equation}
\label{eq:variable-decoder-radial-fallback}
\widehat\nu_{R,M}(\zz)
\defeq
\delta_{\sqrt d},
\end{equation} 
so as to saisfy the second moment assumption on the random variable $R$, of $\Exp[R^2]=d$. This fallback branch thus produces a valid covariance-normalized elliptical law
$\widehat{\mm}
+
\widehat{\CC}^{1/2}\sqrt d\,\uu$. We will subsequently show that, asymptotically, this fallback branch is never accessed.

\subsection{Radial law reconstruction} 
\label{app-sec:radial-law-reconstruction}
If the transformer output $\zz$ is ill-behaved, we set the radial law to~\eqref{eq:variable-decoder-radial-fallback}. This is a valid covariance-normalized radial law since its second moment is
$d$.

Otherwise, since \(U_1\) is symmetric, the law of \(|RU_1|\) determines the signed marginal law of \(RU_1\). Because \(RU\) is spherically symmetric, this one-coordinate marginal determines the full law of \(RU\), and hence the radial law \(\Law(R)\) through \(R=\|RU\|\). Thus $\nu_R$ can be approximated from
$\widehat\phi_{RU_1,\zz}$.

For any fixed $M$, we choose a grid of $J_M$ radii $0=r_{1,M}<\cdots<r_{J_M,M}$ taken to contain $\sqrt d$ and assume that the radial law has the form $\nu_R
\approx
\sum_{j=1}^{J_M}w_j\delta_{r_{j,M}}$. Based on our normalization convention, the admissible weights lie in the set
\begin{equation}
\label{eq:variable-decoder-weight-set}
\mathcal W_M
\coloneqq
\left\{
\ww\in\R^{J_M}:
\ww\ge\bm 0,\;
\1^\top\ww=1,\;
\sum_{j=1}^{J_M}w_jr_{j,M}^2=d
\right\},
\end{equation}
which is nonempty due to the inclusion of $\sqrt d$. We are then tasked with reconstructing the optimal vector of weights $\ww^\star = [w_1, \ldots w_{J_M}] \in \mathcal W_M$ from the distribution of the absolute marginal $|RU_1|$ which we recovered approximately (the absolute value is chosen for convenience, since it removes the redundant sign from the symmetric random variable $U_1$).

We select a set of $K_M$ CDF threshold values against which to evaluate the distribution of $\abs{RU_1}$, $\{x_{k, M}\}_{k=1}^{K_M} \subseteq \R_+$. Then, for ever $x_{k, M}$ we can evaluate the CDF of $RU_1$ at $x_{k, M}$ via the following relation
\begin{equation}
\label{eq:variable-decoder-cdf-mixture}
\mathbb P(|RU_1|\le x_{k, M})
=
\sum_{j=1}^{J_M}
w_j\,
\mathbb P(r_{j,M}|U_1|\le x_{k, M}).
\end{equation}
First, we compute the LHS of~\eqref{eq:variable-decoder-cdf-mixture} using $\widehat\phi_{RU_1,\zz}$ in~\eqref{eq:variable-decoder-standardized-quantile}. Again using~\eqref{eq:distrib-of-quantile-of-uniform-rv-is-true-distrib}, we obtain 
\begin{align}
    \mathbb P\left(|RU_1|\le x_{k, M}\right) &\approx \;\mathbb P\left(|\widehat\phi_{RU_1,\zz}(V)|\le x_{k, M}\right)\nn \\[1.5mm]
    &= \;\mathbb P\left(|\sum_{i=1}^M \widehat a_{i, \zz} 1_{I_{i,M}}(V)|\le x_{k, M}\right) \nn \\[1.5mm]
    &= \; \mathbb P \left(\sum_{i=1}^M |\widehat a_{i, \zz}| 1_{I_{i,M}}(V)\le x_{k, M}\right) \nn\\[1.5mm]
    &=\frac{1}{M} \sum_{i=1}^M 1_{\{\abs{\widehat a_{i, \zz}} \leq x_{k, M}\}},
\end{align}
where the second equality comes from $\widehat\phi_{RU_1,\zz} \in \cS_M$, while the rest follows from disjointness of $I_{i, M}$. We collect these probabilities in a vector $\widehat \pp_M(\zz) \in \R^{K_M}$ defined as
\begin{equation}
\label{eq:LHS-of-radial-recovery-problem}
    \widehat \pp_M(\zz) \defeq \left[\; \mathbb P\left(|RU_1|\le x_{1, M}\right), \, \ldots\, \mathbb P\left(|RU_1|\le x_{K_M, M}\right)\; \right]^\top.
\end{equation}

Second, we evaluate the probabilities on the RHS of~\eqref{eq:variable-decoder-cdf-mixture}. To this end, we use the result $U_1^2\sim \operatorname{Beta}\left(\frac12,\frac{d-1}{2}\right)$~\citep[Section 1.5]{muirhead1982aspects} which gives
\begin{align}
P(r|U_1|\le x)
\defeq
    \begin{cases}
        I_{\min\{x^2/r^2,1\}}
\left(
\frac12,\frac{d-1}{2}
\right) \text{ if  } r > 0\\ 
        1, \text{ if  } r = 0, 
    \end{cases}
\end{align}
where $I_y(a, b)$ is the regularized incomplete beta function, and the minimum is taken to account for $\abs{U_1} \in [0,1]$ sealing the probability to $1$ once \(x\ge r\). Then, for every pair $(j,k) \in [J_M] \times [K_M]$, we collect the probability $\mathbb P
\left(
r_{j,M}|U_1|\le x_{k,M}
\right)$ in a matrix $\AA_M \in \R^{K_M \times J_M}$ as
\begin{equation}
\label{eq:variable-decoder-shell-kernel}
[\AA_M]_{kj}
\defeq
\mathbb P
\left(
r_{j,M}|U_1|\le x_{k,M}
\right).
\end{equation}
Thus, recovering $\nu_R$ amounts to solving the linear system $\AA_M\ww = \widehat\pp_M(\zz)$. Practically, we approximate a solution by optimizing the following $\rho_M$-regularized strongly convex constrained objective 
\begin{equation}
\label{eq:variable-decoder-radial-fit}
\widehat{\ww}_M(\zz)
\in
\argmin_{\ww\in\mathcal W_M}
\left\{
\frac{1}{K_M}
\norm{
\AA_M\ww-\widehat{\pp}_M(\zz)
}_2^2
+
\rho_M\norm{\ww}_2^2
\right\}.
\end{equation}
 The reconstructed radial
law is then $\widehat\nu_{R,M}(\zz)
\coloneqq
\sum_{j=1}^{J_M}
[\widehat{\ww}_M(\zz)]_j
\delta_{r_{j,M}}$, which, clearly satisfies  $\Exp_{\widehat\nu_{R,M}(\zz)}[r^2]
=
d$. Optimization~\eqref{eq:variable-decoder-radial-fit} is carried out up to an error of $\tau_M$, which is theoretically determined in subsequent sections.

\subsection{Deterministic reconstruction of the $M$-atom output empirical measure}

We reconstruct the cloud using the stochastic representation
in~\eqref{eq:elliptical-radial-representation}.
For the fixed ambient dimension $d$, choose a sequence of directions
$\{\uu_i\}_{i\ge1}\subseteq S^{d-1}$ satisfying
\begin{equation}\label{eq:angular-error}
 \lim_{k\to\infty}
 \wasstwo\!\left(
   \frac1k\sum_{i=1}^k\delta_{\uu_i},\;\sigma_d
 \right)=0,
\end{equation}
where $\sigma_d \coloneqq \mathrm{Unif}(S^{d-1})$.
We use the same sequence for every input token and every output
position.

\paragraph{Choosing and fixing the directions.}
A sequence satisfying~\eqref{eq:angular-error} can be obtained
by sampling independent uniform directions once.
For example, draw independent vectors
$\gg_i\sim\mathcal N(\bm0,\II_d)$ and set
\begin{equation}\label{eq:sampled-directions}
 \uu_i=\frac{\gg_i}{\norm{\gg_i}},\quad i\ge1.
\end{equation}
Directions $\uu_i$ are almost surely well-defined and are \iid
with law $\sigma_d$
\citep[Theorem 1.5.6]{muirhead1982aspects}.

\begin{lemma}[Consistency of sampled directions]
\label{lem:angular-sequence}
Independent directions with law $\sigma_d$ satisfy
\eqref{eq:angular-error} almost surely.
\end{lemma}
\begin{proof}
By Varadarajan's theorem
\citep{varadarajan1958convergence}, their empirical measures
converge weakly to $\sigma_d$ almost surely.
All these measures have Euclidean second moment equal to $1$.
The characterization of Wasserstein convergence by weak convergence
and convergence of second moments therefore gives
\eqref{eq:angular-error}
\citep[Remark 7.1.11]{ambrosio2005gradient}.
\end{proof}

FOr any fixed realization satisfying~\eqref{eq:angular-error},
the resulting decoder is deterministic as a function of $\zz$.
For each $M$, only a finite prefix $\{\uu_i\}_{i\ge1}$ is needed. The directions are never resampled between
tokens or output positions.

\paragraph{Radial allocation and synthesis.}
We construct $M$ equally weighted particles using $R_M$
representative radii, where $1\le R_M\le M$.
Divide the particles as evenly as possible into $R_M$ groups.
Thus the group sizes $k_{s,M}$ sum to $M$ and belong to
$\{\lfloor M/R_M\rfloor,\lceil M/R_M\rceil\}$,
with the larger groups first.

Group $s$ represents radial probability mass
$p_{s,M}=k_{s,M}/M$.
Partition $(0,1]$ into consecutive cells with these lengths:
\begin{equation}\label{eq:allocation}
 \ell_{0,M}=0,\quad
 \ell_{s,M}=\sum_{i=1}^s p_{i,M},\quad
 J_{s,M}=(\ell_{s-1,M},\ell_{s,M}],
 \quad 1\le s\le R_M.
\end{equation}
For $\nu\in\cP_2([0,\infty))$, define the representative radius
of group $s$ by
\begin{equation}\label{eq:radial-cell}
 r_{s,M}(\nu)
 =\frac{1}{p_{s,M}}
   \int_{J_{s,M}}\Phi(\nu)(v)\,dv.
\end{equation}
This average minimizes the squared error when replacing the
radial quantile by a constant on $J_{s,M}$.

For the fitted radial law
$\widehat\nu_R=\sum_{j=1}^{J_M}w_j\delta_{r_{j,M}}$,
with dependence on $\zz$ and $M$ understood, the integral
is a finite sum.
Writing $W_j=\sum_{i=1}^jw_i$ and $W_0=0$, we obtain
\begin{equation}\label{eq:explicit-radius}
 r_{s,M}(\widehat\nu_R)
 =\frac{1}{p_{s,M}}
   \sum_{j=1}^{J_M}r_{j,M}\,
   \abs{J_{s,M}\cap(W_{j-1},W_j]},
\end{equation}
where $\abs{\cdot}$ denotes interval length.
For the fallback law $\delta_{\sqrt d}$, all representative radii equal $\sqrt d$.

At each representative radius, use the first $k_{s,M}$
directions of the fixed sequence. Applying the location
and covariance transformation gives
\begin{equation}\label{eq:renderer}
 \begin{aligned}
 \mathcal R_M(\mm,\CC,\nu)
=
 \frac1M\sum_{s=1}^{R_M}\sum_{i=1}^{k_{s,M}}
 \delta_{\mm+r_{s,M}(\nu)\CC^{1/2}\uu_i}, \,\; \text{ and }\;\, 
 D_M(\zz) = 
 \mathcal R_M\bigl(
   \widehat{\mm}(\zz),\widehat{\CC}(\zz),\widehat\nu_R
 \bigr).
 \end{aligned}
\end{equation}
We output exactly $M$ equal-weight particles.
Performing angular approximation at every representative radius
approximates the independent radius--direction representation.

\subsection{Computational complexity}
\paragraph{Projecting onto the monotone cone of $\R$.} The first step of projecting onto the monotone cone of $R^M$ amounts to one-dimensional isotonic regression for which the PAV method~\citep{ayer1955empirical} requires $\bigO{M}$ time and $\bigO{M}$ memory. Hence projecting all \(L_d=\bigO{d^2}\) blocks costs \(\bigO{Md^2}\).

\paragraph{Recovering the mean and covariance.} Computing directional means and variances costs $\bigO{M}$ and therefore totals to $\bigO{Md^2}$ for all directions. Assembling them into the mean vector and covariance matrix adds a further $\bigO{d^2}$. Finally, projecting $\CC^0(\zz)$ onto $\mathbb{S}^d_+$ adds $\bigO{d^3}$. This step amounts to a total of order $\bigO{Md^2+d^3}$.

\paragraph{Reconstructing the radial law $\widehat \nu_R$.} We break the radial law reconstruction in Section~\ref{app-sec:radial-law-reconstruction} into three blocks of significant cost. First, assembling $\widehat\phi_{RU_1,\zz}$, requires a straightforward $\bigO{Md^2}$ operations. Second, computing $[\widehat{\pp}_M]_k$ can be done in $\bigO{M + K_M}$ using the fact that quantile values and thresholds are ordered (a two-pointer linear scan and merge). Finally, consider solving~\eqref{eq:variable-decoder-radial-fit}
using accelerated projected gradient with
$\rho_M=\tau_M=M^{-1}$, where $\tau_M$ is the target objective suboptimality.
The objective is $L$-smooth with constant
\[
L_M=\frac{2}{K_M}\|\AA_M\|_{\mathrm{op}}^2+\frac{2}{M}
\le 2J_M+\frac{2}{M},
\]
since the entries of $\AA_M$ lie in $[0,1]$.
As $\mathcal W_M$ is contained in the probability simplex,
its Euclidean diameter is at most $\sqrt{2}$.
The accelerated convergence bound therefore guarantees
objective error at most $M^{-1}$ after
$\bigO{\sqrt{MJ_M}}$ iterations.

Each iteration requires a gradient evaluation of cost
$\bigO{K_MJ_M}$, and a Euclidean projection
\[
\Pi_{\mathcal W_M}(v)
=
\operatorname*{argmin}_{w\ge0}
\left\{
\frac12\|w-v\|_2^2:
\sum_{j=1}^{J_M}w_j=1,\quad
\sum_{j=1}^{J_M}r_{j,M}^2w_j=d
\right\}.
\]
This is a separable convex quadratic program with two
linear equality constraints, admitting an exact
$\bigO{J_M}$-time algorithm in the real-arithmetic model
\citep{megiddo1993linear}.
Including projections, the optimization cost is thus
\[
\bigO{(K_MJ_M+J_M)\sqrt{MJ_M}}.
\]
For fixed $d$ and our grids
$J_M,K_M=\bigO{\sqrt M}$, this becomes $\bigO{M^{7/4}}$.
This is an achievable theoretical bound; the experiments
use CVXPY~\citep{diamond2016cvxpy, agrawal2018rewriting} with OSQP and a Clarabel fallback.

\paragraph{Generating the output empirical measure deterministically.}
For the practical reference cloud, we need only the first
$k_M^{\max}=\lceil M/R_M\rceil$ directions. Generating these directions by~\eqref{eq:sampled-directions}
requires $d k_M^{\max}$ scalar standard normal draws and
$\bigO{d k_M^{\max}}$ arithmetic operations for normalization.
Under a unit-cost model for normal sampling, this is
an offline cost of $\bigO{d k_M^{\max}}$ shared across reconstructions.

After the radial fit and computation of
$\widehat{\CC}(\zz)^{1/2}$, we evaluate~\eqref{eq:explicit-radius}
by traversing the fitted-weight intervals $(W_{j-1},W_j]$
and the cells $J_{s,M}$ in order.
This requires $\bigO{J_M+R_M}$ operations, since each step advances
at least one interval index.

Next, compute $\widehat{\CC}(\zz)^{1/2}\uu_i$ once for each
$i\le k_M^{\max}$ and reuse these vectors across radial groups.
Including direction initialization, dense matrix--vector
multiplication, and the final scaling and translation,
the first reconstruction costs
\begin{equation}\label{eq:synthesis-cost}
 O\!\left(
 d k_M^{\max}+J_M+R_M+d^2 k_M^{\max}+Md
 \right).
\end{equation}
Subsequent reconstructions reuse the stored directions and
omit their initialization cost.
This count excludes moment extraction, covariance factorization,
and radial optimization.
For fixed $d$ and $J_M=O(M)$, the synthesis cost is $O(M)$,
matching the order required to write the output coordinates.
This does not establish optimality of the complete decoder.

\paragraph{Total cost.}
Under the explicit schedules,
\[
J_M,K_M,R_M=\bigO{\sqrt M},
\quad
k_M^{\max}
=
\left\lceil \frac{M}{R_M}\right\rceil
=
\bigO{\sqrt M},
\quad
\rho_M=\tau_M=M^{-1}.
\]
Combining the preceding costs, decoding a token into an
$M$-atom empirical measure costs
$\bigO{
M^{7/4}+Md^2+d^3}$
arithmetic operations, excluding the offline generation and storage
of the fixed angular directions. For fixed $d$, radial optimization dominates asymptotically giving the bound
$\bigO{M^{7/4}}$.

\subsection{Resolution choices and decoder stability statement}
\label{app-subsec:decoder-stability-statement-main}

We now specify the asymptotic resolutions used by the decoder.
Recall the radial grid
\[
0=r_{1,M}<\cdots<r_{J_M,M},
\]
introduced in Section~\ref{app-sec:radial-law-reconstruction} and
chosen to contain $\sqrt d$. Define its maximal radius and maximal
spacing
\begin{equation}
B_M
\defeq
r_{J_M,M},
\quad
h_M
\defeq
\max_{1\le j<J_M}
\left(r_{j+1,M}-r_{j,M}\right).
\end{equation}
Thus $B_M\to\infty$ allows the grid to capture arbitrarily large
radii, while $h_M\to0$ makes the grid asymptotically dense.

Recall also that $K_M$ is the number of CDF evaluations in the radial
fit~\eqref{eq:variable-decoder-radial-fit}, $\rho_M$ is its
regularization parameter, $\tau_M$ is the permitted objective
suboptimality, $\kappa_M$ is the fallback threshold used in the
standardized-marginal reconstruction, and $R_M$ is the number of
representative radii used in the particle construction
\eqref{eq:allocation}--\eqref{eq:renderer}. We require
\begin{equation}
\label{eq:schedules}
\begin{cases}
B_M\to\infty,
\quad
h_M\to0,
\quad
K_M\to\infty;
\\[4mm]
\rho_M>0,
\quad
\rho_M\to0,
\quad
\kappa_M>0,
\quad
\kappa_M\to0,
\quad
\tau_M\to0;
\\[4mm]
R_M\to\infty,
\quad
\frac{R_M}{M}\to0.
\end{cases}
\end{equation}
The first line ensures consistency of the radial-law discretization
and of the finite CDF objective. The second removes the asymptotic
effects of regularization, fallback thresholding, and numerical
optimization. The final line ensures that the radial quantile
partition becomes finer while the group sizes
$k_{s,M}$ in~\eqref{eq:allocation} diverge, so that the angular
approximation~\eqref{eq:angular-error} is accurate per
radial group.

For the CDF evaluations in
\eqref{eq:variable-decoder-cdf-mixture}--\eqref{eq:variable-decoder-radial-fit}, for every $k\in[K_M]$
we use the tangent thresholds
\begin{equation}
\label{eq:choice-of-x-tangent}
x_{k,M}
\defeq
\tan\!\left(
\frac{\pi}{2}
\frac{k-\frac12}{K_M}
\right)
.
\end{equation}
These are the images under $t\mapsto\tan(\pi t/2)$ of the midpoints
of the uniform $K_M$-partition of $(0,1)$. One explicit choice satisfying~\eqref{eq:schedules} is
\begin{equation}
\label{eq:explicit-schedules}
\begin{gathered}
n_M
=
\lceil M^{1/4}\rceil+\lceil\sqrt d\rceil,
\qquad
\{r_{j,M}\}_{j=1}^{J_M}
=
\{j/n_M:0\le j\le n_M^2\}
\cup
\{\sqrt d\},
\\
K_M=\lceil\sqrt M\rceil,
\qquad
R_M=\lfloor\sqrt M\rfloor,
\qquad
\rho_M=\kappa_M=\tau_M=M^{-1},
\end{gathered}
\end{equation}
where the radial grid is sorted and duplicate points are removed.
For this choice,
\[
B_M=n_M\to\infty,
\qquad
h_M\le n_M^{-1}\to0,
\]
and the inclusion of $\sqrt d$ guarantees that the feasible set
$\mathcal W_M$ in~\eqref{eq:variable-decoder-weight-set} is nonempty.
For fixed $d$,
\[
J_M=\Theta(\sqrt M),
\qquad
K_M=\Theta(\sqrt M),
\qquad
R_M=\Theta(\sqrt M),
\]
while
$k_{s,M}\in
\{\lfloor M/R_M\rfloor,\lceil M/R_M\rceil\}
=\Theta(\sqrt M)$.
The particular exponents are not essential, since the stability argument uses
only the limiting conditions in~\eqref{eq:schedules}.

\UniformDecoderStability*
\begin{proof}
    The proof follows the conceptual chain of how $\zz$'s token error propagates through measure-slice error into reconstructions $(\widehat m, \widehat C, \widehat \phi)$, then through to the radial law approximation $\widehat \nu_R$, then finally through the decoded particles intoto $\mu$.

So we fix \(\mu\) and a token \(\zz\) with
$\|\zz-\overline E_M(\mu)\|_2\le\eta$, and ask: how does $\eta$ propagate through $D_M$ as we have defined it in~\eqref{eq:renderer}?

For simplicity of notation, let
$\nu_\mu\coloneqq \nu_{R,\mu}$, 
$\widehat\mm\coloneqq\widehat\mm(\zz)$, 
$\widehat\CC\coloneqq\widehat\CC(\zz)$, 
$\widehat\nu_R\coloneqq\widehat\nu_{R,M}(\zz)$. From~\eqref{eq:elliptical-radial-representation} and~\eqref{eq:renderer}, respectively, recall that
\begin{equation}
 D_M(\zz)
=
\mathcal R_M(\widehat\mm,\widehat\CC,\widehat\nu_R), \;\; \text{ and } \;\; \mu
=
\mathrm{law}(\mm_\mu+\CC_\mu^{1/2}R_\mu\uu). 
\end{equation}

Now, using two intermediate measures,
$\mathcal R_M(\widehat\mm,\widehat\CC,\nu_\mu)$ and
$\Law(\widehat\mm+\widehat\CC^{1/2}R_\mu\uu)$, we apply the triangle inequality as follows. 
\begin{align}
\wasstwo(D_M(\zz),\mu)
&\le
\underbrace{
\wasstwo\!\left(
\mathcal R_M(\widehat\mm,\widehat\CC,\widehat\nu_R),
\mathcal R_M(\widehat\mm,\widehat\CC,\nu_\mu)
\right)
}_{T_{1,M}} \nn
\\[2mm]
&\hspace{10mm}+
\underbrace{
\wasstwo\!\left(
\mathcal R_M(\widehat\mm,\widehat\CC,\nu_\mu),
\Law(\widehat\mm+\widehat\CC^{1/2}R_\mu\uu)
\right)
}_{T_{2,M}} \nn
\\[2mm]
&\hspace{10mm}+
\underbrace{
\wasstwo\!\left(
\Law(\widehat\mm+\widehat\CC^{1/2}R_\mu\uu),
\Law(\mm_\mu+\CC_\mu^{1/2}R_\mu\uu)
\right)
}_{T_{3,M}}.
\label{eq:ldflsjlfkjsljslj}
\end{align}

We start with $T_{3,M}$ and notice that the two laws are based on the same true radial variable \(R_\mu\) and the same spherical direction law \(\uu\sim\mathbb S^{d-1}\). We upper bound $T_{3,M}$ by constructing one admissible coupling of the two laws. To this end, we define the random vectors 
$\widehat X
\defeq
\widehat{\mm}
+
\widehat{\CC}^{1/2}R_\mu\uu$, and $X
\defeq
\mm_\mu
+
\CC_\mu^{1/2}R_\mu\uu$ which obey the two laws inside $T_{3,M}$, respectively. Therefore, $(\widehat X,X)$ is a valid coupling, and using the optimal property of the $\wasstwo$ definition we have that
\begin{align}
T_{3,M}
&\le
\left( \Exp\|\widehat X-X\|^2 \right)^{1/2} \nn\\
&= 
\left(
\Exp
\left\|
(\widehat{\mm}-\mm_\mu)
+
(\widehat{\CC}^{1/2}-\CC_\mu^{1/2})R_\mu\uu
\right\|^2
\right)^{1/2} \nn \\
&\leq \|\widehat{\mm}-\mm_\mu\| + 
\left(
\Exp
\left\|
(\widehat{\CC}^{1/2}-\CC_\mu^{1/2})R_\mu\uu
\right\|^2
\right)^{1/2}\nn\\
&= \|\widehat{\mm}-\mm_\mu\| + 
\sqrt{d}\left(
\Exp
\left\|
(\widehat{\CC}^{1/2}-\CC_\mu^{1/2})\uu
\right\|^2
\right)^{1/2},
\label{eq:dsdkdjaoproeshdfkdbcsdi}
\end{align}
where the last inequality uses Minkowski's inequality, and the equality comes from $\uu$ and $R$'s independence and the radius normalization assumption. We now handle the second term on the RHS of~\eqref{eq:dsdkdjaoproeshdfkdbcsdi}.
\begin{align}
    \left(\Exp
\left\|
(\widehat{\CC}^{1/2}-\CC_\mu^{1/2})\uu
\right\|^2
\right)^{1/2} &= \left(\Exp\left[ 
\uu^\top (\widehat{\CC}^{1/2}-\CC_\mu^{1/2})^\top(\widehat{\CC}^{1/2}-\CC_\mu^{1/2})\uu\right]
\right)^{1/2} \nn \\ 
&=\left(\Exp\left[ 
\tr\left((\widehat{\CC}^{1/2}-\CC_\mu^{1/2})^\top(\widehat{\CC}^{1/2}-\CC_\mu^{1/2})\uu\uu^\top\right)\right]
\right)^{1/2} \nn \\
&= \left( 
\tr\left((\widehat{\CC}^{1/2}-\CC_\mu^{1/2})^\top(\widehat{\CC}^{1/2}-\CC_\mu^{1/2})\Exp\left[\uu\uu^\top\right]\right)
\right)^{1/2} \nn \\
&= \frac{1}{\sqrt{d}}\left( 
\tr\left((\widehat{\CC}^{1/2}-\CC_\mu^{1/2})^\top(\widehat{\CC}^{1/2}-\CC_\mu^{1/2})\right)
\right)^{1/2},
\label{eq:dsdkdjaoproeshdfkdbcsdi1}
\end{align}
where the first equality comes from circularity of the trace, the second comes from linearity of expectation, and the third comes form $\Exp\left[\uu\uu^\top\right] = \frac1d\II_d$ for uniform vectors on the sphere. Putting~\eqref{eq:dsdkdjaoproeshdfkdbcsdi} and~\eqref{eq:dsdkdjaoproeshdfkdbcsdi1} together, and using the definition of the Frobenius norm, we get that
\begin{equation}
    T_{3, M} \leq \|\widehat{\mm}-\mm_\mu\| + \norm{\widehat{\CC}^{1/2}-\CC_\mu^{1/2}}_F
\end{equation}
It remains to replace the square-root covariance error by the
covariance error controlled in Lemma~\ref{lem:extraction}.
By point~(c) of Lemma~\ref{lem:extraction},
$\widehat{\CC}
\succeq
\frac{\lambda_-}{2}\II_d$,
while Lemma~\ref{lem:unif-bounds-mean-covar-elliptical} gives
$\CC_\mu
\succeq
\lambda_-\II_d$.
Hence both matrices are bounded below by
$(\lambda_-/2)\II_d$, and the matrix square-root estimate yields
\[
\norm{
\widehat{\CC}^{1/2}
-
\CC_\mu^{1/2}
}_F
\le
\frac{
\norm{\widehat{\CC}-\CC_\mu}_F
}{
2\sqrt{\lambda_-/2}
},
\]
where we used the fact that if \(A,B\succeq aI_d,\), then  $
\|A^{1/2}-B^{1/2}\|_F
\le
\frac{\|A-B\|_F}{2\sqrt a}$~\citep[Theorem~6.2]{higham2008functions}.
Therefore,
\[
T_{3,M}
\le
\norm{\widehat{\mm}-\mm_\mu}
+
\frac{
\norm{\widehat{\CC}-\CC_\mu}_F
}{
2\sqrt{\lambda_-/2}
}.
\]
Applying point~(a) of Lemma~\ref{lem:extraction}, we obtain
\begin{equation}
T_{3,M}
\le
C(\eta+b_M),
\label{eq:bound-t3}
\end{equation}
where the constant $C<\infty$ is independent of
$M$, $\eta$, $\mu$, and $\zz$.

We move on to $T_{1,M}$ where we shoudl estimate the discrepancy between $\widehat \nu_R$ and $\nu_\mu$. We begin by using the Lipschitz property proven in Lemma~\ref{lem:rendering} (b) and point (c) in the covariance extraction lemma~\ref{lem:extraction} to bound
\begin{align}
    T_{1,M}
&\coloneqq
\wasstwo\!\left(
\mathcal R_M(\widehat{\mm},\widehat{\CC},\widehat\nu_R),
\mathcal R_M(\widehat{\mm},\widehat{\CC},\nu_{R,\mu})
\right) \nn\\[2mm]
&\leq 
\norm{\widehat{\CC}^{1/2}}_{\mathrm{op}}
\wasstwo(\widehat\nu_R,\nu_{R,\mu})\nn\\
&\leq \sqrt{2\lambda_+}
\wasstwo(\widehat\nu_R,\nu_{R,\mu})
\label{eq:khdslsjlkldjsljdfls}
\end{align}

To control the radial-law error $\wasstwo(\widehat\nu_R,\nu_{R,\mu})$, we use Proposition~\ref{prop:radial-fit}. We first check the conditions of the proposition. Let sequences $\eta_n\downarrow0$ and $M_n\to\infty$, and choose arbitrary
$\mu_n\in\cK_{\mathrm{ell}}$ and
$\zz_n\in\R^{M_nL_d}$ satisfying
\[
\norm{\zz_n-\overline E_{M_n}(\mu_n)}_2\le\eta_n.
\]
Define
$\nu_n\defeq\nu_{R,\mu_n}$, and
$\widehat\nu_n
\defeq\widehat\nu_{R,M_n}(\zz_n)$.
Since $\nu_n\in\cV_R$, these form an admissible sequence of target
radial laws for Proposition~\ref{prop:radial-fit}.

Let $V\sim\operatorname{Unif}(0,1)$ and define
$\delta_n
\defeq
\wasstwo\!\left(
\Law\!\left(
\left|\widehat\phi_{RU_1,\zz_n}(V)\right|
\right),
\mathcal A_d\nu_n
\right)$.
By~\eqref{eq:distrib-of-quantile-of-uniform-rv-is-true-distrib},
\[
\mathcal A_d\nu_n
=
\Law\!\left(
\left|\phi_{R_{\mu_n}U_1}(V)\right|
\right).
\]
Hence, coupling the two laws with the same $V$ and using
$\abs{|a|-|b|}\le\abs{a-b}$,
\begin{align}
\delta_n
&\le
\left(
\Exp\!\left[
\left(
\left|\widehat\phi_{RU_1,\zz_n}(V)\right|
-
\left|\phi_{R_{\mu_n}U_1}(V)\right|
\right)^2
\right]
\right)^{1/2}
\le
\norm{
\widehat\phi_{RU_1,\zz_n}
-
\phi_{R_{\mu_n}U_1}
}_{\elltwo}
\le
C(\eta_n+b_{M_n}),
\label{eq:decoder-marginal-error}
\end{align}
where the last inequality follows from point~(a) of
Lemma~\ref{lem:extraction}. Since
$\eta_n\to0$ and $b_M\to0$, we obtain
$\delta_n\longrightarrow0$.

Moreover, Lemma~\ref{lem:density} and the decoder schedules give
$a_{M_n}\longrightarrow0
$, $
\rho_{M_n}\longrightarrow0
$, $
\tau_{M_n}\longrightarrow0
$, $
K_{M_n}\longrightarrow\infty.
$
Therefore Proposition~\ref{prop:radial-fit}, applied with target
$\nu_n\in\cV_R$ in conjunction with~\eqref{eq:khdslsjlkldjsljdfls}, yields
\begin{equation}
\label{eq:decoder-radial-error}
 T_{1,M} = \sqrt{2\lambda_+}\wasstwo(\widehat\nu_n,\nu_n)
\longrightarrow0.
\end{equation}

Finally, we bound the second term in~\eqref{eq:ldflsjlfkjsljslj}.
Since $\nu_\mu=\nu_{R,\mu}\in\cV_R$, point~(c) of
Lemma~\ref{lem:rendering} yields
\begin{align}
T_{2,M}
&=
\wasstwo\!\left(
\mathcal R_M(\widehat{\mm},\widehat{\CC},\nu_\mu),
\Law(\widehat{\mm}+\widehat{\CC}^{1/2}R_\mu\uu)
\right)
\nn\\
&\le
\norm{\widehat{\CC}^{1/2}}_{\mathrm{op}}
\left(
\vartheta_M+\sqrt d\,\gamma_M
\right)
\nn\\
&\le
\sqrt{2\lambda_+}
\left(
\vartheta_M+\sqrt d\,\gamma_M
\right),
\label{eq:bound-t2}
\end{align}
By point~(a) of Lemma~\ref{lem:rendering},
$\vartheta_M\longrightarrow0$,$
\gamma_M\longrightarrow0$.
Hence
$T_{2,M}\longrightarrow0$.

Finally, since we introduced the sequence \(M_n\) to handle \(T_1\), we evaluate all three terms along that same sequence. Therefore Proposition~\ref{prop:radial-fit}, applied with target
$\nu_n\in\cV_R$, yields
$\wasstwo(\widehat\nu_n,\nu_n)\longrightarrow0$.
Hence, by~\eqref{eq:khdslsjlkldjsljdfls},
\[
T_{1,M_n}
\le
\sqrt{2\lambda_+}\,
\wasstwo(\widehat\nu_n,\nu_n)
\longrightarrow0.
\]

For the second term, the bound~\eqref{eq:bound-t2} together with $\vartheta_M\to0$ and $\gamma_M\to0$ by
Lemma~\ref{lem:rendering} give
\[
T_{2,M_n}
\le
\sqrt{2\lambda_+}
\left(
\vartheta_{M_n}+\sqrt d\,\gamma_{M_n}
\right)
\longrightarrow0.
\]

Likewise, from~\eqref{eq:bound-t3} and because $\eta_n\to0$ and $b_M\to0$,
\[
T_{3,M_n}
\le
C(\eta_n+b_{M_n})
\longrightarrow0.
\]

Returning to~\eqref{eq:ldflsjlfkjsljslj}, we obtain
\[
\wasstwo(D_{M_n}(\zz_n),\mu_n)
\le
T_{1,M_n}+T_{2,M_n}+T_{3,M_n}
\longrightarrow0.
\]

Recall that the sequences $\eta_n\downarrow0$ and $M_n\to\infty$,
as well as the admissible choices
$\mu_n\in\cK_{\mathrm{ell}}$ and
$\zz_n\in\R^{M_nL_d}$ satisfying
$\norm{\zz_n-\overline E_{M_n}(\mu_n)}_2\le\eta_n$,
were arbitrary. Therefore,
\[
\lim_{\eta\downarrow0}\limsup_{M\to\infty}
\sup_{\substack{
\mu\in\cK_{\mathrm{ell}},\ \zz\in\R^{ML_d}\\
\norm{\zz-\overline E_M(\mu)}_2\le\eta
}}
\wasstwo(D_M(\zz),\mu)
=
0.\qedhere
\]
\end{proof}

\section{Supporting results for the proof of decoder stability in Proposition~\ref{prop:variable-decoder-stability}}
The proof proceeds in three steps: we first control the recovered geometry and standardized marginal, then the radial fit, and finally the particle reconstruction. This section recurrently uses the stochastic representation of elliptical laws in~\eqref{eq:elliptical-radial-representation}.

\subsection{Compactness and recovery of the geometry and marginal} 

The purpose of this subsection is to show that the geometric and standardized-marginal components of the decoder are stable under small perturbations of the sliced token. More precisely, we show that closeness of \(\zz\) to the population token \(\overline E_M(\mu)\), together with vanishing finite-resolution slicing error, implies uniform control of the recovered mean, covariance, and standardized marginal. Consequently, the recovered covariance remains uniformly nondegenerate and the fallback branch is eventually inactive. This prepares the quantities required for the radial-law reconstruction in the next subsection.

\begin{restatable}[Uniform bounds for mean and covariance]{lem-rest}{LemUniformBoundsForMeanCovar}
\label{lem:unif-bounds-mean-covar-elliptical}
Let $d\ge2$ and consider the $\wasstwo$-compact set $\cK_{\mathrm{ell}}\subset\cP_2(\R^d)$ defined in Section~\ref{sec:slicing}. For every $\mu \in \cK_{\mathrm{ell}}$, denote its mean, covariance and radial law respectively by $\mm_\mu$, $\CC_\mu$ and $\nu_{R,\mu}$. Then,
\begin{enumerate}
    \item the mean is uniformly bounded over $\cK_{\mathrm{ell}}$, namely $\sup_{\mu\in\cK_{\mathrm{ell}}}\norm{\mm_\mu}<\infty$;
    \item if $\CC_\mu \succ \0$ for all $\mu \in \cK_{\mathrm{ell}}$, there exist $0<\lambda_-\le\lambda_+<\infty$ such that $\lambda_-\II_d\preceq\CC_\mu\preceq\lambda_+\II_d, \, \forall \mu \in \cK_{\mathrm{ell}}$;
    \item the set of $\cK_{\mathrm{ell}}$-associated radial laws $\cV_R\coloneqq
 \{\nu_{R,\mu} \, | \, \mu\in\cK_{\mathrm{ell}}\}$ is $\wasstwo$-compact;
    \item the set of $\cK_{\mathrm{ell}}$-associated marginal laws $\mathcal L_{RU_1} \coloneqq \{ \mathrm{law}(RU_1) \,|\, R\sim \nu_{R,\mu}, \, \mu\in \cK_{\mathrm{ell}}, \, U_1 = \ee_1^\top \uu \text{ with } \uu \sim S^{d-1} \text{ and } \uu \perp R\}$ is $\wasstwo$-compact.
\end{enumerate}
\end{restatable}

\begin{proof}
The broad approach for proving (a) and (b)is to show that the maps $\mu \mapsto \mm_\mu$, $\mu \mapsto \lambda_{\min}(\CC_\mu)$ and $\mu \mapsto \lambda_{\max}(\CC_\mu)$ are continuous in $\cK_{\mathrm{ell}}$. Then, since $\cK_{\mathrm{ell}}$ is nonempty and $\wasstwo$-compact, these
continuous functions attain their extrema.

We use Theorem 7.12 implication i) $\implies$ iv) from \citep{villani2003topics}, which states that for a sequence of measures $\mu_n \in \cP_2(\R^d)$ and a measure $\mu\in\cP(\R^d)$,
\begin{equation}
\label{eq:villani-quad-growth-func-cont}
    \lim_{n\to\infty}\wasstwo(\mu_n, \mu) = 0 \;\implies\; \lim_{n\to\infty} \int g d\mu_n = \int g d\mu
\end{equation}
for any continuous function $g:\R^d\to\R$ such that $\abs{g(\xx)} \leq C\left[1 + \norm{\xx-\xx_0}^2\right]$ for some $\xx_0\in\R^d$ and some $C\in \R_+$. For our purposes, we define functions $g_i(\xx) = x_i$ and $g_{i,j}(\xx)=x_ix_j$ for $i, j \in [d]$ which satisfy the quadratic growth condition. Then from~\eqref{eq:villani-quad-growth-func-cont} and $g_i$ we get that $\mu\mapsto\mm_\mu$ is continuous w.r.t. $\wasstwo$ and this settles point (a). 

Similarly, letting $\CC_\mu \coloneqq \int_{\R^d} \xx\xx^\top d\mu(\xx) - \mm_\mu\mm_\mu^\top$ and considering~\eqref{eq:villani-quad-growth-func-cont} together with $g_{i,j}$ we get that $\mu\mapsto\CC_\mu$ is continuous w.r.t $\wasstwo$. Furthermore, we recall the eigenvalue bound~\citep[Corollary III.2.6]{bhatia1997matrix} for any two symmetric matrices $\AA, \BB \in \R^{d\times d}$
\begin{equation}
    \max _{1\le j\le n}|{}\lambda _{j}(\AA)-\lambda _{j}(\BB)|{}\le \|{}\AA-\BB\|{},
\end{equation}
which implies that $\lambda_{\min}$ and $\lambda_{\max}$ are
$1$-Lipschitz with respect to the operator norm.
Since $\mu\mapsto\CC_\mu$ is continuous and
$\cK_{\mathrm{ell}}$ is compact, the quantities
\[
 \lambda_-
 \defeq\min_{\mu\in\cK_{\mathrm{ell}}}
             \lambda_{\min}(\CC_\mu),
 \quad
 \lambda_+
 \defeq\max_{\mu\in\cK_{\mathrm{ell}}}
             \lambda_{\max}(\CC_\mu)
\]
are attained and finite.
Positive definiteness of every $\CC_\mu$ implies
$\lambda_->0$, proving point (b).

For proving point (c) we we show that the map $\mu \mapsto \nu_{R, \mu}$ is continuous, which implies that it will map the compact $\cK_{\mathrm{ell}}$ to a compact image, namely $\cV_R$.  Let $\mu_n, \mu \in \cP_2(\R^d)$. By Proposition 2.1 of~\citet{villani2003topics}, there exists an optimal coupling $\gamma^\star_n(\mu_n, \mu)$ for every $n$. 

Recall from~\eqref{eq:elliptical-radial-representation} that $\CC_{\mu_n}^{-1/2}(X-\mm)$ defines the law of $R\uu$, where $R\perp \uu$, and $\uu \sim S^{d-1}$. We define the push-forward maps 
\begin{equation*}
    \mathcal M_n(x)\defeq\CC_{\mu_n}^{-1/2}(x-\mm_{\mu_n}),
\quad
\mathcal M(x)\defeq\CC_{\mu}^{-1/2}(x-\mm_{\mu}),
\end{equation*}
and apply them to $\mu_n$ and $\mu$, respectively, to get the push-forward measures
\begin{equation}
\label{eq:def-whitening-law}
\bar\mu_n \defeq (\mathcal M_n)_\#\mu_n,
\quad
\bar\mu \defeq \mathcal M_\#\mu.
\end{equation}
By the definition of the wasserstein-2 distance, we have that
\begin{equation}
\label{eq:bdslkfjsldjalsjdlajdla}
    \wasstwo^2(\bar\mu_n,\bar\mu)
\le
\int
\|\mathcal M_n(x)-\mathcal M(y)\|^2
\,d\pi_n(x,y),
\end{equation}
since $\bar\gamma_n \defeq (\mathcal M_n,\mathcal M)_\#\gamma^\star_n$ is also a coupling. We process the norm on the RHS of~\eqref{eq:bdslkfjsldjalsjdlajdla}.
\begin{align}
   \norm{\mathcal M_n(x)-\mathcal M(y)}^2 &= \norm{
\CC_{\mu_n}^{-1/2}
\bigl[(x-y)-(\mm_{\mu_n}-\mm_\mu)\bigr]+
\bigl(\CC_{\mu_n}^{-1/2}-\CC_\mu^{-1/2}\bigr)
(y-\mm_\mu)
}^2 \nn\\
&\leq 4\|\CC_{\mu_n}^{-1/2}\|_{\mathrm{op}}^2
\left(
\|x-y\|^2
+
\|\mm_{\mu_n}-\mm_\mu\|^2
\right)\nn\\
&\hspace{40mm}+
2\|\CC_{\mu_n}^{-1/2}-\CC_\mu^{-1/2}\|_{\mathrm{op}}^2
\|y-\mm_\mu\|^2, \nn
\end{align}
where we used $\|a+b\|^2\le2\|a\|^2+2\|b\|^2$ and $\|Av\|\le \|A\|_{\mathrm{op}}\|v\|$. We then continue~\eqref{eq:bdslkfjsldjalsjdlajdla} as
\begin{align}
\label{eq:bdslkfjsldjalsjdlajdla1}
    \wasstwo^2(\bar\mu_n,\bar\mu)
&\le
\int
4\|\CC_{\mu_n}^{-1/2}\|_{\mathrm{op}}^2
\left(
\|x-y\|^2
+
\|\mm_{\mu_n}-\mm_\mu\|^2
\right)\nn\\
&\hspace{30mm}+
2\|\CC_{\mu_n}^{-1/2}-\CC_\mu^{-1/2}\|_{\mathrm{op}}^2
\|y-\mm_\mu\|^2
\,d\gamma^\star_n(x,y), \nn\\
&= 4\|\CC_{\mu_n}^{-1/2}\|_{\mathrm{op}}^2 \left(\wasstwo(\mu_n, \mu) + \|\mm_{\mu_n}-\mm_\mu\|^2\right) \nn \\
&\hspace{30mm}+ 2\|\CC_{\mu_n}^{-1/2}-\CC_\mu^{-1/2}\|_{\mathrm{op}}^2
\int \|y-\mm_\mu\|^2
\,d\gamma^\star_n(x,y) 
\end{align}
Now, whenever $\lim_{n\to\infty}\wasstwo(\mu_n, \mu) = 0$ points a) and b) ensure the RHS goes to zero and hence, $\lim_{n\to\infty}\wasstwo(\bar\mu_n, \bar\mu) = 0$.

Now, by our definition~\eqref{eq:def-whitening-law}, $\mu_n = \mathrm{law}(R_{\mu_n}\uu)$. Notice that since $\norm{\uu} = 1$ almost surely, we obtain $\nu_{R,\mu_n} = (\norm{\cdot})_\#\bar\mu$.
Since the $\norm{\cdot}$ is a $1$-Lipschitz map, it contracts the $\wasstwo$ distance giving
\begin{equation}
    \wasstwo(\nu_{R,\mu_n}, \nu_{R,\mu}) \leq \wasstwo(\bar\mu_n, \bar \mu),
\end{equation}
and we have our result. 

Proving point (d) follows a similar route as (c), noting that the first coordinate projection of $\uu$ is a $1$-Lipschitz map.
\end{proof}

\bigskip

\begin{restatable}[Stability of moment and marginal extraction]
{lem-rest}{MomentAndMarginalExtractionStability}
\label{lem:extraction}
There exist constants $\eta_0\in(0,1)$, $C<\infty$, and
$M_0\in\mathbb N$ such that, for every
$\eta\in(0,\eta_0]$, every $M\ge M_0$, every
$\mu\in\cK_{\mathrm{ell}}$, and every
$\zz\in\R^{ML_d}$ satisfying
$\norm{\zz-\overline E_M(\mu)}_2\le\eta$, 
\begin{enumerate}
    \item the moment, covariance, and radial law quantile reconstruction are bounded by
    \begin{equation}
\label{eq:extraction-bound}
\norm{\widehat{\mm}(\zz)-\mm_\mu}
+
\norm{\widehat{\CC}(\zz)-\CC_\mu}_F
+
\norm{
\widehat\phi_{RU_1,\zz}
-
\phi_{R_\mu U_1}
}_{\elltwo}
\le
C(\eta+b_M),
\end{equation}
where $\lim_{M\to\infty} b_M = 0$, and $C$ depends on $d$, $\lambda_+$ and $\lambda_-$ from Lemma~\eqref{lem:unif-bounds-mean-covar-elliptical}; 
    \item the decoder fallback branch is inactive;
    \item and the reconstructed covariance has uniform spectral bounds, $\frac{\lambda_-}{2}\II_d
\preceq
\widehat{\CC}(\zz)
\preceq
2\lambda_+\II_d.$
\end{enumerate}
\end{restatable}
\begin{proof}
Bounding each term will be done as a function of the total slice error, which we define as 
$\varepsilon_\ell
\coloneqq
\norm{
\phi_{\ell,\zz}
-
\Phi(\mu^{\ss_\ell})
}_{\elltwo}$  for $\ell\in[L_d]$. Let an exact population token be
$\overline{\zz}
\defeq
\overline E_M(\mu)$,
where 
$\overline{\zz}
=
[\overline{\zz}_1^\top,\ldots,\overline{\zz}_{L_d}^\top]^\top$.
By~\eqref{eq:variable-decoder-repaired-slice} and the exact-token
identity following it,
\[
\Pi_M\Phi(\mu^{\ss_\ell})
=
C_M^{-1}
\left(
\proj_M^\uparrow
\left(
\sqrt{L_d}\,\overline{\zz}_\ell
\right)
\right).
\]
Hence, using that $C_M^{-1}$ is an isometry and the nonexpansiveness of Euclideanprojections onto closed convex sets, and the token $\zz$ along with the quantile repair procedure,
\begin{align}
\norm{
\phi_{\ell,\zz}
-
\Pi_M\Phi(\mu^{\ss_\ell})
}_{\elltwo}
&=
\norm{
\proj_M^\uparrow(\sqrt{L_d}\,\zz_\ell)
-
\proj_M^\uparrow(\sqrt{L_d}\,\overline{\zz}_\ell)
}_2
\le
\sqrt{L_d}\,
\norm{
\zz_\ell-\overline{\zz}_\ell
}_2.
\label{eq:repaired-slice-token-bound}
\end{align}
By the triangle inequality, for every slicing direction $\ell \in [L_d]$,
\begin{align}
\varepsilon_\ell
&\le
\norm{
\phi_{\ell,\zz}
-
\Pi_M\Phi(\mu^{\ss_\ell})
}_{\elltwo}
+
\norm{
\Pi_M\Phi(\mu^{\ss_\ell})
-
\Phi(\mu^{\ss_\ell})
}_{\elltwo} \nn\\
&\leq \sqrt{L_d}\,
\norm{
\zz_\ell-\overline{\zz}_\ell
}_2
+
\norm{
\Pi_M\Phi(\mu^{\ss_\ell})
-
\Phi(\mu^{\ss_\ell})
}_{\elltwo},
\label{eq:dhfkshfksjdodskdc}
\end{align}
where the second inequality comes from~\eqref{eq:repaired-slice-token-bound}. Define the worst case total slicing error as 
\begin{equation}
b_M\coloneqq\sup_{\mu\in\cK_{\mathrm{ell}}}
 \left(\frac1{L_d}\sum_{\ell=1}^{L_d}
 \norm{\Pi_M\Phi(\mu^{\ss_\ell})-\Phi(\mu^{\ss_\ell})}_{\elltwo}^2\right)^{1/2}
 \label{eq:worst-case-slicing-err}
\end{equation}. 
Squaring both sides of~\eqref{eq:dhfkshfksjdodskdc}, averaging both sides over $L_d$ and taking square root, we get
\begin{align}
\left(
\frac1{L_d}
\sum_{\ell=1}^{L_d}
\varepsilon_\ell^2
\right)^{1/2}
&\le \left(
\frac1{L_d}
\sum_\ell
\left(\sqrt{L_d}\norm{
\zz_\ell-\overline{\zz}_\ell
}_2+\norm{
\Pi_M\Phi(\mu^{\ss_\ell})
-
\Phi(\mu^{\ss_\ell})
}_{\elltwo}\right)^2
\right)^{1/2}\nn \\
&\le
\left(
\sum_{\ell=1}^{L_d}
\norm{
\zz_\ell-\overline{\zz}_\ell
}_2^2
\right)^{1/2}
+
\left(
\frac1{L_d}
\sum_{\ell=1}^{L_d}
\norm{
\Pi_M\Phi(\mu^{\ss_\ell})
-
\Phi(\mu^{\ss_\ell})
}_{\elltwo}^2
\right)^{1/2}
\nn\\
&\le
\norm{\zz-\overline E_M(\mu)}_2+b_M \nn\\ 
&\leq \eta + b_M,
\label{eq:slice-perturbation}
\end{align}
where the second inequality comes from applying Minkowski's inequality in $\R^{L_d}$ and the third inequality comes from the definitions of $\zz$, $\overline\zz$ and the $\ell_2$-norm, and~\eqref{eq:worst-case-slicing-err}. Define the RHS of~\eqref{eq:slice-perturbation} as $e_M \coloneqq \eta+b_M$.

Next we show that $\elltwo$ closeness of the quantiles implies closeness of the means. We first bound the error in the recovered directional means.
By~\eqref{eq:variable-decoder-directional-moments} and the step-function
representation of $\phi_{\ell,\zz}$,
\[
m_{\ss_\ell}(\zz)
=
\frac1M\sum_{i=1}^M a_{\ell,i}(\zz)
=
\int_0^1 \phi_{\ell,\zz}(u)\,du.
\]
On the other hand, applying
\eqref{eq:distrib-of-quantile-of-uniform-rv-is-true-distrib}
to the projected law $\mu^{\ss_\ell}$ gives
\[
\int_0^1 \Phi(\mu^{\ss_\ell})(u)\,du
=
\Exp_{\mu^{\ss_\ell}}[X]
=
\dotprod{\ss_\ell}{\mm_\mu}.
\]
Therefore, using Cauchy--Schwarz and
$\norm{\1}_{\elltwo}=1$, we have 
\begin{align}
\abs{
m_{\ss_\ell}(\zz)
-
\dotprod{\ss_\ell}{\mm_\mu}
}
&=
\left|
\int_0^1
\left(
\phi_{\ell,\zz}(u)
-
\Phi(\mu^{\ss_\ell})(u)
\right)
\,du
\right|
\le
\norm{
\phi_{\ell,\zz}
-
\Phi(\mu^{\ss_\ell})
}_{\elltwo}
=
\varepsilon_\ell.
\label{eq:directional-mean-error}
\end{align}
We use these directional moment bounds to control the reconstructed
mean. By the definition of $\widehat{\mm}(\zz)$ and
\eqref{eq:directional-mean-error},
\begin{align}
\norm{\widehat{\mm}(\zz)-\mm_\mu}^2
&=
\sum_{i=1}^d
\abs{
m_{\ee_i}(\zz)-\dotprod{\ee_i}{\mm_\mu}
}^2 \le
\sum_{\ell=1}^{L_d}\varepsilon_\ell^2
\le
L_d e_M^2,
\label{eq:mean-reconstruction-error}
\end{align}
where the last inequality follows from the definition of $e_M$ following
\eqref{eq:slice-perturbation}. Let constant $C_1 = \sqrt{L_d}$.

Turning to the covariance, we first control the recovered directional variances. By
\eqref{eq:variable-decoder-directional-moments} and the step-function
representation of $\phi_{\ell,\zz}$, and by \eqref{eq:distrib-of-quantile-of-uniform-rv-is-true-distrib}, respectively, we have
\begin{equation*}
c_{\ss_\ell}(\zz)
=
\left\|
\phi_{\ell,\zz}
-
m_{\ss_\ell}(\zz)\1
\right\|_{\elltwo}, \qquad \sqrt{\ss_\ell^\top\CC_\mu\ss_\ell}
=
\left\|
\Phi(\mu^{\ss_\ell})
-
\dotprod{\ss_\ell}{\mm_\mu}\1
\right\|_{\elltwo}.
\end{equation*}
Hence, by the reverse triangle inequality,
\begin{align}
\left|
c_{\ss_\ell}(\zz)
-
\sqrt{\ss_\ell^\top\CC_\mu\ss_\ell}
\right|
&\le
\left\|
\phi_{\ell,\zz}
-
m_{\ss_\ell}(\zz)\1
-
\Phi(\mu^{\ss_\ell})
+
\dotprod{\ss_\ell}{\mm_\mu}\1
\right\|_{\elltwo}
\nn\\
&\le
\norm{
\phi_{\ell,\zz}
-
\Phi(\mu^{\ss_\ell})
}_{\elltwo}
+
\abs{
m_{\ss_\ell}(\zz)
-
\dotprod{\ss_\ell}{\mm_\mu}
}
\nn\\
&\le
2\varepsilon_\ell,
\label{eq:directional-std-error}
\end{align}
where the last inequality follows from
\eqref{eq:directional-mean-error}. We go from standard deviations to variances using
\eqref{eq:directional-std-error},
\begin{align}
\abs{
c_{\ss_\ell}^2(\zz)
-
\ss_\ell^\top\CC_\mu\ss_\ell
}
&=
\left|
c_{\ss_\ell}(\zz)
-
\sqrt{\ss_\ell^\top\CC_\mu\ss_\ell}
\right|
\left(
c_{\ss_\ell}(\zz)
+
\sqrt{\ss_\ell^\top\CC_\mu\ss_\ell}
\right)
\nn\\
&\le
2\varepsilon_\ell
\left(
c_{\ss_\ell}(\zz)
+
\sqrt{\ss_\ell^\top\CC_\mu\ss_\ell}
\right).
\end{align}
By Lemma~\ref{lem:unif-bounds-mean-covar-elliptical},
$\ss_\ell^\top\CC_\mu\ss_\ell
\le
\lambda_+$ over $\cK_{\mathrm{ell}}$.
Moreover, \eqref{eq:directional-std-error} implies
$c_{\ss_\ell}(\zz)
\le
\sqrt{\ss_\ell^\top\CC_\mu\ss_\ell}
+
2\varepsilon_\ell
\le
\sqrt{\lambda_+}
+
2\varepsilon_\ell$, and therefore,
\begin{equation}
\label{eq:directional-variance-error}
\abs{
c_{\ss_\ell}^2(\zz)
-
\ss_\ell^\top\CC_\mu\ss_\ell
}
\le
4\varepsilon_\ell
\left(
\sqrt{\lambda_+}
+
\varepsilon_\ell
\right).
\end{equation}

We now use the directional moment bounds to control the reconstructed covariance.  Define for each $\ell\in[L_d]$
the quantity $\delta_\ell
\coloneqq
c_{\ss_\ell}^2(\zz)
-
\ss_\ell^\top\CC_\mu\ss_\ell$. By~\eqref{eq:directional-variance-error},
$\delta_\ell^2
\le
32\lambda_+\varepsilon_\ell^2
+
32\varepsilon_\ell^4$
and summing over $\ell$ gives
\begin{align}
\sum_{\ell=1}^{L_d}\delta_\ell^2
&\le
32\lambda_+
\sum_{\ell=1}^{L_d}\varepsilon_\ell^2
+
32
\sum_{\ell=1}^{L_d}\varepsilon_\ell^4
\le
32\lambda_+L_d e_M^2
+
32L_d^2e_M^4,
\label{eq:directional-variance-total-error}
\end{align}
where we used
$\sum_{\ell=1}^{L_d}\varepsilon_\ell^2
\le
L_d e_M^2$
from~\eqref{eq:slice-perturbation}, together with
$\sum_{i=1}^n a_i^4
\le
\left(\sum_{i=1}^n a_i^2\right)^2$.

We now choose constants. Fix $\eta_0 < 1/2$. From Proposition~\ref{lem:cell-averages} we know there exists an $M_1$ such that $\forall M \geq M_1$, $b_M \le \eta_0$. Then, for every $\eta \leq \eta_0$ and therefore $e_M = \eta + b_M \le 2\eta_0 < 1$. Then, the RHS of~\eqref{eq:directional-variance-total-error} is in $\bigO{e_M^2}$ and there exists a constant $C_2 = C_2(d, \lambda_+)<\infty$, such that
\begin{equation}
\label{eq:directional-variance-total-error-linear}
\left(
\sum_{\ell=1}^{L_d}\delta_\ell^2
\right)^{1/2}
\le
C_2e_M.
\end{equation}
Note that $C_2$ is independent of
$M$, $\mu$, and $\zz$. 

We next transfer this bound to the reconstructed covariance matrix $\CC^0(\zz)$ defined in~\eqref{eq:temporary-covar-mat}.
For the diagonal entries, 
\[
[\CC^0(\zz)-\CC_\mu]_{ii}
=
\delta_{\ee_i}.
\]
For $i<j$, letting
$\ss_{ij}=(\ee_i+\ee_j)/\sqrt2$, the covariance reconstruction formula
and the identity
\[
\ss_{ij}^\top\CC_\mu\ss_{ij}
=
\frac12
\left(
[\CC_\mu]_{ii}
+
[\CC_\mu]_{jj}
+
2[\CC_\mu]_{ij}
\right)
\]
give
$[\CC^0(\zz)-\CC_\mu]_{ij}
=
\delta_{\ss_{ij}}
-
\frac12
\left(
\delta_{\ee_i}
+
\delta_{\ee_j}
\right)$.
Therefore we have 
$\abs{
[\CC^0(\zz)-\CC_\mu]_{ij}
}^2
\le
3\left(
\delta_{\ss_{ij}}^2
+
\delta_{\ee_i}^2
+
\delta_{\ee_j}^2
\right)$.
Summing over all entries finally yields
\begin{equation}
\label{eq:raw-covariance-error}
\norm{\CC^0(\zz)-\CC_\mu}_F
\le
C_3(d)\left(
\sum_{\ell=1}^{L_d}\delta_\ell^2
\right)^{1/2}
\le
C_3(d)C_2e_M,
\end{equation}
where $C_3(d)<\infty$ is a dimension dependent factor that comes out of summing over all matrix entries. To pass the bound back onto $\widehat \CC(\zz)$ recall that it is the Euclidean projection of
$\CC^0(\zz)$ onto $\mathbb S_+^d$ by
\eqref{eq:variable-decoder-psd-projection}, that
$\CC_\mu\in\mathbb S_+^d$, and that the Euclidean projection is nonexpansive. We get
\begin{equation}
\label{eq:covariance-reconstruction-error}
\norm{\widehat{\CC}(\zz)-\CC_\mu}_F
\le
\norm{\CC^0(\zz)-\CC_\mu}_F
\le
C_3(d)C_2e_M.
\end{equation}
Therefore, we have covered the first two terms of our target inequality. 

At this point, we interrupt the proof of point~(a) to prove point~(c),
since it is convenient. Using the operator norm inequality and
\eqref{eq:covariance-reconstruction-error}, we have
\[
\norm{\widehat{\CC}(\zz)-\CC_\mu}_{\mathrm{op}}
\le
\norm{\widehat{\CC}(\zz)-\CC_\mu}_{F}
\le
C_3(d)C_2 e_M.
\]
Since $e_M\le 2\eta_0$ for every $\eta\in(0,\eta_0]$ and every
$M\ge M_0$, we choose $\eta_0>0$ sufficiently small so that
$2C_3(d)C_2\eta_0
\le
\frac{\lambda_-}{2}$.
It then follows that
$\norm{\widehat{\CC}(\zz)-\CC_\mu}_{\mathrm{op}}
\le
\frac{\lambda_-}{2}$ and therefore
\[
\CC_\mu-\frac{\lambda_-}{2}\II_d
\preceq
\widehat{\CC}(\zz)
\preceq
\CC_\mu+\frac{\lambda_-}{2}\II_d.
\]
By Lemma~\ref{lem:unif-bounds-mean-covar-elliptical}, we have that 
$\lambda_-\II_d
\preceq
\CC_\mu
\preceq
\lambda_+\II_d$,
and therefore
\begin{equation}
\label{eq:extraction-geometry}
\frac{\lambda_-}{2}\II_d
\preceq
\widehat{\CC}(\zz)
\preceq
\left(\lambda_+ + \frac{\lambda_-}{2}\right)\II_d
\preceq
2\lambda_+\II_d.
\end{equation}
With this, we have proven pont (c). Note that at this stage, the choice of $\eta_0$ has been updated to $\eta_0
\le
\min\left\{
\frac12,\,
\frac{\lambda_-}{4C_3(d)C_2}
\right\}$. 

We continue with bounding the third term in the LHS of point (a). We recall that: first, in computing $\phi^0_{\zz}$ in~\eqref{eq:variable-decoder-pooled-quantile} we divide by $\beta(\zz)=\sum_{\ell=1}^{L_d}\widehat c_\ell^2(\zz)$. Under the conditions of this lemma, $\beta(\zz)$ is positive by using $\widehat c_\ell(\zz)
=
\sqrt{
\ss_\ell^\top\widehat{\CC}(\zz)\ss_\ell
}$,
and $\norm{\ss_\ell}=1$ in the lower bound of
\eqref{eq:extraction-geometry}
\begin{equation}
\widehat c_\ell^2(\zz)
=
\ss_\ell^\top\widehat{\CC}(\zz)\ss_\ell
\ge
\frac{\lambda_-}{2}.
\label{eq:lksdjhflkshdwehdowhohfw}
\end{equation}
Therefore, $\beta(\zz) \geq \frac{L_d\lambda_-}{2}$. Second, by~\eqref{eq:extraction-geometry},
$\widehat c_\ell(\zz)\le\sqrt{2\lambda_+}$. Third, define the true directional scale by
$c_{\ell,\mu}
\defeq
\sqrt{\ss_\ell^\top\CC_\mu\ss_\ell}$.
Then, we have the next bound on the standard deviation error of $\widehat c_\ell(\zz)$,
\begin{align}
\abs{
\widehat c_\ell(\zz)-c_{\ell,\mu}
}
&=
\frac{
\abs{
\widehat c_\ell^2(\zz)-c_{\ell,\mu}^2
}
}{
\widehat c_\ell(\zz)+c_{\ell,\mu}
}\nn\\[2mm]
&=
\frac{
\abs{
\ss_\ell^\top
\bigl(\widehat{\CC}(\zz)-\CC_\mu\bigr)
\ss_\ell
}
}{
\widehat c_\ell(\zz)+c_{\ell,\mu}
}\nn\\
&\leq \frac{
\norm{\widehat{\CC}(\zz)-\CC_\mu}_{\mathrm{op}}
}{
\sqrt{\lambda_-}
}\nn \\
&\leq \frac{C_3(d)C_2}{\sqrt{\lambda_-}} e_M,
\label{eq:dldsdlhdkndasd}
\end{align}
where we used via
Lemma~\ref{lem:unif-bounds-mean-covar-elliptical} that 
$\widehat c_\ell(\zz)+c_{\ell,\mu}
\ge
\sqrt{\lambda_-} + \frac{\sqrt{\lambda_-}}{2}\geq \sqrt{\lambda_-}$. Finally, for simplicity, we write
$\phi_\mu
\coloneqq
\phi_{R_\mu U_1}$.
Recall from~\eqref{eq:elliptical-common-standardized-quantile} that
$\Phi(\mu^{\ss_\ell})
=
\dotprod{\ss_\ell}{\mm_\mu}\1
+
c_{\ell,\mu}\phi_\mu$.
Furthermore, the covariance normalization
$\Exp[R_\mu^2]=d$ and
$\Exp[U_1^2]=1/d$ imply
\begin{equation}
\label{eq:true-standardized-quantile-norm}
\norm{\phi_\mu}_{\elltwo}^2
=
\Exp[(R_\mu U_1)^2]
=
1.
\end{equation}

We're now ready to estimate the discrepancy between $\phi_\mu$ and $\phi_{\zz}^0$ defined in
\eqref{eq:variable-decoder-pooled-quantile}, which  gives
\begin{align}
\norm{\phi_{\zz}^0-\phi_\mu}_\elltwo \nn
& \\
&\hspace{-20mm}=\norm{\frac1{\beta(\zz)}
\sum_{\ell=1}^{L_d}
\widehat c_\ell(\zz)
\Big[
\phi_{\ell,\zz}
-
\Phi(\mu^{\ss_\ell})
+
\dotprod{\ss_\ell}{
\mm_\mu-\widehat{\mm}(\zz)
}\1
+
\bigl(
c_{\ell,\mu}-\widehat c_\ell(\zz)
\bigr)\phi_\mu
\Big]}_\elltwo \nn \\
&\hspace{-20mm}\leq \frac1{\beta(\zz)}
\sum_{\ell=1}^{L_d}
\widehat c_\ell(\zz)
\Bigg(
\norm{
\phi_{\ell,\zz}
-
\Phi(\mu^{\ss_\ell})
}_{\elltwo}
\nn\\
&\qquad
+
\abs{
\dotprod{\ss_\ell}{
\mm_\mu-\widehat{\mm}(\zz)
}
}
\norm{\1}_{\elltwo}
+
\abs{
c_{\ell,\mu}-\widehat c_\ell(\zz)
}
\norm{\phi_\mu}_{\elltwo}
\Bigg) \nn\\
&\hspace{-20mm}= \frac1{\beta(\zz)}
\sum_{\ell=1}^{L_d}
\widehat c_\ell(\zz)
\Bigg(
\varepsilon_\ell
+
\abs{
\dotprod{\ss_\ell}{
\mm_\mu-\widehat{\mm}(\zz)
}
}
+
\abs{
c_{\ell,\mu}-\widehat c_\ell(\zz)
}
\Bigg) \nn\\
&\hspace{-20mm}\leq \frac1{\beta(\zz)}
\sum_{\ell=1}^{L_d}
\widehat c_\ell(\zz)
\Bigg(
\varepsilon_\ell
+
 \|\widehat\mm-\mm_\mu\|
+
\abs{
c_{\ell,\mu}-\widehat c_\ell(\zz)
}
\Bigg) \nn \\
&\hspace{-20mm}\le
\frac{2\sqrt{2\lambda_+}}{L_d\lambda_-}
\left[
\sum_{\ell=1}^{L_d}\varepsilon_\ell
+
L_d\norm{\widehat\mm-\mm_\mu}
+
\sum_{\ell=1}^{L_d}
\abs{c_{\ell,\mu}-\widehat c_\ell}
\right]
\label{eq:pooled-marginal-error-expansion}
\end{align}
where we applied the triangle inequality, and the final equality follows from definitions and the aforeproven properties and bounds. We upper bound the remaining quantities. 

We know from before that
$\left(
\frac1{L_d}\sum_{\ell=1}^{L_d}\varepsilon_\ell^2
\right)^{1/2}
\le e_M$. Cauchy--Schwarz then gives
\[
\sum_{\ell=1}^{L_d}\varepsilon_\ell
\le
\sqrt{L_d}
\left(
\sum_{\ell=1}^{L_d}\varepsilon_\ell^2
\right)^{1/2}
\le
L_d e_M.
\]
For the second term in the sum we use the bound~\eqref{eq:mean-reconstruction-error}.Finally, for the third term, we use~\eqref{eq:dldsdlhdkndasd} to get
\[
\sum_{\ell=1}^{L_d}
\abs{\widehat c_\ell-c_{\ell,\mu}}
\le
L_d
\frac{C_3(d)C_2}{\sqrt{\lambda_-}}e_M.
\]
Substituting everything gives
\[
\begin{aligned}
\norm{\phi_{\zz}^0-\phi_\mu}_{\elltwo}
&\le
\frac{2\sqrt{2\lambda_+}}{L_d\lambda_-}
\left[
L_d e_M
+
L_d\sqrt{L_d}\,e_M
+
L_d\frac{C_3(d)C_2}{\sqrt{\lambda_-}}e_M
\right]
\\
&=
\frac{2\sqrt{2\lambda_+}}{\lambda_-}
\left(
1+\sqrt{L_d}
+\frac{C_3(d)C_2}{\sqrt{\lambda_-}}
\right)e_M,
\end{aligned}
\]
and for simplicity we define $C_4
\coloneqq
\frac{2\sqrt{2\lambda_+}}{\lambda_-}
\left(
1+\sqrt{L_d}
+\frac{C_3(d)C_2}{\sqrt{\lambda_-}}
\right)$.

Since $U_1\overset{d}{=}-U_1$, the law of $R_\mu U_1$ is symmetric
about zero, and therefore
$\phi_\mu(u)
=
-\phi_\mu(1-u)$
for almost every $u\in(0,1)$.
Thus the symmetrization in
\eqref{eq:variable-decoder-symmetrization} leaves $\phi_\mu$
unchanged. Using the triangle inequality and the fact that
$u\mapsto1-u$ preserves the $\elltwo$ norm,
\begin{align}
\norm{
\phi_{\zz}^{\rm sym}-\phi_\mu
}_{\elltwo}
&\le
\norm{
\phi_{\zz}^0-\phi_\mu
}_{\elltwo}
\le
C_4e_M.
\label{eq:symmetrized-marginal-error}
\end{align}

We now prove point~(b), namely that the fallback branch is inactive.
Since $e_M\le 2\eta_0$, we may choose $\eta_0>0$ sufficiently
small so that
$2C_4\eta_0\le\frac12$.
Hence, using
$\norm{\phi_\mu}_{\elltwo}=1$ from
\eqref{eq:true-standardized-quantile-norm}, the reverse triangle
inequality and~\eqref{eq:symmetrized-marginal-error},
\[
\norm{\phi_{\zz}^{\rm sym}}_{\elltwo}
\ge
\norm{\phi_\mu}_{\elltwo}
-
\norm{\phi_{\zz}^{\rm sym}-\phi_\mu}_{\elltwo}
\ge
1-C_4e_M
\ge
\frac12.
\]

Moreover, by~\eqref{eq:lksdjhflkshdwehdowhohfw},
$\beta(\zz)
\ge
\frac{L_d\lambda_-}{2}$.
Since $\kappa_M\to0$ by~\eqref{eq:schedules}, we may increase
$M_0$, if necessary, so that for every $M\ge M_0$,
\[
\kappa_M
<
\min\left\{
\frac{L_d\lambda_-}{2},
\frac12
\right\}.
\]
Therefore, for every $\eta\in(0,\eta_0]$ and every $M\ge M_0$,
$\beta(\zz)>\kappa_M,\;
\norm{\phi_{\zz}^{\rm sym}}_{\elltwo}>\kappa_M$,
and both conditions required for the non-fallback branch are
satisfied.

Finally, using~\eqref{eq:variable-decoder-standardized-quantile},
\eqref{eq:true-standardized-quantile-norm}, and the reverse triangle
inequality,
\begin{align}
\norm{
\widehat\phi_{RU_1,\zz}-\phi_\mu
}_{\elltwo}
&\le
\norm{
\frac{\phi_{\zz}^{\rm sym}}
{\norm{\phi_{\zz}^{\rm sym}}_{\elltwo}}
-
\phi_{\zz}^{\rm sym}
}_{\elltwo}
+
\norm{
\phi_{\zz}^{\rm sym}-\phi_\mu
}_{\elltwo}
\nn\\
&=
\abs{
1-\norm{\phi_{\zz}^{\rm sym}}_{\elltwo}
}
+
\norm{
\phi_{\zz}^{\rm sym}-\phi_\mu
}_{\elltwo}
\nn\\
&\le
2
\norm{
\phi_{\zz}^{\rm sym}-\phi_\mu
}_{\elltwo}\nn\\
&\le
C_5e_M.
\label{eq:standardized-marginal-error}
\end{align}

Combining
\eqref{eq:mean-reconstruction-error},
\eqref{eq:covariance-reconstruction-error}, and
\eqref{eq:standardized-marginal-error}, and enlarging the constant
if necessary, gives
\[
\norm{\widehat{\mm}(\zz)-\mm_\mu}
+
\norm{\widehat{\CC}(\zz)-\CC_\mu}_F
+
\norm{
\widehat\phi_{RU_1,\zz}-\phi_{R_\mu U_1}
}_{\elltwo}
\le
Ce_M,
\]
which proves~\eqref{eq:extraction-bound}.
\end{proof}

\subsection{From marginal comparison to radial-law stability}
The radial optimizer~\eqref{eq:variable-decoder-radial-fit} is not minimizing \(\wasstwo\), but only differences of CDF values at finitely many thresholds. Consequently,  for fixed \(M\), two very different probability laws can still agree at those finitely many points. We therefore need a continuous-law distance sitting between the finite objective and the convergence of distributions. To this end, we introduce the quantity $\Delta: \mathcal P([0,\infty))\times \mathcal P([0,\infty)) \to [0, \infty)$ given by
\begin{equation}
    \label{eq:new-metric}
\Delta(\mu, \nu) \defeq \int_0^\infty
\bigl(F_\mu(x)-F_\nu(x)\bigr)^2
\frac{2\,dx}{\pi(1+x^2)},  
\end{equation}
where $F_\mu$ is the CDF of a measure $\mu$. We next show this is a metric for measures supported on $[0,\infty)$.

\begin{restatable}[CDF distance and thresholds]
{lem-rest}{CDFDiscrepancyAndTangentThresholds}
\label{lem:cdf}
The function $\Delta$ in~\eqref{eq:new-metric} is a metric $\mathcal P([0,\infty))$ and induces weak convergence. Furthermore, for $\mu,\nu\in\cP_2([0,\infty))$,
\begin{equation}
\Delta(\mu,\nu)^2
\le
\frac{2}{\pi}\wasstwo(\mu,\nu).
\end{equation}
Finally, the error between the metric $\Delta$ and its discrete approximation evaluated at thresholds~\eqref{eq:choice-of-x-tangent} is uniformly bounded for any fixed $M$,
\begin{equation}
\sup_{\mu,\nu\in\cP([0,\infty))}
\left|
\Delta(\mu,\nu)^2
-
\frac1{K_M}\sum_{k=1}^{K_M}
\bigl(F_\mu(x_{k,M})-F_\nu(x_{k,M})\bigr)^2
\right|
\le
\frac4{K_M}.
\end{equation}
\end{restatable}

\begin{proof}
    \textbf{First, we show that $\Delta$ is a
metric that metrizes weak
convergence on $\cP([0,\infty))$}.  From definition~\eqref{eq:new-metric} of $\Delta$, nonnegativity and symmetry are immediate. Moreover, since $\Delta$ is
the weighted $L^2$ distance between the two CDFs, the $L^2$ triangle
inequality gives, for every
$\mu,\nu,\lambda\in\cP([0,\infty))$,
\[
\Delta(\mu,\lambda)
\le
\Delta(\mu,\nu)+\Delta(\nu,\lambda).
\]
Finally, we need to verify that $\Delta(\mu,\nu)=0$ implies $\mu=\nu$.
Since the weight
$x\longmapsto \frac{2}{\pi(1+x^2)} > 0$
on $[0,\infty)$, the equality
$\Delta(\mu,\nu)=0$ implies $F_\mu(x)=F_\nu(x)$
for Lebesgue-almost every $x\ge0$. Since both CDFs are nondecreasing
and right-continuous, equality almost everywhere implies equality
everywhere. Hence $F_\mu=F_\nu$, and therefore $\mu=\nu$. Thus
$\Delta$ is a metric.

We next show that this metric induces weak convergence. Suppose first
that $\mu_n\overset{d}{\longrightarrow}\mu$.
By the CDF characterization of weak convergence,
$F_{\mu_n}(x)\longrightarrow F_\mu(x)$
at every continuity point $x$ of $F_\mu$. A CDF has at most countably
many discontinuities, so this convergence holds for Lebesgue-almost
every $x\ge0$. Moreover, since $F_\mu, F_\nu \in [-1,1]$,
\[
0\le
\bigl(F_{\mu_n}(x)-F_\mu(x)\bigr)^2
\frac{2}{\pi(1+x^2)}
\le
\frac{2}{\pi(1+x^2)},
\]
Since $\frac{2}{\pi(1+x^2)}$ is integrable, the dominated
convergence theorem gives $\lim_{n\to\infty}\Delta(\mu_n,\mu)=0$.

In reverse, suppose that $\lim_{n\to\infty}\Delta(\mu_n,\mu)=0$.
We show that
$\lim_{n\to\infty}F_{\mu_n}(x)= F_\mu(x)$
at every continuity point $x>0$ of $F_\mu$. By contradiction, suppose the latter doesm't hold. Then,
there exist an $x$, an $\varepsilon>0$, and a subsequence, still
denoted by $\mu_n$, such that
$\abs{F_{\mu_n}(x)-F_\mu(x)}
\ge\varepsilon$
for every $n$.

Consider first the case
$F_{\mu_n}(x)\ge F_\mu(x)+\varepsilon$.
Since $F_\mu$ is continuous at $x$, there exists $h>0$ such that
$F_\mu(x+h)-F_\mu(x)<\varepsilon/2$.
For every $y\in[x,x+h]$, monotonicity gives
\[
F_{\mu_n}(y)\ge F_{\mu_n}(x)
\ge F_\mu(x)+\varepsilon,
\quad \text{and}\quad 
F_\mu(y)\le F_\mu(x+h)
<
F_\mu(x)+\frac{\varepsilon}{2}.
\]
Subtracting, 
$F_{\mu_n}(y)-F_\mu(y)
\ge\frac{\varepsilon}{2}$ for $y\in[x,x+h]$.
It follows that, uniformly in $n$,
\[
\Delta(\mu_n,\mu)^2
\ge
\frac{\varepsilon^2}{4}
\int_x^{x+h}
\frac{2\,dy}{\pi(1+y^2)}
>0,
\]
which contradicts
$\Delta(\mu_n,\mu)\to0$.

The case
$F_{\mu_n}(x)\le F_\mu(x)-\varepsilon$
is analogous. Therefore
$F_{\mu_n}(x)\longrightarrow F_\mu(x)$
at every positive continuity point of $F_\mu$.

If $0$ is also a continuity point of $F_\mu$, then
$F_\mu(0)=0$, since the measures are supported on $[0,\infty)$.
For every positive continuity point $x$,
\[
0\le F_{\mu_n}(0)\le F_{\mu_n}(x).
\]
Taking $n\to\infty$ and then letting positive continuity points
$x\downarrow0$ gives
\[
F_{\mu_n}(0)\longrightarrow0=F_\mu(0).
\]
Thus the CDFs converge at every continuity point of $F_\mu$, and the
CDF characterization of weak convergence yields $\mu_n \overset{d}{\rightarrow} \mu$~\citep[Section~2]{billingsley1999convergence}.

\medskip 

\textbf{We now prove the $\wasstwo$ bound}. 
Let $\mu,\nu\in\cP_2([0,\infty))$, and let $(X,Y)$ be any coupling of
$\mu$ and $\nu$. We want to bout the CDF difference by a function of the coupling, so that we can transition to a $\wasstwo$ distance-based bound. Since $\abs{F_\mu(x)-F_\nu(x)}\le1$, we have
\[
\bigl(F_\mu(x)-F_\nu(x)\bigr)^2 \leq \abs{F_\mu(x)-F_\nu(x)}
=
\abs{
\Exp\!\left[
\1_{\{X\le x\}}-\1_{\{Y\le x\}}
\right]
}
\le
\Exp\!\left[
\abs{
\1_{\{X\le x\}}-\1_{\{Y\le x\}}
}
\right],
\]
Furthermore,
$\frac{1}{1+x^2}\le1$ on $[0,\infty)$, and using Tonelli's theorem to swap expectation and integration,
\begin{align*}
\Delta(\mu,\nu)^2
&=
\int_0^\infty
\bigl(F_\mu(x)-F_\nu(x)\bigr)^2
\frac{2\,dx}{\pi(1+x^2)}
\\
&\le
\frac2\pi
\int_0^\infty
\abs{F_\mu(x)-F_\nu(x)}\,dx
\\
&\le
\frac2\pi
\int_0^\infty
\Exp\!\left[
\abs{
\1_{\{X\le x\}}-\1_{\{Y\le x\}}
}
\right]\,dx.\\
&\le
\frac2\pi
\Exp
\int_0^\infty
\abs{
\1_{\{X\le x\}}-\1_{\{Y\le x\}}
}\,dx.
\end{align*}
For each realization of \((X, Y)\), the integral argument
is \(1\) only when \(x\) lies between the respective realized values and is \(0\) otherwise. Therefore,
$\int_0^\infty
\abs{
\1_{\{X\le x\}}-\1_{\{Y\le x\}}
}\,dx
=
\abs{X-Y}$,
and hence
\[
\Delta(\mu,\nu)^2
\le
\frac2\pi\Exp\abs{X-Y} \le \frac2\pi\left(\Exp\abs{X-Y}^2\right)^{1/2},
\]
where the final inequality is an application of Cauchy--Schwarz. Since the coupling $(X,Y)$ was arbitrary, taking the infimum over all
couplings yields
$\Delta(\mu,\nu)^2
\le
\frac2\pi\wasstwo(\mu,\nu)$,
which proves our second point.

\textbf{Finally, we prove the uniform quadrature bound.}
Our goal is to compare the continuous discrepancy
$\Delta(\mu,\nu)^2$ with the finite CDF objective evaluated at the
thresholds~\eqref{eq:choice-of-x-tangent}. We use
a tangent change of variables to rewrite $\Delta(\mu,\nu)^2$ as an
integral over $(0,1)$. Under this transformation, the thresholds
$x_{k,M}$ correspond exactly to the midpoints of a uniform partition
of $(0,1)$, like the one we use in~\eqref{eq:empirical-partition-intervals}. We can therefore interpret the finite CDF objective as a
midpoint approximation of this integral and bound its error using the
monotonicity of the two CDFs.

In the definition of $\Delta$~\eqref{eq:new-metric} we make the change of variables $x
=
\tan\!\left(\frac{\pi t}{2}\right),\,
t\in(0,1)$ and get
\begin{equation}
    \Delta(\mu,\nu)^2
=
\int_0^1
\left[
F_\mu\!\left(\tan\!\frac{\pi t}{2}\right)
-
F_\nu\!\left(\tan\!\frac{\pi t}{2}\right)
\right]^2
dt.
\end{equation}
We partition the integration interval $[0,1]$ into the intervals
$I_{k,M}
=
\left[
\frac{k-1}{K_M},
\frac{k}{K_M}
\right]$, $k\in[K_M]$,
and denote the midpoint of $I_{k,M}$ by
$t_{k,M}
=
\frac{k-\frac12}{K_M}$.
By the definition of the tangent thresholds in
\eqref{eq:choice-of-x-tangent},
\[
x_{k,M}
=
\tan\!\left(
\frac{\pi t_{k,M}}{2}
\right),
\]
It is then easy to see that the quantity
$\frac1{K_M}
\sum_{k=1}^{K_M}
\bigl(
F_\mu(x_{k,M})-F_\nu(x_{k,M})
\bigr)^2$
is precisely the midpoint approximation of
the integral defining $\Delta(\mu,\nu)^2$.

We now bound the midpoint approximation error. First, for $t \in [0,1)$ define
\begin{equation}
    g_{\mu,\nu}(t)
\defeq
\left(F_\mu\!\left(\tan\!\frac{\pi t}{2}\right) - F_\nu\!\left(\tan\!\frac{\pi t}{2}\right)\right)^2,
\end{equation}
Fix
$k\in[K_M]$ and write
$a_{k,M}
\coloneqq
\frac{k-1}{K_M}$,
$b_{k,M}
\coloneqq
\frac{k}{K_M}$.
For every $t\in I_{k,M}$
\begin{align*}
\abs{
g_{\mu,\nu}(t)
-
g_{\mu,\nu}(t_{k,M})
}
&=
\abs{
\left(F_\mu\!\left(\tan\!\frac{\pi t}{2}\right) - F_\nu\!\left(\tan\!\frac{\pi t}{2}\right)\right)^2
-
\left(F_\mu\!\left(\tan\!\frac{\pi t_{k,M}}{2}\right) - F_\nu\!\left(\tan\!\frac{\pi t_{k,M}}{2}\right)\right)^2
}
\\
&\le 2\abs{
F_\mu\!\left(\tan\!\frac{\pi t}{2}\right) - F_\nu\!\left(\tan\!\frac{\pi t}{2}\right)
-
\left(F_\mu\!\left(\tan\!\frac{\pi t_{k,M}}{2}\right) - F_\nu\!\left(\tan\!\frac{\pi t_{k,M}}{2}\right)\right)
}\nn\\
&\le 2\abs{
F_\mu\!\left(\tan\!\frac{\pi t}{2}\right) - F_\mu\!\left(\tan\!\frac{\pi t_{k,M}}{2}\right) } + 2\abs{F_\nu\!\left(\tan\!\frac{\pi t}{2}\right)
-
F_\nu\!\left(\tan\!\frac{\pi t_{k,M}}{2}\right)
},
\end{align*}
where we used $\abs{a^2-b^2}
=
\abs{a-b}\abs{a+b}
\le
2\abs{a-b}$ for $a,b\in[-1,1]$. Since $F_\mu, F_\nu$ are nondecreasing and the tangent function increases on $(0,\pi/2)$, and $t,t_{k,M}\in I_{k,M}$, we have that 
\begin{align*}
\begin{cases}
\abs{
F_\mu\!\left(\tan\!\frac{\pi t}{2}\right) - F_\mu\!\left(\tan\!\frac{\pi t_{k,M}}{2}\right) }
\le
F_\mu\!\left(\tan\!\frac{\pi b_{k,M}}{2}\right)-F_\mu\!\left(\tan\!\frac{\pi a_{k,M}}{2}\right),
\\[3mm]
\abs{F_\nu\!\left(\tan\!\frac{\pi t}{2}\right)
-
F_\nu\!\left(\tan\!\frac{\pi t_{k,M}}{2}\right)}
\le
F_\nu\!\left(\tan\!\frac{\pi b_{k,M}}{2}\right)-F_\nu\!\left(\tan\!\frac{\pi a_{k,M}}{2}\right).
\end{cases}
\end{align*}

Consequently, in our target quantity for interval $I_{k,M}$,
\begin{align*}
\left|
\int_{I_{k,M}}
g_{\mu,\nu}(t)\,dt
-
\frac1{K_M}
g_{\mu,\nu}(t_{k,M})
\right|
&=
\left|
\int_{I_{k,M}}
\left(
g_{\mu,\nu}(t)
-
g_{\mu,\nu}(t_{k,M})
\right)dt
\right|
\\
&\le
\frac{2}{K_M}
\Bigg[
F_\mu\!\left(\tan\!\frac{\pi b_{k,M}}{2}\right)-F_\mu\!\left(\tan\!\frac{\pi a_{k,M}}{2}\right) \\
&\hspace{15mm}+
F_\nu\!\left(\tan\!\frac{\pi b_{k,M}}{2}\right)-F_\nu\!\left(\tan\!\frac{\pi a_{k,M}}{2}\right)
\Bigg].
\end{align*}

We now sum this estimate over all $k\in[K_M]$. The increments of each
nondecreasing function telescope to $F_\mu\!\left(\tan\!\frac{\pi}{2}\right)-F_\mu\!\left(\tan(0)\right) \leq 1$ and we get, via a final application of the triangle inequality
\begin{align*}
\left|
\Delta(\mu,\nu)^2
-
\frac1{K_M}
\sum_{k=1}^{K_M}
\bigl(
F_\mu(x_{k,M})-F_\nu(x_{k,M})
\bigr)^2
\right|
\le
\frac{2}{K_M}(1+1)
=
\frac4{K_M}.
\end{align*}
Since the bound does not depend on $\mu$, $\nu$, it holds uniformly over $\cP([0,\infty)])$.
\end{proof}

\begin{restatable}[Identification and stability of the radius]
{lem-rest}{IdentificationAndStabilityOfRadius}
\label{lem:inverse}
Let $\nu$ be a radial law such that, for $R\sim\nu$ and $\uu \sim \mathrm{Unif}(\mathbb S^{d-1})$ with $\uu \perp R$, we define the map \(\mathcal A_d:
\mathcal P([0,\infty))
\to
\mathcal P([0,\infty))\) as
\begin{equation*}
\mathcal A_d\nu
\defeq
\Law(R|U_1|),  
\end{equation*}
where $U_1$ is the first coordinate of
$\uu$. The map $\mathcal A_d$ 
is weakly continuous and injective. Moreover, for
$\nu,\nu'\in\cP_2([0,\infty))$,
\begin{equation}
\label{eq:forward-Lipschitz}
\wasstwo(\mathcal A_d\nu,\mathcal A_d\nu')
\le
d^{-1/2}\wasstwo(\nu,\nu').
\end{equation}
\end{restatable}
\begin{proof}
\textbf{We start with the weak continuity of $\mathcal A_d$.}
Let $\nu_n,\nu\in\cP([0,\infty))$ satisfy be such that $\nu_n\overset{d}{\longrightarrow}\nu$.
We want to show that
$\mathcal A_d\nu_n
\overset{d}{\longrightarrow}
\mathcal A_d\nu$, for which we use the the bounded-continuous-function characterization of weak convergence,
\[
\mu_n\overset d\longrightarrow\mu
\quad\Longleftrightarrow\quad
\int h\,d\mu_n\to\int h\,d\mu
\]for every \(h \in C_b([0,\infty))\).

Consider $f:[0,\infty)\to\R$ with $f \in C_b([0,\infty))$, and define
\[
g(r)
\defeq
\Exp\!\left[f(r|U_1|)\right].
\]
Since $f$ is bounded, $g$ is bounded. Moreover, if $r_n\to r$, then
$r_n|U_1|\to r|U_1|$ almost surely, and thus
$f(r_n|U_1|)
\longrightarrow
f(r|U_1|)$
almost surely.
Since $f$ is bounded, dominated convergence gives
\[
g(r_n)\longrightarrow g(r).
\]
Thus $g \in C_b([0,\infty))$.

Now, if $R_n\sim\nu_n$ and $R\sim\nu$, both independent of $U_1$, it holds that
\[
\int f\,d(\mathcal A_d\nu_n)
=
\Exp[f(R_n|U_1|)]
= 
\Exp\!\left[
\Exp\!\left[f(R_n|U_1|)\mid R_n\right]
\right]
=
\Exp[g(R_n)]
=
\int g(r)\,d\nu_n(r).
\]
Since $\nu_n\overset{d}{\longrightarrow}\nu$ and $g$ is bounded and
continuous,
\[
\int g(r)\,d\nu_n(r)
\longrightarrow
\int g(r)\,d\nu(r)
=\Exp[g(R)]
=
\Exp\!\left[\Exp[f(R|U_1|)\mid R]\right]
=
\Exp[f(R|U_1|)]
=
\int f\,d(\mathcal A_d\nu),
\]
and we have our result.

\medskip
\textbf{We now show injectivity of $\mathcal A_d$,} namely that $\mathcal A_d\nu
=
\mathcal A_d\nu' \implies \nu=\nu'$. Let $R\sim\nu$, $R'\sim\nu'$, independently of $\uu\sim \mathrm{Unif} \mathbb S^{d-1}$. 

By assumption,
$R|U_1|
\overset{d}{=}
R'|U_1|$. This implies that $RU_1
\overset{d}{=}
R'U_1$ since, for an independent Rademacher random variable $\xi$ and a symmetric random variable $X$ we know that $\xi \abs{X} \overset{d}{=} X$~\citet[Lemma 6.3.1]{vershynin2019high} and therefore
\[
RU_1
\overset{d}{=}
\varepsilon R|U_1|
\overset{d}{=}
\varepsilon R'|U_1|
\overset{d}{=}
R'U_1.
\]

Now notice that for a random variable $Y \coloneqq R\uu$, with $\uu \perp R$, $\uu \sim \mathrm{Unif}(\mathbb S^{d-1})$ we have that $\norm{Y} = R$ almost surely. We leverage this fact to arrive at $R \overset{d}{=} R'$.

First, construct
$\YY\coloneqq R\uu$, $\YY'\coloneqq R'\uu$.
Both laws are spherically symmetric, meaning that multiplication with an orthogonal matrix $\QQ$ does not change their distribution. Therefore, for a vector $\bt\in\R^d$ constructed as $\bt = \norm{\bt}\vv$ with some $\vv \in \mathbb S^{d-1}$, and the orthogonal $\QQ$ for which $\QQ\vv = \ee_1$,
\begin{equation*}
\dotprod{\bt}{\YY}
=
\norm{\bt}\dotprod{\vv}{\YY}
=
\norm{\bt}\dotprod{\QQ e_1}{\YY}
=
\norm{\bt}\dotprod{e_1}{\QQ^\top\YY}
\overset{d}{=}
\norm{\bt}\dotprod{e_1}{\YY}
=
\norm{\bt}Y_1
\end{equation*}
Similarly, $\dotprod{\bt}{\YY'}
\overset{d}{=}
\norm{\bt}\,Y'_1$. Since
$Y_1=RU_1$, $Y'_1=R'U_1$,
and these two random variables have the same law from before, we have that $Y_1 \overset{d}{=} Y_1'$. Immediately, we have that for any $\bt \in R^d$, 
\begin{equation*}
    \dotprod{\bt}{\YY} \overset{d}{=} \dotprod{\bt}{\YY'},
\end{equation*}
and by the Cramér--Wold theorem
\citep[Theorem~29.4]{billingsley1995probability} this implies that $\YY \overset{d}{=}\YY'$. Therefore, $\norm{\YY} \overset{d}{=}\norm{\YY'}$ and we have obtained that $R\overset{d}{=}R'$ and thus $\nu = \nu'$.

\medskip
\textbf{We now prove the forward Lipschitz estimate.} Let $\nu,\nu'\in\cP_2([0,\infty))$. We want to prove
\[
\wasstwo(\mathcal A_d\nu,\mathcal A_d\nu')
\le
d^{-1/2}\wasstwo(\nu,\nu').
\]

Take any coupling $(R,R')$ of $\nu$ and $\nu'$, and let $U_1$ be
independent of this coupling. Then
$(R|U_1|,R'|U_1|)$
is a coupling of $\mathcal A_d\nu$ and $\mathcal A_d\nu'$. Therefore,
by the definition of $\wasstwo$,
\begin{align}
\wasstwo^2(\mathcal A_d\nu,\mathcal A_d\nu')
&\le
\Exp\!\left[
\bigl(R|U_1|-R'|U_1|\bigr)^2
\right]\nn\\
&=
\Exp\!\left[
(R-R')^2U_1^2
\right].
\label{eq:djhfskfhjlsjls}
\end{align}
Since $U_1$ is independent of $(R,R')$, and $\Exp[U_1^2]=\frac1d$, we have
\[
\Exp\!\left[(R-R')^2U_1^2\right]
=
\Exp[(R-R')^2]\Exp[U_1^2] = \frac1d\Exp[(R-R')^2].
\]
and therefore,
$\wasstwo^2(\mathcal A_d\nu,\mathcal A_d\nu')
\le
\frac1d\Exp[(R-R')^2]$.

Since the coupling $(R,R')$ was arbitrary, taking the infimum over all
couplings on the RHS of~\eqref{eq:djhfskfhjlsjls} followed by square root yields
$\wasstwo(\mathcal A_d\nu,\mathcal A_d\nu')
\le
d^{-1/2}\wasstwo(\nu,\nu')$.\qedhere
\end{proof}

\bigskip

\begin{restatable}[Uniform inverse stability of the radial law]
{lem-rest}{UniformInverseStabilityRadius}
\label{lem:inverse-modulus}
Let $\mathcal A_d$ be the absolute-marginal map introduced in
Lemma~\ref{lem:inverse} and $\Delta$ be the metric in~\eqref{eq:new-metric}. Then, for every $\varepsilon>0$, there exists
$\delta>0$ such that, for every $\nu\in\cV_R$ and every
$\nu'\in\cP_2([0,\infty))$ satisfying
\begin{equation*}
    \int r^2\,d\nu'(r)=d \quad \text{ and } \quad \Delta(\mathcal A_d\nu',\mathcal A_d\nu)\le\delta,
\end{equation*}
we have $\wasstwo(\nu',\nu)\le\varepsilon$.
\end{restatable}

\begin{proof}
We argue by contradiction. The statement says that, uniformly over
the target family $\cV_R$, two radial laws must be close in
$\wasstwo$ whenever their absolute marginals are sufficiently close
in $\Delta$ and both radial laws have the prescribed second moment.

Suppose the conclusion fails. Then,
there exist $\varepsilon_0>0$ and sequences
$\nu_n\in\cV_R$, $\nu_n'\in\cP_2([0,\infty))$ such that $\wasstwo(\nu_n',\nu_n)\ge\varepsilon_0$ for every $n$ while
\begin{equation}
\int r^2\,d\nu_n'(r)=d,
\quad
\Delta(\mathcal A_d\nu_n',\mathcal A_d\nu_n)\longrightarrow0.    
\label{eq:sdfsdlfjlsdjlasjd}
\end{equation}

Since $\cV_R$ is compact in $\wasstwo$ by Lemma~\ref{lem:unif-bounds-mean-covar-elliptical}, and $\nu_n\in\cV_R$ for every
$n$, there exist a subsequence $(\nu_{n_k})_k$ and some
$\nu^\star\in\cV_R$ such that $\wasstwo(\nu_{n_k},\nu^\star)\longrightarrow0$.
By the Lipschitz property in Lemma~\ref{lem:inverse} and the $\wasstwo$ bound on $\Delta$ in Lemma~\ref{lem:cdf}, we have that also
\[
\wasstwo(\mathcal A_d\nu_{n_k},\mathcal A_d\nu^\star)
\longrightarrow0, \quad \text{ and } \quad \Delta(\mathcal A_d\nu_{n_k},\mathcal A_d\nu^\star)
\longrightarrow0,
\]
respectively. Furthermore, by~\eqref{eq:sdfsdlfjlsdjlasjd} we have that, along the same subsequence $\Delta(\mathcal A_d\nu_{n_k}',\mathcal A_d\nu_{n_k})
\longrightarrow0$. Then, by the triangle inequality for $\Delta$ we have that
\begin{align}
\Delta(\mathcal A_d\nu_{n_k}',\mathcal A_d\nu^\star)
&\le
\Delta(\mathcal A_d\nu_{n_k}',\mathcal A_d\nu_{n_k})
+
\Delta(\mathcal A_d\nu_{n_k},\mathcal A_d\nu^\star)
\longrightarrow0.
\end{align}
Since $\Delta$ metrizes weak convergence by Lemma~\ref{lem:cdf}, we obtain
\begin{equation}
\label{eq:absolute-marginal-weak-limit}
\mathcal A_d\nu_{n_k}'
\overset{d}{\longrightarrow}
\mathcal A_d\nu^\star.
\end{equation}

We now show that this leads to 
$\wasstwo(\nu_{n_k}',\nu^\star)\longrightarrow0$. By the moment condition we assumed,
Markov's inequality gives, for every $B>0$,
\[
\nu_{n_k}'((B,\infty))
\le
\frac{1}{B^2}\int r^2\,d\nu_{n_k}'(r)
=
\frac{d}{B^2}.
\]
Hence, for every $\varepsilon>0$, choosing $B$ large enough that
$d/B^2<\varepsilon$ yields $\nu_{n_k}'([0,B])\ge1-\varepsilon
$ for every $k$. Therefore  $(\nu_{n_k}')_k$ is tight, and by Prokhorov's theorem,
\citep[Theorem~5.1]{billingsley1999convergence},
it is relatively compact for weak convergence.

Let $\widetilde\nu$ be any weak subsequential limit of
$(\nu_{n_k}')_k$. Let $\widetilde\nu$ be any weak subsequential limit of
$(\nu_{n_k}')_k$, so that for some further subsequence
$(\nu_{n_{k_j}}')_j$,
$\nu_{n_{k_j}}'
\overset{d}{\longrightarrow}
\widetilde\nu$.
By the weak continuity of $\mathcal A_d$ from
Lemma~\ref{lem:inverse},
$\mathcal A_d\nu_{n_{k_j}}'
\overset{d}{\longrightarrow}
\mathcal A_d\widetilde\nu$.
On the other hand, \eqref{eq:absolute-marginal-weak-limit} implies
along the same further subsequence that
$\mathcal A_d\nu_{n_{k_j}}'
\overset{d}{\longrightarrow}
\mathcal A_d\nu^\star$.
By uniqueness of weak limits,
$\mathcal A_d\widetilde\nu
=
\mathcal A_d\nu^\star$,
and, since $\mathcal A_d$ is
injective by Lemma~\ref{lem:inverse}, we obtain $\widetilde\nu=\nu^\star$. Thus $\nu^\star$ is the unique weak subsequential limit, and therefore
\[
\nu_{n_k}'\overset{d}{\longrightarrow}\nu^\star.
\]

Finally,
$\int r^2\,d\nu_{n_k}'(r)
=
\int r^2\,d\nu^\star(r)
=
d$,
so weak convergence together with convergence of the second moments
implies
\[
\wasstwo(\nu_{n_k}',\nu^\star)\longrightarrow0
\]
by the standard characterization of $\wasstwo$ convergence
\citep[Remark~7.1.11]{ambrosio2005gradient}.

Since also
$\wasstwo(\nu_{n_k},\nu^\star)\longrightarrow0$,
the triangle inequality yields
\[
\wasstwo(\nu_{n_k}',\nu_{n_k})
\le
\wasstwo(\nu_{n_k}',\nu^\star)
+
\wasstwo(\nu^\star,\nu_{n_k})
\longrightarrow0,
\]
contradicting
$\wasstwo(\nu_n',\nu_n)\ge\varepsilon_0$.
\end{proof}

\subsection{Approximation by radial grids and stability of the fit}
The radial reconstruction step optimizes only over laws supported on
the finite grid $\{r_{j,M}\}_{j=1}^{J_M}$ and satisfying the exact
second-moment constraint. Before analyzing the fitted law, we therefore
need to verify that this feasible class is rich enough to approximate
every target radial law in $\cV_R$.

\begin{restatable}[Approximation with the prescribed second moment]
{lem-rest}{ApproximationPrescribedSecondMoment}
\label{lem:density}
Let $\ww \in \mathcal W_M$ of~\eqref{eq:variable-decoder-weight-set} and define
$\nu_{R,\ww}
\defeq
\sum_{j=1}^{J_M}w_j\delta_{r_{j,M}}$. Further,
define the uniform radial-grid approximation error
\begin{equation}
\label{eq:grid-error}
a_M
\defeq
\sup_{\nu\in\cV_R}
\inf_{\ww\in\mathcal W_M}
\wasstwo(\nu,\nu_{R,\ww}).
\end{equation}
Recall the radial grid $0=r_{1,M}<\cdots<r_{J_M,M}$, and define $B_M \coloneqq r_{J_M,M}$ and let its maximal spacing by
$h_M
\defeq
\max_{1\le j<J_M}
\left(r_{j+1,M}-r_{j,M}\right)$. If $\lim_{M\to\infty}B_M=\infty$  and $\lim_{M\to\infty}h_M=0$,
then
$\lim_{M\to\infty} a_M=0$.
\end{restatable}
\begin{proof}
Fix $\nu\in\cV_R$ and let $R\sim\nu$. We construct a feasible
grid-supported law that approximates $\nu$ uniformly over
$\cV_R$.

Define $\underline R_M$ be obtained by truncating $R$ at $B_M$ and
rounding downward to the nearest grid point,
\[
\underline R_M
\defeq
\sum_{j=1}^{J_M-1}
r_{j,M}\,
\1_{\{r_{j,M}\le R<r_{j+1,M}\}}
+
B_M\,\1_{\{R\ge B_M\}}.
\]
Then
$\underline R_M$ is grid-valued, $0\le\underline R_M\le R$ almost surely, and, almost surely,
\[
(R-\underline R_M)^2
\le
h_M^2\1_{\{R\le B_M\}}
+
R^2\1_{\{R>B_M\}}.
\]
Hence
\begin{equation}
\label{eq:grid-rounding-error}
\Exp(R-\underline R_M)^2
\le
h_M^2
+
\int_{(B_M,\infty)}r^2\,d\nu(r).
\end{equation}
Since $\cV_R$ is compact in $\wasstwo$, its squared radii are
uniformly integrable
\citep[Proposition~7.1.5]{ambrosio2005gradient}. Therefore, using
$h_M\to0$ and $B_M\to\infty$,
\begin{equation}
\sup_{\nu\in\cV_R}
\Exp(R-\underline R_M)^2
\longrightarrow0.
\label{eq:dskgfsfhsafh}
\end{equation}
In particular, the coupling $(R,\underline R_M)$ together with~\eqref{eq:dskgfsfhsafh} gives
\begin{equation}
\sup_{\nu\in\cV_R}
\wasstwo\!\left(\nu,\Law(\underline R_M)\right)
\longrightarrow0. 
\label{eq:lsdslfjafl}
\end{equation}

The law \(\Law(\underline R_M)\) is supported on the radial grid, but it need not satisfy the prescribed second moment exactly. To obtain a feasible law in \(\mathcal W_M\), we must therefore restore the constraint
$\Exp[\underline R_M^2]=d$. Write
\[
m_{M,\nu}\defeq\Exp[\underline R_M^2],
\quad
\epsilon_{M,\nu}\defeq d-m_{M,\nu}.
\]
Since $\underline R_M\le R$ almost surely and $\Exp[R^2]=d$, we have
$\epsilon_{M,\nu}\ge0$ almost surely. Moreover,
\begin{align}
\epsilon_{M,\nu}
=
\Exp\!\left[(R-\underline R_M)(R+\underline R_M)\right]\le
\sqrt{\Exp(R-\underline R_M)^2}
\sqrt{\Exp(R+\underline R_M)^2}'\le
2\sqrt d\,
\sqrt{\Exp(R-\underline R_M)^2},
\label{eq:skhfslkfjlsaj}
\end{align}
where the first inequality is by Cauchy--Schwarz, and the second comes from \(R+\underline R_M\le 2R\) almost surely along with $R$'s moment constraint. Combining~\eqref{eq:skhfslkfjlsaj} with~\eqref{eq:dskgfsfhsafh} we get
\[
\sup_{\nu\in\cV_R}\epsilon_{M,\nu}\longrightarrow0.
\]

However, the constraint set $\mathcal W_M$ imposes the moment constraint exaclty. To ensure this, me must make a correction to $\Law(\underline R_M)$ in the form of a new law $\nu_M^\star$. For all sufficiently large $M$, it holds that $B_M^2>d$. Define
\[
\alpha_{M,\nu}
\defeq
\frac{\epsilon_{M,\nu}}{B_M^2-m_{M,\nu}},
\qquad
\nu_M^\star
\defeq
(1-\alpha_{M,\nu})\Law(\underline R_M)
+
\alpha_{M,\nu}\delta_{B_M}.
\]
Since $m_{M,\nu}\le d<B_M^2$, we have
$0\le\alpha_{M,\nu}\le1$, and
\[
\int r^2\,d\nu_M^\star(r)
=
m_{M,\nu}
+
\alpha_{M,\nu}(B_M^2-m_{M,\nu})
=
d.
\]
Thus $\nu_M^\star=\nu_{R,\ww^\star}$ for some
$\ww^\star\in\mathcal W_M$. Coupling $\Law(\underline R_M)$ with $\nu_M^\star$ by moving an
$\alpha_{M,\nu}$-fraction of the mass to $B_M$ yields
\begin{equation}
\wasstwo^2\!\left(
\Law(\underline R_M),\nu_M^\star
\right)
\le
\alpha_{M,\nu}B_M^2
\le
\epsilon_{M,\nu}
\frac{B_M^2}{B_M^2-d}.
\label{eq:lsdkfhlsjfd}
\end{equation}
Since $B_M\to\infty$ and
$\sup_{\nu\in\cV_R}\epsilon_{M,\nu}\to0$, the right-hand side
vanishes uniformly over $\cV_R$. Therefore, by~\eqref{eq:lsdslfjafl}, ~\eqref{eq:lsdkfhlsjfd} and the triangle inequality,
\[
\sup_{\nu\in\cV_R}
\wasstwo(\nu,\nu_M^\star)
\longrightarrow0.
\]
Since $\nu_M^\star$ is supported on the radial grid and has second moment
$d$, there exists a weight vector $\ww_M^\star\in\mathcal W_M$ such that
$\nu_M^\star=\nu_{R,\ww_M^\star}$.
Therefore, for every $\nu\in\cV_R$,
\[
\inf_{\ww\in\mathcal W_M}
\wasstwo(\nu,\nu_{R,\ww})
\le
\wasstwo(\nu,\nu_{R,\ww_M^\star})
=
\wasstwo(\nu,\nu_M^\star).
\]
Taking the supremum over $\nu\in\cV_R$ yields
\[
a_M
\le
\sup_{\nu\in\cV_R}
\wasstwo(\nu,\nu_M^\star).
\]
Since the RHS converges to zero, we conclude that
$a_M\longrightarrow0$.
\end{proof}

\bigskip

\begin{restatable}[Stability of the radial fit]
{prop-rest}{RadialFitStability}
\label{prop:radial-fit}
For each $M$, let $\nu_M\in\cV_R$ be a target radial law and let
$V\sim\operatorname{Unif}(0,1)$. Define
\[
\delta_M
\defeq
\wasstwo\!\left(
\Law\!\left(
\left|\widehat\phi_{RU_1,\zz}(V)\right|
\right),
\mathcal A_d\nu_M
\right).
\]
Let $\tau_M\ge0$ be the objective approximation error for solving
problem~\eqref{eq:variable-decoder-radial-fit} with regularization
$\rho_M$, and recall $a_M$ from Lemma~\ref{lem:density} and the number of CDF threshold points $K_M$. If
\[
a_M\longrightarrow0,
\qquad
\delta_M\longrightarrow0,
\qquad
\rho_M\longrightarrow0,
\qquad
\tau_M\longrightarrow0,
\qquad
K_M\longrightarrow\infty,
\]
then
$\wasstwo(\widehat\nu_R,\nu_M)\longrightarrow0$.
\end{restatable}

\begin{proof}
We show that the absolute marginal generated by the fitted radial law
converges in $\Delta$ to the true absolute marginal
$\mathcal A_d\nu_M$. The conclusion will then follow directly from the
uniform inverse-stability result of Lemma~\ref{lem:inverse-modulus}.

For brevity, set
$\psi_M
\defeq
\Law\!\left(
\left|\widehat\phi_{RU_1,\zz}(V)\right|
\right)$ where $V\sim\operatorname{Unif}(0,1)$,
so that
$\delta_M
=
\wasstwo(\psi_M,\mathcal A_d\nu_M)$.
Also define, for probability measures $\mu,\nu \in \cP([0,\infty))$,
\[
L_M(\mu,\nu)
\defeq
\frac1{K_M}
\sum_{k=1}^{K_M}
\left(
F_\mu(x_{k,M})-F_\nu(x_{k,M})
\right)^2.
\]
By the definitions of $\AA_M$ and the recovered CDF vector in
problem~\eqref{eq:variable-decoder-radial-fit}, its objective can be
written
\[
J_{M,\zz}(\ww)
\defeq
L_M(\mathcal A_d\nu_{R,\ww},\psi_M)
+
\rho_M\norm{\ww}_2^2.
\]

For each $M$, consider the target $\nu_M\in\cV_R$. By the definition of $a_M$ and the
compactness of $\mathcal W_M$, there exists
$\ww_M^\star\in\mathcal W_M$ such that
\begin{equation}
\label{eq:radial-fit-comparison}
\wasstwo(\nu_M,\nu_{R,\ww_M^\star})\le a_M.
\end{equation}
Since $\tau_M$ bounds the optimization error,
it holds that 
$J_{M,\zz}(\widehat{\ww}_M)
\le
J_{M,\zz}(\ww_M^\star)+\tau_M$.
Therefore,
\begin{align}
L_M(\mathcal A_d\widehat\nu_R,\psi_M)
+
\rho_M\norm{\widehat{\ww}_M}_2^2
&\le
L_M(\mathcal A_d\nu_M^\star,\psi_M)
+
\rho_M\norm{\ww_M^\star}_2^2
+
\tau_M.
\end{align}
Since $\ww_M^\star$ is a simplex vector,
$\norm{\ww_M^\star}_2^2\le1$. Dropping the nonnegative term involving
$\widehat{\ww}_M$ gives
\begin{equation}
\label{eq:radial-fit-finite-objective}
L_M(\mathcal A_d\widehat\nu_R,\psi_M)
\le
L_M(\mathcal A_d\nu_M^\star,\psi_M)
+
\rho_M+\tau_M.
\end{equation}

We now use the quadrature estimate of Lemma~\ref{lem:cdf} to replace
the finite CDF discrepancy by $\Delta$. Applying
Lemma~\ref{lem:cdf} on both sides of
\eqref{eq:radial-fit-finite-objective} yields
\begin{align}
\Delta(\mathcal A_d\widehat\nu_R,\psi_M)^2
&\le
L_M(\mathcal A_d\widehat\nu_R,\psi_M)
+\frac4{K_M}
\nn\\
&\le
L_M(\mathcal A_d\nu_M^\star,\psi_M)
+\rho_M+\tau_M+\frac4{K_M}
\nn\\
&\le
\Delta(\mathcal A_d\nu_M^\star,\psi_M)^2
+\rho_M+\tau_M+\frac8{K_M}.
\label{eq:radial-fit-delta}
\end{align}

We're left to bound the first term on the RHS of~\eqref{eq:radial-fit-delta}. By the triangle
inequality for $\wasstwo$, the Lipschitz property of $\mathcal A_d$
from Lemma~\ref{lem:inverse}, and
\eqref{eq:radial-fit-comparison},
\begin{align*}
\wasstwo(\mathcal A_d\nu_M^\star,\psi_M)
&\le
\wasstwo(\mathcal A_d\nu_M^\star,\mathcal A_d\nu_M)
+
\wasstwo(\mathcal A_d\nu_M,\psi_M)
\le
\frac1{\sqrt d}\wasstwo(\nu_M^\star,\nu_M)
+\delta_M
\le
\frac{a_M}{\sqrt d}+\delta_M.
\end{align*}
Hence, by the $\wasstwo$ bound from Lemma~\ref{lem:cdf},
\[
\Delta(\mathcal A_d\nu_M^\star,\psi_M)^2
\le
\frac{2}{\pi}
\left(
\frac{a_M}{\sqrt d}+\delta_M
\right).
\]
Substituting this into \eqref{eq:radial-fit-delta} gives
\begin{equation}
\label{eq:radial-fit-recovered-marginal}
\Delta(\mathcal A_d\widehat\nu_R,\psi_M)^2
\le
\frac{2}{\pi}
\left(
\frac{a_M}{\sqrt d}+\delta_M
\right)
+
\rho_M+\tau_M+\frac8{K_M}.
\end{equation}
By our assumptions of the proposition, the RHS goes to zero, and therefore
$\Delta(\mathcal A_d\widehat\nu_R,\psi_M)
\longrightarrow0$. Moreover, again by by the $\wasstwo$ bound from Lemma~\ref{lem:cdf},
$\Delta(\psi_M,\mathcal A_d\nu_M)^2
\le
\frac{2}{\pi}\delta_M
\longrightarrow0$.
The triangle inequality for $\Delta$ thus gives
\[
\Delta(\mathcal A_d\widehat\nu_R,\mathcal A_d\nu_M)
\le
\Delta(\mathcal A_d\widehat\nu_R,\psi_M)
+
\Delta(\psi_M,\mathcal A_d\nu_M)
\longrightarrow0.
\]

Finally, $\widehat\nu_R$ has second moment exactly $d$ because
$\widehat{\ww}_M\in\mathcal W_M$, while $\nu_M\in\cV_R$ also has second
moment $d$. Hence Lemma~\ref{lem:inverse-modulus} applies and yields
$\wasstwo(\widehat\nu_R,\nu_M)
\longrightarrow0$.
\end{proof}

\subsection{Particle approximation}
\begin{restatable}[Stability and consistency of particle reconstruction]
{lem-rest}{ParticleReconstructionStability}
\label{lem:rendering}
Let
$\mathcal J_M=\{J_{s,M}\}_{s=1}^{R_M}$
be the radial quantile partition from~\eqref{eq:allocation}, and let
$\Pi_{\mathcal J_M}$ denote the corresponding cell-average projection.
Define the radial law quantile approximation error, and two angular approximation errors, as follows.
\begin{equation*}
\begin{cases}
\vartheta_M
\defeq
\sup_{\nu\in\cV_R}
\norm{
\Phi(\nu)-\Pi_{\mathcal J_M}\Phi(\nu)
}_{\elltwo},
\\[2mm]
\varepsilon_k
\defeq
\wasstwo\!\left(
\frac1k\sum_{i=1}^k\delta_{\uu_i},
\sigma_d
\right),\\[2mm]
\gamma_M
\defeq
\max_{1\le s\le R_M}
\varepsilon_{k_{s,M}},
\end{cases}
\end{equation*}
where $\sigma_d \equiv \mathrm{Unif}(\mathbb S^{d-1})$. Then,
\begin{enumerate}
\item $\lim_{M\to\infty}\vartheta_M=$ and $
\lim_{M\to\infty}\gamma_M=0$;
    \item for every $\mm\in\R^d$, every $\CC\succeq0$, and every
$\nu,\nu'\in\cP_2([0,\infty))$,
\begin{equation*}
\wasstwo\!\left(
\mathcal R_M(\mm,\CC,\nu),
\mathcal R_M(\mm,\CC,\nu')
\right)
\le
\norm{\CC^{1/2}}_{\mathrm{op}}
\wasstwo(\nu,\nu');
\end{equation*}
\item for every $\nu\in\cV_R$, if $R\sim\nu$ and
$\uu\sim\mathbb S^{d-1}$ are independent, then
\begin{equation*}
\wasstwo\!\left(
\mathcal R_M(\mm,\CC,\nu),
\Law(\mm+\CC^{1/2}R\uu)
\right)
\le
\norm{\CC^{1/2}}_{\mathrm{op}}
\left(
\vartheta_M+\sqrt d\,\gamma_M
\right).
\end{equation*}
\end{enumerate}

\end{restatable}

\begin{proof}
\textbf{First, point (a)}. By the balanced allocation
in~\eqref{eq:allocation},
\[
\max_{1\le s\le R_M}p_{s,M}
\le
\frac1{R_M}+\frac1M
\longrightarrow0,
\]
where we used $R_M\to\infty$. Thus the mesh size of the partition
$\mathcal J_M$ tends to zero, satisfying the hypothesis of Proposition~\ref{lem:cell-averages}. Define the family of radial quantile functions
$\mathcal Q_R
\defeq
\left\{
\Phi(\nu):\nu\in\cV_R
\right\}
\subset\elltwo$. Via Lemma~\ref{lem:unif-bounds-mean-covar-elliptical} point (c), $\mathcal Q_R$ is compact in $\elltwo$, since $\cV_R$ is $\wasstwo$-compact and,
on the real line, the quantile isometry holds~\eqref{eq:quantile-isometry}.
Therefore, via
Proposition~\ref{lem:cell-averages} we have
\[
\vartheta_M
=
\sup_{\nu\in\cV_R}
\norm{
\Phi(\nu)-\Pi_{\mathcal J_M}\Phi(\nu)
}_{\elltwo}
\longrightarrow0.
\]
For the angular error $\gamma_M$, the balanced allocation also gives
$\min_{1\le s\le R_M}k_{s,M}
=
\left\lfloor\frac{M}{R_M}\right\rfloor
\longrightarrow\infty$,
because $R_M/M\to0$. Since
$\varepsilon_k\to0$ by~\eqref{eq:angular-error},
\[
\gamma_M
=
\max_{1\le s\le R_M}\varepsilon_{k_{s,M}}
\le
\sup_{k\ge\lfloor M/R_M\rfloor}\varepsilon_k
\longrightarrow0.
\]

\textbf{We now prove point (b)}. Consider two radial laws
$\nu,\nu'\in\cP_2([0,\infty))$. By~\eqref{eq:renderer}, their
reconstructions have particles
\[
\mm+r_{s,M}(\nu)\CC^{1/2}\uu_i
\qquad\text{and}\qquad
\mm+r_{s,M}(\nu')\CC^{1/2}\uu_i,
\]
respectively, for the same pairs $(s,i)$. We construct a coupling by
matching particles with the same radial-group index $s$ and the same
direction index $i$. Since every particle has mass $1/M$, the squared
cost of this coupling is
\begin{align}
\frac1M
\sum_{s=1}^{R_M}
\sum_{i=1}^{k_{s,M}}
\norm{
\bigl(
r_{s,M}(\nu)-r_{s,M}(\nu')
\bigr)
\CC^{1/2}\uu_i
}^2
&\le
\norm{\CC^{1/2}}_{\mathrm{op}}^2
\sum_{s=1}^{R_M}
\frac{k_{s,M}}{M}
\bigl(
r_{s,M}(\nu)-r_{s,M}(\nu')
\bigr)^2\nn\\
&=
\norm{\CC^{1/2}}_{\mathrm{op}}^2
\sum_{s=1}^{R_M}
p_{s,M}
\bigl(
r_{s,M}(\nu)-r_{s,M}(\nu')
\bigr)^2,
\end{align}
where the last equality follows from~\eqref{eq:allocation} where
$p_{s,M}=k_{s,M}/M$.
By definition~\eqref{eq:radial-cell}, $r_{s,M}(\nu)$ and $r_{s,M}(\nu')$ are the cell
averages of $\Phi(\nu)$ and $\Phi(\nu')$, respectively. Hence
\begin{align}
\sum_{s=1}^{R_M}
p_{s,M}
\bigl(
r_{s,M}(\nu)-r_{s,M}(\nu')
\bigr)^2
&=
\norm{
\Pi_{\mathcal J_M}\Phi(\nu)
-
\Pi_{\mathcal J_M}\Phi(\nu')
}_{\elltwo}^2 \nn \\
&\leq \norm{
\Phi(\nu)-\Phi(\nu')
}_{\elltwo} \nn\\
&= \wasstwo(\nu,\nu')
\end{align}
where the last lines comes from the nonexpansiveness of orthogonal projections $\Pi_{\mathcal J_M}$ and the quantile isometry~\eqref{eq:quantile-isometry}. Piecing everything together, the following proves point (b) after taking square roots.
\[
\wasstwo^2\!\left(
\mathcal R_M(\mm,\CC,\nu),
\mathcal R_M(\mm,\CC,\nu')
\right)
\le
\norm{\CC^{1/2}}_{\mathrm{op}}^2
\wasstwo^2(\nu,\nu'),
\]

\textbf{Finally, we prove point (c)}, following the same deconstruction step using an intermediate law, in which only the radius has been
discretized. Specifically, we decompose th edistance between $\mathcal R_M(\mm,\CC,\nu)$ and $\Law(\mm+\CC^{1/2}R\uu)$ via $\Law(\mm+\CC^{1/2}\overline R_M\uu)$, where the first comparison controls the error from discretizing the
spherical direction, while the second controls the error from replacing
the true radius by its cell-average approximation. 

Using the mainstay triangle inequality, we have
\begin{align}
&\wasstwo\!\left(
\mathcal R_M(\mm,\CC,\nu),
\Law(\mm+\CC^{1/2}R\uu)
\right)
\nn\\
&\hspace{40mm}\le
\wasstwo\!\left(
\mathcal R_M(\mm,\CC,\nu),
\Law(\mm+\CC^{1/2}\overline R_M\uu)
\right)
\nn\\
&\hspace{45mm}+
\wasstwo\!\left(
\Law(\mm+\CC^{1/2}\overline R_M\uu),
\Law(\mm+\CC^{1/2}R\uu)
\right).
\label{eq:renderer-consistency-split}
\end{align}
We bound these two terms separately.

Let $V\sim\operatorname{Unif}(0,1)$ and set
$R=\Phi(\nu)(V)$ (as per~\eqref{eq:distrib-of-quantile-of-uniform-rv-is-true-distrib}).
Recall from~\eqref{eq:allocation} that the intervals
$J_{s,M}$ form a partition of $(0,1]$ with
$\abs{J_{s,M}}=p_{s,M}$, and from~\eqref{eq:radial-cell} that
$r_{s,M}(\nu)$ is the average of $\Phi(\nu)$ over $J_{s,M}$.
Accordingly, define the cell-averaged radius
$\overline R_M
\coloneqq
\Pi_{\mathcal J_M}\Phi(\nu)(V)$.

Equivalently, on the event $V\in J_{s,M}$,
$\overline R_M=r_{s,M}(\nu)$.
Thus $\overline R_M$ takes the representative radius
$r_{s,M}(\nu)$ with probability
\begin{equation}
\mathbb P(V\in J_{s,M})
=
\abs{J_{s,M}}
=
p_{s,M}.
\label{eq:kskhdkdhkadhlsdjlajd}
\end{equation}
In particular, its radial masses agree exactly with the group
masses used in the renderer~\eqref{eq:renderer}.

We first bound the second term on the RHS of~\eqref{eq:renderer-consistency-split} using coupling of the shared $V$ and the same independent
$\uu\sim\sigma_d$. This gives
\begin{align}
\wasstwo^2\!\left(
\Law(\mm+\CC^{1/2}\overline R_M\uu),
\Law(\mm+\CC^{1/2}R\uu)
\right)
&\leq\Exp\norm{
\CC^{1/2}(\overline R_M-R)\uu
}^2
\nn\\
&\le
\norm{\CC^{1/2}}_{\mathrm{op}}^2
\Exp\abs{\overline R_M-R}^2
\nn\\
&=
\norm{\CC^{1/2}}_{\mathrm{op}}^2
\norm{
\Pi_{\mathcal J_M}\Phi(\nu)-\Phi(\nu)
}_{\elltwo}^2
\nn\\
&\le
\norm{\CC^{1/2}}_{\mathrm{op}}^2
\vartheta_M^2,
\label{eq:sdhlksahldaldldhksfka}
\end{align}
where the second inequality comes from independence of $V$ and $\uu$ and the fact that $\norm{\uu}=1$ almost surely. The rest come from definitions.

We now bound the first term of~\eqref{eq:renderer-consistency-split}.
Fix
$s\in[R_M]$ and define
$\mu_{s,M}^{\mathrm{ang}}
\defeq
\frac1{k_{s,M}}
\sum_{i=1}^{k_{s,M}}
\delta_{\uu_i}$.
By the definition of $\varepsilon_{k_{s,M}}$ in the lemma body,
$\varepsilon_{k_{s,M}}
=
\wasstwo\!(
\mu_{s,M}^{\mathrm{ang}},
\sigma_d
).$

Since both measures are supported on the compact set
$\mathbb S^{d-1}$ and the cost
$(\uu,\vv)\mapsto\norm{\uu-\vv}^2$ is continuous, there exists an
optimal coupling $\pi_{s,M}
\in
\Pi\!\left(
\sigma_d,
\mu_{s,M}^{\mathrm{ang}}
\right)$
such that
\[
\int_{\mathbb S^{d-1}\times\mathbb S^{d-1}}
\norm{\uu-\vv}^2
\,d\pi_{s,M}(\uu,\vv)
=
\varepsilon_{k_{s,M}}^2.
\]

For this fixed group $s$, define a map
$\mathcal M_{s,M}(\uu)
\coloneqq
\mm+r_{s,M}(\nu)\CC^{1/2}\uu$.
Then
$(\mathcal M_{s,M},\, \mathcal M_{s,M})_{\#}\pi_{s,M}$
is a coupling of
\begin{align}
\Law\!\left(
\mm+r_{s,M}(\nu)\CC^{1/2}\uu
\right),
\uu\sim\sigma_d, \quad
\text{ and } \quad \frac1{k_{s,M}}
\sum_{i=1}^{k_{s,M}}
\delta_{
\mm+r_{s,M}(\nu)\CC^{1/2}\uu_i
}.
\end{align}

Its squared transport cost is
\begin{align}
\int
\norm{
\mathcal M_{s,M}(\uu)-\mathcal M_{s,M}(\vv)
}^2
\,d\pi_{s,M}(\uu,\vv)
&=
r_{s,M}(\nu)^2
\int
\norm{
\CC^{1/2}(\uu-\vv)
}^2
\,d\pi_{s,M}(\uu,\vv)
\nn\\
&\le
r_{s,M}(\nu)^2
\norm{\CC^{1/2}}_{\mathrm{op}}^2
\int
\norm{\uu-\vv}^2
\,d\pi_{s,M}(\uu,\vv)
\nn\\
&=
r_{s,M}(\nu)^2
\norm{\CC^{1/2}}_{\mathrm{op}}^2
\varepsilon_{k_{s,M}}^2.
\label{eq:group-angular-cost}
\end{align}

Recall from~\eqref{eq:kskhdkdhkadhlsdjlajd} that 
$\mathbb P(\overline R_M=r_{s,M}(\nu))
=
p_{s,M}$.
Thus, the intermediate law is the mixture
\[
\Law(\mm+\CC^{1/2}\overline R_M\uu)
=
\sum_{s=1}^{R_M}
p_{s,M}
\Law\!\left(
\mm+r_{s,M}(\nu)\CC^{1/2}\uu
\right).
\]
Moreover, by~\eqref{eq:renderer} and
$p_{s,M}=k_{s,M}/M$,
\begin{align}
\mathcal R_M(\mm,\CC,\nu)
&=
\frac1M
\sum_{s=1}^{R_M}
\sum_{i=1}^{k_{s,M}}
\delta_{
\mm+r_{s,M}(\nu)\CC^{1/2}\uu_i
}
=
\sum_{s=1}^{R_M}
p_{s,M}
\left(
\frac1{k_{s,M}}
\sum_{i=1}^{k_{s,M}}
\delta_{
\mm+r_{s,M}(\nu)\CC^{1/2}\uu_i
}
\right).
\end{align}

Therefore, mixing the groupwise couplings
$(\mathcal M_{s,M},\mathcal M_{s,M})_{\#}\pi_{s,M}$
with weights $p_{s,M}$ gives an admissible coupling between
$\Law(\mm+\CC^{1/2}\overline R_M\uu)$ and
$\mathcal R_M(\mm,\CC,\nu)$. Using
\eqref{eq:group-angular-cost},
\begin{align}
\wasstwo^2\!\left(
\mathcal R_M(\mm,\CC,\nu),
\Law(\mm+\CC^{1/2}\overline R_M\uu)
\right)
&\le
\norm{\CC^{1/2}}_{\mathrm{op}}^2
\sum_{s=1}^{R_M}
p_{s,M}
r_{s,M}(\nu)^2
\varepsilon_{k_{s,M}}^2
\nn\\
&\le
\norm{\CC^{1/2}}_{\mathrm{op}}^2
\gamma_M^2
\sum_{s=1}^{R_M}
p_{s,M}r_{s,M}(\nu)^2.
\end{align}

Since $r_{s,M}(\nu)$ is the average of $\Phi(\nu)$ on
$J_{s,M}$, Jensen's inequality gives
\[
\sum_{s=1}^{R_M}
p_{s,M}r_{s,M}(\nu)^2
\le
\int_0^1
\Phi(\nu)(v)^2\,dv
=
\int_0^\infty r^2\,d\nu(r)
=
d.
\]
Consequently,
\begin{equation}
    \wasstwo\!\left(
\mathcal R_M(\mm,\CC,\nu),
\Law(\mm+\CC^{1/2}\overline R_M\uu)
\right)
\le
\sqrt d\,
\norm{\CC^{1/2}}_{\mathrm{op}}
\gamma_M.
\label{eq:shdterm2}
\end{equation}

Substituting
\eqref{eq:shdterm2} and
\eqref{eq:sdhlksahldaldldhksfka} into
\eqref{eq:renderer-consistency-split} gives point (c).
\end{proof}

\clearpage

%% file: 7_1_appendix_additional_exp_details.tex
\section{Additional experiments and experimental details}
\label{sec:app-additional-exp-details}

\subsection{Common protocols and settings across experiments} 
\label{app-subsec:common-experimental-protocols-and-details}

\textbf{Computational infrastructure.} Experiments were implemented in Python 3.12.10 and mostly executed on a MacBook Pro equipped with an Apple M4 Pro SoC, a 12-core CPU, a 16-core GPU, and 24 GB of unified memory, using the PyTorch MPS backend. In the multivariate case, hyperparameter tuning and model training were delegated to a single NVIDIA L4 GPU with 24\,GB of GPU memory, using PyTorch~2.13.0 and CUDA~13.0 in FP32 precision with TF32 disabled.

\textbf{Architecture of standard transformer module.}
We use a causal pre-normalized transformer operating on the sequence of
measure tokens, with the encoder and decoder varying with the experiment. Given hidden states $\hh^{(\ell-1)}$, each block computes
\begin{align*}
\widetilde{\hh}^{(\ell)}
&=
\hh^{(\ell-1)}
+
\operatorname{MHA}\!\left(
\operatorname{LN}(\hh^{(\ell-1)})
\right),\\
\hh^{(\ell)}
&=
\widetilde{\hh}^{(\ell)}
+
\operatorname{MLP}\!\left(
\operatorname{LN}(\widetilde{\hh}^{(\ell)})
\right),
\end{align*}
where self-attention is causally masked.  A linear map embeds each input
token, fixed sinusoidal positional encodings are added, and a final layer
normalization and linear map produce the prediction. The fixed architecture choices are given in Table~\ref{tab:transformer-architecture} and hyperparameter tuning is described per experiment. 

\begin{table}[t!]
\centering
\caption{Transformer architecture used in the experiments.}
\label{tab:transformer-architecture}
\begin{tabular}{ll}
\toprule
Component & Choice \\
\midrule
Attention heads & $4$ \\
Feed-forward dimension & $512$ \\
Normalization & Pre-LayerNorm with final LayerNorm \\
Activation & GELU \\
Positional encoding & Fixed sinusoidal \\
Attention mask & Causal \\
Dropout & $0$ \\
Input and output maps & Learned linear projections \\
\bottomrule
\end{tabular}
\end{table}

\textbf{Training and checkpoint selection.} Training minimizes  $\loss(\theta)=\frac{1}{T}\sum_{t=0}^{T-1}
    \norm{\widehat\zz_{t+1}-\zz_{t+1}}^2$ for the respective token types, with target $\zz_{t+1}$ and prediction $\widehat\zz_{t+1}$. 

During training, we select checkpoints via the model's native token loss on a fixed validation set: quantile-token loss for the Quantile Transformer (QT) and moment-token loss for the Moment Transformer (MT). We reload the best checkpoint for all reported test metrics and figures. Thus, decoded $\wasstwo$ error is \textbf{not} used for selection. We apply encoding before each forward pass, and reserve  decoding for test-set evaluation and visualization. We report the fixed (not tuned) optimization hyperparameters in Table~\ref{tab:optimization-parameters}.

\begin{table}[t!]
\centering
\caption{Optimization parameters used for the learned models.}
\label{tab:optimization-parameters}
\begin{tabular}{ll}
\toprule
Parameter & Value \\
\midrule
Optimizer & AdamW \\
Peak learning rate & $10^{-3}$ \\
Adam coefficients & $(\beta_1,\beta_2)=(0.9,0.999)$ \\
Adam $\epsilon$ & $10^{-8}$ \\
Weight decay & $10^{-4}$ \\
Gradient-norm threshold & $1$ \\
Learning-rate schedule & $500$-step linear warmup, then cosine decay \\
Minimum learning rate & $10^{-4}$ \\
Optimization steps & $5000$ \\
Batch size & $1024$ \\
Numerical precision & FP32 \\
Dropout & $0$ \\
Validation frequency & Every $500$ steps, including step $0$ \\
Validation checkpoint criterion & Token-space loss \\
\bottomrule
\end{tabular}
\end{table}

\textbf{Hyperparameter tuning protocol.}
We tune hyperparameters separately per architecture and per experiment on a fixed pilot configuration (i.e., fixed particle count, seed, data generation regime, and train/validation data streams). We train all models and all
hyperparameter candidates on the same sequence of sampled
empirical measures. We generate training data online, but every candidate
uses an identically-seeded, model-independent data-generation stream. We evaluate all candidates on the same fixed validation set, generated once
from a separate random-number stream.

We evaluate the full search-space Cartesian product on the fixed pilot configuration and select by best validation MSE in the model's native token space. We then fix the selected configuration across all particle counts, seeds, and dynamical regimes in that experiment. Deterministic baselines require no tuning, and scaling-only models are not tuned unless stated otherwise. Each experiment specifies its pilot configuration, tuned models, search space, and tuning results.

\textbf{Validation sets, test sets, and protocol.}
For each experiment \(e\), condition \(c\in\mathcal C_e\), particle count \(M\in\mathcal M_e\), and seed \(s\in\mathcal S_e\), we generate $4,096$ evaluation trajectories using a random-number stream that is independent of the online training-data stream. The first $2,048$ trajectories form the validation set, and the remaining $2,048$ form the test set (the sets are therefore disjoint). Each set is processed internally as two batches of $1,024$ trajectories.
Therefore, for fixed \((e,c,M,s)\), all learned models, baselines, and oracles use the same validation and test trajectories. We average each reported metric first over test trajectories, and then across seeds by reporting the mean and sample standard deviation.

\begin{table}[t!]
\centering
\caption{Hyperparameter search space and selected values for each learned
prediction model.}
\label{tab:hyperparameter-search}
\begin{tabular}{llll}
\toprule
Hyperparameter & Candidate values & \makecell{Best for  \\Quantile Transformer} & \makecell{Best for \\ Moment Transformer} \\
\midrule
Peak learning rate
& $\{10^{-3},\,3\times10^{-4}\}$
& $10^{-3}$
& $10^{-3}$ \\
Hidden dimension
& $\{64,\,128\}$
& $128$
& $128$ \\
Transformer blocks
& $\{2,\,3\}$
& $3$
& $3$ \\
\bottomrule
\end{tabular}
\end{table}
\subsection{Additional details and experiments for the LDS setting in Section~\ref{sec:experiments}}
\label{app-subsec:additional-exp-details-linear-gaussian}

\textbf{Dynamical system parameters.}
The latent state space is $p$-dimensional, with $p=10$, and the
observations are scalar. We consider the sequence of Gaussian marginals
induced by the linear dynamical system
\begin{equation}
\xx_{t+1}=\AA\xx_t+\ww_{t+1},
\qquad
y_t=\cc^\top\xx_t+v_t,
\end{equation}
where
$\ww_t\sim\normal(\pmb{0}_{p},\QQ),
\;
v_t\sim\normal(0,R),
\;
\QQ=0.03^2\I_{p},
\;
R=0.10^2$,
and
$\cc=\frac{1}{\sqrt{p}}\pmb{1}_{p}$ (every latent coordinate contributes equally to the scalar observation).
Starting from $\xx_0\sim\normal(\mm_0,\PP_0)$, we propagate the population
parameters analytically:
\begin{equation}
    \mm_{t+1}=\AA\mm_t,
    \qquad
    \PP_{t+1}=\AA\PP_t\AA^\top+\QQ.
\end{equation}
The corresponding scalar observation law is
    $\mu_t
    =
    \normal\left(
        \cc^\top\mm_t,\,
        \cc^\top\PP_t\cc+R
    \right)$.
We  draw a fresh empirical point cloud at every time step
    $y_{t,1},\ldots,y_{t,M}
    \overset{\mathrm{iid}}{\sim}\mu_t$,
independently across time. Thus, particles have no persistent identities and
temporal dependence occurs at the level of the evolving population
distributions.

We consider three hidden state transition regimes. Let
$\AA_{\mathrm{st}}\in\R^{p\times p}$ be the tridiagonal matrix satisfying
$[\AA_{\mathrm{st}}]_{i,i}=0.80,\;
[\AA_{\mathrm{st}}]_{i,i+1}=0.12,\;
[\AA_{\mathrm{st}}]_{i+1,i}=-0.08$,
with all remaining entries equal to zero. Since the spectral radius
$\rho(\AA_{\mathrm{st}})\approx0.8218$, we scale $\AA_{\mathrm{st}}$ to obtain transition matrices for the marginally stable and unstable regimes, respectively
\begin{equation*}
\AA_{\mathrm{ms}}
\defeq
\frac{\AA_{\mathrm{st}}}{\rho(\AA_{\mathrm{st}})},
\qquad
\AA_{\mathrm{un}}
\defeq
\frac{1.1\,\AA_{\mathrm{st}}}{\rho(\AA_{\mathrm{st}})}.
\end{equation*}
The resulting spectral radii are
$\rho(\AA_{\mathrm{st}})\approx0.8218,\;
\rho(\AA_{\mathrm{ms}})=1,\;
\rho(\AA_{\mathrm{un}})=1.1$.

For every trajectory, the initial population parameters are sampled
independently as
$\mm_0\sim\operatorname{Unif}([-2,2]^p),
\;
\pp_0\sim\operatorname{Unif}([0.1^2,0.6^2]^p)$,
with
$\PP_0=\operatorname{Diag}(\pp_0)$.
The population parameters then evolve analytically according to~\eqref{eq:experiment-lds}.

Each sequence contains $T+1$ population measures
$(\mu_0,\ldots,\mu_T)$, yielding $T$ causal next-measure predictions. Apart from $\AA$,
all data-generation, model, and optimization parameters are held fixed across
the three regimes, and every learned model is trained separately in each
regime.
\begin{figure}[t!]
    \centering
    \includegraphics[width=0.85\linewidth]{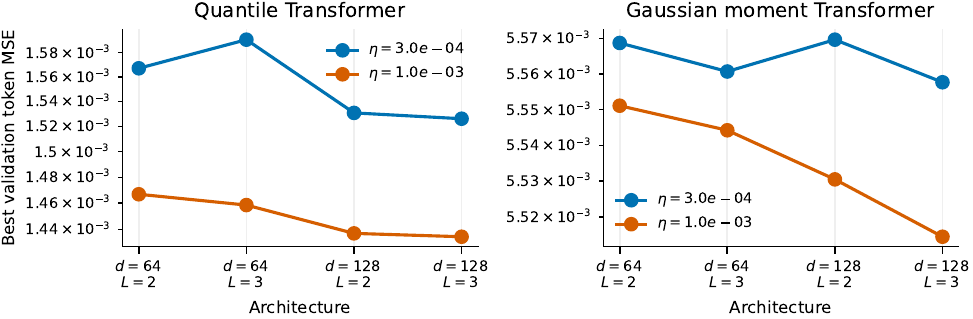}
    \caption{Hyperparameter tuning for Gaussian LDS experiments for the quantile and moment transformers.}
    \label{fig:gaussian-synth-hyperpar-tuning}
\end{figure}

\begin{figure}[b!]
    \centering
    \includegraphics[width=0.3\linewidth]{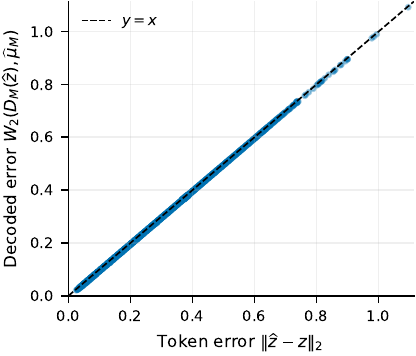}
    \hspace{1mm}\includegraphics[width=0.67\linewidth]{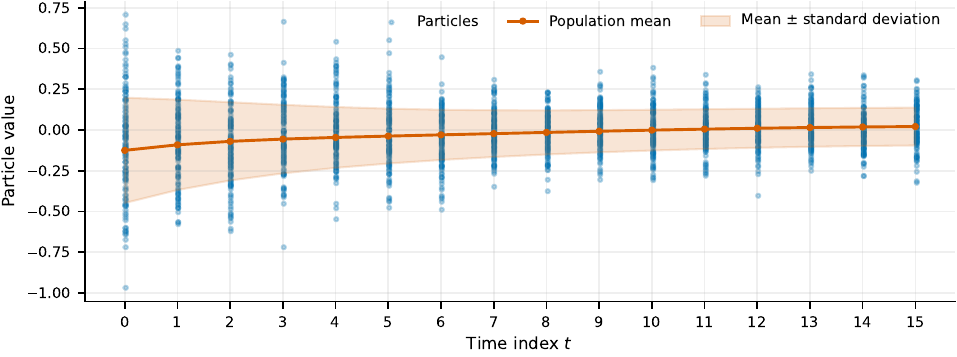}
    \caption{Left: ratio between $\wasstwo$ distance of the decoded predicted quantile vs. the empirical measure, and the $\ell_2$ distance between the predicted quantile token and the target quantile token. Right: point cloud dynamics.}
    \label{fig:token-bound-scatter}
\end{figure}

\textbf{Train, validation and test data generation.} Here, $\mathcal C_e = \{\AA_{\mathrm{st}},\AA_{\mathrm{ms}},\AA_{\mathrm{un}}\}$,  \(\mathcal M_e = \{32,128,512\}\), \(\mathcal S_e = \{0,1,2\}\). The experiment tests the
generalization to new trajectories of a single dynamical system (i.e., fixed $\AA$, $\cc$). Each trajectory has $T=16$ point clouds sampled from $\mu_t$ independently across time. Validation and test sets are fixed for every tuple in $\mathcal C_e \times \mathcal M_e \times \mathcal S_e$.

\textbf{Hyperparameter tuning.}
The fixed pilot configuration for hyperparameter tuning is $(s=0, M=128, \AA = \AA_{\mathrm{st}})$. The search space combinations and final selections are listed in Table~\ref{tab:hyperparameter-search}. Tuning results are reported in Figure~\ref{fig:gaussian-synth-hyperpar-tuning}.

\begin{figure}[t!]
    \centering
    \begin{minipage}[t]{0.48\linewidth}
        \centering
        \includegraphics[width=\linewidth]{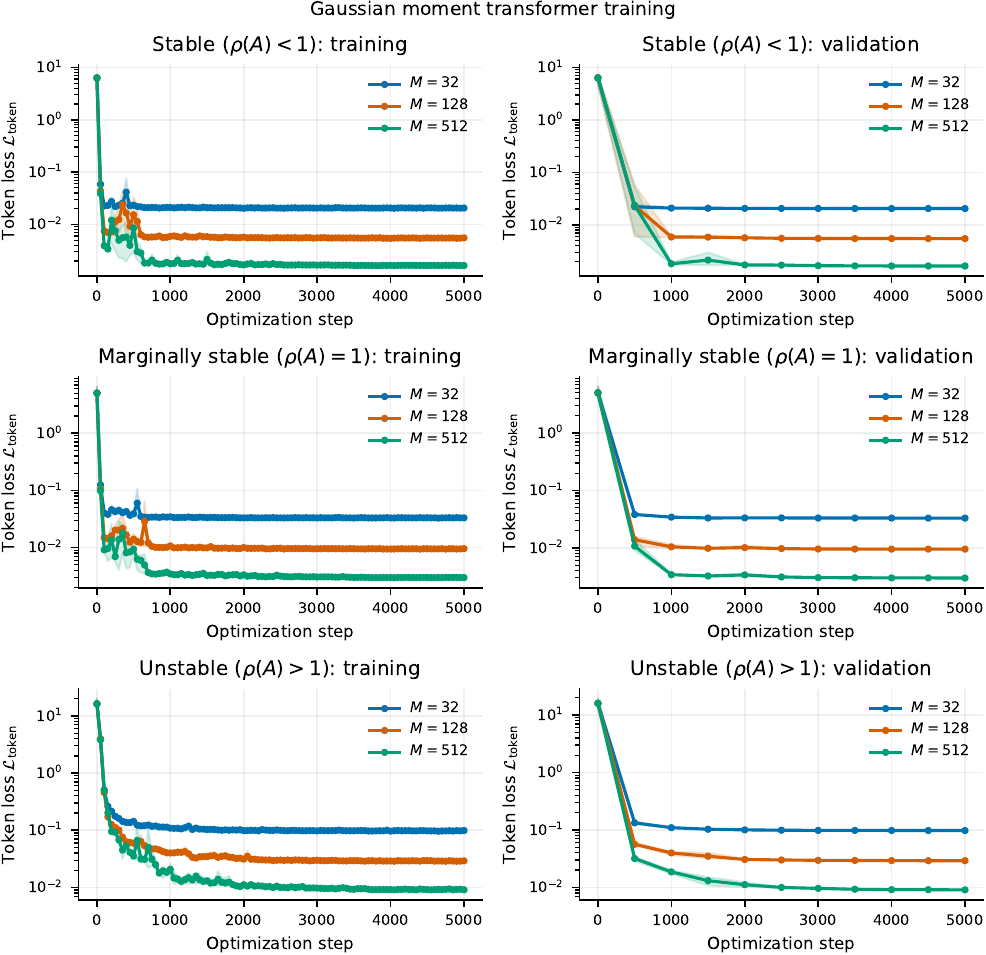}
        \caption{Gaussian moment transformer training and validation losses.}
        \label{fig:optimization-plot-1}
    \end{minipage}\hfill
    \begin{minipage}[t]{0.48\linewidth}
        \centering
        \includegraphics[width=\linewidth]{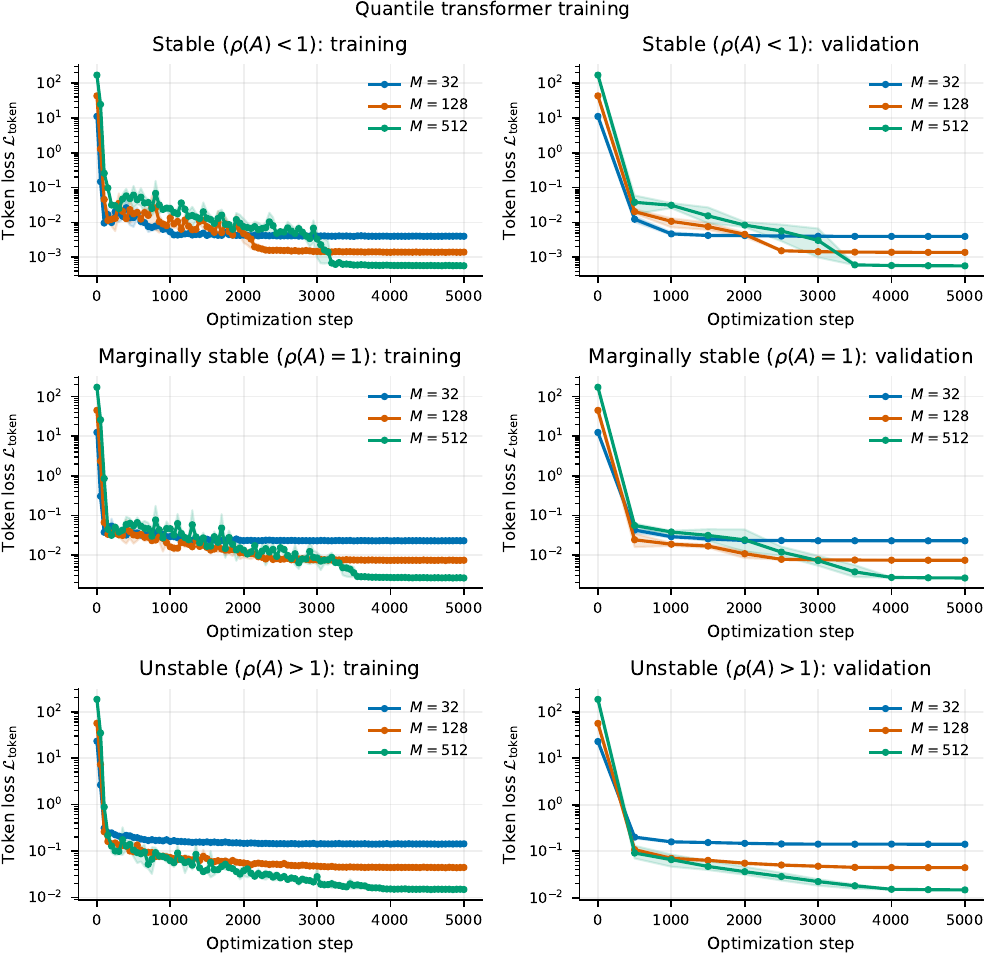}
        \caption{Quantile Transformer training and validation losses.}
        \label{fig:optimization-plot-2}
    \end{minipage}
\end{figure}
\textbf{Training.} 
We train each model separately for every tuple in $\mathcal C_e \times \mathcal M_e \times \mathcal S_e$, over $5000$ steps, with convergence plots given in Figures~\ref{fig:optimization-plot-1}~and~\ref{fig:optimization-plot-2}. Both learned models converge rapidly and remain stable, with validation loss closely tracking training loss. Performance improves with \(M\), and higher residual errors can be seen in the unstable regime due to amplification by the expanding dynamics. QT benefits more visibly from continued optimization, whereas the MT reaches its plateau earlier.

\textbf{Evaluation metrics.} Recall the equal-mass cells $I_{i,M}$ from
\eqref{eq:empirical-partition-intervals} and the empirical decoder $D_M$ from
\eqref{eq:empirical-token-decoder}.  The Gaussian moment baseline predicts a
mean $\widehat m$ and a log standard deviation $\widehat\ell$.  The following proposition describes
how this output is mapped back to the empirical-measure space.

\begin{proposition}[Decoding a Gaussian quantile token]
\label{prop:gaussian-moment-token-decoding}
Let $m\in\R$, $\sigma>0$, and let
$\phi_0\defeq\Phi(\normal(0,1))$ denote the standard-normal quantile function.
Let $u_{i,M}\defeq(i-\tfrac12)/M$ be the midpoint of $I_{i,M}$ for $i\in[M]$.
Define the Gaussian midpoint quantile token $\qq_M(m,\sigma)\in\R^M$ by
\begin{equation}
[\qq_M(m,\sigma)]_i
\defeq
\frac{1}{\sqrt M}
\Phi\!\left(\normal(m,\sigma^2)\right)(u_{i,M})
=
\frac{1}{\sqrt M}
\left(m+\sigma\phi_0(u_{i,M})\right).
\label{eq:gaussian-moment-to-quantile-token}
\end{equation}
Then
$D_M(\qq_M(m,\sigma))
=
\frac1M\sum_{i=1}^M
\delta_{\Phi(\normal(m,\sigma^2))(u_{i,M})}$.
Moreover, $\qq_M(m,\sigma)\in\R^M_{\uparrow}$, so the decoder acts
isometrically on such tokens by
\eqref{eq:decoder-lipschitz-gaussian-case}.
\end{proposition}

\begin{proof}
The first identity follows from the Gaussian location--scale formula
$\Phi(\normal(m,\sigma^2))=m+\sigma\phi_0$. Applying the definition of $D_M$
in \eqref{eq:empirical-token-decoder} gives
the decoder form. Since $\phi_0$ is nondecreasing
and the $u_{i,M}$ are increasing,
$\qq_M(m,\sigma)\in\R^M_{\uparrow}$; the final claim follows
from~\eqref{eq:decoder-lipschitz-gaussian-case}.
\end{proof}

Define
$\qq_{t,M}^{i,\star}
\coloneqq
\qq_M(\cc^\top\mm_t^i,\cc^\top\PP_t^i\cc+\sigma_v^2),
\;
\widehat\mu_{t,M}^{i,\star}\coloneqq D_M(\qq_{t,M}^{i,\star})$.
Performance is measured as the seed average of
$\mathcal L^{\text{\tiny test}}_{\wasstwo,\text{\tiny emp}} \coloneqq \frac1{TN_{\text{\tiny test}}} \sum_{i,t} \wasstwo(\widehat\mu_{t,M}^{i,\text{\tiny pred}},\widehat\mu_{t,M}^i)$,
$\mathcal L^{\text{\tiny test}}_{\wasstwo,\text{\tiny grid}}\coloneqq \frac1{TN_{\text{\tiny test}}}
\sum_{i,t} \wasstwo(\widehat\mu_{t,M}^{i,\text{\tiny pred}},\widehat\mu_{t,M}^{i,\star})$,
$\mathcal L^{\text{\tiny test}}_{\qq}\coloneqq \frac1{TN_{\text{\tiny test}}}
\sum_{i,t}\norm{\qq_{t,M}^{i,\text{\tiny pred}}-\qq_{t,M}^{i,\star}}_2$,
where $i \in [N_{\text{\tiny test}}]$ and $t \in [T]$, and
\[
(\widehat\mu_{t,M}^{i,\text{\tiny pred}},\qq_{t,M}^{i,\text{\tiny pred}})
=
\begin{cases}
(D_M(\widehat\zz_{t,M}^i),\,\widehat\zz_{t,M}^i),
    & \text{Quantile transformer},\\
(D_M(\qq_M(\widehat m_{t,M}^i,\widehat\sigma_{t,M}^i)),
 \,\qq_M(\widehat m_{t,M}^i,\widehat\sigma_{t,M}^i)),
    & \text{Gaussian moment transformer},\\
(\widehat\mu_{t,M}^{i,\star},\,\qq_{t,M}^{i,\star}),
    & \text{Analytic oracle},\\
(\widehat\mu_{t-1,M}^i,\,\zz_{t-1,M}^i),
    & \text{Persistence}.
\end{cases}
\]
\begin{figure}[t!]
    \centering
    
  \includegraphics[width=0.9\linewidth]{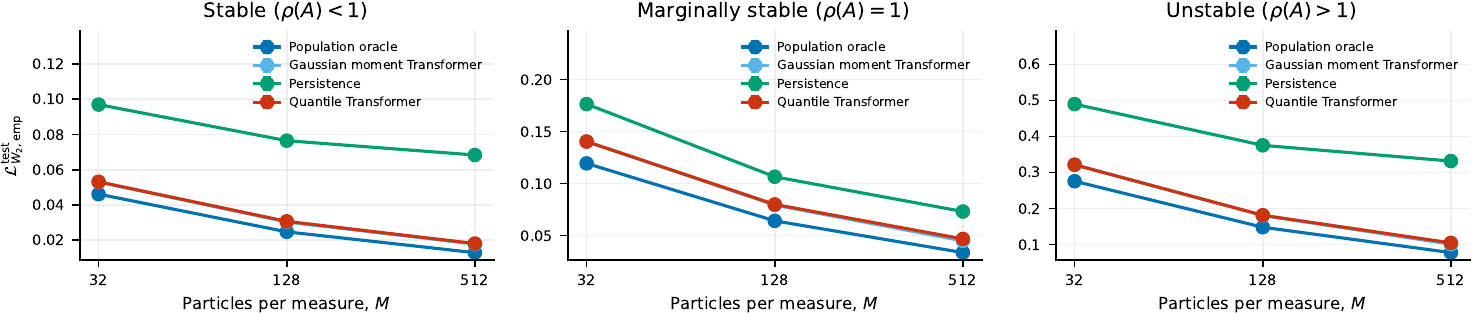}
    \vspace{0.5em}

  \includegraphics[width=0.9\linewidth]{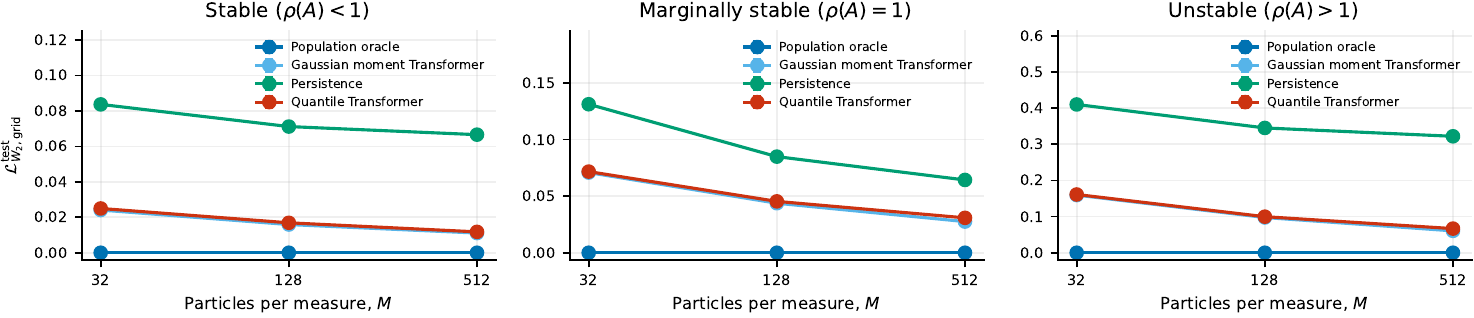}

    \vspace{0.5em}

    \includegraphics[width=0.9\linewidth]{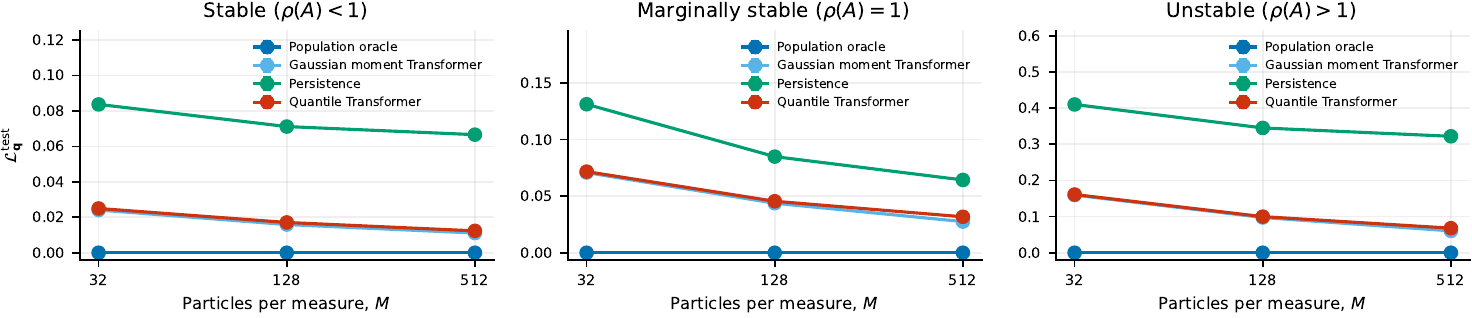}

    \caption{Three-seed average of test set accuracy at three levels of sampling $M \in \{32, 128, 512\}$.}
    \label{fig:accuracy-vs-M-old}
\end{figure}
\begin{figure}[b!]
    \centering
\includegraphics[width=0.40\linewidth]{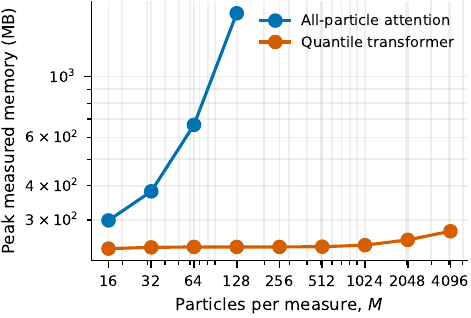}
\hspace{5mm}
\includegraphics[width=0.40\linewidth]{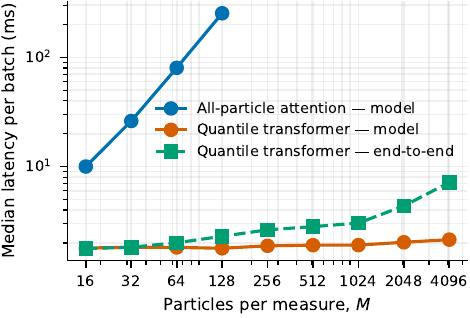}
    \caption{Forward pass scaling of an all-to-all particle and sequence-to-sequence transformer versus QT.}
    \label{fig:latencies-gaussian}
\end{figure}
Thus, the baseline does not sample from its predicted Gaussian.  It returns an
equally weighted, $M$-atom midpoint approximation of that law.  The midpoint
levels are induced by the same $1/M$ partition used by the empirical quantile
representation and avoid the endpoints of $(0,1)$, where Gaussian quantiles
diverge. Figure~\ref{fig:accuracy-vs-M-old} shows the model-agnostic QT performing almost indistinguishably from the model-aware MT across all metrics.

\textbf{Geometry diagnostic.}
For equally weighted one-dimensional empirical measures, the monotone coupling is \(\wasstwo\)-optimal, so the Euclidean distance between normalized quantile tokens equals the \(\wasstwo\)-distance between their decoded measures. Figure~\ref{fig:token-bound-scatter} checks this identity, thereby verifying the encoder–decoder implementation and confirming that token-space errors have the intended Wasserstein interpretation.

\textbf{Computational scaling.}
We compare the quantile Transformer with an all-particle-attention baseline as $M$ increases as powers of two between $2^4$ and $2^{12}$, fixing $T=15$, batch size $16$, and the architecture set to that of Table~\ref{tab:transformer-architecture}. We report median model-only (i.e., without token sorting and quantile encoding) and end-to-end inference latency over $30$ repetitions after $10$ warm-up iterations. The results are depicted in Figure~\ref{fig:latencies-gaussian}. Configurations exceeding the available memory are recorded as infeasible and skipped. In contrast, the quantile Transformer aggregates each empirical measure into a single token and attends over a sequence of length \(T\), os the attention matrix dimensions are independent of \(M\).

\par\addvspace{4\baselineskip}

\subsection{Additional experiments: non-linear Gaussian dynamics in Section~\ref{sec:experiments}}
\label{app-subsec:additional-nonlinear-gaussian-dynamics}

\begin{figure}[b!]
    \centering
    \includegraphics[width=0.3\linewidth]{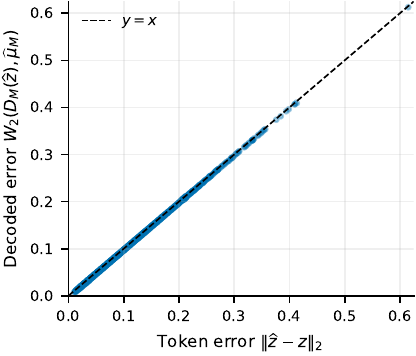}
    \hspace{1mm}\includegraphics[width=0.67\linewidth]{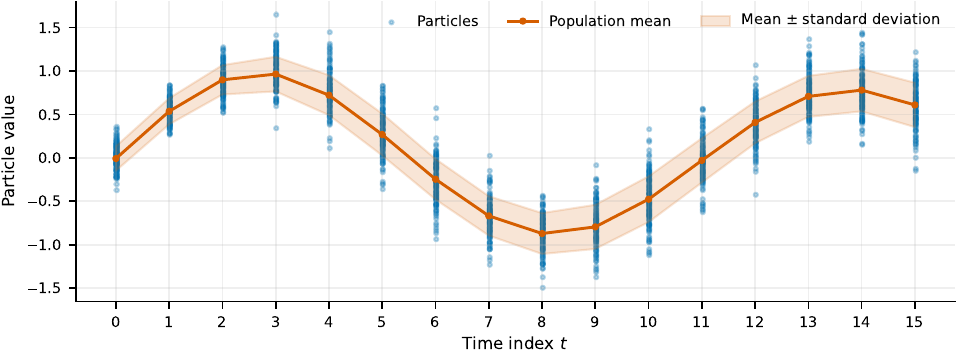}
    \caption{Left: the ratio between $\wasstwo$ distance of the decoded predicted quantile vs. the empirical measure, and the $\ell_2$ distance between the predicted quantile token and the target quantile token. Right: a depiction of the point cloud dynamics.}
    \label{fig:token-bound-scatter-2}
\end{figure}

\begin{table}[t!]
\centering
\caption{Hyperparameter search space and selected values for the nonlinear
Gaussian experiment.}
\label{tab:nonlinear-hyperparameter-search}
\begin{tabular}{llll}
\toprule
Hyperparameter
& Candidate values
& \makecell{Quantile\\Transformer}
& \makecell{Gaussian moment\\Transformer} \\
\midrule
Learning rate
& $\{10^{-3},\,3\times10^{-4}\}$
& $10^{-3}$
& $10^{-3}$ \\
Hidden dimension
& $\{64,\,128\}$
& $128$
& $64$ \\
Transformer blocks
& $\{2,\,3\}$
& $3$
& $3$ \\
\bottomrule
\end{tabular}
\end{table}
\textbf{Nonlinear Gaussian dynamics.}
We additionally consider a scalar Gaussian measure sequence
$\mu_t=\normal(m_t,\sigma_t^2)$ whose parameters follow the autonomous
second-order dynamics
\begin{equation*}
m_{t+1}
=
2r\cos(\omega)m_t-r^2m_{t-1}-\alpha m_t^3,
\qquad
\log\sigma_{t+1}
=
\rho\log\sigma_t+\beta m_t^2+\eta.
\end{equation*}
We use
$r=0.98$, $\omega=0.55$, $\alpha=0.03$, $\rho=0.75$,
$\beta=0.15$, and $\eta=-0.40$.  For each trajectory, the initial
parameters are sampled independently as
\begin{equation*}
m_0,m_1\sim\operatorname{Unif}([-1,1]),
\qquad
\sigma_0,\sigma_1\sim\operatorname{Unif}([0.12,0.35]).
\end{equation*}
\begin{figure}[t!]
    \centering
    \includegraphics[width=0.85\linewidth]{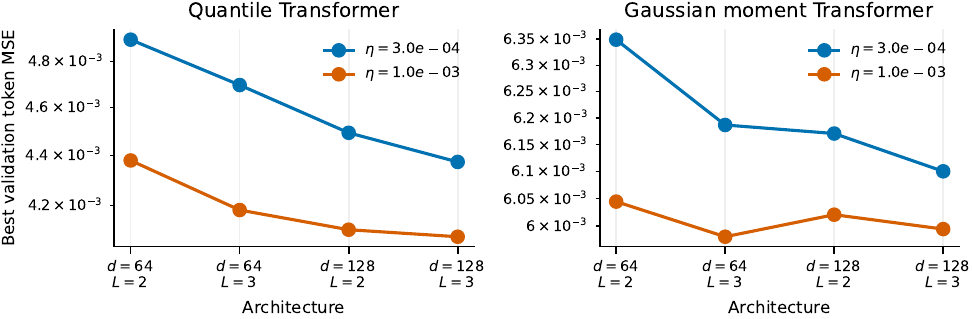}
    \caption{Hyperparameter tuning for the QT and MT.}
    \label{fig:gaussian-synth-hyperpar-tuning-1}
\end{figure}
The cubic term produces amplitude-dependent oscillations, while the
mean-dependent log-standard-deviation dynamics make the dispersion evolve
nonlinearly with the location. A visualization of point clouds generated from this dynamics is given in Figure~\ref{fig:token-bound-scatter-2} (right). Since the transition depends on both
$m_{t-1}$ and $m_t$, the first scored prediction is $\mu_2$ after observing
$(\mu_0,\mu_1)$. The mean recurrence depends on two consecutive marginals, providing
a setting in which the current measure alone does not generally
determine the next measure.

\textbf{Train, validation and test data generation.} Here, we have a single experimental condition ($\abs{\mathcal C_e}=1$) and $\mathcal M_e=\{32,128,512\}$, and
$\mathcal S_e=\{0,1,2\}$. The experiments test generalization to new initial conditions for a fixed
dynamical system. As in
Appendix~\ref{app-subsec:additional-exp-details-linear-gaussian},
each trajectory has $T=16$ point clouds sampled from $\mu_t$ independently over $t$. Because $\mu_1$ is initialized independently of $\mu_0$, we exclude the prediction
of $\mu_1$ from both training and evaluation.
The scored targets are therefore $\mu_2,\ldots,\mu_{15}$,
($14$ predictions per trajectory). Validation and test sets are fixed per tuple of $\mathcal M_e \times \mathcal S_e$.

\textbf{Hyperparameter tuning.}
The fixed pilot configuration on which hyperparameters are tuned is $(s=0,M=128,T=15)$. The search space combinations and final selections are listed in Table~\ref{tab:nonlinear-hyperparameter-search}, with plots reported in Figure~\ref{fig:gaussian-synth-hyperpar-tuning-1}.

\begin{figure}[t!]
    \centering
    \begin{minipage}[t]{0.48\linewidth}
        \includegraphics[width=\linewidth]{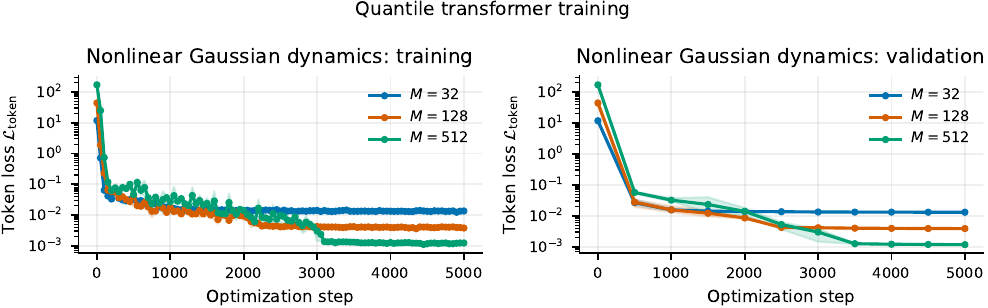}
    \end{minipage}\hfill
    \begin{minipage}[t]{0.48\linewidth}
        \includegraphics[width=\linewidth]{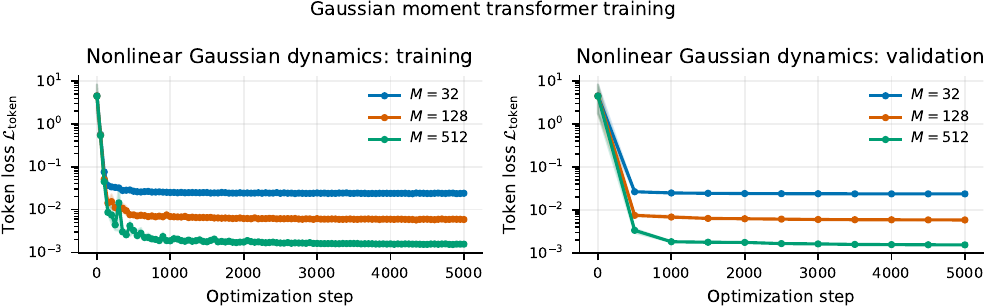}
    \end{minipage}
    \caption{Training and validation losses for the QT (left) and the MT (right) across all settings.}
    \label{fig:optimization-plot-3}
\end{figure}

\textbf{Training.} We train each model separately for every tuple in $\mathcal M_e \times \mathcal S_e$, over $5000$ steps, with convergence plots given in Figure~\ref{fig:optimization-plot-3}. Both learned models converge rapidly and remain stable, with validation loss closely tracking training loss. Performance improves with \(M\), and QT again benefits more visibly from continued optimization, whereas the MT reaches its plateau earlier.

\begin{figure}[h!]
    \centering
    
  \includegraphics[width=0.3\linewidth]{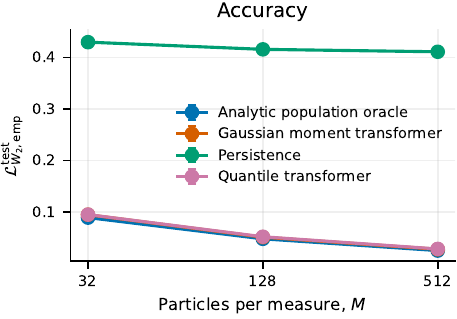}
    \hspace{0.5em}
\includegraphics[width=0.3\linewidth]{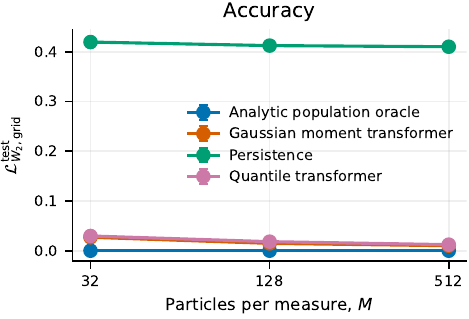}
    \hspace{0.5em}
\includegraphics[width=0.3\linewidth]{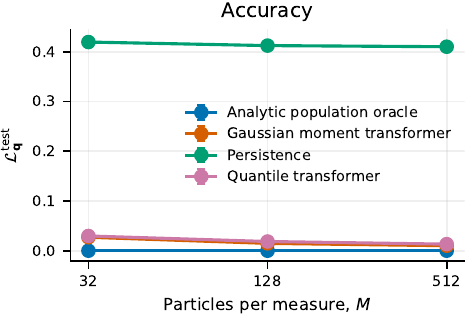}

    \caption{Test set accuracy at three levels of sampling $M \in \{32, 128, 512\}$.}
    \label{fig:accuracy-vs-M-2}
\end{figure}

\textbf{Evaluation metrics.} Performance evaluation uses the same baselines and metrics reported for Sections~\ref{sec:experiments} and~\ref{app-subsec:additional-exp-details-linear-gaussian}.
The prediction accuracy evaluation is given in Figure~\ref{fig:accuracy-vs-M-2}. We note that
both learned models substantially outperform Persistence across all particle counts and approach the analytic population oracle as \(M\) increases. The MT performs slightly better than the QT, consistent with the former's privileged knowledge of the Gaussian family. Persistence improves little with \(M\), indicating that its error is dominated by the changing nonlinear dynamics rather than sampling noise. The oracle has zero grid and quantile discrepancy by construction, while its empirical \(\wasstwo\) error decreases with \(M\) because of finite-sample variability. These experiments are consistent with QT's performance in the linear case.

\textbf{Geometry diagnostic.}
As in Section~\ref{app-subsec:additional-exp-details-linear-gaussian}, Figure~\ref{fig:token-bound-scatter-2} (left) verifies the encoder–decoder implementation and confirms that token-space errors have the intended Wasserstein interpretation.

\par\addvspace{4\baselineskip}

\subsection{Additional experiments: time-changing bimodal distribution }
\label{app-subsec:additional-bimodal-gaussian}

\begin{figure}[b!]
\centering
\includegraphics[width=0.30\linewidth]{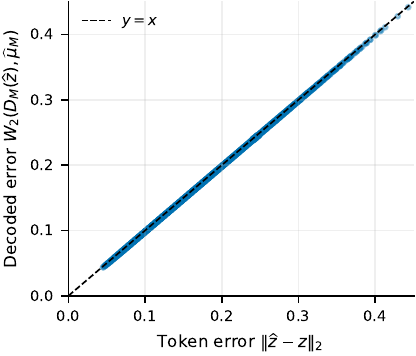}
\hfill
\includegraphics[width=0.67\linewidth]{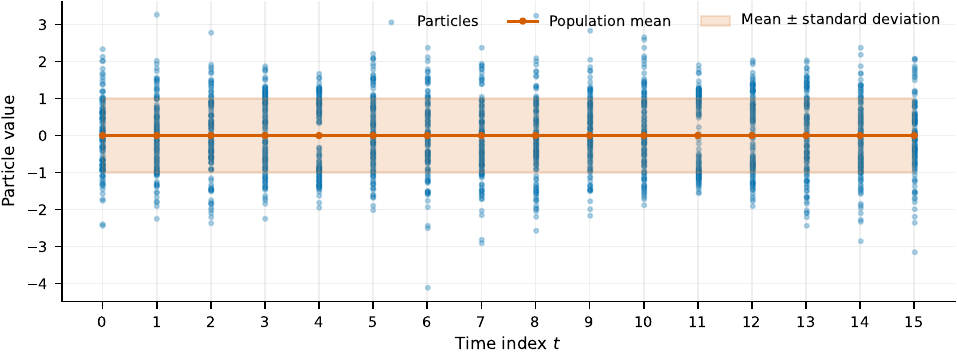}
\caption{Left: diagnostic comparing decoded empirical $\wasstwo$ error
with quantile-token error.
Right: an example of evolving empirical measures with constant
population mean and variance.}
\label{fig:bimodality-geometry}
\end{figure}

\textbf{Bimodal dynamics.}
We consider symmetric Gaussian mixtures
\begin{equation}
\mu_t
=
\frac12\normal(-a_t,1-a_t^2)
+
\frac12\normal(a_t,1-a_t^2),
\qquad
a_t=0.55+0.40\cos\left(\varphi+\frac{4\pi t}{15}\right),
\label{eq:bimodality-dynamics}
\end{equation}
where $\varphi\sim\operatorname{Unif}([0,2\pi))$ is sampled once per
trajectory. Particles are sampled independently from $\mu_t$, with
fresh sampling noise across time.
Since $a_t\in[0.15,0.95]$, the component variances remain positive.
The population mean and variance are constant at zero and one, respectively,
while the distribution transitions between unimodal and bimodal shapes.
This isolates forecasting of shape changes beyond location and scale. We chose this example such that MT fails, since mean and variance are constant through the sequence. 
We give a sample trajectory in Figure~\ref{fig:bimodality-geometry} (right).

\textbf{Train, validation and test data generation.} Here, we have only one experimental condition given by
\eqref{eq:bimodality-dynamics} ($\abs{\mathcal C_e}=1$) and $\mathcal M_e=\{32,128,512\}$, and
$\mathcal S_e=\{0,1,2\}$. The experiments test generalization to new initial conditions of a fixed
dynamical system. As in
Appendix~\ref{app-subsec:additional-exp-details-linear-gaussian},
each trajectory has $T=16$ point clouds sampled from $\mu_t$ independently over $t$. Validation and test sets are fixed per tuple of $\mathcal M_e \times \mathcal S_e$.

\begin{figure}[t!]
\centering
\includegraphics[width=\linewidth]{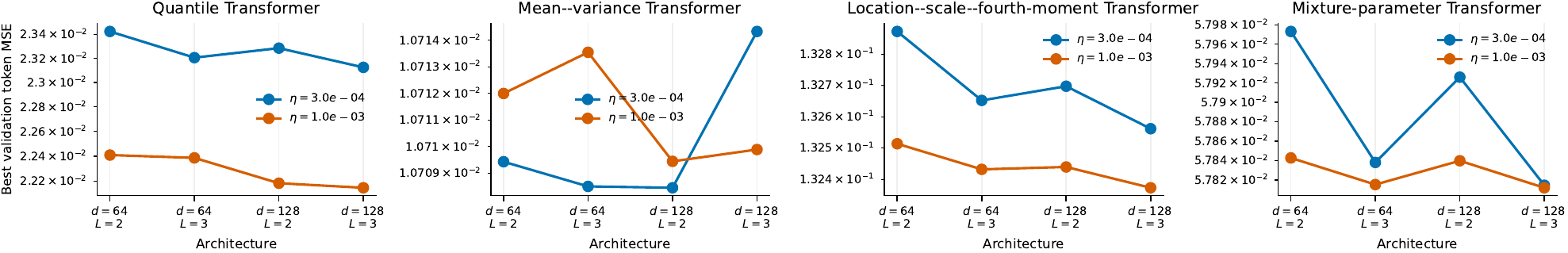}
\caption{Hyperparameter tuning for the four learned models.
Selection uses each model's native validation token loss.}
\label{fig:bimodality-tuning}
\end{figure}

\textbf{Hyperparameter tuning.} The fixed pilot configuration on which hyperparameters are tuned is $(s=0,M=128,T=15)$. The search space combinations and final selections are listed in Table~\ref{tab:bimodality-hyperparameter-search}, with plots reported in Figure~\ref{fig:bimodality-tuning}.

\begin{table}[b!]
\centering
\caption{Hyperparameter search space and selected values for the
evolving-bimodality experiment.}
\label{tab:bimodality-hyperparameter-search}
\begin{tabular}{llcccc}
\toprule
Hyperparameter
& \shortstack{Candidate\\values}
& \shortstack{Quantile\\transf.}
& \shortstack{Mean--var.\\transf.}
& \shortstack{Loc--scale--\\4th-mom\\transf.}
& \shortstack{Mixture-parameter\\transf.} \\
\midrule
Peak learning rate
& $\{10^{-3},\,3\times10^{-4}\}$
& $10^{-3}$ & $3\times10^{-4}$ & $10^{-3}$ & $10^{-3}$ \\
Hidden dimension
& $\{64,\,128\}$
& $128$ & $128$ & $128$ & $128$ \\
Transformer blocks
& $\{2,\,3\}$
& $3$ & $2$ & $3$ & $3$ \\
\bottomrule
\end{tabular}
\end{table}

\begin{figure}[t!]
\centering
\includegraphics[width=0.32\linewidth]{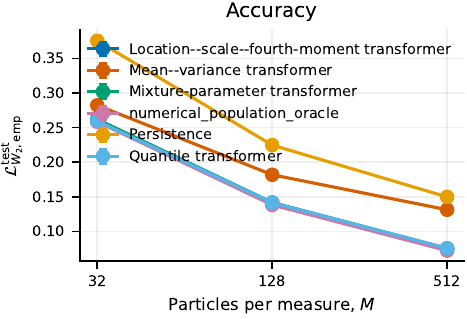}
\hfill
\includegraphics[width=0.32\linewidth]{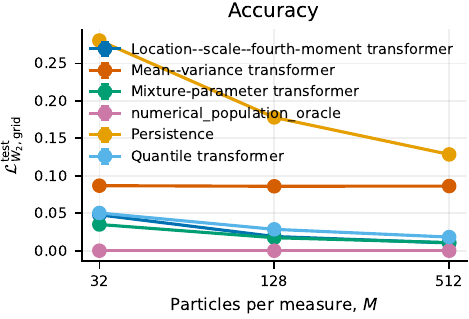}
\hfill
\includegraphics[width=0.32\linewidth]{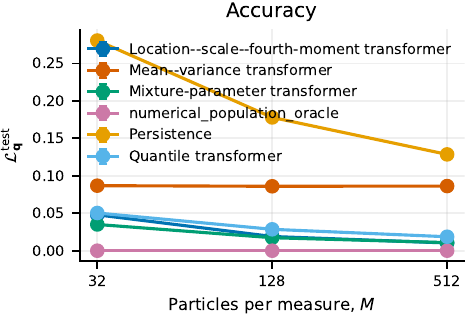}
\caption{Test accuracy for $M\in\{32,128,512\}$:
empirical $\wasstwo$ error (left), population-grid $\wasstwo$ discrepancy
(middle), and population-token discrepancy (right).
Results show the mean and sample standard deviation over three seeds.}
\label{fig:bimodal-seq-plot}
\end{figure}

\textbf{Baselines.}
We compare against Persistence and three learned summary Transformers.
The \emph{mean--variance Transformer} predicts empirical mean and log
standard deviation and decodes them as Gaussian midpoint quantiles (i.e., uses the wrong measure class and only works in the steps where the two distributions merge ---- See Figure~\ref{fig:bimodal-seq-plot}, steps $0$--$2$, $6$--$9$, $13$--$15$).
The \emph{location--scale--fourth-moment Transformer} assumes the family of measures 
$\mu_{m,\sigma,a}
=
\frac12\normal(m-\sigma a,\sigma^2(1-a^2))
+
\frac12\normal(m+\sigma a,\sigma^2(1-a^2))$.
It predicts $(\widehat m,\widehat\ell,\widehat\kappa)$ from empirical
mean, log standard deviation, and standardized kurtosis, then decodes as
$\mu_{\widehat m,e^{\widehat\ell},\widehat a}$, where
$\widehat a
=
\left(
\frac{3-\operatorname{clip}(\widehat\kappa,1,3)}{2}
\right)^{1/4}$.
Thus, the mixture family and its kurtosis--separation relation are
known, while location, scale, and separation are predicted.
The \emph{mixture-parameter Transformer} assumes even more information embodied as the family
$\mu_a
=
\frac12\normal(-a,1-a^2)
+
\frac12\normal(a,1-a^2)$ (i.e., it knows that the mean is zero and the standard deviation is one). It predicts only the separation parameter.

Both mixture baselines use deterministic numerical inverse-CDF decoding
on the midpoint quantile grid.
All learned baselines receive only empirical summaries, whereas the
\emph{numerical population oracle} uses the true separation $a_t$ to
construct the corresponding midpoint empirical measure.

\begin{figure}[h!]
\centering
\includegraphics[width=0.49\linewidth]{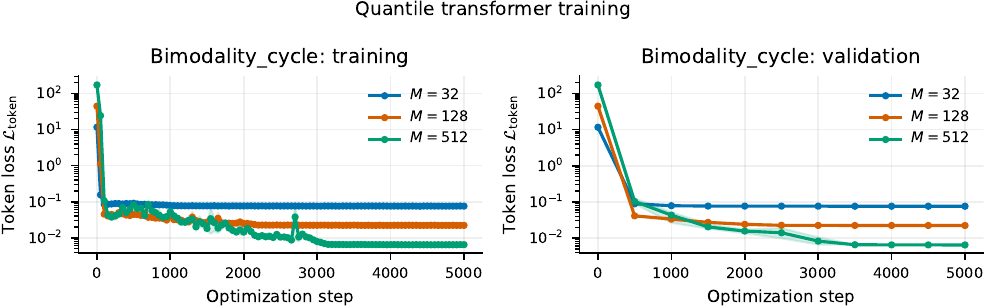}\hfill
\includegraphics[width=0.49\linewidth]{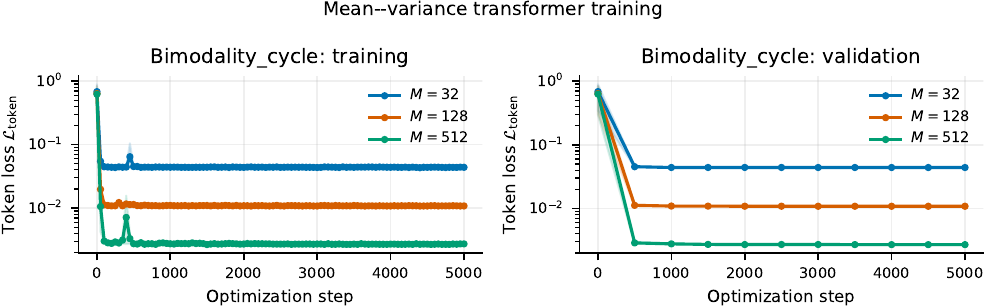}\\[3mm]
\includegraphics[width=0.49\linewidth]{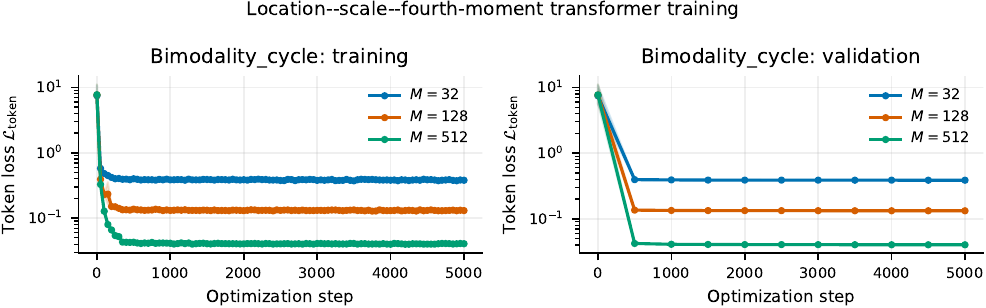}
\hfill
\includegraphics[width=0.49\linewidth]{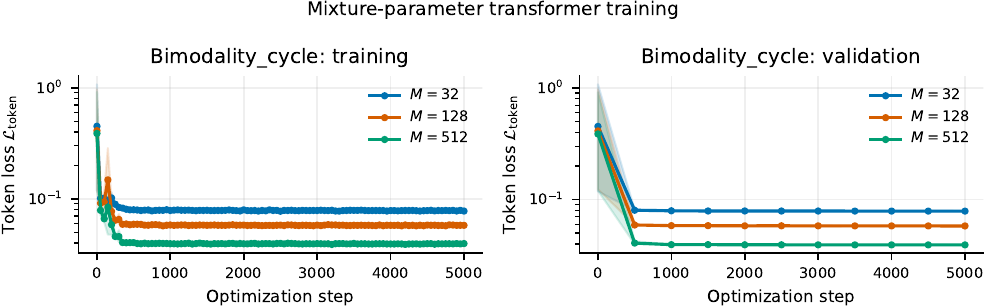}
\caption{Training and validation losses for QT and the
mean--variance, location--scale--fourth-moment, and mixture-parameter
transformers, respectively, in reading order.}
\label{fig:bimodality-convergence}
\end{figure}

\textbf{Training.}
We train each model separately for every tuple in $\mathcal M_e \times \mathcal S_e$, over $5000$ steps, with convergence plots given in Figure~\ref{fig:bimodality-convergence}. All models converge rapidly and remain stable, with validation loss closely tracking training loss. Performance improves with \(M\), and QT again benefits more visibly from continued optimization, compared to the summary transformers.

\textbf{Evaluation metrics.}
For the standardized mixture
$\mu_a=\frac12\normal(-a,1-a^2)+\frac12\normal(a,1-a^2)$,
the mean and variance are zero and one, respectively, so its standardized
kurtosis is
$\kappa(a)
=
\mathbb E[Y_a^4]
=
3-2a^4$.
Hence $a$ (i.e., the separation) can be recovered from kurtosis through
\[
g(\kappa)
=
\left(
\frac{3-\operatorname{clip}(\kappa,1,3)}{2}
\right)^{1/4}.
\]
Empirical standardized kurtosis is computed from centered particles using
the empirical variance with denominator $M$, floored at $10^{-6}$.
The location--scale--fourth-moment model applies $g$ to its predicted
kurtosis, while the mixture-parameter model predicts the corresponding
separation directly. For the latter, the unconstrained scalar predicted by the transformer, $b$, is mapped to the final prediction
$\widehat a = \min\{|b|,1-10^{-5}\}$ to enforce a valid parameter range.
To decode the mixture baselines, let $F_a =
\frac12
F_0\!\left(\frac{x+a}{\sqrt{1-a^2}}\right)
+
\frac12
F_0\!\left(\frac{x-a}{\sqrt{1-a^2}}\right)$ denote the CDF of the
standardized mixture $\mu_a$, where $F_0$ is the standard normal CDF. A mixture with location $m$, scale
$\sigma$, and separation $a$ is the law of
$X=m+\sigma Y_a$, where $Y_a\sim\mu_a$. Its quantile function therefore
satisfies
$F_{m,\sigma,a}^{-1}(u)
=
m+\sigma F_a^{-1}(u)$.
Evaluating this quantile function on the midpoint grid
$u_i=(i-\frac12)/M$ gives the normalized population token
\[
[\qq_M^{\mathrm{mix}}(m,\sigma,a)]_i
=
\frac{m+\sigma F_a^{-1}((i-\frac12)/M)}{\sqrt M}.
\]
Since $F_a^{-1}$ has no closed-form expression, each midpoint quantile
$F_a^{-1}((i-\frac12)/M)$ is computed numerically by solving
$F_a(x)=(i-\frac12)/M$ with $48$ bisection iterations over $x\in[-10,10]$.
The empirical, population-grid, and population-token errors
are defined as in Sections~\ref{sec:experiments} and~\ref{app-subsec:additional-exp-details-linear-gaussian}, using
$\qq_M^{\mathrm{mix}}(0,1,a_t)$ as the population reference and averaging
over $t\in[T]$.
The grid metric compares finite empirical measures obtained from the
midpoint quantiles, rather than computing the exact $\wasstwo$ distance
to the continuous mixture.
The oracle has zero grid and population-token discrepancy by construction.

Figure~\ref{fig:bimodal-seq-plot} shows test-set performance.
As $M$ increases, QT's
empirical $\wasstwo$ and its population grid errors decrease. The mean--variance model's grid error instead remains relatively constant, reflecting its inability to represent the changing shape. At $M=512$, the location--scale--fourth-moment and mixture-parameter
models achieve relatively smaller grid errors,
but their empirical errors are close to those
of QT and the population oracle.
Thus, our quantile tokens capture evolving distributional shape without
a prescribed mixture decoder, while family-aware summaries retain
an advantage in population-grid accuracy.

\textbf{Geometry diagnostic.} Figure~\ref{fig:bimodality-geometry}  (left) verifies the encoder–decoder implementation and confirms that token-space errors have the intended Wasserstein interpretation.

\par\addvspace{4\baselineskip}

\subsection{Additional experiments: nonlinear Student-$t$ dynamics}
\label{app-subsec:additional-nonlinear-student-t}

\begin{figure}[t!]
\centering
\includegraphics[width=0.30\linewidth]{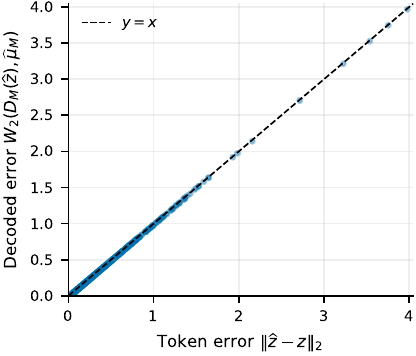}
\hfill
\includegraphics[width=0.67\linewidth]{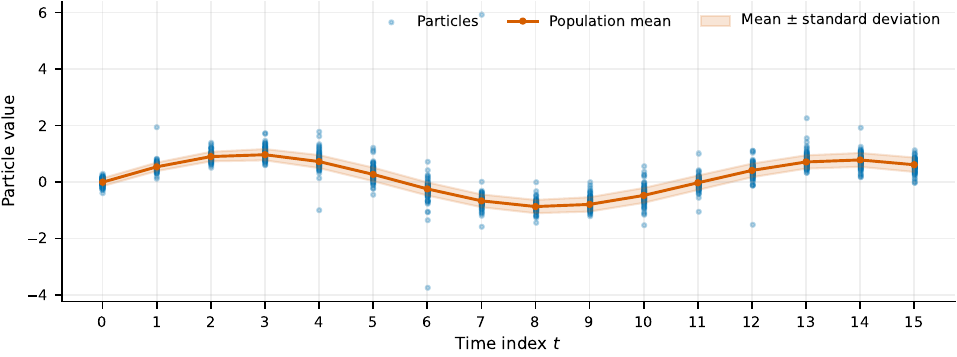}
\caption{Left: diagnostic comparing decoded empirical $\wasstwo$ error
with quantile-token error.
Right: an example empirical measure sequence under nonlinear
Student-$t$ dynamics.}
\label{fig:student-t-geometry}
\end{figure}

\textbf{Nonlinear Student-$t$ dynamics.}
We retain the location and scale dynamics and their initialization from
Section~\ref{app-subsec:additional-nonlinear-gaussian-dynamics},
replacing only the Gaussian observation law by
\begin{equation}
Y_t=m_t+\sigma_t Z_\nu,
\qquad
Z_\nu=\sqrt{\frac{\nu-2}{\nu}}\,U_\nu,
\qquad
U_\nu\sim t_\nu,
\qquad \nu=3.
\label{eq:student-t-observations}
\end{equation}
The standardized variable $Z_\nu$ has zero mean and unit variance,
with $m_t$ and $\sigma_t$ giving the
mean and standard deviation.
This experiment tests distributional forecasting under heavy-tailed
observations while preserving the underlying parameter dynamics.
Figure~\ref{fig:student-t-geometry} shows an example sequence.

\textbf{Train, validation and test data generation.} Here, we have only one experimental condition given by
\eqref{eq:student-t-observations} ($\abs{\mathcal C_e}=1$) and $\mathcal M_e=\{32,128,512\}$, and
$\mathcal S_e=\{0,1,2\}$. As in Appendix~\ref{app-subsec:additional-nonlinear-gaussian-dynamics}, predictions are scored after observing at least
two measures, giving 14 predictions. Validation and test sets are fixed per tuple of $\mathcal M_e \times \mathcal S_e$.

\begin{figure}[b!]
\centering
\includegraphics[width=0.87\linewidth]{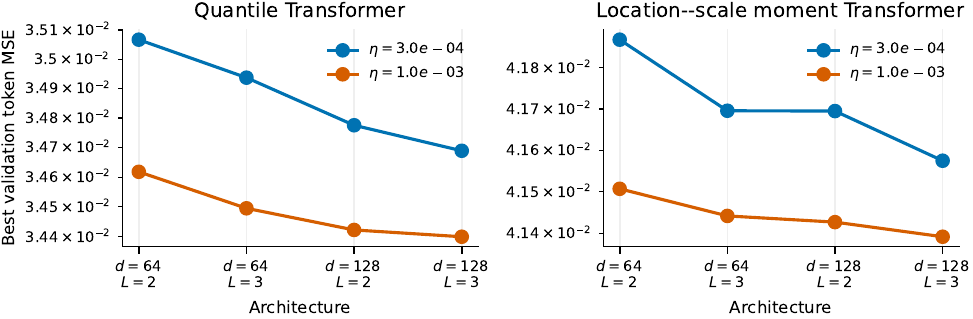}
\caption{Hyperparameter tuning for the QT and the
MT under Student-$t$ observations.}
\label{fig:student-t-tuning}
\end{figure}

\textbf{Hyperparameter tuning.}
The fixed pilot configuration on which hyperparameters are tuned is $(s=0,M=128,T=15,\nu=3)$. The search space combinations and final selections are listed in Table~\ref{tab:student-t-hyperparameter-search}, with plots reported in Figure~\ref{fig:student-t-tuning}.

\begin{table}[t!]
\centering
\caption{Hyperparameter search space and selected values for the
nonlinear Student-$t$ experiment.}
\label{tab:student-t-hyperparameter-search}
\begin{tabular}{llcc}
\toprule
Hyperparameter
& \shortstack{Candidate\\values}
& \shortstack{Quantile\\Transformer}
& \shortstack{Shared moment\\Transformer} \\
\midrule
Peak learning rate
& $\{10^{-3},\,3\times10^{-4}\}$
& $10^{-3}$ & $10^{-3}$ \\
Hidden dimension
& $\{64,\,128\}$
& $128$ & $128$ \\
Transformer blocks
& $\{2,\,3\}$
& $3$ & $3$ \\
\bottomrule
\end{tabular}
\end{table}


\textbf{Baselines.}
We use \emph{Persistence},and a learned
\emph{Moment Transformer} (MT) that predicts
$(\widehat m,\widehat\ell)$ from empirical mean and log standard
deviation. The trained MT assumes the measure family
\[
\widehat Y_{t}
=
\widehat m
+
e^{\widehat\ell}
\sqrt{\frac{\nu-2}{\nu}}\,U_\nu,
\qquad
U_\nu\sim t_\nu,
\qquad
\nu=3.
\]
Since $\operatorname{Var}(U_\nu)=\nu/(\nu-2)$ for $\nu>2$, the factor
$\sqrt{(\nu-2)/\nu}$ standardizes the random variable to unit
variance. Hence, the decoder's $\widehat m$ and
$e^{\widehat\ell}$ estimate the population mean and standard
deviation.

The Student-$t$
decoder is therefore given the correct observation family and degrees of freedom, and is thus privileged. The \emph{population oracle} uses the true
$(m_t,\sigma_t)$ together with the known Student-$t$ observation law
$Y_t
=
m_t
+
\sigma_t
\sqrt{\frac{\nu-2}{\nu}}\,U_\nu,
\;
\nu=3,$
and returns the corresponding midpoint-quantile-based empirical measure.

\begin{figure}[b!]
\centering
\includegraphics[width=0.85\linewidth]{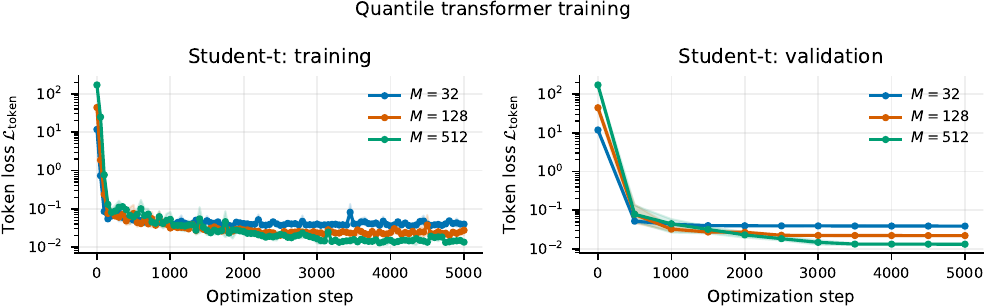}
\vspace{0.5em}
\includegraphics[width=0.85\linewidth]{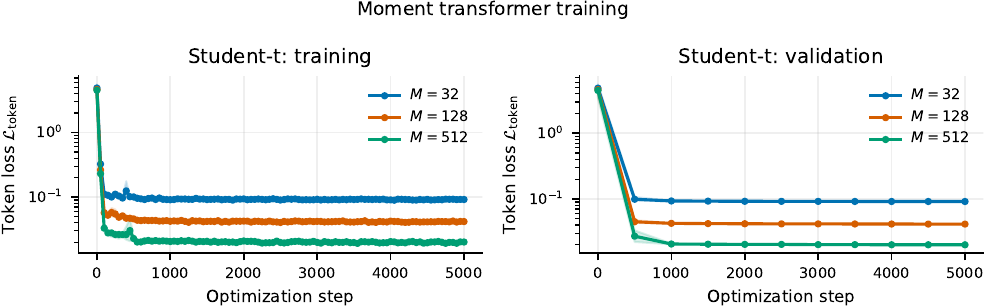}
\caption{Training and validation losses for the Quantile Transformer
(top) and shared moment Transformer (bottom) in the nonlinear
Student-$t$ experiment.}
\label{fig:student-t-convergence}
\end{figure}

\textbf{Training.}
We train each model separately for every tuple in $\mathcal M_e \times \mathcal S_e$, over $5000$ steps, with convergence plots given in Figure~\ref{fig:student-t-convergence}. Both learned models converge rapidly and remain stable, with validation loss closely tracking training loss. Performance improves with \(M\), and QT again benefits more visibly from continued optimization, whereas the MT reaches its plateau earlier.

\textbf{Evaluation metrics.}
The moment-model variant is decoded by evaluating the quantile
function of their assumed continuous output law on the midpoint grid
$u_i=\frac{i-\frac12}{M},
\; i\in[M]$.

For the Student-$t$ decoder, let $F_\nu$ denote the CDF of the standard
Student-$t$ distribution with $\nu$ degrees of freedom. If
$U_\nu\sim t_\nu$, then $F_\nu^{-1}(u)$ is its quantile function.
Since
$Z_\nu
=
\sqrt{\frac{\nu-2}{\nu}}\,U_\nu$
has unit variance, and
$Y=m+\sigma Z_\nu$,
the quantile function of the corresponding location--scale Student-$t$
law is
$F_{t_\nu;m,\sigma}^{-1}(u)
=
m
+
\sigma\sqrt{\frac{\nu-2}{\nu}}\,
F_\nu^{-1}(u)$.
Evaluating this quantile function on the midpoint grid and applying the
$1/\sqrt M$ token normalization gives
\begin{equation}
[\qq_M^{t_\nu}(m,\sigma)]_i
=
\frac{1}{\sqrt M}
\left[
m+\sigma\sqrt{\frac{\nu-2}{\nu}}\,
F_\nu^{-1}\left(\frac{i-\frac12}{M}\right)
\right],
\qquad i\in[M].
\label{eq:student-t-quantile-decoder}
\end{equation}
The Student-$t$ quantiles $F_3^{-1}(u_i)$ are evaluated numerically.  Applying the empirical decoder to a normalized token returns the equally weighted empirical
measure supported on the corresponding midpoint quantiles. In
particular,
$D_M\!\left(\qq_M^{t_3}(\widehat m,e^{\widehat\ell})\right)
=
\frac1M\sum_{i=1}^M
\delta_{\widehat m+
\frac{e^{\widehat\ell}}{\sqrt3}
F_3^{-1}((i-\frac12)/M)}$.
The empirical, population-grid, and population-token losses
are defined as in Sections~\ref{sec:experiments} and~\ref{app-subsec:additional-exp-details-linear-gaussian}. For the population-based metrics, the reference token is
the correctly specified Student-$t$ token
$\qq_M^{t_3}(m_t,\sigma_t)$ constructed from the true population
parameters. 

\begin{figure}[t!]
\centering
\includegraphics[width=0.32\linewidth]{figures/studentt_1d_synthetic/accuracy_vs_M.pdf}
\hfill
\includegraphics[width=0.32\linewidth]{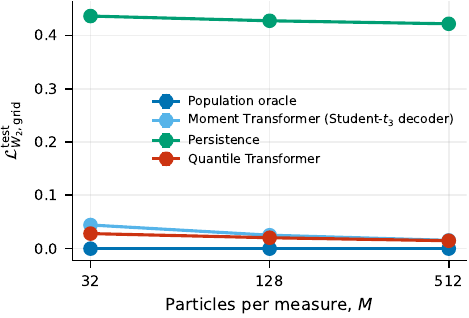}
\hfill
\includegraphics[width=0.32\linewidth]{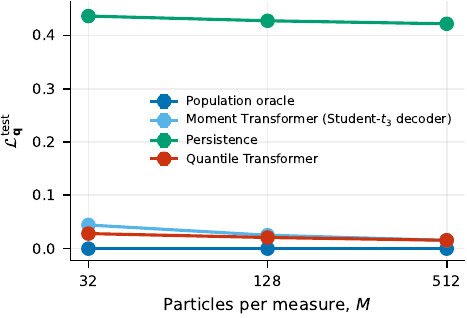}
\caption{Test accuracy for $M\in\{32,128,512\}$:
empirical $\wasstwo$ error (left), population-grid $\wasstwo$ discrepancy
(middle), and population-token discrepancy (right).
Results show the mean and sample standard deviation over three seeds.
The two moment-model curves use the same checkpoints and differ
only in their decoders.}
\label{fig:student-t-accuracy}
\end{figure}

Figure~\ref{fig:student-t-accuracy} reports prediction errors.
As $M$ increases from $32$ to $512$, the QT's $\wasstwo$ and population grid errors decrease.
At $M=512$, the correctly specified moment decoder achieves
empirical error close to the QT and
the population oracle. Its grid discrepancy stays slightly above the QT's value.

Persistence remains substantially less accurate, as expected.
Thus the quantile prediction remains competitive with a
correctly specified parametric decoder even under heavy-tailed observations.

\textbf{Geometry diagnostic.}
Figure~\ref{fig:student-t-geometry} (left) verifies the encoder–decoder implementation and confirms that token-space errors have the intended Wasserstein interpretation.

\par\addvspace{4\baselineskip}

\subsection{Additional experiments: multivariate Gaussian dynamics}
\label{app-subsec:multivariate-gaussian}

\textbf{Dynamical system parameters.}
We extend the Gaussian linear dynamical system of
Appendix~\ref{app-subsec:additional-exp-details-linear-gaussian}
to observations in $\mathbb R^5$, retaining latent dimension $p=10$.
The population parameters evolve as
\[
\mm_{t+1}=\AA\mm_t,
\qquad
\PP_{t+1}=\AA\PP_t\AA^\top+\QQ,
\]
and the observation law is
\[
\mu_t=\normal(\bb_t,\CC_t),
\qquad
\bb_t=\HH\mm_t,
\qquad
\CC_t=\HH\PP_t\HH^\top+\RR.
\]
Define the equicorrelation matrix
$\EE_r(a)=(1-a)\II_r+a\boldsymbol 1_r\boldsymbol 1_r^\top$.
We use
$\QQ=0.03^2\EE_{10}(0.25),\,
\RR=0.10^2\EE_5(0.30)$.
Writing $\ee_j$ for the coordinate vectors in $\mathbb R^{10}$,
row $i$ of the observation matrix is
\[
\HH_{i,:}
=
\frac{
0.8e_i^\top+0.45\ee_{i+5}^\top
+0.2e_{1+(i\bmod 5)}^\top
}{
\sqrt{0.8^2+0.45^2+0.2^2}
},
\qquad i=1,\ldots,5.
\]
For each trajectory, we independently sample
$\mm_0\sim\operatorname{Unif}([-2,2]^{10})$ and 
$a_{0,j}\overset{\mathrm{iid}}{\sim}
\operatorname{Unif}([0.10,0.60])$,
and set
$\PP_0=\operatorname{Diag}(\boldsymbol a_0)
\EE_{10}(0.35)\operatorname{Diag}(\boldsymbol a_0)$. We use the same three transition regimes as in the scalar Gaussian
experiment. The stable matrix is tridiagonal, with
\[
[\AA_{\mathrm{st}}]_{ii}=0.80,\qquad
[\AA_{\mathrm{st}}]_{i,i+1}=0.12,\qquad
[\AA_{\mathrm{st}}]_{i+1,i}=-0.08,
\]
and all other entries being zero. Its spectral radius is
$\rho(\AA_{\mathrm{st}})\approx0.82$.
The marginally stable and unstable matrices are
\[
\AA_{\mathrm{ms}}
=\frac{A_{\mathrm{st}}}{\rho(A_{\mathrm{st}})},
\qquad
\AA_{\mathrm{un}}
=\frac{1.1\AA_{\mathrm{st}}}{\rho(\AA_{\mathrm{st}})},
\]
with spectral radii $1$ and $1.1$, respectively.
All remaining data-generation parameters are shared.

\begin{table}[b!]
\centering
\caption{Hyperparameter search space and selected values for the
multivariate Gaussian experiment.}
\label{tab:mv-gaussian-tuning}
\begin{tabular}{llll}
\toprule
Hyperparameter
& \shortstack{Candidate\\values}
& \shortstack{Sliced-quantile\\Transformer}
& \shortstack{Gaussian moment\\Transformer} \\
\midrule
Peak learning rate
& $\{3\times10^{-4},10^{-4}\}$
& $3\times10^{-4}$ & $3\times10^{-4}$ \\
Hidden dimension
& $\{256,512\}$
& $512$ & $512$ \\
Transformer blocks
& $\{3,4\}$
& $4$ & $4$ \\
\bottomrule
\end{tabular}
\end{table}
\begin{figure}[t!]
\centering
\includegraphics[width=0.9\linewidth]
{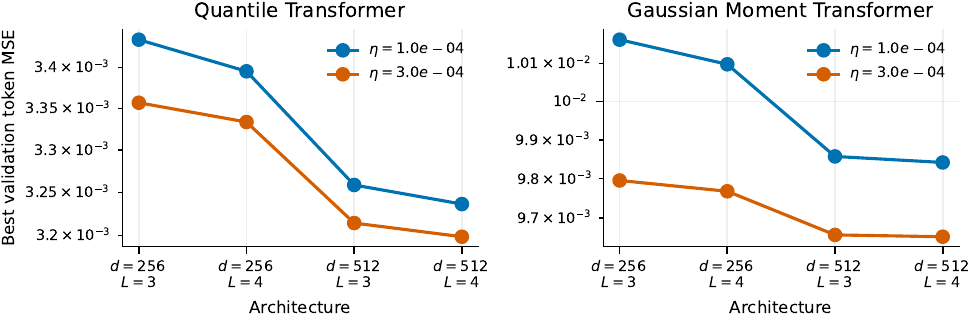}
\caption{Best validation token loss for each hyperparameter candidate.}
\label{fig:mv-gaussian-tuning}
\end{figure}
\textbf{Train, validation and test data generation.} Here, $\mathcal C_e = \{\AA_{\mathrm{st}},\AA_{\mathrm{ms}},\AA_{\mathrm{un}}\}$,  \(\mathcal M_e = \{32,128,512\}\), \(\mathcal S_e = \{0,1,2\}\). The experiment tests the
generalization to new trajectories of a single dynamical system (i.e., fixed $\AA$, $\cc$). Each trajectory consists $T=16$ point clouds sampled from $\mu_t$ independently across time. Validation and test sets are fixed for every tuple in $\mathcal C_e \times \mathcal M_e \times \mathcal S_e$.

\textbf{Hyperparameter tuning.}
The fixed pilot configuration for hyperparameter tuning is $(s=0, M=512, \AA = \AA_{\mathrm{ms}})$. The search space combinations and final selections are listed in Table~\ref{tab:mv-gaussian-tuning}. Tuning plots are reported in Figure~\ref{fig:mv-gaussian-tuning}. Tuning uses FP32 on an NVIDIA L4 GPU.

Different from the shared architecture and optimization choices in Tables~\ref{tab:transformer-architecture}
and~\ref{tab:optimization-parameters}, we use eight attention
heads, feed-forward width $4d_{\mathrm{model}}$, batch size
$256$, and $20{,}000$ updates, with $2{,}000$ warmup steps
and validation every $2{,}000$ steps. The minimum learning
rate is $0.1\eta_{\max}$.

\textbf{Baselines.}
We compare QT with Persistence, a Gaussian
MT, and a population oracle.
The moment Transformer uses a $20$-dimensional token containing
the empirical mean and the lower-triangular entries of
$\operatorname{chol}(\widehat\Sigma+10^{-5}I_5)$,
where $\widehat\Sigma$ uses divisor $M$.
Its predicted mean and triangular factor specify
$\normal(\widehat b,LL^\top)$, after replacing diagonal entries
of $L$ by $\max\{|L_{ii}|,10^{-3}\}$.

We decode MT predictions and the population oracle into $M$-particle clouds using the same fixed standard
Gaussian reference cloud.
The latter results by applying the standard-normal quantile function \(\phi_0\) coordinatewise to a scrambled five-dimensional
Sobol seeded at $0$, and coordinates clipped to
$[10^{-6},1-10^{-6}]$.
We then transform the cloud by the predicted or true location and symmetric
covariance square root.
The population oracle is thus a discretization
of the true law.

The Quantile Transformer uses the one-dimensional directions in $\cV$~\eqref{eq:elliptical-identifying-directions}, with $L_d = L_5 = \abs{cV_5} = 15$. Projected particles are sorted separately along each direction,
concatenated, and normalized by $1/\sqrt{15M}$.
The input to the learned linear projection is multiplied by
$\sqrt{15M}$, and the output projection is divided by the same
factor. Training targets and losses retain their normalized units.

Predicted tokens are decoded using the variable-generator
elliptical construction developed in Appendix~\ref{app-subsec:decoder-reconstruction}.
Directional predictions are projected onto the cone of
nondecreasing sequences by equal-weight isotonic regression.
Their moments determine a reconstructed location $\widehat b$
and covariance $\widehat C$, with negative covariance eigenvalues
replaced by zero.
The standardized, symmetrized marginal constructed from these
repaired slices is then used to estimate the radial law.

The numerical schedules of decoder parameters in~\eqref{eq:schedules} are
$n_M=\lceil M^{1/4}\rceil+\lceil\sqrt5\rceil$,
$K_M=\lceil\sqrt M\rceil$,
$\rho_M=\kappa_M=\tau_M=M^{-1}$.
The radial support is
\[
\mathcal R_M
=
\{j/n_M \, \mid \, j \in \{0\} \cup [n_M^2]\}\cup\{\sqrt5\},
\]
and the absolute-marginal CDF is evaluated at
$x_k=\tan\!\bigl(\frac{\pi}{2}(k-\frac12)/K_M\bigr)$,
$k \in [K_M]$.
Writing $\widehat p_k$ for these CDF values and
$A_{kj}=\mathbb P(|r_jU_1|\leq x_k)$ with
$U\sim\operatorname{Unif}(\mathbb S^4)$, the radial
weights solve
\[
\min_{w\geq0}
\frac{1}{K_M}\|Aw-\widehat p\|_2^2+\rho_M\|w\|_2^2
\quad\text{subject to}\quad
\sum_jw_j=1,\qquad
\sum_jw_jr_j^2=5.
\]

The problem is implemented in CPU float64 using CVXPY~1.7.5
and OSQP~1.1.3, with absolute and relative tolerances $10^{-8}$,
polishing enabled, and at most $20,000$ iterations.
An unsuccessful numerical acceptance check triggers an OSQP
retry at tolerance $10^{-10}$ with $100,000$ iterations,
followed, if necessary, by Clarabel~0.11.1 at tolerance
$10^{-10}$ with $500$ iterations.
Warm starts are disabled.
Accepted weights satisfy post-repair feasibility tolerance
$10^{-10}$ and a computed primal--dual objective-gap bound
of at most $\tau_M$.
If either degeneracy condition from the appendix holds,
$\beta\leq\kappa_M$ or
$\|\phi^{\mathrm{sym}}\|_{L^2}\leq\kappa_M$,
the radial law is replaced by $\delta_{\sqrt5}$,
retaining the reconstructed location and covariance as
parameters of the underlying elliptical law.

For particle synthesis, the number of radial groups is
$R_M=\lfloor\sqrt M\rfloor$,
without dimension adjustment, giving $R_M \in \{5,11,22\}$ for
$M \in \{32,128,512\}$, respectively.
Write $M=qR_M+r$, with $0\leq r<R_M$, and assign
$k_g=q+\boldsymbol 1_{\{g<r\}}$, $g \in \{0\} \cup [R_M-1]$.
Let $p_g=k_g/M$, $\ell_0=0$, and
$\ell_{g+1}=\ell_g+p_g$.
For the fitted radial law $\widehat\nu_M$, group $g$ uses
the radial quantile average
\[
\bar r_g
=\frac{1}{p_g}
\int_{\ell_g}^{\ell_{g+1}}F_{\widehat\nu_M}^{-1}(u)\,du.
\]

We use randomly rotated antipodal orthogonal blocks to reduce
finite-sample angular imbalance, since every complete block
has zero mean and isotropic second moment.
Formally, for each group $g$ and block $b$, draw
$G_{g,b}\in\mathbb R^{5\times5}$ with independent standard-normal
entries and compute its QR decomposition, adjusting signs so
that the diagonal of the triangular factor is nonnegative.
If $u_{g,b,1},\ldots,u_{g,b,5}$ are the columns of the resulting
orthogonal matrix, form
\[
\mathcal B_{g,b}
=
(u_{g,b,1},-u_{g,b,1},\ldots,
 u_{g,b,5},-u_{g,b,5}).
\]
Each complete block satisfies
$\frac1{10}\sum_{u\in\mathcal B_{g,b}}u=0,
\;
\frac1{10}\sum_{u\in\mathcal B_{g,b}}uu^\top=\frac15I_5$.
We concatenate independently generated blocks within each group
and retain the first $k_g$ directions, denoted $u_{g,a}$.
A truncated block need not retain exact isotropy.
The decoded measure is
\[
\widehat\mu_M^{\mathrm{pred}}
=
\frac1M
\sum_{g=0}^{R_M-1}\sum_{a=1}^{k_g}
\delta_{\widehat b+\bar r_g\widehat C^{1/2}u_{g,a}},
\]
where $\widehat C^{1/2}$ is the symmetric positive-semidefinite
square root.
Radial averaging and angular truncation mean that this finite
cloud need not have covariance exactly $\widehat C$.

For construction we pick seed $c\in \{0\} \cup [9]$ and the zero-indexed
group $g$, NumPy PCG64 is initialized with
\texttt{SeedSequence([c,5,$R_M$,g,314159])}.
For each $(M,c)$, the resulting direction arrays are fixed and
reused across all prediction times, trajectories, training seeds,
and transition regimes.
Different groups use separately randomized block sequences.

\begin{figure}[t!]
    \centering
    \begin{minipage}[t]{0.48\linewidth}
        \centering
        \includegraphics[width=\linewidth]{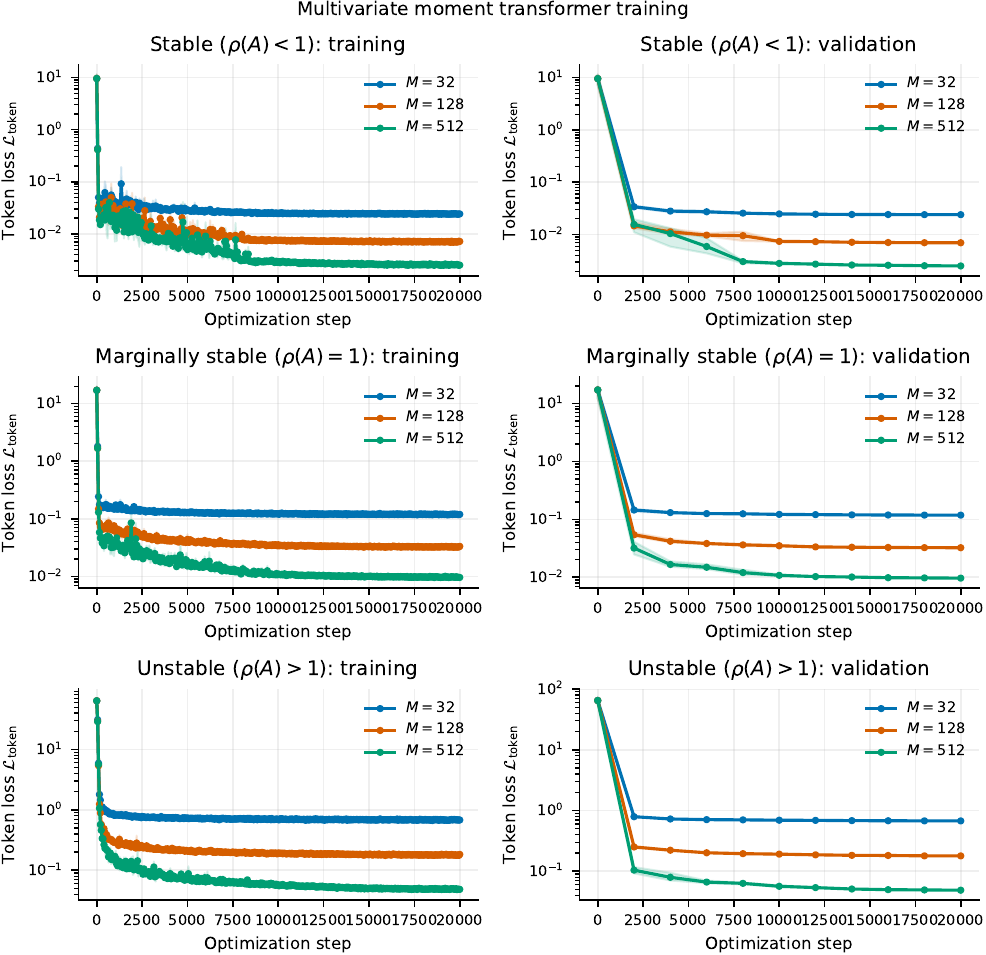}
        \caption{Training convergence for the multivariate Gaussian moment transformer.}
        \label{fig:mv-gaussian-training-moment}
    \end{minipage}\hfill
    \begin{minipage}[t]{0.48\linewidth}
        \centering
        \includegraphics[width=\linewidth]{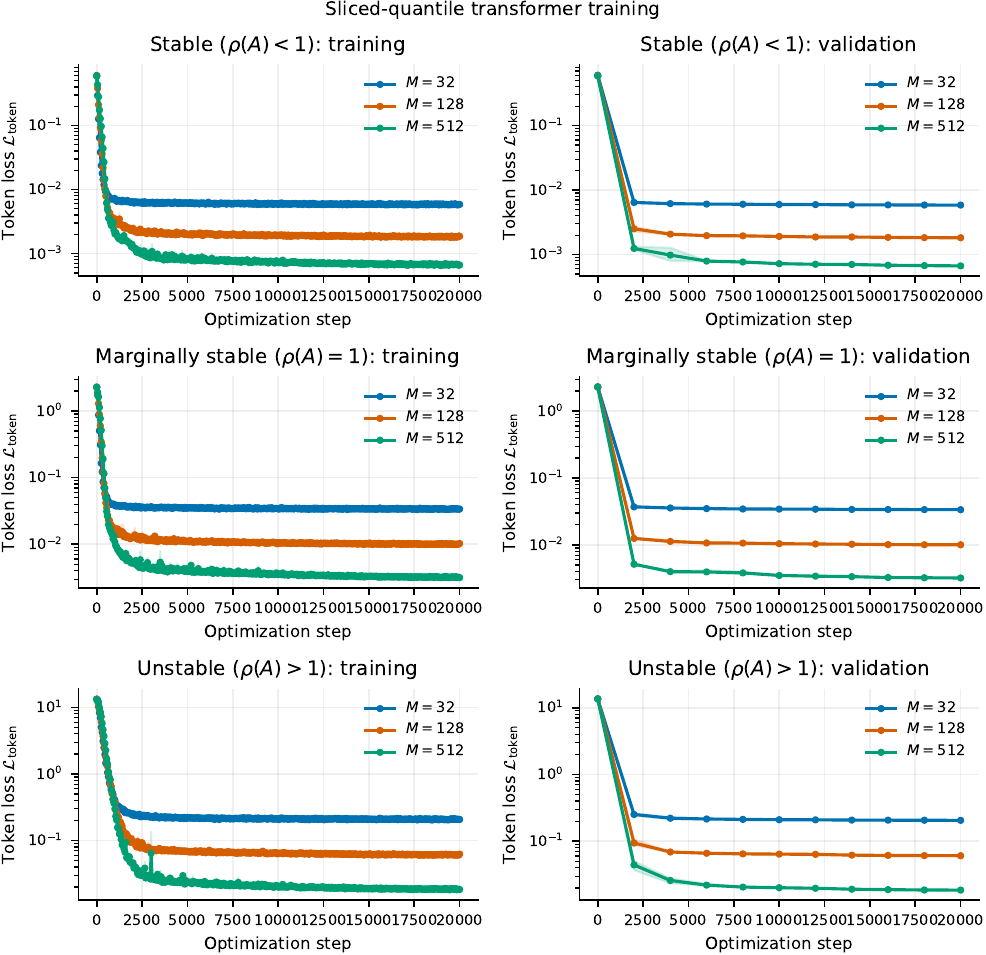}
        \caption{Training convergence for the Quantile Transformer.}
        \label{fig:mv-gaussian-training-quantile}
    \end{minipage}
\end{figure}

\textbf{Training.} 
We train each model separately for every tuple in $\mathcal C_e \times \mathcal M_e \times \mathcal S_e$, over $20{,}000$ steps, with convergence plots given in Figures~\ref{fig:mv-gaussian-training-quantile}~and~\ref{fig:mv-gaussian-training-moment}. Both learned models converge rapidly, with QT stabilizing earlier than MT, and remain stable, with validation loss closely tracking training loss. As before, performance improves with \(M\).

\textbf{Evaluation metrics.}
We report
$\mathcal L^{\mathrm{test}}_{\wasstwo,\mathrm{emp}}$
and $\mathcal L^{\mathrm{test}}_{\qq}$.
The former compares each predicted $M$-particle measure with
the observed target cloud.
For equally weighted clouds $X=(x_a)_{a=1}^M$ and
$Y=(y_a)_{a=1}^M$ in $\mathbb R^5$, we compute
\[
\wasstwo(X,Y)
=
\left(
\min_{\pi\in\mathfrak S_M}
\frac1M\sum_{a=1}^M\|x_a-y_{\pi(a)}\|_2^2
\right)^{1/2}.
\]
The assignment problem is solved in CPU float64 using
\texttt{scipy.optimize.linear\_sum\_assignment}, without
slicing or entropic regularization.
For the Quantile Transformer, distances are evaluated separately
for the $10$ fixed angular constructions and then averaged.

The population reference for the token metric uses Gaussian
quantile cell averages,
\[
[\qq_{t,M}^{\star}]_{\ell,i}
=
\frac{
v_\ell^\top\bb_t+
\sqrt{v_\ell^\top\CC_t v_\ell}\,\gamma_{i,M}
}{\sqrt{15M}},
\qquad
\gamma_{i,M}
=
M\int_{(i-1)/M}^{i/M}
\phi_0(u)\,du.
\]
The token loss compares this reference with the raw predicted
token, before isotonic repair or decoding.
Moment predictions are converted to population tokens using
their predicted Gaussian parameters; Persistence uses the
preceding empirical token, and the oracle uses
$\qq_{t,M}^{\star}$ itself.
Thus, the oracle has zero token error but generally nonzero
empirical Wasserstein error.

\begin{figure}[h!]
\centering
\includegraphics[width=0.9\linewidth]
{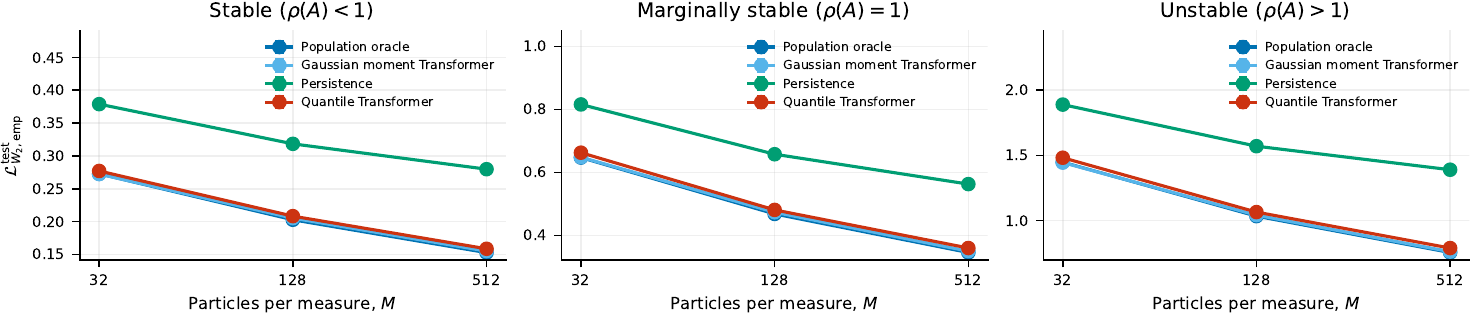}
\medskip
\includegraphics[width=0.9\linewidth]
{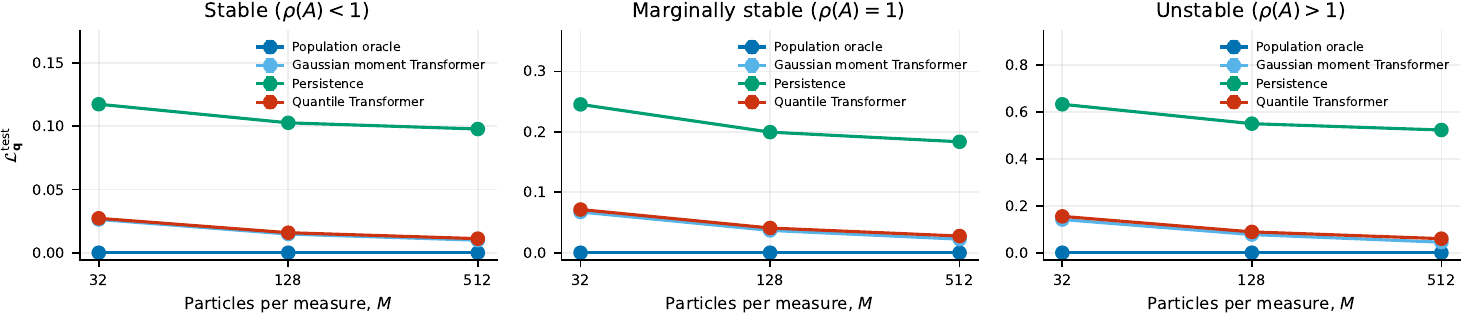}
\caption{Test errors versus particle count: empirical $\wasstwo$ distance 
(top) and
population-token Euclidean error (bottom).
Results show means and sample standard deviations across three seeds.}
\label{fig:mv-gaussian-accuracy}
\end{figure}

Both losses are averaged over the $2,048$ test trajectories and
$15$ scored prediction times, then summarized by the mean and
sample standard deviation across the three training seeds.
For the Quantile Transformer's Wasserstein loss, averaging over
angular constructions occurs within each run before aggregation
across training seeds.
Figure~\ref{fig:mv-gaussian-accuracy} reports
these two metrics.

Figure~\ref{fig:mv-gaussian-accuracy} depicts QT and baseline performance on test data. The evaluation uses the selected training checkpoints with MPS inference and CPU float64 decoding and transport for decoding. Both learned models substantially outperform Persistence across all
three regimes, with errors decreasing as $M$ increases in Figure~\ref{fig:mv-gaussian-accuracy}. The Gaussian MT consistently achieves lower errors due to its privileged class knowledge, but the class-agnostic QT with balanced elliptical decoding remains close to both it and the population oracle in empirical \(\wasstwo\). As expected, errors peak in the unstable regime.

\par\addvspace{4\baselineskip}

\subsection{Additional experiments: multivariate Student-t dynamics}
\label{app-subsec:multivariate-student}

\textbf{Dynamical system parameters.}
We consider correlated Student-$t$ measures in dimension $d=5$
with $\nu=3$ degrees of freedom.
For each coordinate $j=1,\ldots,5$, the location and marginal
log standard deviation evolve according to
\begin{align*}
m_{t+1,j}
&=2(0.98)\cos(0.55)m_{t,j}
  -(0.98)^2m_{t-1,j}-0.03m_{t,j}^3,\\
\ell_{t+1,j}
&=0.75\ell_{t,j}+0.15m_{t,j}^2-0.40,
\qquad t\geq1,
\end{align*}
where $\sigma_{t,j}=\exp(\ell_{t,j})$.
For each trajectory, all initial coordinates are sampled independently:
\[
m_{0,j},m_{1,j}\overset{\mathrm{iid}}{\sim}
\operatorname{Unif}([-1,1]),
\qquad
\sigma_{0,j},\sigma_{1,j}\overset{\mathrm{iid}}{\sim}
\operatorname{Unif}([0.12,0.35]).
\]
Set
$\bb_t=(m_{t,1},\ldots,m_{t,5})^\top$, $D_t=\operatorname{Diag}(\sigma_{t,1},\ldots,\sigma_{t,5})
$, $\CC_t=D_tE_5(0.35)D_t$,
using the equicorrelation notation from Section~\ref{app-subsec:multivariate-gaussian}.
The population law has location $\bb_t$ and covariance $\CC_t$, with the Student-$t$ scale matrix
$(\nu-2)\CC_t/\nu=\CC_t/3$.

\begin{figure}[b!]
\centering
\includegraphics[width=0.84\linewidth]
{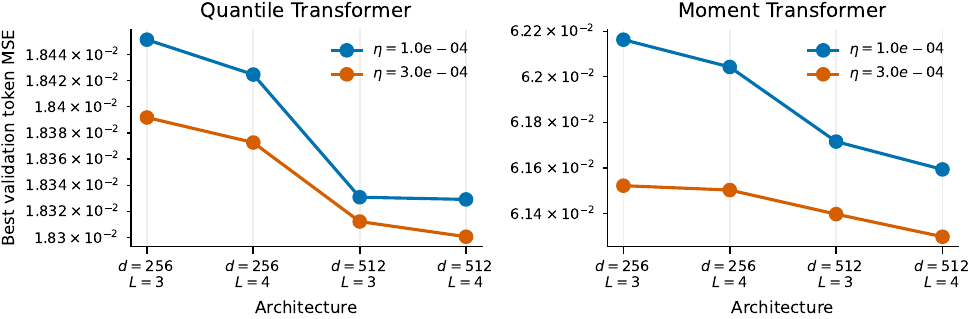}
\caption{Best validation token loss for each hyperparameter candidate,
with independent selection for each model.}
\label{fig:mv-student-tuning}
\end{figure}

\textbf{Train, validation and test data generation.} Given $L_tL_t^\top=\CC_t$, with $L_t$ the Cholesky factor,
each particle is generated as
\[
Y_{t,a}
=
\bb_t+\sqrt{\frac{\nu-2}{U_{t,a}}}\,L_tZ_{t,a},
\quad
Z_{t,a}\sim\normal(0,I_5),
\quad
U_{t,a}\sim\chi^2_\nu,
\]
with $Z_{t,a} \perp U_{t,a}$.
Here, we have only one experimental condition  and $\mathcal M_e=\{32,128,512\}$, and
$\mathcal S_e=\{0,1,2\}$. Each sequence contains $T+1=16$ measures. As in Appendix~\ref{app-subsec:additional-nonlinear-gaussian-dynamics}, predictions are scored after observing at least
two measures, giving 14 predictions (since we initialize $\mu_0$, $\mu_1$ independently). Validation and test sets are fixed per tuple of $\mathcal M_e \times \mathcal S_e$.

\begin{table}[t!]
\centering
\caption{Hyperparameter search space and selected values for the
multivariate Student-$t$ experiment.}
\label{tab:mv-student-tuning}
\begin{tabular}{llll}
\toprule
Hyperparameter
& \shortstack{Candidate\\values}
& \shortstack{Sliced-quantile\\Transformer}
& \shortstack{Student-$t$ moment\\Transformer} \\
\midrule
Peak learning rate
& $\{10^{-4},\,3\times10^{-4}\}$
& $3\times10^{-4}$
& $3\times10^{-4}$ \\
Hidden dimension
& $\{256,512\}$
& $512$
& $512$ \\
Transformer blocks
& $\{3,4\}$
& $4$
& $4$ \\
\bottomrule
\end{tabular}
\end{table}

\textbf{Hyperparameter tuning.}
Both learned models are tuned on MPS with Student-$t$
sequences for the fixed pilot configuration $(M,s)=(512,0)$. We use the same protocol as in Section~\ref{app-subsec:multivariate-gaussian}. Table~\ref{tab:mv-student-tuning} and Figure~\ref{fig:mv-student-tuning} summarize the hyperparameter tuning results. The remaining architecture and optimization settings are identical to Section~\ref{app-subsec:multivariate-gaussian}.

\textbf{Baselines.}
We use Persistence and the $20$-dimensional empirical
mean/Cholesky MT from Section~\ref{app-subsec:multivariate-gaussian}.
MT decodes its predicted location and
covariance using the true Student-$t_3$ family.
The population oracle uses the true
population parameters.

For these two methods, the fixed reference cloud is constructed
from a scrambled eight-dimensional Sobol design seeded at $0$.
After clipping coordinates to $[10^{-12},1-10^{-12}]$ and applying the standard-normal quantile function \(\phi_0\) coordinatewise, let
$z_a\in\mathbb R^5$ contain the first five coordinates and
$h_a\in\mathbb R^3$ the remaining three.
The reference particles are
$\xi_a=\frac{z_a}{\|h_a\|_2}$, $a\in [M]$.
They are mapped to
$\widehat b+\widehat C^{1/2}\xi_a$ for MT and
$\bb_t+\CC_t^{1/2}\xi_a$ for the oracle.
This is a deterministic finite approximation of the
unit-covariance Student-$t_3$ reference law.
QT retains all implementation details of Section~\ref{app-subsec:multivariate-gaussian}.

\begin{figure}[t!]
    \centering
    \begin{minipage}[t]{0.48\linewidth}
        \centering
        \includegraphics[width=\linewidth]{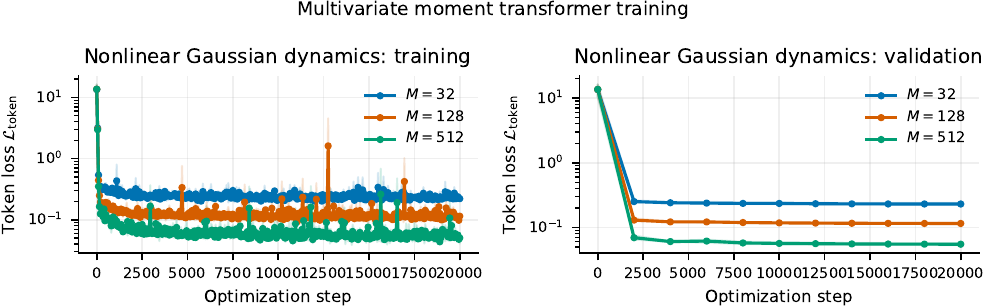}
        \caption{Training convergence for the Gaussian moment transformer in the multivariate Student-\(t\) setting.}
        \label{fig:mv-student-t-training-moment}
    \end{minipage}\hfill
    \begin{minipage}[t]{0.48\linewidth}
        \centering
        \includegraphics[width=\linewidth]{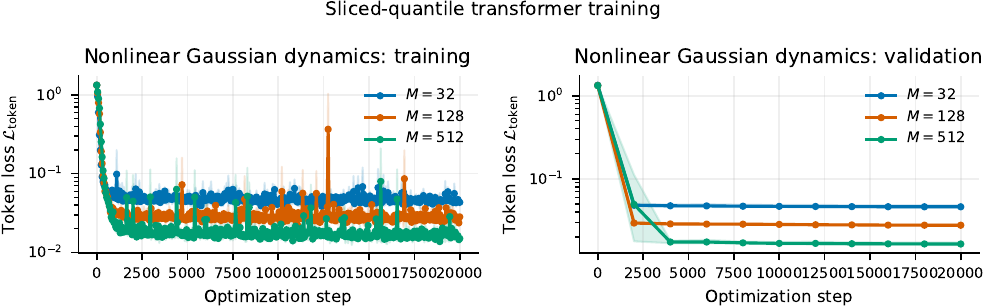}
        \caption{Training convergence for the Quantile Transformer in the multivariate Student-\(t\) setting.}
        \label{fig:mv-student-t-training-quantile}
    \end{minipage}
    \vspace{-5mm}
\end{figure}

\textbf{Training.} We train each model separately using CUDA on an NVIDIA L4 GPU, for every tuple in $\mathcal M_e \times \mathcal S_e$, over $20{,}000$ steps, with convergence plots given in Figures~\ref{fig:mv-student-t-training-moment},\ref{fig:mv-student-t-training-quantile}. Both learned models converge rapidly and remain stable, with validation loss closely tracking training loss. As before, performance improves with \(M\).

\begin{figure}[h!]
\centering
\includegraphics[width=0.37\linewidth]
{figures/multivariate_student-t/accuracy_vs_M.pdf}
\hspace{10mm}
\includegraphics[width=0.37\linewidth]
{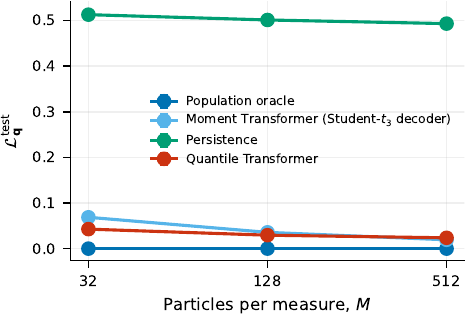}
\caption{Test errors versus particle count: empirical $\wasstwo$ distance 
(left) and
population-token Euclidean error (right).
Results show means and sample standard deviations across three seeds.}
\label{fig:mv-student-accuracy}
\vspace{-5mm}
\end{figure}

\textbf{Evaluation metrics.}
We report the empirical full-dimensional $\wasstwo$ loss
$\mathcal L^{\mathrm{test}}_{\wasstwo,\mathrm{emp}}$
and population-token loss
$\mathcal L^{\mathrm{test}}_{\qq}$.
Their computation follows Section~\ref{app-subsec:multivariate-gaussian}. The population token uses the standardized Student-$t_3$
quantile basis in place of the Gaussian basis.
Writing $F_3$ for the standard Student-$t_3$ CDF, we define the population token by
\begin{equation}
 [\qq_{t,M}^{\star}]_{\ell,i}
=
\frac{
v_\ell^\top\bb_t+
\sqrt{v_\ell^\top\CC_t v_\ell}\,
\gamma^{(3)}_{i,M}
}{\sqrt{15M}}, \qquad  \gamma^{(3)}_{i,M}
=
\frac{M}{\sqrt3}
\int_{(i-1)/M}^{i/M}F_3^{-1}(u)\,du. 
\end{equation}
The moment baseline is mapped to this token space using its
predicted location and covariance.
The Quantile Transformer is evaluated using its raw predicted
token. Results are reported in Figure~\ref{fig:mv-student-accuracy}.

In Figure~\ref{fig:mv-student-accuracy}, both learned models substantially outperform Persistence, with errors
decreasing as $M$ increases. QT achieves lower
empirical $\wasstwo$ and population-token errors than the Student-$t_3$ MT at $M=32$ and $128$, while MT performs
slightly better at $M=512$. Recall that MT has privileged knowledge of the distribution family while QT is class-agnostic.

\par\addvspace{4\baselineskip}

\subsection{Additional experiments: comparison with the M2M models of~\citet{vandergrift2026measure}}
\label{app-subsec:comparison-vandergrift}

\textbf{Dynamical system parameters.} We compare the models on a Gaussian-preserving McKean--Vlasov
system in dimension $d=3$. Its marginals
$\mu_t=\mathcal N(m_t,\Sigma_t)$ satisfy
\begin{align}
\begin{cases}
\dot m_t
&=-0.4m_t+0.35\tanh(\BB m_t)
  +0.15\tanh(\operatorname{diag}(\Sigma_t)-\mathbf1),\\
\dot\Sigma_t
&=\AA_t\Sigma_t+\Sigma_t \AA_t^\top+0.09\II_3,\\
\AA_t
&=-0.6\II_3
  +0.2\tanh\!\left(\frac{\operatorname{tr}\Sigma_t}{3}-1\right)\HH
  +0.1\tanh\!\left(\frac{\|m_t\|^2}{3}\right)\KK.
\end{cases}
\label{eq:dskfhsdfjaldjlsadjladlas}
\end{align}
Here $\tanh$ acts componentwise.
The matrices $\BB,\HH,\KK$ are generated once from independent
standard Gaussian matrices using seed $100$, symmetrizing
$\HH,\KK$ and normalizing each matrix to unit operator norm.
They are shared across all trajectories and data splits.

\begin{figure}[b!]
\centering
\includegraphics[width=0.32\linewidth]{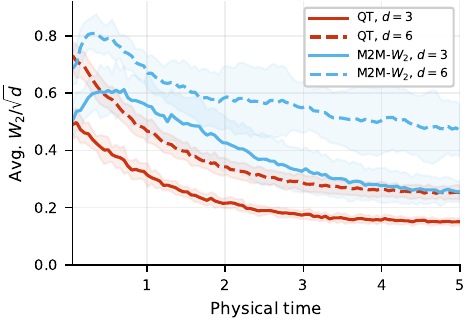} \includegraphics[width=0.32\linewidth]{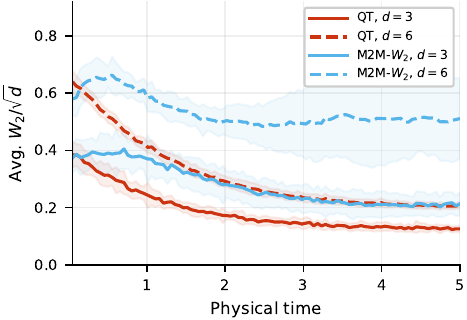} \includegraphics[width=0.32\linewidth]{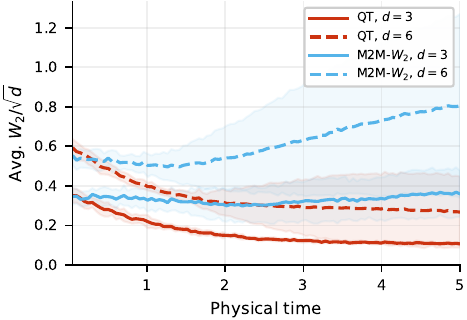}
\caption{Comparison of QT with M2M-W2 of~\citet{vandergrift2026measure} for (left-to -right) $M=32, 128, 500$.}
\label{fig:m2m-performance-measure-accuracy}
\end{figure}

\textbf{Data generation.} We retain the training-trajectory count, number of observed
marginals and stored-particle count of
\citet[Section~5.2 and Appendix~A.2.2]{vandergrift2026measure},
using the Gaussian dynamics above.
Initial means are uniform on $[-1.5,1.5]^3$ and initial covariance eigenvalues \iid uniform on
$[0.5,1.5]$, with independent orientations obtained by
sign-corrected QR decomposition of standard Gaussian matrices.
We integrate the moment equations in double precision by RK4,
using $20$ substeps between observation times $t_j=5j/99$.
Particles are sampled \iid from the resulting Gaussian
marginals, including independently across observation times.

\begin{table}[t!]
\centering
\caption{Hyperparameter search space and selected values for the
comparison with~\citet{vandergrift2026measure}. Learning rates
are tuned separately for each dimension at $M=128$ and reused
across all particle counts.}
\label{tab:m2m-comparison-tuning}
\begin{tabular}{llll}
\toprule
Hyperparameter
& \shortstack{Candidate\\values}
& \shortstack{Quantile\\Transformer}
& \shortstack{M2M-$\wasstwo$\\Transformer} \\
\midrule
Peak learning rate ($d=3$)
& \multirow{2}{*}{\shortstack{
    $3\times10^{-5},\,10^{-4},\,3\times10^{-4},$\\
    $5\times10^{-4},\,10^{-3}$}}
& $3\times10^{-5}$
& $5\times10^{-4}$ \\
Peak learning rate ($d=6$)
&
& $3\times10^{-5}$
& $10^{-3}$ \\
\midrule
Hidden dimension
& Fixed
& $512$
& $512$ \\
Transformer blocks
& Fixed per model
& $4$
& $5$ \\
\bottomrule
\end{tabular}
\end{table}

\textbf{Validation and test sets.}
We use $10$ validation and $10$ test trajectories, each containing
$100$ marginals with $500$ stored particles per marginal.
Checkpoint validation uses a fixed set of
$10\times99\times4=3{,}960$ adjacent-measure pairs,
with $128$ particles per measure, i.e., $4$ subsamples for each
validation transition \((\mu_{t_j},\mu_{t_{j+1}})\).
Validation and test rollouts start from $128$-particle initial
clouds and are evaluated against independently sampled
$128$-particle reference clouds at each forecast time.
Initial and reference clouds are fixed and shared across methods.

\textbf{Hyperparameter tuning.} We tune only the learning rate, independently for each model. Hyperparameter candidates and selections are summarized in Table~\ref{tab:m2m-comparison-tuning}.
M2M-$\wasstwo$ candidates receive $15{,}000$ updates, whereas
quantile candidates receive $100{,}000$ updates.
Every $1{,}000$ updates, each candidate is assessed using its
own training objective on the fixed validation set. Different from all previous experiments, we rank the selected checkpoints by their mean empirical \(\wasstwo\) error on the validation trajectories (rather than validating on ``native'' token loss for QT). Passing to $W_2$-based selection is only restricted to tuning, and not for training checkpoint selection.

\textbf{Baselines.} We reconstruct the static M2M-$\wasstwo$ method of
\citet[Section~3.3]{vandergrift2026measure}, applying their Table~8
static architecture to our setting.
It maps the current particle cloud directly to the next cloud.
For the GeomLoss~\citep{feydy2019interpolating} training objective, we use the debiased
$p=2$ Sinkhorn divergence with ground cost
$\|x-y\|^2/2$, blur $0.05$, scaling $0.9$, and the tensorized
backend, without taking a square root.
Our reconstruction uses learned constant modulation,
zero-initialized modulation and output layers, and sampling
with replacement from exact minibatch OT plans.

QT has width $512$, four blocks, eight
heads, feedforward multiplier $4$, no dropout, and a maximum
context of $15$ measures.
Its six identifying directions give $768$-dimensional tokens
normalized by $1/\sqrt{768}$.
We retain projection scaling and the balanced general
elliptical decoder from Section~\ref{sec:measures-over-Rd}, with
$R_M=\lfloor\sqrt{128}\rfloor=11$ radial groups.
Both methods recursively forecast from the same initial
$128$-particle cloud.
M2M feeds back predicted particles, while QT
feeds back predicted tokens and only subsequently decoding.

\textbf{Training.} M2M-$\wasstwo$ retains the optimizer, batching, full training budget
and linear learning-rate schedule of
\citet[Appendices~A.2.2, A.6 and A.8]{vandergrift2026measure}.
QT uses equally sized batches of observed
contexts, scoring only the next-token prediction at each
sampled endpoint.
It minimizes squared token error using AdamW with weight
decay $10^{-4}$ (excluding biases and normalization parameters),
gradient clipping at $1$, $10{,}000$ warm-up updates and cosine
decay to $10\%$ of the peak rate. The winning checkpoint is selected based on the euclidean token loss, as before. 
Both models use initialization seed $0$ and FP32 training
on an NVIDIA L4. Conversely, test set inference is performed on MPS.
The selected checkpoints occur at updates $100{,}000$
and $96{,}000$ for M2M-$\wasstwo$ and the quantile model,
respectively.

\textbf{Evaluation metrics.} We report $\mathcal L^{\mathrm{test}}_{\wasstwo,\mathrm{emp}}$,
computed by exact minimum-cost assignment between predicted
and independent reference clouds of $128$ equally weighted
particles, followed by a square root.
Curves average over the ten test trajectories, with aggregate
scores additionally averageing over the $99$ forecast marginals,
excluding initialization.
For QT, distances are first averaged over
ten fixed balanced angular constructions, without pooling
particles.

\begin{figure}[t!]
\centering
\includegraphics[width=0.44\linewidth]{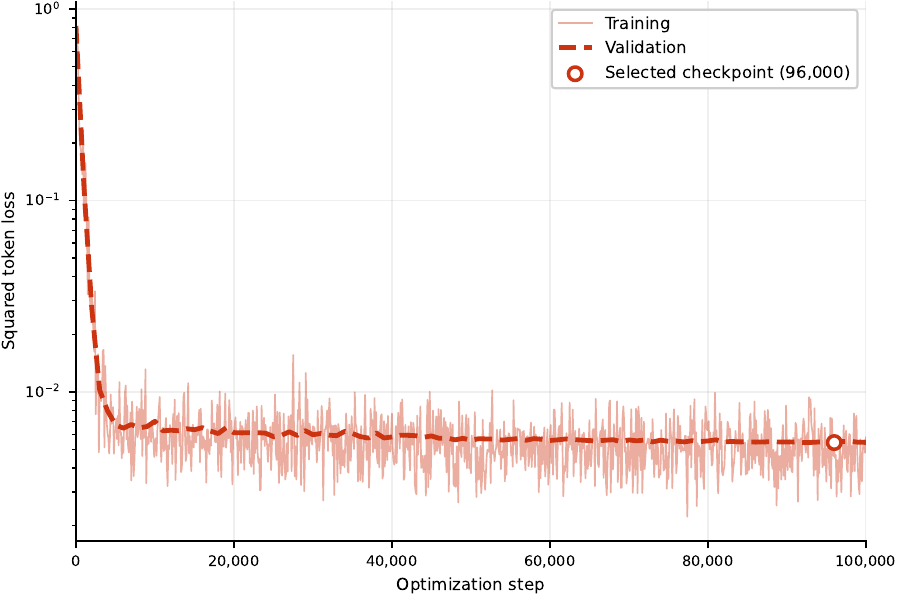}
\includegraphics[width=0.44\linewidth]{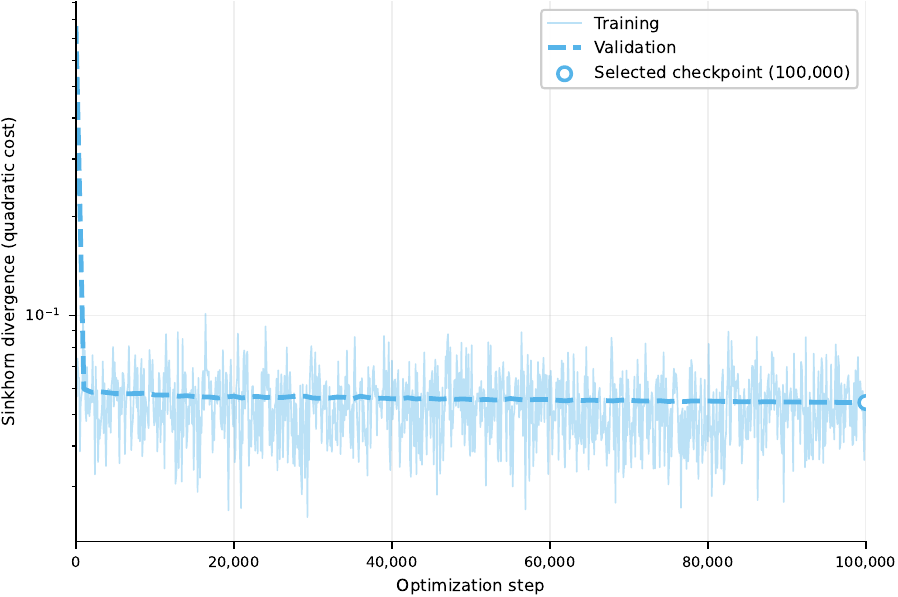}
\caption{Training convergence for the quantile transformer (left) and M2M-$W_2$ transformer (right) at $d=3$, $M=128$.}
\label{fig:m2m-performance}
\end{figure}

Figure~\ref{fig:m2m-performance-measure-accuracy} reports
the mean empirical $\wasstwo/\sqrt{d}$ error over physical
time $[0,5]$, for $d\in\{3,6\}$ and $M\in\{32,128,500\}$.
QT outperforms static M2M-$\wasstwo$ in all six settings,
reducing the time-averaged error by $32.7\%$--$50.7\%$.
Each model is trained with one seed per setting.
Shading denotes one standard deviation across test
trajectories after construction averaging.

\par\addvspace{4\baselineskip}

\subsection{Additional experiments: Gaussian-to-elliptical radial dynamics}
\label{app-subsec:gaussian-to-elliptical}

\textbf{Dynamical system parameters.} This experiment aims to show the limitations of the Gaussian Moment Transformer.
We consider sequences in $\cP_2(\R^d)$ with $d = 2$, which start out Gaussian and then evolve under a nonlinear radial
transformation to become elliptical, with varying radial laws. 

For each trajectory, we independently sample $\bb \sim\operatorname{Unif}([-1,1]^2)$, $\bm{\sigma} \sim\operatorname{Unif}([0.12,0.35]^2)$ and set 
\[
D=\operatorname{Diag}(\bm{\sigma}),
\qquad
\CC_0=D \begin{pmatrix} 1 & 0.35 \\
0.35& 1\end{pmatrix} D,
\]
We choose the initial population law as
$\mu_0=\normal(\bb,\CC_0)$.
Further, we fix $\lambda=0.05$ and define the paarmetrized push-forward map
\begin{equation}
    \label{eq:app-push-forward-gaussian-to-elliptical}
    f_{\bb,\CC_0}(x)
=
\bb+
\frac{x-\bb}{
\sqrt{1+\lambda(x-\bb)^\top\CC_0^{-1}(x-\bb)}
}.
\end{equation}
Our measure sequence then evolves according to~\eqref{eq:app-push-forward-gaussian-to-elliptical} for $T=15$ steps as
$\mu_{t}=(f_{\bb,\CC_0})_\#\mu_{t-1}$.

The parameters $\bb$ and $\CC_0$ remain fixed within each
trajectory. This ensures that there is one fixed dynamical condition, with variation across
sequences supplied by the initial locations and covariances.
\begin{table}[t!]
\centering
\caption{Hyperparameter search space and selected values for the
Gaussian-to-elliptical experiment.}
\label{tab:gaussian-to-elliptical-tuning}
\begin{tabular}{llll}
\toprule
Hyperparameter
& \shortstack{Candidate\\values}
& \shortstack{Quantile\\Transformer}
& \shortstack{Moment\\Transformer} \\
\midrule
Peak learning rate
& $10^{-4},\,3\times10^{-4}$
& $3\times10^{-4}$
& $10^{-4}$ \\
Hidden dimension
& $256,\,512$
& $512$
& $512$ \\
Transformer blocks
& $3,\,4$
& $4$
& $4$ \\
\bottomrule
\end{tabular}
\end{table}
\begin{figure}[b!]
\centering
\includegraphics[width=0.9\linewidth]
{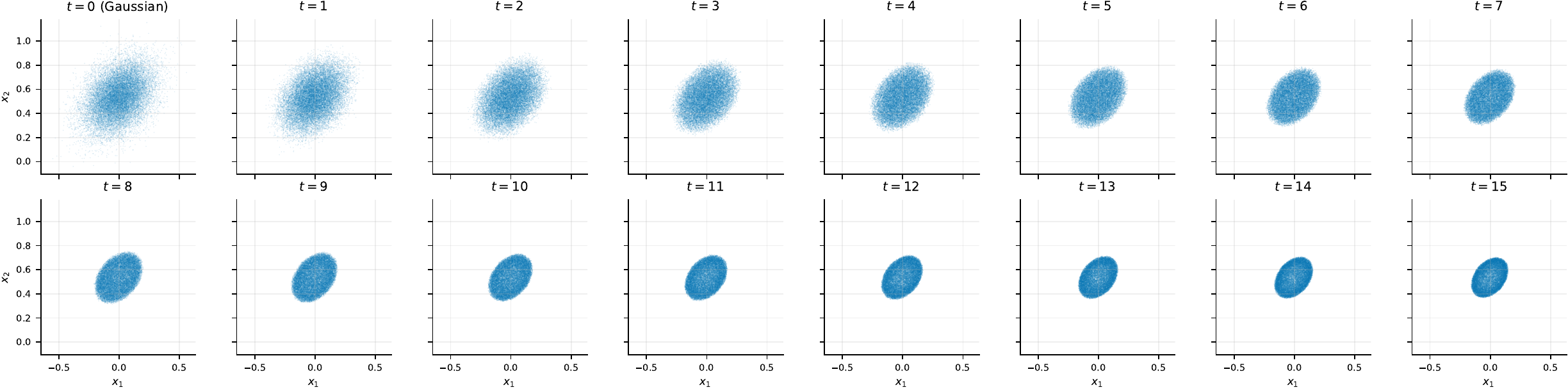}
\caption{Visualization of a sequence of distributions based on $20,000$ samples/step. For $t\geq 1$ the support becomes compact, and distributions stop being Gaussian.}
\label{fig:gaussian-to-elliptical-tuning-visualization}
\end{figure}
Each population $\mu_t$ law admits the stochastic representation where, given $ Z\sim\normal(0,I_2)$, we write
\begin{equation}
\label{eq-app:stoch-repr-of-measure-seq-in-elliptical-case}
X_t
=
\bb+\CC_0^{1/2}
\frac{Z}{\sqrt{1+t\lambda\|Z\|_2^2}},    
\end{equation}
We show that all laws are elliptical, and for $t \geq 1$, they are non-Gaussian (see also Figure~\ref{fig:gaussian-to-elliptical-tuning-visualization} for a visualization of the sequence, in which bounded support becomes apparent after several iterations).

\begin{restatable}{proposition}{radialellipticity}
\label{prop:radial-ellipticity}
Let $\bb\in\mathbb R^2$, $\CC_0\succ0$, $\lambda>0$,
and $Z\sim\normal(0,I_2)$. Then, for all $t\geq 0$ the law $\mu_t \operatorname{Law}(X_t)$ for $X_t$ in~\eqref{eq-app:stoch-repr-of-measure-seq-in-elliptical-case} is elliptical with finite second moment and positive-definite covariance. Furthermore, for all $t\geq 1$, $\mu_t$ is not Gaussian. 
\end{restatable}

\begin{proof} We use the polar decomposition of Gaussians to express $Z$ as $Z=R_0U$, where
$R_0\sim\chi_2$ and $U\sim\operatorname{Unif}(\mathbb S^1)$
are independent. Then, the $Z$-containing factor in~\eqref{eq-app:stoch-repr-of-measure-seq-in-elliptical-case} transforms as
\begin{equation}
    \frac{Z}{\sqrt{1+t\lambda\|Z\|_2^2}}
=
\frac{R_0}{\sqrt{1+t\lambda R_0^2}}\,U.
\end{equation}
Denoting $R_t\coloneqq\frac{R_0}{\sqrt{1+t\lambda R_0^2}}$ the random vector $X_t$ therefore takes the form
$X_t=\bb+\CC_0^{1/2}R_tU$.
Since $R_t$ is nonnegative and independent of $U$, and
$\CC_0^{1/2}$ has full rank, Theorem~1 of
\citet{cambanis1981theory} implies that
$\mu_t=\operatorname{Law}(X_t)$ is elliptical.

To show finiteness of teh second moment, note that $0<R_t\le R_0$ almost surely, implying that $0<\mathbb E[R_t^2]\le\mathbb E[R_0^2]=2$. Further, from independence and the fact that \(\mathbb E[UU^\top]=I_2/2\), we have
\begin{equation}
\mathbb E[\|X_t\|_2^2]
=\|\bb\|_2^2+
\frac{\mathbb E[R_t^2]}{2}\operatorname{tr}(\CC_0)
<\infty.
\end{equation}
Then, positive definiteness of the covariance follows from $\operatorname{Cov}(X_t)
=
\frac{\mathbb E[R_t^2]}{2}\CC_0\succ0$.

\begin{figure}[t!]
\centering
\includegraphics[width=0.9\linewidth]
{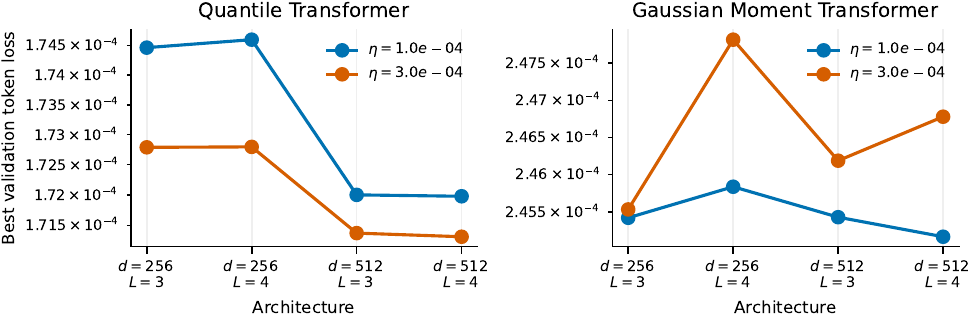}
\caption{Best validation token loss for each hyperparameter candidate.}
\label{fig:gaussian-to-elliptical-tuning}
\end{figure}

Finally, to show that the laws are not Gaussian for $t\geq 1$, it suffices to show that they have bounded support. For $t>0$, $R_t<(t\lambda)^{-1/2}$ almost surely,
so $\mu_t$ has bounded support. Since its covariance is
positive definite, $\mu_t$ cannot be Gaussian, because every
Gaussian law with positive-definite covariance has full
support on $\mathbb R^2$
\citep[Theorem~1.2.9]{muirhead1982aspects}.
\end{proof}

\begin{figure}[b!]
\centering
\includegraphics[width=0.9\linewidth]
{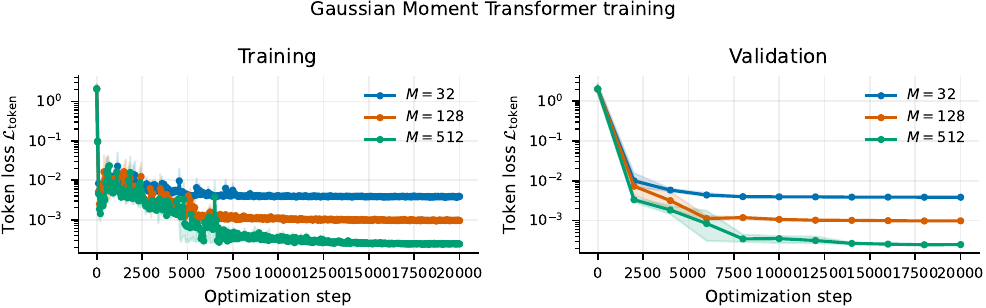}
\includegraphics[width=0.9\linewidth]{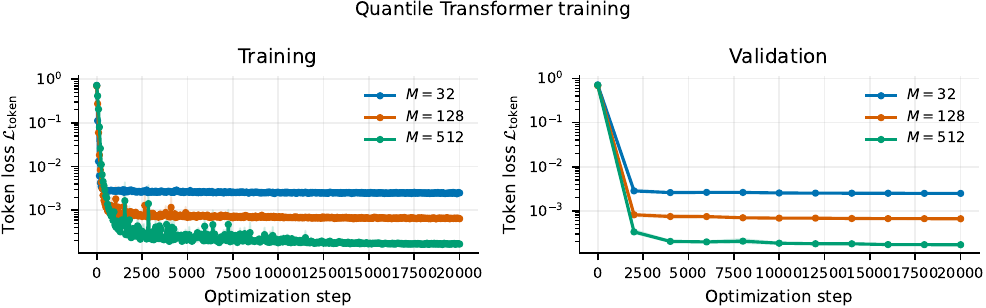}
\caption{Training convergence for the Gaussian Moment Transformer (top) and Quantile Transformer (bottom).}
\label{fig:mv-gaussian-to-elliptical-training}
\end{figure}

It is easy to see that the radial distribution changes in time ($\forall s > t$, $R_s < R_t$ almost surely). Furthermore, this holds even after normalizing to unit covariance since the covariance-standardized vector is $\CC_t^{-1/2}(X_t-\bb)=\widetilde R_tU$, where
$\widetilde R_t\coloneqq R_t/\sqrt{0.5 \, \mathbb E[R_t^2]}$. Then, at $t=0$, $\widetilde R_0=R_0$ has unbounded support.
For $t>0$, since $R_0$ has unbounded support,
\[
\bigl(\operatorname{ess\,sup}\widetilde R_t\bigr)^2
=
\frac{1}{t\lambda a_t}
=
\frac{2}{
\mathbb E\!\left[
\frac{t\lambda R_0^2}{1+t\lambda R_0^2}
\right]}.
\]
The denominator is strictly increasing in $t$, because
$R_0>0$ almost surely. Hence the dynamics change
distributional shape, not merely covariance.

\textbf{Train, validation and test data generation.} Consider the CHolesky decomposition $\CC_0 = L_0L_0^\top$. Then,
each observed particle $(t,i) \in [T]\times [M]$ is generated as
\[
Y_{t,i}
=
\bb+
\frac{L_0Z_{t,i}}
{\sqrt{1+t\lambda\|Z_{t,i}\|_2^2}},
\]
with $Z_{t,i}\sim\normal(0,I_2)$. Independent Gaussian draws are used across particles,
times, and sequences.

Here, we have a single experimental condition ($\abs{\mathcal C_e}=1$) and $\mathcal M_e=\{32,128,512\}$, and
$\mathcal S_e=\{0,1,2\}$. The experiments test generalization to new initial conditions for a fixed
dynamical system~\eqref{eq-app:stoch-repr-of-measure-seq-in-elliptical-case}. Each trajectory has $T=16$ point clouds sampled from $\mu_t$ independently across time. Validation and test sets are fixed for every tuple in $\mathcal C_e \times \mathcal M_e \times \mathcal S_e$.  

\begin{figure}[t!]
\centering
\includegraphics[width=0.4\linewidth]
{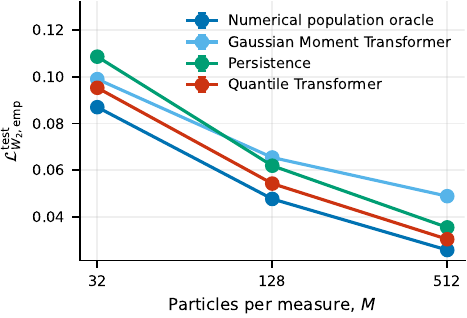}\hspace{15mm}
\includegraphics[width=0.4\linewidth]
{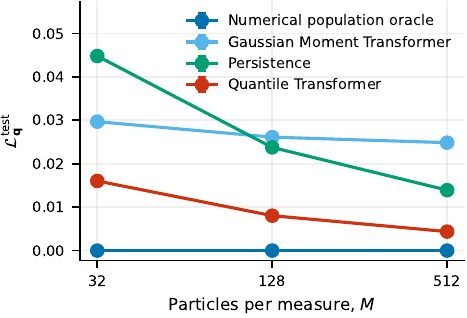}
\caption{Test errors vs{.} particle count: empirical $\wasstwo$ distance 
(left) and
population-token error (right).}
\label{fig:mv-gaussian-to-elliptical-accuracy1}
\end{figure}

\textbf{Baselines.}
We compare the QT with Persistence,
a Gaussian MT, and a population oracle.
The MT follows the implementation in 
Section~\ref{app-subsec:multivariate-gaussian}.
Its decoder is misspecified for every scored target, since measures $\mu_t$ are not Gaussian for $t\geq 1$.

For reconstruction, let $\{u_i\}_{i=1}^M \subseteq [0,1]^2$ be the first $M$ points
of a scrambled Sobol sequence with seed $0$. We clip coordinates to
$[10^{-6},1-10^{-6}]$ and apply the standard-normal quantile function \(\phi_0\) coordinatewise to obtain $\{z_i\}_{i=1}^M\in\R^2$.
These points form a fixed approximation of
$\normal(0,I_2)$ (see \citet[Thm. 14.1, second proof]{billingsley1995probability}) and are reused across predictions.
The moment baseline and population oracle respectively
produce the particles
\[
\widehat Y_{t,i}
=\widehat b_t+\widehat C_t^{1/2}z_i,
\quad
Y^\star_{t,i}
=
\bb+
\frac{\CC_0^{1/2}z_i}
{\sqrt{1+t\lambda\|z_i\|_2^2}},
\quad i\in[M].
\]
These are deterministic finite approximations of their
population laws.

The QT follows the implementation of Section~\ref{app-subsec:multivariate-gaussian},
specialized to $d=2$.
All decoder settings are identical, including
$R_M=\lfloor\sqrt M\rfloor$ radial groups and $10$ fixed
balanced-construction seeds.
The decoder is agnostic of $\lambda$, the Gaussian
initialization, or the analytic radial law.

\textbf{Hyperparameter tuning.}
The QT and the MT are  tuned independently on the
pilot configuration $(M,s)=(512,0)$, with the grid and final values detailed in Table~\ref{tab:gaussian-to-elliptical-tuning}. The tuning protocol for this grid is identical to the previous sections. 

\textbf{Training.}
Final models will be trained for $20{,}000$ updates using
the optimization and checkpoint-selection protocol of
Section~\ref{app-subsec:multivariate-gaussian}. Training and validation curves are reported in Figure~\ref{fig:mv-gaussian-to-elliptical-training}, where we see agreement between training and validation loss values.

\textbf{Evaluation metrics.}
We report $\mathcal L^{\mathrm{test}}_{\wasstwo,\mathrm{emp}}$
and $\mathcal L^{\mathrm{test}}_{\qq}$ using the evaluation
and averaging protocol of
Section~\ref{app-subsec:multivariate-gaussian}. For the population oracle token, let $H_t$ be the CDF of
the first coordinate of
$Z/\sqrt{1+t\lambda\|Z\|_2^2}$, where
$Z\sim\normal(0,I_2)$.
By~\eqref{eq-app:stoch-repr-of-measure-seq-in-elliptical-case}
and rotational symmetry, the population token is
\[
[\qq^\star_{t,M}]_{\ell,i}
=
\frac{
v_\ell^\top\bb+
\sqrt{v_\ell^\top\CC_0v_\ell}\,
\gamma^{(t)}_{i,M}
}{\sqrt{3M}},
\qquad
\gamma^{(t)}_{i,M}
=
M\int_{(i-1)/M}^{i/M}H_t^{-1}(u)\,du,
\]
where $v_{\ell} \in \cV_{d} = \cV_2$. Here, $\gamma_{i,M}^{(t)}$ are computed by numerical quadrature
and CDF inversion.

\begin{figure}[t!]
\centering
\includegraphics[width=0.9999\linewidth]{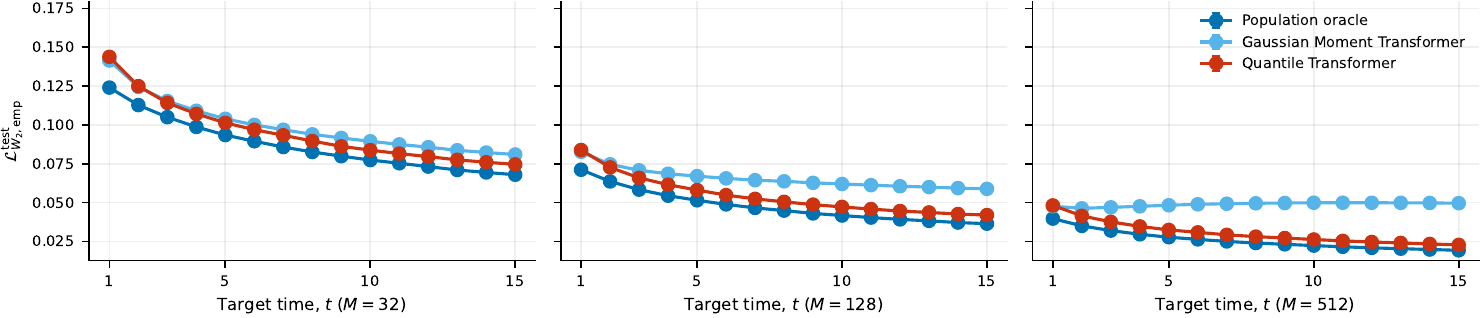}
\caption{Model vs{.} time.
Results show means and sample standard deviations across three seeds.}
\label{fig:mv-gaussian-to-elliptical-accuracy2}
\end{figure}

The Gaussian MT is converted to tokens
using its predicted Gaussian law, as in
Section~\ref{app-subsec:multivariate-gaussian}.
Thus its token error includes the Gaussian shape mismatch.
QT uses its raw predicted token, and
the population oracle uses $\qq^\star_{t,M}$. 

Figures~\ref{fig:mv-gaussian-to-elliptical-accuracy1},\ref{fig:mv-gaussian-to-elliptical-accuracy2} depict the accuracy comparison. QT performs better than Persistence for both metrics, and progressively better than MT. The latter is due to the MT assuming a mismatched measure class for decoding (Gaussian versus arbitrary elliptical). For good prediction, MT would require knowledge of all the $15$ distinct radial laws present in this measure sequence. This fact is prominent in Figure~\ref{fig:mv-gaussian-to-elliptical-accuracy2}, where MT quantile predictions get progressively worse, as the measures depart further from Gaussianity. This experiment highlights the benefit of QT's weaker assumptions.

\par\addvspace{4\baselineskip}

\subsection{Additional experiments: non-elliptical Gaussian-mixture dynamics}
\label{app-subsec:multivariate-mixture}

\textbf{Dynamical system parameters.} This experiment evaluates how much deviations from ellipticity influence the performance of our architecture. We consider Gaussian-mixture measures in $\cP_2(\R^d)$ for $d=3$,
with fixed population mean and covariance but changing
distributional shape.

\begin{figure}[b!]
\centering
\includegraphics[width=0.95\linewidth]
{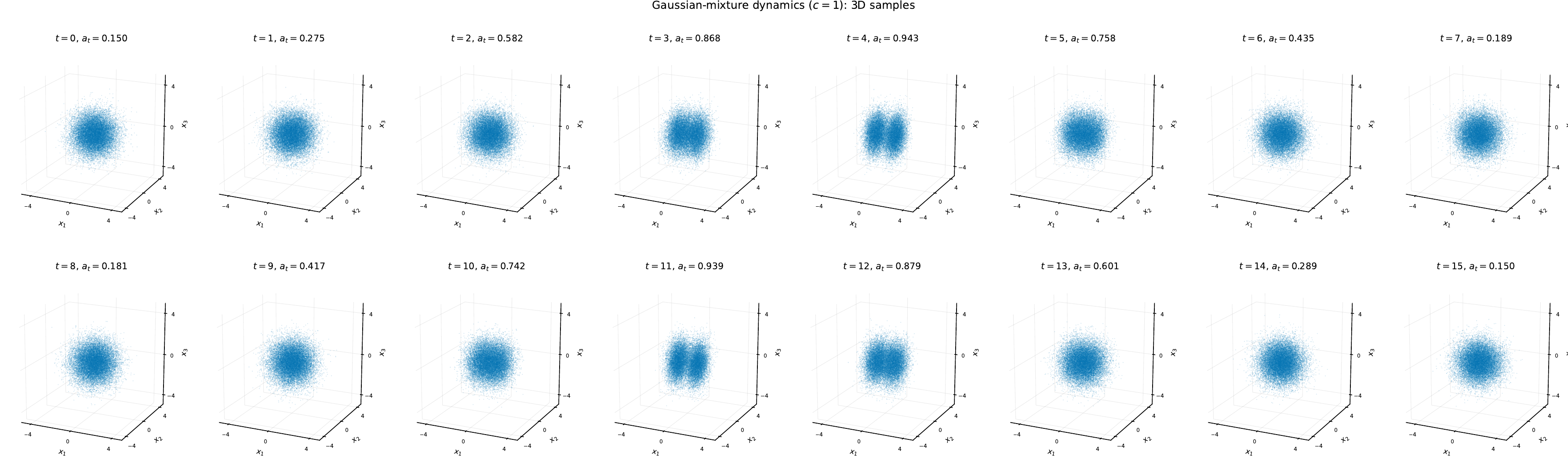}
\caption{Example of a sequence of non-elliptical measures following dynamics~\eqref{eq-app:sdkfshflashlfajja} for $c=1$.}
\label{fig:gaussian-to-elliptical-sequence-example}
\end{figure}

Consider the basis vector $\ee_1$ in $\R^3$, and let $a_t$ be a varying quantity to be defined shortly. We then set 
\begin{equation}
\label{eq-app:non-ellipticity-seq}
    \mu_t=
\frac12\normal(-a_te_1,D_t)
+\frac12\normal(a_te_1,D_t),
\end{equation}
where $D_t=\operatorname{Diag}(1-a_t^2,1,1)$. In other words, the first marginal is the symmetric Gaussian
mixture
$\frac12\normal(-a_t,1-a_t^2)+\frac12\normal(a_t,1-a_t^2)$,
while the other two are standard Gaussian distributions.
The three coordinates are mutually independent.

Each sequence is determined by the evolution of $a_t$, for a fixed draw of parameter $\phi\sim\operatorname{Unif}([0,2\pi))$,
\begin{equation}
\label{eq-app:sdkfshflashlfajja}
a_t=c\bigl(0.55+0.40\cos(\phi+t\omega)\bigr),
\end{equation}
for $\omega=\frac{4\pi}{15}$. Larger values of $a_t$ induce higher mixture separation, i.e., stronger non-ellipticity.

We consider two settings controlling the amplitude of $a_t$ uniformly across $[T]$:
$c=0.25$ for mild non-ellipticity,
and $c=1$ for stronger non-ellipticity. In both cases, $0<a_t<1$, so $D_t \succ 0$. We provide a sample sequence for $c=1$ in Figure~\ref{fig:gaussian-to-elliptical-sequence-example}.

\medskip

\begin{restatable}{proposition}{mixturenonellipticity}
\label{prop:mixture-nonellipticity}
For each $c\in\{0.25,1\}$, $\phi\in[0,2\pi)$, and
$t\in[T]$, the measure $\mu_t$ defined
in~\eqref{eq-app:non-ellipticity-seq} has mean zero,
covariance $I_3$, and finite moments of every order,
but is not elliptical.
\end{restatable}

\begin{proof}
Fix $c$, $\phi$, and $t$ as above.
The measure $\mu_t$ admits the stochastic representation
\[
X_t\defeq a_tS\ee_1+D_t^{1/2}Z\sim\mu_t,
\]
where $S$ is a Rademacher random variable independent
of $Z\sim\normal(0,I_3)$.
Since $0<a_t<1$, this representation gives finite
moments of every order, with
$\mathbb E[X_t]=0$,
and 
$\operatorname{Cov}(X_t)
=
a_t^2\ee_1\ee_1^\top+D_t=I_3$.
Moreover, independence, the standard Gaussian
moments, and the fact that each coordinate has mean zero and variance one make the coordinate kurtoses match the fourth moments as follows,
\begin{align*}
\mathbb E[X_{t,1}^4]
&=
a_t^4+6a_t^2(1-a_t^2)+3(1-a_t^2)^2
=
3-2a_t^4,\\
\mathbb E[X_{t,2}^4]
&=\mathbb E[X_{t,3}^4]=3.
\end{align*}

Now, by contradiction, assume that $\mu_t$ is elliptical.
Its zero mean and identity covariance, together with
\citet[Theorems~1 and~4]{cambanis1981theory}, imply that $\mu_t$ admits the stochastic representation
\[
X_t\overset{d}=RU,
\]
where $R\geq0$ is independent of
$U\sim\operatorname{Unif}(\mathbb S^2)$.
Hence its law is invariant under coordinate
permutations, so its coordinate fourth moments
must agree. However,
\[
\mathbb E[X_{t,2}^4]-\mathbb E[X_{t,1}^4]
=
2a_t^4
=
2c^4\bigl(0.55+0.40\cos(\phi+t\omega)\bigr)^4
>0. \qedhere
\]
\end{proof}

\begin{figure}[t!]
\centering
\includegraphics[width=0.44\linewidth]
{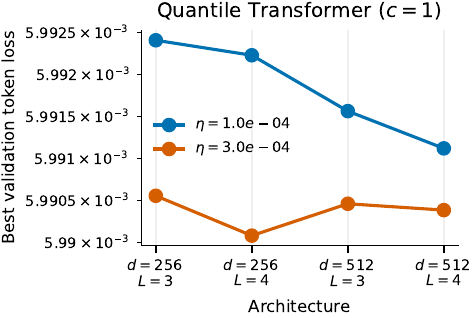} \hspace{7mm} \includegraphics[width=0.44\linewidth]
{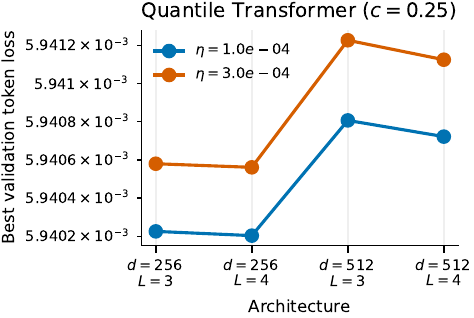}
\caption{Best validation token loss for each hyperparameter candidate for $c=1$ (left) and $c=0.25$ (right).}
\label{fig:mv-gaussian-mixture-tuning}
\end{figure}

\begin{table}[b!]
\centering
\caption{Hyperparameter grid and selected values for the
Quantile Transformer in the non-elliptical Gaussian-mixture experiment. Here, $c$ quantifies deviation from ellipticity (larger $\equiv$ ``more'' non-elliptical). }
\label{tab:gaussian-mixture-tuning}
\begin{tabular}{llll}
\toprule
Hyperparameter
& \shortstack{Candidate\\values}
& $c=0.25$
& $c=1$ \\
\midrule
Peak learning rate
& $\{3\times10^{-4},10^{-4}\}$
& $10^{-4}$ & $3\times10^{-4}$ \\
Hidden dimension
& $\{256,512\}$
& $256$ & $256$ \\
Transformer blocks
& $\{3,4\}$
& $4$ & $4$ \\
\bottomrule
\end{tabular}
\end{table}
We now show why the values of $c$ control departure from ellipticity, by measuring our measures' $\wasstwo$ distance to the set of elliptical measures having the same mean (zero) and covariance ($\I_3$). Define $\mathcal E_{0,I}
\coloneqq
\left\{
\nu\in\cP_2(\R^3) \, \mid\,
\nu\text{ is elliptical},\
\mathbb E_\nu[X]=0,\
\operatorname{Cov}_\nu(X)=\I_3
\right\}$ and let 
\begin{equation}
\label{eq-app:knslfslkdjls}
d_{\mathrm{ell}}(\mu)
\coloneqq
\inf_{\nu\in\mathcal E_{0,I}}\wasstwo(\mu,\nu).    
\end{equation}
As follows, we show that the $d_{\mathrm{ell}}$ is smaller for $c=0.25$ than for $c=1$.

\begin{restatable}{proposition}{mixtureellipticitydistance}
\label{prop:mixture-ellipticity-distance}
Let $\mu_t^{(c)}$ denote the measure defined
in~\eqref{eq-app:non-ellipticity-seq} under condition $c$,
and let
$w_t^{(c)}
\coloneqq
\wasstwo\bigl((\ee_1^\top)_\#\mu_t^{(c)},\normal(0,1)\bigr)$.
For each $c\in\{0.25,1\}$, fixed phase $\phi$, and
$t\in[T]$, it holds that
\[
\frac{w_t^{(c)}}{\sqrt2}
\le d_{\mathrm{ell}}(\mu_t^{(c)})
\le w_t^{(c)}.
\]
Moreover,
$d_{\mathrm{ell}}(\mu_t^{(0.25)})
\le
\frac14\,d_{\mathrm{ell}}(\mu_t^{(1)})$.
\end{restatable}

\begin{proof}
Every $\nu\in\mathcal E_{0,I}$ is spherically symmetric
\citep[Theorems~1 and~4]{cambanis1981theory}.
Consequently, if a map $P$ swaps the first two coordinates, then
$P_\#\nu=\nu$. By the product structure of $\mu_t^{(c)}$,
orthogonal invariance, and the triangle inequality,
\[
\sqrt2\,w_t^{(c)}
=
\wasstwo(\mu_t^{(c)},P_\#\mu_t^{(c)})
\le 2\wasstwo(\mu_t^{(c)},\nu).
\]
Taking the infimum over $\nu$ proves the lower bound.
The upper bound follows by choosing $\nu=\normal(0,I_3)$ in definition~\eqref{eq-app:knslfslkdjls}, for which the product
structure gives
$d_{\mathrm{ell}}(\mu_t^{(c)})
\le \wasstwo(\mu_t^{(c)},\nu)
=w_t^{(c)}$.

\begin{figure}[b!]
\centering
\includegraphics[width=0.85\linewidth]
{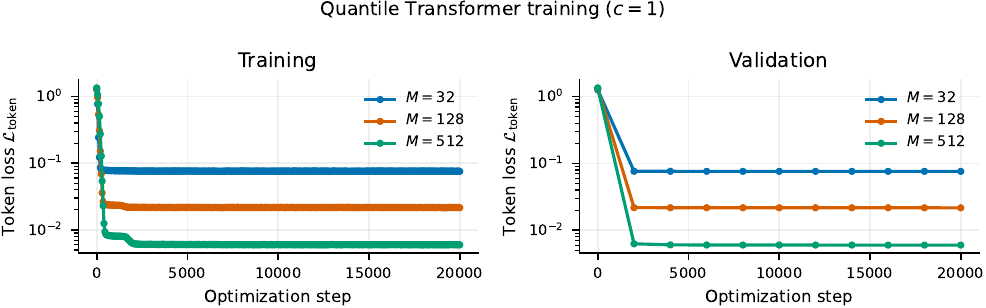} \\[3mm]
\includegraphics[width=0.85\linewidth]{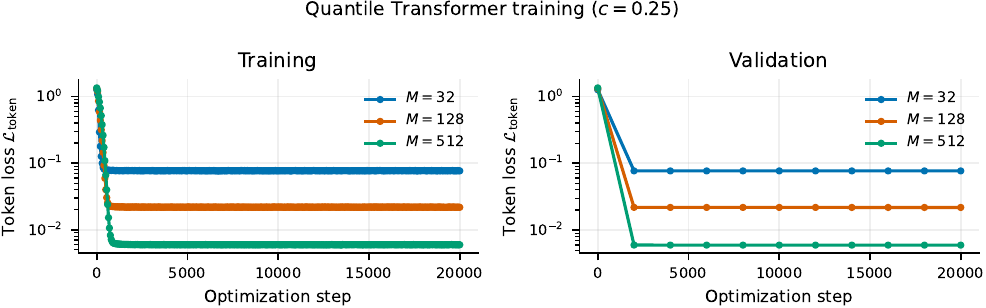}
\caption{Training convergence for the Quantile Transformer for $c=1$ (top) and $c=0.25$ (bottom).}
\label{fig:mv-nonelliptical-training}
\end{figure}

To compare the two conditions, we construct an elliptical
approximation of $\mu_t^{(0.25)}$ from any elliptical
approximation of $\mu_t^{(1)}$.
Fix $\nu\in\mathcal E_{0,I}$ and an optimal coupling
$(X,Y)$ of $\mu_t^{(1)}$ and $\nu$.
Let $G\sim\normal(0,I_3)$ be independent of $(X,Y)$, and set
\[
\widetilde X=\frac14X+\frac{\sqrt{15}}4G,
\qquad
\widetilde Y=\frac14Y+\frac{\sqrt{15}}4G.
\]
Denote the quantity in~\eqref{eq-app:sdkfshflashlfajja} as $a_t^{(c)}$.
Then $a_t^{(0.25)}=a_t^{(1)}/4$, and the Gaussian components
of $\widetilde X$ have means $\pm a_t^{(0.25)}\ee_1$
and covariance
\[
\frac1{16}\operatorname{Diag}(1-(a_t^{(1)})^2,1,1)
+\frac{15}{16}I_3
=
\operatorname{Diag}(1-(a_t^{(0.25)})^2,1,1).
\]
Thus $\widetilde X\sim\mu_t^{(0.25)}$.
Also, $\widetilde Y$ is spherically symmetric, as a sum
of independent spherically symmetric vectors, and has
mean zero and covariance $I_3$.
Its law therefore belongs to $\mathcal E_{0,I}$.

The shared Gaussian noise cancels, giving
$\widetilde X-\widetilde Y=(X-Y)/4$. Consequently,
\[
d_{\mathrm{ell}}(\mu_t^{(0.25)})
\le
\bigl(\mathbb E\|\widetilde X-\widetilde Y\|_2^2\bigr)^{1/2}
=
\frac14\wasstwo(\mu_t^{(1)},\nu).
\]
Taking the infimum over $\nu\in\mathcal E_{0,I}$
proves the claim.
\end{proof}

\textbf{Train, validation and test data generation.} 
For each time $(t, i) \in [T] \times [M]$ combination, we generate particles
\[
Y_{t,i}=a_t S_{t,i} \ee_1+D_t^{1/2}Z_{t,i},
\]
where 
$Z_{t,i}\sim\normal(0,I_3)$,
$\mathbb P(S_{t,i}=1)
=
\mathbb P(S_{t,i}=-1)
=\frac12$ and $Z_{t,i} \perp S_{t,i}$.

Here,
$\mathcal C_e=\{ c = 0.25, c = 1\}$,
$\mathcal M_e=\{32,128,512\}$, and
$\mathcal S_e=\{0,1,2\}$.
For each condition, we use disjoint validation and
test sets with $2,048$ trajectories per split,
processed in batches of $256$.
The $\phi$ realizations are fixed across conditions $\mathcal C_e$ to match their temporal evolution.

\textbf{Baselines.} We conceive the baselines to answer the following questions. Is QT better than Persistence under the current decoder misspecification? How much worse, in $\wasstwo$, is it relative to the true distribution oracle? Furthermore, how much of the performance discrepancy is due to the token model (sliced quantiles) and how much to the decoder (elliptical)? We provide $5$ baselines, as follows.

QT uses the normalized
sliced-quantile representation and input/output projection
scaling of Section~\ref{app-subsec:multivariate-gaussian}, adapted to dimension $3$. We use the slices of $\cV_3$ in~\eqref{eq:elliptical-identifying-directions}, with $L_d = \abs{\cV_3} = 6$, with tokens having dimension $6M$, and being normalized by
$1/\sqrt{6M}$. The elliptical decoder follows the same implementation as prior sections (see, e.g., Section~\ref{app-subsec:multivariate-gaussian}).

Our first baseline is Persistence. Second, we consider the True Distribution Oracle, which receives the exact mixture parameter \(a_t\) and generates the \(M\) particles from $\mu_t$ in~\eqref{eq-app:non-ellipticity-seq}. The \(M\)-particle clouds are generated using scrambled Sobol points, as before, and this baseline's error tot he target cloud $\hat \mu_t$ is averaged over $10$ such clouds. This measures finite-cloud discrepancy when the true (underlying) target distribution is known exactly.

Third, we consider the Population token baseline, which isolates the effects of using a quantile representation compared to true-distribution sampling. For measures~\eqref{eq-app:non-ellipticity-seq} with generic parameter $a$, we know the analytical expression its one-dimensional $v_\ell$-slice projections, $v_\ell \in \cV_3$, and corresponding CDF $F_{a, \ell}$ (see Evaluation, Section~\ref{app-subsec:additional-bimodal-gaussian}). We can numerically compute its quantile-cell averages as
\begin{equation}
    \bigl[\qq_M{(a)}\bigr]_{(\ell-1)M+j}
    =
    \frac{M}{\sqrt{6M}}
    \int_{(j-1)/M}^{j/M}
        F_{\ell,a}^{-1}(u)\,\mathrm{d}u,
    \qquad
    \ell\in[6],\quad j=[M],
    \label{eq-app:mixture-population-token}
\end{equation}
and assemble the normalized population token $\qq_{M, t}^\star = \qq_M(a_t)$. Here, knowledge of $a_t$ is only implicit, via $F_{\ell,a_t}$. To compute this baseline's $\wasstwo$ error relative to target clouds $\hat \mu_t$, we need to decode the Population quantile token into an $M$-point cloud. For this, we rely on two decoders:
\begin{enumerate}
    \item a decoder specialized to the mixture family~\eqref{eq-app:non-ellipticity-seq}. The decoder first estimates $\hat a_t$ in the interval $[0, 0.95]$, by solving
    \begin{equation}
\label{eq-app:mixture-param-optim}
    \hat a_t \in \arg\min_{a\in[0,0.95]}
    \bigl\|
        \qq_{M, t}^\star-\qq_M(a)
    \bigr\|_2^2,
\end{equation}
Then,
we construct
$\widehat Y_{t,i}
=
\bigl(
F_{1,\widehat a_t}^{-1}(u_{i,1}),
\phi_0(u_{i,2}),
\phi_0(u_{i,3})
\bigr)^\top$, for each Sobol point $u_i\in(0,1)^3$, $i \in [M]$, 
where $\phi_0$ is the standard-normal quantile function
defined in Proposition~\ref{prop:gaussian-moment-token-decoding}.
The resulting cloud approximates law~\eqref{eq-app:non-ellipticity-seq} using the mixture parameter $\hat a_t$,
whose coordinates are independent.
    \item our elliptical decoder, previously only used by QT. Using this decoder helps us quantify performance degradation compared to the mixture-aware decoder.
\end{enumerate}
For each decoder-based method, $\wasstwo$ error
is averaged over ten Sobol clouds with seeds
$\{0\}\cup [9]$.

Our final baseline uses QT token predictions, but decoded using the specialized mixture decoder. Note that optimization problem~\eqref{eq-app:mixture-param-optim} here is solved relative to the transformer output quantile token $\hat \zz_{t, M}$ . This evaluates the accuracy and appropriateness of the learned quantile representations by highlighting differences in $\wasstwo$ distance to the target cloud $\hat \mu_t$. Comparing its $\wasstwo$ error with that of the elliptical
decoder assesses the goodness of learned tokens (i.e., with the correct decoder, are the predictions competitive?) and the effect of decoder misspecification.

\textbf{Hyperparameter tuning.}
We tune the Quantile Transformer separately for each
$c\in\{0.25,1\}$, using the fixed pilot configuration
$(s=0,M=512)$.
The search space and selected values are listed in
Table~\ref{tab:gaussian-mixture-tuning}.
Tuning results are reported in
Figure~\ref{fig:mv-gaussian-mixture-tuning}.

\textbf{Training.}
We train a QT separately for every tuple in
$\mathcal C_e \times \mathcal M_e \times \mathcal S_e$
over $20{,}000$ steps, with convergence plots given in
Figure~\ref{fig:mv-nonelliptical-training}.
For both values of $c$, training and validation losses
decrease rapidly within the first $2{,}000$ steps and
remain closely aligned thereafter.
Residual token losses decrease substantially with $M$
and are comparable across both degrees of non-ellipticity.

\textbf{Evaluation metrics.}
We report the empirical $\wasstwo$
loss $\mathcal L^{\mathrm{test}}_{\wasstwo,\mathrm{emp}}$
and population-token loss
$\mathcal L^{\mathrm{test}}_{\qq}$ for each
condition, particle count, and respective baseline.

\begin{figure}[t!]
\centering

\begin{minipage}[t]{0.32\linewidth}
\centering
\vspace{2mm}
\plotpanel[\linewidth]{$c=0.25$}
  {figures/multivariate_nonelliptical_mixture/accuracy_vs_M_empirical_w2_population_tokenc025}
  {fig:population-c025-b}
\par\vspace{3mm}
\plotpanel[\linewidth]{$c=0.25$}
  {figures/multivariate_nonelliptical_mixture/accuracy_vs_M_empirical_w2_quantile_transformerc025}
  {fig:qt-c025-b}
\end{minipage}\hfill
\begin{minipage}[t]{0.32\linewidth}
\centering
\vspace{2mm}
\plotpanel[\linewidth]{$c=1$}
  {figures/multivariate_nonelliptical_mixture/accuracy_vs_M_empirical_w2_population_tokenc1}
  {fig:population-c1-b}
\par\vspace{3mm}
\plotpanel[\linewidth]{$c=1$}
  {figures/multivariate_nonelliptical_mixture/accuracy_vs_M_empirical_w2_quantile_transformerc1}
  {fig:qt-c1-b}
\end{minipage}\hfill
\begin{minipage}[t]{0.32\linewidth}
\centering
\vspace{2mm}
\plotpanel[\linewidth]{$a_t$ sensitivity $M=128, c=0.25$}
  {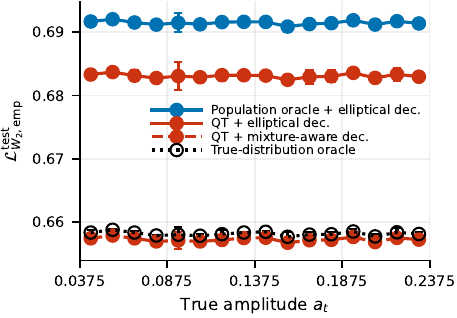}
  {fig:acc-by-amplitude-c025-b}
\par\vspace{3mm}
\plotpanel[\linewidth]{$a_t$ sensitivity $M=128, c=1$}
{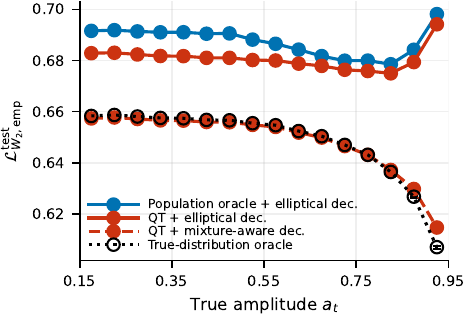}
  {fig:acc-by-amplitude-c1-b}
\end{minipage}

\caption{\textbf{1\textsuperscript{st} column:} performance under mild ellipticity departure. \textbf{2\textsuperscript{nd} column:} performance under stronger ellipticity departure. \textbf{3\textsuperscript{rd} column:} sensitivity of the empirical $\wasstwo$ error
to amplitude $a_t$ at $M=128$.}\vspace{-5mm}
\label{fig:accuracy-vs-M-bla-b}
\end{figure}

In Fig.~\ref{fig:accuracy-vs-M-bla-b}
(\ref{fig:population-c025-b},\ref{fig:population-c1-b}),
mixture-aware decoding of \emph{Population oracle} tokens matches the
\emph{True distribution oracle}, while elliptical decoding of these tokens is increasingly erroneous with stronger departure. Panels~(\ref{fig:qt-c025-b},\ref{fig:qt-c1-b}) show that QT also 
nearly matches the \emph{True distribution oracle} under mixture-aware decoding, suggesting the appropriateness of quantile representations in this scenario. QT incurs a similar error degradation for elliptical decoding, suggesting that  decoder
misspecification, rather than token prediction, is the
main source of excess error. Finally, panels (\ref{fig:acc-by-amplitude-c1-b}) and (\ref{fig:acc-by-amplitude-c025-b}) show splits average $\wasstwo$ errors according to $a_t$. We see that QT has a stable performance under mild-to-moderate distortion, while for $c=1$ when amplitude surpasses $0.75$, performance degrades. This degradation is in tandem with the Population oracle with elliptical decoder, showing again how errors hinge on correct decoder specification  in this scenario.
